\documentclass[10pt]{article}
\usepackage[letterpaper,textwidth=17.8cm,textheight=23.4cm,columnsep=13.5pt]{geometry}
\usepackage[utf8]{inputenc}
\usepackage[T1]{fontenc}
\usepackage{lmodern}
\usepackage{microtype}
\usepackage{amsmath,amsfonts,amssymb,mathtools,bm}
\usepackage{graphicx,xcolor,colortbl,booktabs,array,multirow}
\usepackage{algorithm}
\usepackage[noend]{algpseudocode}
\usepackage{enumitem,float,multicol}
\usepackage{authblk}
\usepackage[labelfont=bf]{caption}
\usepackage[numbers,sort&compress]{natbib}
\usepackage{jabbrv}
\usepackage{etoolbox,xifthen,environ}
\usepackage[colorlinks=true,allcolors=blue]{hyperref}
\DeclareMathOperator{\sign}{sign}

\newif\ifpreprintintable
\AtBeginEnvironment{table}{\preprintintabletrue}
\AtBeginEnvironment{table*}{\preprintintabletrue}
\AtBeginEnvironment{tabular}{\ifpreprintintable\sffamily\fontsize{7.5}{10}\selectfont\fi}

\makeatletter
\date{}

\RenewEnviron{abstract}{\global\let\preprint@abstract\BODY}
\newcommand{\equalauthors}[1]{\gdef\preprint@equal{#1}}
\newcommand{\correspondingauthor}[1]{\gdef\preprint@corresponding{#1}}
\apptocmd{\@maketitle}{\begin{quote}\small\preprint@abstract\end{quote}\vskip 1em}{}{%
  \PackageError{preprint}{Cannot add the abstract}{Check the definition of \string\@maketitle.}}
\pretocmd{\maketitle}{\twocolumn}{}{%
  \PackageError{preprint}{Cannot start two columns}{Check the definition of \string\maketitle.}}
\apptocmd{\maketitle}{%
  \begingroup%
  \footnotetext{\@ifundefined{preprint@equal}{}{\preprint@equal\ }%
    \@ifundefined{preprint@corresponding}{}{\preprint@corresponding}}%
  \addtocounter{footnote}{-1}\endgroup
  \addtocontents{toc}{\protect\setcounter{tocdepth}{0}}%
  \section{Introduction}}{}{%
  \PackageError{preprint}{Cannot extend the title block}{Check the definition of \string\maketitle.}}

\newboolean{shortarticle}
\newboolean{singlecolumn}
\let\ps@firststyle\ps@plain
\newcommand{\Firstpage}{}

\newcommand{\methodstext}[1]{\def\preprint@methods{#1}}
\newcommand{\preprint@methodshead}[1]{\par\smallskip\noindent\textbf{#1.}\enspace\ignorespaces}
\newcommand{\printmethods}{\@ifundefined{preprint@methods}{}{%
  \section{Materials and Methods}%
  \begingroup\small
  \renewcommand{\subsection}{\@ifstar\preprint@methodshead\preprint@methodshead}%
  \preprint@methods\par\endgroup}}
\newcommand{\thankstext}[1]{\def\preprint@acknow{#1}}
\newcommand{\printthanks}{\@ifundefined{preprint@acknow}{}{%
  \section*{Acknowledgments}\addcontentsline{toc}{section}{Acknowledgments}\preprint@acknow}}

\let\preprint@subsection\subsection
\newcommand{\preprintappendices}{%
  \onecolumn\appendix\small
  \addtocontents{toc}{\protect\setcounter{tocdepth}{2}}%
  \section*{Contents of the Appendix}%
  \begin{multicols*}{2}\raggedcolumns
    \renewcommand*{\l@subsection}{\@dottedtocline{2}{1.5em}{3.0em}}%
    \@starttoc{toc}\end{multicols*}\clearpage
  \renewcommand{\subsection}{\@ifstar\preprint@subsection\preprint@subsection}%
  \setcounter{figure}{0}\renewcommand{\thefigure}{A\arabic{figure}}%
  \setcounter{table}{0}\renewcommand{\thetable}{A\arabic{table}}%
  \setcounter{algorithm}{0}\renewcommand{\thealgorithm}{A\arabic{algorithm}}%
  \counterwithin*{equation}{section}\renewcommand{\theequation}{\thesection\arabic{equation}}%
  \renewcommand{\@seccntformat}[1]{%
    \ifstrequal{##1}{section}{Appendix \thesection: }{\csname the##1\endcsname\quad}}}
\makeatother

\newcommand{\SIE}{\mathbb{E}}
\newcommand{\SIdd}{\mathrm{d}}
\newcommand{\SIph}{\phi}                  %
\newcommand{\SIPh}{\Phi}                  %
\newcommand{\SID}{\mathcal{D}}            %
\newcommand{\SIind}{\mathbf{1}}
\newcommand{\SIhb}{\mathcal{H}}           %
\newcommand{\SIinternal}{S_I}  %
\newcommand{\SIexternal}{S_E}  %
\DeclareMathOperator*{\SIextr}{extr}

\begin{document}

\title{Dendritic gating and persistent activity enable local learning in recurrent neural networks}

\author[a,1,*]{Mattia Scardecchia}
\author[b,1,*]{Riccardo Zecchina}

\affil[a]{Department of Computer Science, Courant Institute School of Mathematics, Computing, and Data Science, New York University, New York, NY 10012, USA}
\affil[b]{Department of Computing Sciences, Bocconi University, Milan 20136, Italy}

\equalauthors{\textsuperscript{1}M.S. and R.Z. contributed equally to this work.}
\correspondingauthor{\textsuperscript{*}To whom correspondence may be addressed. E-mail: \href{mailto:mattia.scardecchia@nyu.edu}{\nolinkurl{mattia.scardecchia@nyu.edu}} or \href{mailto:riccardo.zecchina@unibocconi.it}{\nolinkurl{riccardo.zecchina@unibocconi.it}}.}

\begin{abstract}

A central challenge, both for modeling cortical learning and for energy-efficient hardware, is to understand how recurrent networks can learn through their own dynamics, using only local signals.
Here we address this problem by considering the plasticity rule, the structure of the neurons and the dynamics together.
During training, a transient supervisory signal guides the network toward an activity pattern. A rule local in space and time then makes this pattern stable, and reachable from the input alone.
We consider neurons with nonlinear dendritic branches, which gate recurrent signals and synaptic updates depending on the network's activity.
As the number and nonlinearity of the branches increase, the accuracy in image classification grows steeply, becoming comparable to that of backpropagation through time on the same architectures.
We show that the rule follows a route distinct from gradient descent: it directly shapes the attractors of the dynamics, and these attractors make its local updates globally effective.
Furthermore, persistent activity allows supervision windows and plasticity delays to vary independently across neurons, which removes the need for global coordination.
The trained networks tolerate noise better than those obtained by backpropagation, and learning remains effective with binary states and synapses.
Statistical-mechanical calculations indicate that the network can settle in dense regions of stable activity patterns, which support persistence, and that nonlinear branches increase its capacity for robust classification.
Together, these results suggest that effective local learning depends on the interplay between neuronal structure, collective dynamics and synaptic plasticity, and not on the rule alone.
\end{abstract}

\maketitle
\thispagestyle{firststyle}
\ifthenelse{\boolean{shortarticle}}{\ifthenelse{\boolean{singlecolumn}}{\abscontentformatted}{\abscontent}}{}

\Firstpage
Recurrent neural networks can compute by relaxing toward attractors.
In cortical circuits, recurrence is pervasive~\cite{douglas1995} and attractor dynamics support short-term memory and decisions~\cite{inagaki2019,finkelstein2021}.
In analog hardware, physical relaxation offers a route to low-energy computation~\cite{markovic2020}.
Learning in these systems must make task-relevant activity patterns stable and ensure that the appropriate inputs lead to them.
Both settings call for local plasticity rules that shape the dynamics of recurrent networks for a task, helping explain how neural circuits learn and enabling learning directly in hardware.%

Recurrent networks are commonly trained by backpropagation through time (BPTT)~\cite{werbos1990} or implicit differentiation at a fixed point~\cite{bai2019}.
Conventional implementations use feedback weights that mirror the forward ones (weight transport), additional memory, and a separate computation to assign credit, requirements that are hard to meet in biological circuits~\cite{lillicrap2020} and costly in analog hardware~\cite{momeni2025}.
Local alternatives ease some of these demands.
For networks that compute through evolving activity rather than a settled state, eligibility-based methods retain local traces of how synapses affect neuronal activity and combine them with a learning signal~\cite{bellec2020}.
These traces support online updates, but approximations to credit assignment through recurrent interactions can leave a performance gap relative to BPTT~\cite{marschall2020}.
For convergent networks, methods such as equilibrium propagation~\cite{scellier2017} and the least-control principle~\cite{meulemans2022} learn  from relaxation.
Of the recurrent variants reviewed in Table~\ref{tab:conditions}, none matches BPTT beyond MNIST unless it relies on weight transport and stores some auxiliary state,
such as the network activity at the end of a free relaxation.

\begin{table*}[t]
\centering
\caption{Local learning rules that use a network relaxation.
Each property is assessed separately across variants of a rule.}
\label{tab:conditions}
\footnotesize
\setlength{\tabcolsep}{2pt}
\begin{tabular}{@{}>{\centering\arraybackslash}p{0.6cm}>{\raggedright\arraybackslash}p{3.85cm}*{7}{>{\centering\arraybackslash}p{1.73cm}}@{}}
\toprule
 & & No weight transport & No auxiliary state & No Lyapunov function & Fast relaxation & No global coordination & Low precision & Match backpropagation \\
\midrule
\multirow{6}{*}[-2pt]{\rotatebox[origin=c]{90}{\textit{Feed-forward}}} & Dendritic microcircuits~\cite{sacramento2018} & $\sim$ & $\times$ & $\sim$ & $\sim$ & $\times$ & $\times$ & $\sim$ \\
\cmidrule(l{0pt}r{0pt}){2-9}
 & Dual propagation~\cite{hoier2023} & $\times$ & $\times$ & $\checkmark$ & $\checkmark$ & $\times$ & $\times$ & $\checkmark$ \\
\cmidrule(l{0pt}r{0pt}){2-9}
 & Predictive coding~\cite{whittington2017} & $\times$ & $\times$ & $\times$ & $\checkmark$\rlap{~\cite{pinchetti2025}} & $\checkmark$\rlap{~\cite{salvatori2024}} & $\times$ & $\checkmark$\rlap{~\cite{pinchetti2025}} \\
\cmidrule(l{0pt}r{0pt}){2-9}
 & Least control~\cite{meulemans2022} & $\checkmark$\rlap{~\cite{meulemans2021}} & $\times$ & $\checkmark$ & $\times$ & $\sim$\rlap{~\cite{meulemans2022strong}} & $\times$ & $\checkmark$ \\
\cmidrule(l{0pt}r{0pt}){2-9}
 & Equilibrium propagation~\cite{kerjan2026} & $\times$ & $\times$ & $\checkmark$\rlap{~\cite{scurria2026}} & $\checkmark$ & $\times$ & $\times$ & $\checkmark$ \\
\cmidrule[\lightrulewidth](l{0pt}r{0pt}){1-9}\morecmidrules\cmidrule[\lightrulewidth](l{0pt}r{0pt}){1-9}
\multirow{5}{*}[0pt]{\rotatebox[origin=c]{90}{\textit{Recurrent}}} & Predictive coding~\cite{salvatori2022} & $\times$ & $\times$ & $\times$ & $\times$ & $\times$ & $\times$ & $\times$ \\
\cmidrule(l{0pt}r{0pt}){2-9}
 & Least control~\cite{meulemans2022} & $\sim$ & $\times$ & $\sim$ & $\times$ & $\times$ & $\times$ & $\sim$ \\
\cmidrule(l{0pt}r{0pt}){2-9}
 & Equilibrium propagation~\cite{scellier2017} & $\sim$\rlap{~\cite{ernoult2020}} & $\times$ & $\sim$\rlap{~\cite{ernoult2020}} & $\times$ & $\times$ & $\sim$\rlap{~\cite{laydevant2021}} & $\checkmark$\rlap{~\cite{laborieux2021}} \\
\cmidrule(l{0pt}r{0pt}){2-9}
 & This work & $\checkmark$ & $\checkmark$ & $\checkmark$ & $\checkmark$ & $\checkmark$ & $\checkmark$ & $\checkmark$ \\
\bottomrule
\end{tabular}

\vspace{4pt}
{\sffamily\fontsize{7}{9}\selectfont\raggedright
Rows are grouped by how the trained network computes: feed-forward, with the relaxation used only for learning, or by a recurrent relaxation.
A variant of a method matches backpropagation on a benchmark if its test accuracy is at most 1 point below that of backpropagation, or of an equivalent exact-gradient method, on the same architecture.
The marks grade the hardest benchmark matched: $\checkmark$, harder than MNIST; $\sim$, MNIST only; $\times$, none.
The last column considers every variant of the method; the other columns consider only the variants that have the property.
A citation next to a $\checkmark$ or $\sim$ names the variant of the method that earns the mark, when it is not the version cited in the row's name (Appendix, Table~\ref{tab:si_conditions}).
Weight transport: learned symmetric interactions (transposed, tied or mirrored weights).
Auxiliary state: stored past states, error units or feedback controllers.
Lyapunov function: a prescribed function that the dynamics descends.
Fast relaxation: at most about 10 updates per neuron.
Global coordination: a network-wide event (phase switch, convergence check, plasticity trigger) gates supervision or plasticity.
Low precision: synaptic efficacies and neuronal states are binary. \par}
\end{table*}

Learning rules are usually judged by their ability to train an arbitrary architecture.
In the brain, by contrast, plasticity has likely evolved together with neurons and circuit dynamics, and its effectiveness may depend on both.
We therefore consider the three together.
On neuronal structure, most existing approaches use point neurons, which sum inputs before applying one nonlinearity.
Cortical dendrites instead integrate inputs within computational subunits~\cite{schiller2000,polsky2004} that can increase expressivity and storage capacity~\cite{poirazi2003,lauditi2024}.
Models have used them to segregate teaching signals~\cite{sacramento2018}, gate inputs~\cite{sezener2021}, and improve equilibrium propagation~\cite{kubo2026}.
In a recurrent network, dendritic branches could play a further role: by making the effective couplings and their changes depend on the network state, they would shape how a synaptic change made at one state interferes with the dynamics at others, affecting storage and generalization.

Classical attractor models rely on symmetric couplings for convergence~\cite{hopfield1982}.
Cortical connections are generally asymmetric~\cite{song2005}, and random asymmetric networks can be chaotic~\cite{sompolinsky1988chaos}.
For local and distributed learning, a useful property of the dynamics is the persistence of activity after supervision ends, since plasticity can then tolerate a delay and needs less coordination across neurons.
Persistent activity can arise from single-neuron mechanisms, from collective feedback in the network, or from both~\cite{major2004}.
In asymmetric networks of point neurons, it has been shown to allow local plasticity to stabilize activity patterns induced by transient supervision~\cite{badalotti2025}.

\begin{figure*}[t]
\centering
\includegraphics{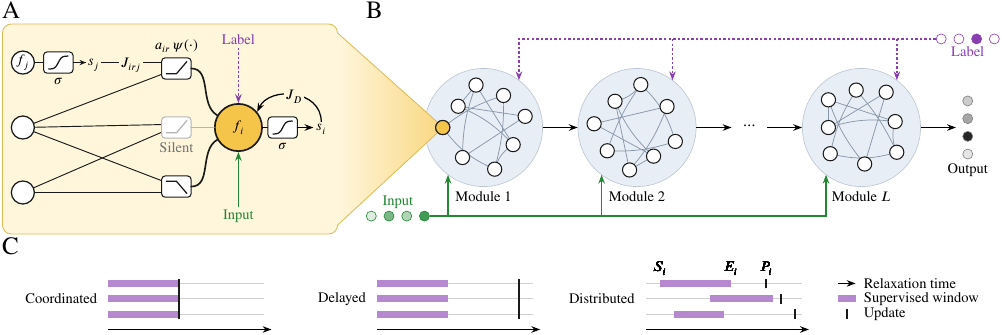}
\caption{\textbf{Overview of our model and algorithm.}
\textbf{(A) Dendritic neuron model.}
Neuron $i$ (shaded) has a membrane potential $f_i$, which integrates the states of other neurons through $R$ dendritic branches, and a state $s_i = \sigma(f_i)$.
Each branch sums the states of $K$ neurons, weighted by its synapses $J_{irj}$, and applies a rectifier $\psi$ multiplied by fixed signed weights $a_{ir}$ (negative at bottom), so it is silent (gray) when the sum is negative.
The soma adds the branch outputs to the self-coupling term $J_D s_i$, the input field and, in training, the supervisory signal (dashed).
\textbf{(B) Chain of $L$ recurrent networks of dendritic neurons.}
Every module receives the input and, in training, the label (dashed).
Each module after the first also reads the previous one, through multiplicative gates on its branches (section~\ref{sec:modules}).
A linear readout of the last module gives the output.
\textbf{(C) Training protocols.}
Each row is a neuron $i$, which receives the supervisory signal from time $S_i$ to $E_i$ and is updated at time $P_i$.
In the coordinated protocol, all neurons share one window and are updated at its end; in the delayed protocol, the update follows a free relaxation; in the distributed protocol, each neuron has its own window and delay (section~\ref{sec:protocol}).}
\label{fig:model}
\end{figure*}

Here we study the interplay of plasticity, dynamics and neuronal structure in asymmetric recurrent networks with discrete or continuous states and rectifier dendritic branches (Fig.~\ref{fig:model}A).
During training, a fixed random projection of the label provides a transient supervisory signal of finite strength, steering activity toward a task-informed state.
Building on the stabilization principle of Ref.~\cite{badalotti2025}, we introduce a novel two-term rule that jointly promotes the stability of this state and its reachability from the input alone.
The rule is local in space and time, learns within a single relaxation of a few steps, and works without weight transport, stored trajectories or error units (Table~\ref{tab:conditions}).
When plasticity acts after a delay, the supervised activity is sustained in the simplest way, by coupling each neuron to its own state, or collectively, through feedback from output neurons that amplifies the network's choice (section~\ref{sec:coordination}).

With enough branches, the rule reaches test errors comparable to those of our BPTT baselines, or lower, on the same architectures, for both CIFAR-10 and Fashion-MNIST~\cite{krizhevsky2009,xiao2017}, and the trained networks are more tolerant to noise at inference.
Dendritic gating contributes strongly, since it makes both the effective couplings and their changes depend on the network state.
With linear branches, the rule does not improve on random features; at a fixed number of synapses, its test error decreases steeply as the branches go from linear to rectifier, and most of this gain is retained with state-dependent gates whose parameters are not learned.

The learned dynamics also contributes.
The updates of the rule are nearly orthogonal to those of gradient descent on a terminal loss function.
Yet, in the networks it trains, an update reduces this loss more than a gradient step of the same size, because it can switch the attractor that an input reaches (section~\ref{sec:attractors}).

Since activity persists after supervision, learning can also be distributed: with randomized times for the supervision and plasticity of each neuron (Fig.~\ref{fig:model}C), performance is almost unchanged (section~\ref{sec:coordination}).
The coupling of each neuron to its own state is needed mainly early in training; later, the learned attractors hold the activity themselves.
The rule extends to chains of recurrent modules (Fig.~\ref{fig:model}B), in which deeper modules separate the classes progressively better, and to binary synapses and states, with hidden synaptic variables of as few as three bits.
In both cases, test errors remain comparable to those of BPTT.

Statistical mechanics complements these results by characterizing the available states and the dynamics that reach them.
Before learning, local-entropy calculations~\cite{baldassi2015} show that dense clusters of fixed points persist with dendrites and an input field, while dynamical mean-field theory~\cite{sompolinsky1987relaxational} and simulations indicate that large random networks converge above a finite critical coupling of each neuron to its own state.
During learning, belief propagation~\cite{mezard2009} shows that networks trained by the local rule can settle in regions containing many fixed points, whereas BPTT does not create such regions and activity continues to evolve: similar test errors are thus achieved through different collective dynamics.
Depending on the supervision scheme (section~\ref{sec:protocol}), the attractors built by the rule are shared by the inputs of a class or distinct for each input.
For the second kind, we compute the storage capacity in synthetic settings, treating recurrent trajectories as internal representations: rectifier branches store more than linear ones when classification requires large margins or labels are encoded in strong input correlations.

\section{The model and its dynamical features}

\subsection{Dendritic recurrent networks}
\label{sec:model}
We consider a recurrent network of $N$ neurons, each carrying a \textit{membrane potential} $f_i \in \mathbb{R}$.
The \textit{state} of neuron $i$ at time $t$ is $s_i^t = \sigma(f_i^t)$, where $\sigma: \mathbb{R} \to \mathbb{S}$ is either the sign function (discrete states, $\mathbb{S} = \{-1, +1\}$) or the hyperbolic tangent (continuous states, $\mathbb{S} = [-1, 1]$).
The membrane potentials evolve under the influence of an external input $\bm x \in \mathbb{R}^D$ and, optionally, a label $\bm y \in \mathbb{R}^C$:
\begin{equation}
\begin{aligned}
f_i^{t+1} ={}& (1-\tau)\, f_i^{t}
+ \tau \Big[ J_D\, s_i^{t} + h_i(\bm s^{t}) \\
&\qquad + \lambda_x \big(W^{\mathrm{in}} \bm x\big)_i
+ \lambda_y \big(W^{\mathrm{back}} \bm y\big)_i \Big],
\end{aligned}
\label{eq:dynamics}
\end{equation}
where $h_i(\bm s^t)$ is the \textit{recurrent drive}, $\tau \in (0,1]$ is the step size, $J_D \geq 0$ is a self-coupling, and $W^{\mathrm{in}} \in \mathbb{R}^{N \times D}$ and $W^{\mathrm{back}} \in \mathbb{R}^{N \times C}$ are fixed matrices. The coefficient $\lambda_x$ sets the strength of the input field, while $\lambda_y \ge 0$ controls whether supervision is active.
The self-coupling is introduced to induce bistability in the neurons~\cite{stern2014}. We use it for simplicity, but more biologically realistic choices have a similar effect on the dynamics~\cite{badalotti2025}.
In the simplest case, the drive can be taken as a linear combination of the states:
$h_i(\bm s) = \sum_{j \neq i} J_{ij}\, s_j$,
where $J \in \mathbb{R}^{N \times N}$ is an asymmetric coupling matrix. This \textit{point-neuron} model has been studied in Ref.~\cite{badalotti2025}.

With point neurons, the couplings mediating the interactions are independent of the network state. Instead, we consider a \textit{dendritic neuron} model in which the effective interactions contain state-dependent terms acting as gates. A dendritic neuron is characterized by synapses $J \in \mathbb{R}^{R \times N}$, a \textit{dendritic activation} $\psi: \mathbb{R} \to \mathbb{R}$, and branch weights $\bm a \in \mathbb{R}^R$. Each of its $R$ branches nonlinearly integrates inputs from $K$ other neurons, before aggregation in the soma (Fig.~\ref{fig:model}A):
\begin{equation}
\begin{aligned}
h_i(\bm s) &= \sum_{r=1}^{R} a_{ir}\, \psi\big(g_{ir}(\bm s)\big) , \\
g_{ir}(\bm s) &= \sum_{j \in B_{ir}} J_{irj}\, s_j ,
\end{aligned}
\label{eq:drive}
\end{equation}
where $B_{ir}$ contains the indices of the neurons that are input to branch $r$ of neuron $i$. We take $\psi$ to be a leaky rectifier, $\psi(g) = \max(g, \gamma g)$ with slope $\gamma \in [0,1]$, and keep the branch weights fixed; in most of the paper, $\gamma = 0$ (the rectifier).

\subsection{Convergence and persistent activity}
\label{sec:rm}
For point neurons with a self-coupling $J_D$, Ref.~\cite{badalotti2025} found that the fixed points of a random network include rare, dense and wide regions, the \emph{Representation Manifold} (RM), associated with dynamical accessibility.
We extend that analysis to dendritic neurons and to an input field, and compute the self-coupling above which the dynamics converges by dynamical mean-field theory (DMFT).

We take discrete states, a fixed Gaussian random field $\lambda_x\bm x$ and independent zero-mean Gaussian weights, with $K=N-1$; $\psi$ is the rectifier shifted and rescaled to zero mean and unit variance for a standard Gaussian argument, and the weights are scaled so that the recurrent drive has unit variance, the unit of $J_D$ and $\lambda_x$.
A state is a fixed point if $J_D+s_i[h_i(\bm s)+\lambda_x x_i]>0$ for every $i$.
For large $R$ we find (Materials and Methods; Appendices~\ref{si:sec:total}--\ref{si:sec:dmft} and Fig.~\ref{si:fig:entropy}):
\begin{itemize}\setlength{\itemsep}{0.5\itemsep}\setlength{\parskip}{0.5\parskip}
\item \emph{Fixed points are exponentially many, and typical ones are isolated}: other fixed points are exponentially many only beyond a finite Hamming distance, which shrinks steeply as $J_D$ grows. This suggests that the fixed points accessible to local algorithms are atypical~\cite{gamarnik2021overlap}.
\item \emph{The RM persists with dendrites and an input field, from $J_D\simeq0.1$}: above this value the local entropy~\cite{baldassi2015}, which counts the fixed points at distance $d$ from a reference one in the densest regions, grows monotonically with $d$, so these regions extend continuously to large distances.
Belief propagation biased towards them finds fixed points there.
\item \emph{The dynamics converges at a larger self-coupling}: DMFT~\cite{sompolinsky1987relaxational} places the threshold at $J_D\approx1.00$, $0.97$ and $0.89$ for $\lambda_x=0$, $0.2$ and $0.4$. In simulations ($N=12{,}288$, $R=128$) it is about $0.07$ lower, and grows mildly with $N$ towards these values.
\end{itemize}
The self-coupling is a simple way to make activity persistent before learning, whatever the state (Appendix, Fig.~\ref{fig:si_field_removal}A).
A collective mechanism can also sustain activity: in section~\ref{sec:coordination}, a soft winner-take-all feedback from the output neurons, which amplifies the choice of the network, replaces the self-coupling.
Finally, learning itself contributes, but selectively: with the proposed rule, networks reach fixed points within the first epoch even at $J_D=0$, and their basins of attraction then hold only the learned states.

\section{The learning algorithm}

\subsection{The training protocols}
\label{sec:protocol}

We now make precise the training strategy outlined in the introduction, starting from its difference from backpropagation.
With backpropagation through time, the inference dynamics is run for a fixed time, and the parameters are then updated in a direction that locally decreases a terminal loss.
Here a supervisory signal of finite strength steers the network toward a task-informed state, and local plasticity promotes both its stability without supervision and its reachability from the input-driven state.
No terminal loss function is differentiated through the recurrent dynamics, and nothing is propagated backward in time.
We describe the algorithm for classification, but the framework extends to other hetero-association tasks.

Assume that the network is presented with an input $\bm x \in \mathbb{R}^D$ with a one-hot label $\bm y \in \mathbb{R}^C$.
The network starts from the input-dependent state $\bm s^0 = \sigma(\bm f^0)$, with $\bm f^0 = W^{\mathrm{in}} \bm x$, and relaxes according to Eq.~\ref{eq:dynamics}; we write $\bm s^t$ for its state at time $t$.
Neuron $i$ receives a supervisory signal from time $S_i$ to time $E_i$.
In its simplest form, which we use unless stated otherwise, this signal is the term $\lambda_y (W^{\mathrm{back}} \bm y)_i = \lambda_y \xi^y_i$ of Eq.~\ref{eq:dynamics}, where the \textit{class prototype} $\bm\xi^y \in \{-1,+1\}^N$ is the column of $W^{\mathrm{back}}$ associated with the label.
At time $P_i \geq E_i$, the neuron changes its synapses by the local rule of section~\ref{sec:rule}, evaluated at the state of the network at that time, $\bm s^{P_i}$.
The input remains available throughout the relaxation, allowing the input-derived source state used by the reachability term to be evaluated without storing a past network state.
The training relaxation ends after $T$ steps, and the weights of a linear readout $W^{\mathrm{out}} \in \mathbb{R}^{C \times N}$ are trained on its final state with the delta rule for the cross-entropy loss, $\Delta W^{\mathrm{out}} \propto (\bm y - \bm p)\, (\bm s^T)^{\top}$, where $\bm p = \operatorname{softmax}(W^{\mathrm{out}} \bm s^T)$.
At inference, the network relaxes from $\bm s^0$ according to Eq.~\ref{eq:dynamics}, with $\lambda_y = 0$, for a fixed number of steps.
The predicted class is the index of the largest component of $W^{\mathrm{out}} \hat{\bm s}$, where $\hat{\bm s}$ is the state at the readout time, the end of this relaxation.

Throughout the paper, we consider three training protocols that differ in how the times $S_i$, $E_i$ and $P_i$ are chosen (Fig.~\ref{fig:model}C).
In the \textit{coordinated} protocol, all neurons share one supervised window and are updated at its end, which also ends the relaxation: $P_i = E_i = T$ for every neuron.
In the \textit{delayed} protocol, the shared window is followed by a free relaxation without the supervisory signal, after which all neurons are updated together: $P_i = T > E_i$.
In the \textit{distributed} protocol, each neuron has its own window and its own delay $P_i - E_i$, drawn at random for every neuron and every input.
In the coordinated and delayed protocols, every neuron is updated at the end of the training relaxation, $P_i = T$, so that the local rule acts on one state, $\bm s^T$.
We describe the rule for this case (Algorithm~\ref{alg:training}), which covers all our experiments except the distributed protocol of section~\ref{sec:coordination}, in which each neuron applies the same rule at its own time, to the state $\bm s^{P_i}$.

The framework is flexible: the local rule promotes reaching and holding the state at which it acts, so supervision need only make this state encode the desired output for the current input.
Pushing the network toward a class prototype is the simplest form of such supervision. An error-based version feeds back through $W^{\mathrm{back}}$ the error of a frozen readout (Appendix~\ref{si:single_self_coupling}).
Learning also does not require the relaxations to converge exactly: each relaxation runs for a fixed number of steps, and the local rule of section~\ref{sec:rule} is evaluated at the states reached.
In our benchmarks, two synchronous steps at $\tau = 1$ are already sufficient for good performance (Appendix, Table~\ref{tab:si_hyper}, Fig.~\ref{fig:si_relaxation}).
By contrast, reported implementations of methods that exploit convergent dynamics, such as equilibrium propagation~\cite{scellier2017,laborieux2021} and the least-control principle~\cite{meulemans2022}, typically relax for tens to hundreds of steps in simulation.

\subsection{Local plasticity: stability and reachability}
\label{sec:rule}

The local rule addresses two requirements: the supervised state $\bm s^T$ should be a stable fixed point of the dynamics without the supervisory signal, and it should be reachable by relaxation from the input-driven state.
Building on the stabilization principle of Ref.~\cite{badalotti2025}, we formulate both objectives through a neuron-wise margin and introduce an explicit reachability term.
The margin measures how robustly the dynamics at a given state drive each neuron toward a prescribed target sign.

To define the margin, consider a binary target $\bm t \in \{-1,+1\}^N$ and a source state $\bm s \in \mathbb{S}^N$.
Imagine perturbing the states that neuron $i$ reads, $\tilde s_j = s_j + \sqrt{\nu}\, \zeta_j$ for $j \neq i$, where the $\zeta_j$ are independent standard Gaussian variables and the variance $\nu$ is small.
The margin should capture the extent to which the perturbed state $\tilde{\bm s}$ would produce a drive that pushes neuron $i$ toward the target sign $t_i$.
To leading order in $\nu$, the total drive of neuron $i$ in the perturbed state $\tilde{\bm s}$ has mean $\mu_i(\bm s) = J_D\, s_i + h_i(\bm s) + \lambda_x (W^{\mathrm{in}} \bm x)_i$ and variance $\sigma_i(\bm s)^2 = \nu \lVert \bm q_i(\bm s) \rVert^2$, where $\bm q_i(\bm s)$ is the vector of the \textit{linear responses} $q_{ij}(\bm s) = \partial h_i / \partial s_j$ of the recurrent drive (Appendix~\ref{si:rule_derivation}). We define the margin as the target-aligned mean divided by the root-mean-square total drive,
\begin{equation}
m_i(\bm s,\bm t) = \frac{t_i\, \mu_i(\bm s)}{\sqrt{\mu_i(\bm s)^2 + \sigma_i(\bm s)^2}} .
\label{eq:margin}
\end{equation}
This quantity lies in $[-1,1]$, with values close to $1$ indicating that the total drive remains aligned with the target under most perturbations.
Indeed, to leading order in $\nu$, when $m_i(\bm s,\bm t) > 0$, the probability of a nonpositive target-aligned total drive is at most $1 - m_i(\bm s,\bm t)^2$ by Cantelli's inequality.
Because $\sigma_i = \sqrt{\nu}\, \lVert \bm q_i \rVert$, the margin depends on $\bm s$ and $\bm t$ only through the ratio $t_i \mu_i(\bm s) / \lVert \bm q_i(\bm s) \rVert$, and increases with it.

The two learning objectives correspond to different choices of source state, both computable at $\bm s^T$ from the network state or the input field, with the common target $\bm t = \sign(\bm s^T)$: the stabilization margin $m_i^{\mathrm{S}} = m_i(\bm s^T, \bm t)$ measures robustness to perturbations at $\bm s^T$, while the reachability margin $m_i^{\mathrm{R}} = m_i\big(\sigma(W^{\mathrm{in}} \bm x), \bm t\big)$ measures whether the total drive near the input-driven state points toward the target.
With discrete states, the target is $\bm s^T$ itself, and a positive stabilization margin at every neuron makes $\bm s^T$ a fixed point of the dynamics without supervision.
With continuous states, the target keeps only the signs of $\bm s^T$, so each neuron learns to give its total drive the correct sign rather than to reach a precise value of its state.

Each objective contributes its margin gradient only while the margin remains below a prescribed threshold.
Thus, for a generic parameter $\theta$ of neuron $i$, the update is
\begin{equation}
\Delta \theta = \eta \sum_{X \in \{\mathrm{R}, \mathrm{S}\}} \Theta\big(\kappa_X - m_i^X\big)\, \frac{\partial m_i^X}{\partial \theta} ,
\label{eq:rule}
\end{equation}
where $\eta$ is the learning rate, $\Theta$ is the Heaviside step function, and $\kappa_{\mathrm{R}}, \kappa_{\mathrm{S}} < 1$ are the two thresholds.
The derivatives are taken at fixed source state and target, so no differentiation through the relaxation is required.
The update uses presynaptic quantities and quantities aggregated within neuron $i$, including the total drive and the response norm entering the margin.
The gradient of the margin splits into two contributions, one from the mean and one from the variance:
\begin{equation}
\frac{\partial m_i}{\partial \theta} = \frac{1}{(\mu_i^2 + \sigma_i^2)^{3/2}} \left[ \sigma_i^2\, t_i \frac{\partial \mu_i}{\partial \theta} - \frac{t_i \mu_i}{2} \frac{\partial \sigma_i^2}{\partial \theta} \right] .
\label{eq:margin_grad}
\end{equation}
The first term increases the mean total drive toward the target sign.
Once the mean has that sign, the second term favors a reduction in variance, and hence in sensitivity to perturbations.

\subsection{Specializing the algorithm to dendritic networks}
\label{sec:dendritic_rule}

The local rule applies to any internal structure of the neurons; we now specialize it to the dendritic network of section~\ref{sec:model}.
For the leaky rectifier, the drive of a dendritic neuron can be written in the linear form of the point-neuron drive, but with state-dependent \textit{effective couplings} (Appendix~\ref{si:effective_couplings}).
Using $\psi(g)=g\psi'(g)$ away from the rectifier kink gives
\begin{equation}
\begin{aligned}
h_i(\bm s) &= \sum_{j \neq i} q_{ij}(\bm s)\, s_j , \\
q_{ij}(\bm s) &= \sum_{r:\, j \in B_{ir}} a_{ir}\, \psi'\big(g_{ir}(\bm s)\big)\, J_{irj} .
\end{aligned}
\label{eq:linear_response}
\end{equation}
The contribution of each synapse $J_{irj}$ to the effective coupling $q_{ij}(\bm s)$ is thus multiplied by the \textit{gate} $a_{ir}\, \psi'\big(g_{ir}(\bm s)\big)$ of branch $r$, which depends on the state; for $\gamma=0$, branches are either active or silent depending on the sign of $g_{ir}(\bm s)$.

For a dendritic network, away from gate boundaries, the update of each synapse is that of a point neuron with the effective couplings at the source state, but multiplied by the gate of its branch (Appendix~\ref{si:rule_derivation}):
\begin{equation}
\begin{aligned}
\frac{\partial m_i}{\partial J_{irj}} &= a_{ir}\, \psi'(g_{ir})\, \frac{\partial m_i}{\partial q_{ij}} , \\
\frac{\partial m_i}{\partial q_{ij}} &= c_i\, t_i \left[ s_j - \frac{\mu_i}{\lVert \bm q_i \rVert^2}\, q_{ij} \right] ,
\end{aligned}
\label{eq:rule_relu}
\end{equation}
where all quantities are evaluated at $\bm s$, $c_i = \sigma_i^2 / (\mu_i^2 + \sigma_i^2)^{3/2} > 0$, and the second line is Eq.~\ref{eq:margin_grad} for a point neuron with couplings $\bm q_i$.

The update of $J_{irj}$ in Eq.~\ref{eq:rule_relu} combines the presynaptic state $s_j$ with neuron-wide quantities ($c_i$, $\mu_i$, $t_i$ and $\lVert \bm q_i \rVert$) and the gate $a_{ir}\, \psi'(g_{ir})$ of branch $r$.
The full rule also requires $q_{ij}$, which sums the contributions of all branches of neuron $i$ that receive input from $j$ (Eq.~\ref{eq:linear_response}).
Keeping the denominator of the margin fixed when differentiating gives a simpler Hebbian update proportional to $t_i s_j$ that no longer requires $q_{ij}$ at the synapse.
The mean test error we obtained without retuning hyperparameters was at most $1.5$ percentage points higher than that of the full rule (Appendix, Table~\ref{tab:si_variants}).

The branch nonlinearity thus gates both the drive and the plasticity: for the rectifier, a branch that is silent in the source state receives no update.
This double gating is the key difference between dendritic and point neurons, and section~\ref{sec:dendrites} shows that it accounts for most of their performance gap.

To first order in $\eta$, provided the update does not cross a gate boundary at either state, an update $\eta\, \partial m_i / \partial J_{irj}$ at the source state $\bm s$ changes the effective couplings at another state $\bm s'$ by
\begin{equation}
\Delta q_{ij}(\bm s') = \eta\, \frac{\partial m_i}{\partial q_{ij}} \sum_{r:\, j \in B_{ir}} a_{ir}^2\, \psi'\big(g_{ir}(\bm s')\big)\, \psi'\big(g_{ir}(\bm s)\big) ,
\label{eq:effective_update}
\end{equation}
a sum over the branches that carry input $j$, weighted by the product of their gates at the two states.
Within this regime, an update with rectifier branches reaches another state only through the branches active at both, whereas for a point neuron it changes the couplings by the same amount at every state (Appendix~\ref{si:rule_derivation}).
Finite updates that cross gate boundaries can additionally change which branches contribute to the effective couplings.

\begin{algorithm}[t]
\caption{Training on one example $(\bm x, \bm y)$ in the coordinated and delayed protocols (section~\ref{sec:protocol}).}
\label{alg:training}
\begin{algorithmic}[1]
\State $\bm f \gets W^{\mathrm{in}} \bm x$, \quad $\bm s \gets \sigma(\bm f)$
\For{$k = 0, \dots, T-1$} \Comment{training relaxation}
  \State $\lambda \gets \lambda_y$ if $S \leq k < E$, else $0$
  \State $\bm f \gets (1 - \tau) \bm f + \tau \big[\bm\mu(\bm s) + \lambda\, \bm\xi^y\big]$
  \State $\bm s \gets \sigma(\bm f)$
\EndFor
\State $\bm t \gets \sign(\bm s)$
\For{each neuron $i$} \Comment{local plasticity}
  \State $m_i^{\mathrm{S}} \gets m_i(\bm s, \bm t)$
  \State $m_i^{\mathrm{R}} \gets m_i\big(\sigma(W^{\mathrm{in}} \bm x), \bm t\big)$
  \State $\Delta J_{irj} \gets \eta \sum_{X} \Theta(\kappa_X - m_i^X)\, \partial m_i^X / \partial J_{irj}$
\EndFor
\State $\Delta W^{\mathrm{out}} \gets \eta_{\mathrm{out}} \big(\bm y - \operatorname{softmax}(W^{\mathrm{out}} \bm s)\big)\, \bm s^{\top}$ \Comment{readout}
\State $J \gets J + \Delta J$, \quad $W^{\mathrm{out}} \gets W^{\mathrm{out}} + \Delta W^{\mathrm{out}}$
\end{algorithmic}
\end{algorithm}

\section{Experiments and analysis of learning}
\label{sec:experiments}
\subsection{The local rule is competitive with BPTT}
\label{sec:local_bptt}
To assess the performance of the local rule, we used
backpropagation through time (BPTT) as a reference on
the same network architectures, with Fashion-MNIST and
CIFAR-10~\cite{xiao2017,krizhevsky2009} as benchmarks
(Materials and Methods).

We varied the number of branches per neuron $R$ in networks of $N = 256$, $1024$ and $4096$ neurons, with discrete and continuous states.
BPTT trains the network by unrolling the inference dynamics for a fixed horizon and minimizing the cross-entropy of the readout at the terminal state with stochastic gradient descent.
With discrete states, we used a surrogate derivative for the sign function.
We set the self-coupling to zero in these benchmarks.
For the local rule, we triggered the plasticity rule immediately after the supervised window of the training relaxation (the coordinated protocol of section~\ref{sec:protocol}; Fig.~\ref{fig:model}C).
Section~\ref{sec:coordination} shows that a positive self-coupling makes the supervision much more flexible at almost no loss in performance.
As a reference, we also considered random features, a readout trained on the initial states $\bm s^0 = \sigma \left( W^{\mathrm{in}} \bm x \right)$.
We tuned the hyperparameters of both methods in one configuration (CIFAR-10, $N = 256$, $R = 64$), separately for each state type, and transferred them to all other configurations, checking that training remained stable (Materials and Methods).

\begin{figure*}[t]
\centering
\includegraphics{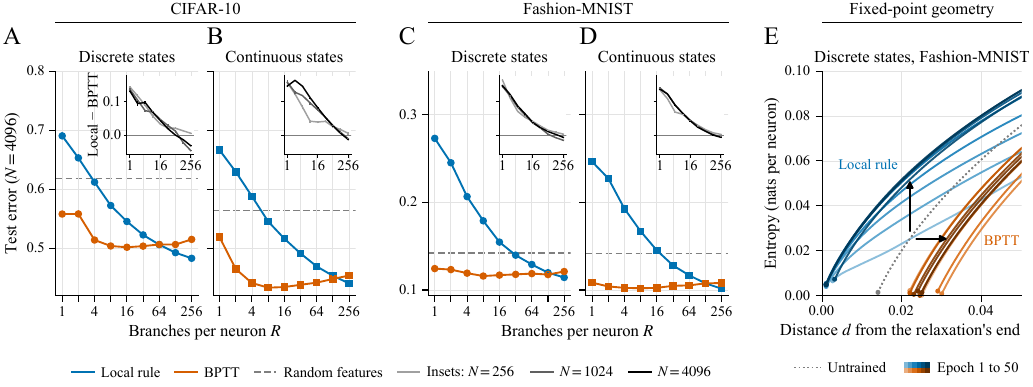}
\caption{\textbf{With many dendritic branches, the local rule is competitive with BPTT but shapes fixed points differently.}
Test error after $50$ epochs on CIFAR-10 (A, B) and Fashion-MNIST (C, D), with $K = 62$ synapses per branch.
\textbf{(A--D) Test error} ($N = 4096$).
The local rule keeps improving with $R$, while BPTT gains little beyond a moderate number of branches.
\textbf{Insets: test error of the local rule minus that of BPTT} at $N = 256$, $1024$ and $4096$.
As the number of branches per neuron $R$ grows, the local rule closes the gap with BPTT.
\textbf{(E) Fixed points near the end of a relaxation during training.}
Entropy of fixed points estimated by belief propagation at Hamming distance $d$ from the end of the relaxation of a test image, lighter for earlier epochs, dotted before training; networks trained on Fashion-MNIST as in C, at $R = 64$, with the changes given in Materials and Methods.
With the local rule, entropy increases with training and fixed points appear down to the smallest distances probed, suggesting a dense cluster; with BPTT, the nearest fixed points move away with training (arrows; dots mark where curves end).
Means and standard errors over $3$ training runs, or pairs of runs for the differences (E: one run per method); error bars are smaller than the symbols where not visible.}
\label{fig:local_bptt_performance}
\end{figure*}

With few branches, the local rule has a higher test error than BPTT, and even than random features, whereas BPTT outperforms random features already at $R = 1$ (Fig.~\ref{fig:local_bptt_performance}).
As $R$ increases, the test error of the local rule decreases steeply, while that of BPTT decreases much less, and only up to a moderate number of branches.
From an $R$ between 64 and 256, depending on the setting, the local rule is competitive with our BPTT baselines or better.
This pattern holds on both data sets, with both state types and at all three network sizes (Fig.~\ref{fig:local_bptt_performance}; Appendix, Figs.~\ref{fig:si_three_n} and \ref{fig:si_scaling_n}).
Both the stability and the reachability terms of the rule are needed: with either one alone, the trained network does not improve on random features (Appendix, Table~\ref{tab:si_term_ablation}).
The dependence on $R$ suggests that the state-dependent gating introduced by dendrites matters much more for the local rule than for BPTT, and makes the local rule competitive once each neuron has enough nonlinear branches.
Section~\ref{sec:dendrites} examines this role of gating, while section~\ref{sec:attractors} characterizes the learned dynamics and how it affects the effectiveness of plasticity.

\subsection{State-dependent gating enables effective learning}
\label{sec:dendrites}
\begin{figure*}[t]
\centering
\includegraphics{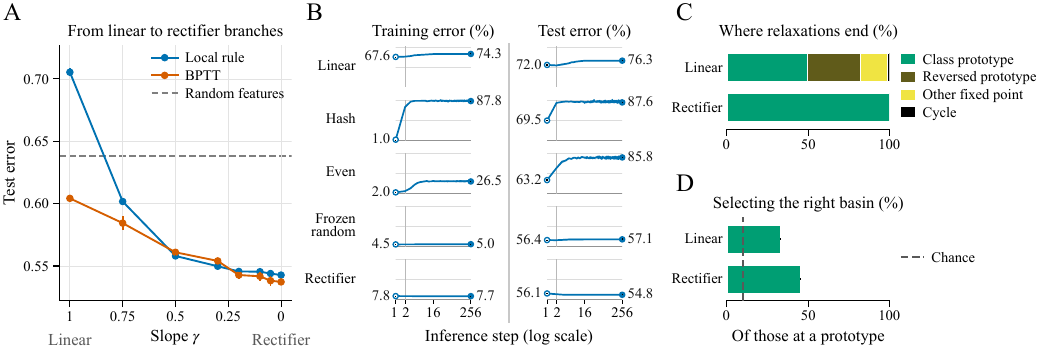}
\caption{\textbf{State-dependent gating enables effective learning with the local rule.}
Networks of $N = 256$ neurons trained on CIFAR-10 as in Fig.~\ref{fig:local_bptt_performance}, with $R = 256$ branches of $K = 62$ synapses.
\textbf{(A) From linear to rectifier branches.}
Test error against the slope $\gamma$ of the leaky rectifier, with discrete states; at $\gamma = 1$ the branches are linear and each neuron is a point neuron.
There, the local rule does not improve on random features; as $\gamma$ decreases, its error falls steeply and is competitive with that of BPTT for $\gamma \le 0.5$.
\textbf{(B) Training and test error during inference} (discrete states).
Numbers beside open and filled circles give the errors at steps $1$ and $256$, respectively.
The vertical line in each plot marks step $2$, the readout time in A.
All rows share the same scale within each column ($0$--$90\%$ for training and $50$--$90\%$ for test).
\textbf{(C) Where inference relaxations from test images end (discrete states).}
With rectifier branches, nearly every relaxation ends at a class prototype; with linear branches, half end at a spurious fixed point or a stable cycle.
Relaxations from random states end in the same way (Appendix, Table~\ref{tab:si_endpoints}).
\textbf{(D) Selecting the right basin.}
Share of the relaxations of C ending at a class prototype that end at that of the correct class (vertical line: chance).
Means and standard errors over $3$ training runs (shading in B, means only in C).}
\label{fig:dendrites}
\end{figure*}

Section~\ref{sec:local_bptt} showed that the local rule needs many branches to compete with BPTT.
To understand why, we first trained networks with linear branches, which make each neuron equivalent to a point neuron ($N = 256$, with $R = 256$ branches of $K = 62$ synapses, trained as in Fig.~\ref{fig:local_bptt_performance}).
In these networks the local rule does not improve on random features, even after a search over eight of its hyperparameters (Appendix~\ref{si:point_neuron_search}), whereas BPTT does (Fig.~\ref{fig:dendrites}A, $\gamma = 1$).
We then varied the slope $\gamma$ of the leaky rectifier (section~\ref{sec:model}) from $1$, which gives linear branches, to $0$, the rectifier.
Since the slope changes neither the inputs nor the number of synapses, varying it tests the effect of branch nonlinearity at a fixed parameter budget.
As $\gamma$ decreases from $1$, the test error of the local rule falls steeply, and for $\gamma \le 0.5$ it is competitive with that of BPTT (Fig.~\ref{fig:dendrites}A).
The test error of the local rule also falls steeply as the number of synapses per branch $K$ grows from $1$ (Appendix, Fig.~\ref{fig:si_routes}), as it does when the number of branches $R$ grows (Fig.~\ref{fig:local_bptt_performance}).

Next, we asked how the nonlinearity helps the local rule.
With the rectifier, the state decides which branches of each neuron are active, so the effective couplings depend on the state (Eq.~\ref{eq:linear_response}).
An update at one state then changes these couplings at another only through the branches active at both (Eq.~\ref{eq:effective_update}).
Recruiting different branches at the input-driven state and at the prototype can thus reduce interference between reachability and stabilization.
When nearby states share branches, stabilization can draw perturbed states back to the prototype, and reachability can extend the response learned at a training image to similar unseen images (Appendix~\ref{si:gating}).
To separate the contribution of this state-dependent gating from that of gates learned for the task, we froze the gate parameters.
The gate of each branch is then computed as that of a rectifier branch, but with a separate set of synapses that training does not change, while the synapses of the branch learn as before (Appendix~\ref{si:gating}).
The gates therefore remain state-dependent even though their parameters are fixed.

Frozen gates computed with the initial synapses, with independent random synapses or with the final synapses of a network trained by BPTT recover over $90\%$ of the gain of rectifier over linear branches (Appendix, Table~\ref{tab:si_gates}).
This is not because the gates of a rectifier network change little: training switches $34$ to $42\%$ of them.
Gates computed with the final synapses of a network trained by the local rule recover about $99\%$.
Recovering the gain requires gating in both the drive and the plasticity: with a gate in only one of them, the network performs as with linear branches.

Gates that are the same at a state and at its reverse (even gates), or that vary erratically with the state (hash gates), recover less of the gain or none of it (Appendix~\ref{si:gating}).
With either of these gates, training error is very low after one step, but test error is already higher than with rectifier branches or frozen random gates.
By step $256$, test error approaches chance and training error rises to $87.8\%$ with hash gates and $26.5\%$ with even gates.
Both errors change little with rectifier branches or frozen random gates (Fig.~\ref{fig:dendrites}B).

To see how gating shapes the attractors that the local rule creates (section~\ref{sec:attractors}), we ran the inference relaxations of networks with discrete states trained on CIFAR-10, from test images and random states (Fig.~\ref{fig:dendrites}C; Appendix, Table~\ref{tab:si_endpoints}).
With rectifier branches, all but a few relaxations in a thousand end at a class prototype.
With linear branches, half or more end elsewhere, mostly at the reversed pattern of a prototype or at a fixed point close to a mixture of three prototypes. %
A random firing threshold for each neuron breaks the symmetry between a state and its reverse and removes most reversed patterns, but the test error of the local rule stays above that of random features (Appendix~\ref{si:point_neuron_search}).
In all five networks of Fig.~\ref{fig:dendrites}B, the correct prototype is a fixed point for every sampled image.
Yet with even gates, $70\%$ of training trajectories and only $4\%$ of test trajectories end at a class prototype by step $256$.
With hash gates, none do (Appendix~\ref{si:gating}).

Reaching a class prototype does not by itself ensure correct classification; gating also helps the dynamics select the correct prototype.
Of the relaxations from CIFAR-10 test images that end at a prototype, $45\%$ reach that of the correct class with rectifier branches, against $33\%$ with linear branches (Fig.~\ref{fig:dendrites}D; Appendix~\ref{si:point_neuron_search}).
These results suggest that dendritic gating lets the local rule shape dynamics that converge less often to spurious attractors and select the correct basin more reliably, compared with point neurons.
The exact correspondence between attractors and class prototypes is a property of the chosen supervision scheme, not of the learning rule. With the error-based supervision of section~\ref{sec:protocol}, relaxations from different inputs end at different fixed points, with matching test error (Appendix~\ref{si:single_self_coupling}).

\subsection{Learned attractors make local updates globally effective}
\label{sec:attractors}
With enough branches, the local rule and BPTT reach similar test errors (section~\ref{sec:local_bptt}), but the dynamics they learn differ.
In long inference relaxations, the dynamics learned by the local rule converges, and its predictions are stable after the first two time units.
By contrast, the dynamics learned by BPTT does not settle within $64$ time units and its predictions are accurate only near the readout time it was trained for (Appendix, Fig.~\ref{fig:si_relaxation}).
This is consistent with its training objective, which constrains the output only at that time.
The dynamics learned by the local rule is also more tolerant to perturbations, both of the synapses and of the network state.
For example, when multiplicative noise of standard deviation twice the magnitude of each synapse is applied, the test error of BPTT rises $1.4$ to $3.1$ times as much as that of the local rule, depending on the data set and state type (Appendix, Fig.~\ref{fig:si_synapse_noise} and section~\ref{si:relaxation}).

Consistent with this, belief propagation~\cite{mezard2009} reveals a difference in the entropy of fixed points around the state reached at the end of an inference relaxation (Fig.~\ref{fig:local_bptt_performance}E; Materials and Methods).
For this analysis, the networks were trained with two changes of settings that leave the test error unchanged, and a self-coupling was added in the relaxations and in the count of fixed points.
Before training, the entropy profiles of the two methods coincide, and the estimates place the nearest fixed points at $d \approx 0.018$ from this state.
From the first epoch of the local rule, using a moderate stabilization threshold, the entropy grows and fixed points appear down to the smallest Hamming distance probed in nearly every case, suggesting that this state becomes immersed in a dense cluster of fixed points; after training with BPTT, the nearest fixed points remain at $d \approx 0.02$ (averages over images).
With a stabilization threshold approaching $1$, the local rule starts producing much stronger attraction around this state than with a moderate one (Appendix, Table~\ref{si:tab:threshold}; for the networks of section~\ref{sec:coordination}, Fig.~\ref{fig:si_field_removal}B).

This difference in behavior is also reflected in the mechanics of the update rule.
Unlike local approximations of gradient descent~\cite{marschall2020,scellier2017,laborieux2021,whittington2017}, the update of the local rule does not follow the gradient of a terminal loss function: on CIFAR-10 with continuous states, it is nearly orthogonal to the descent directions of the hinge loss toward the class prototype and of the cross-entropy of the readout (median cosine similarity $0.01$ and $0.002$; Materials and Methods).
Yet, in networks trained by the local rule, a weight change along the local rule's update, of the size of one training update, removes more of both losses than a change of the same size along their descent directions ($83\%$ and $84\%$, against $48\%$ and $31\%$; Appendix, Fig.~\ref{fig:si_update_gradient}).
Since the relaxations of these networks have converged by the time the losses are measured, each loss is a property of the fixed point reached.
The small component along the gradients does not explain the advantage: updates made exactly orthogonal to both keep more than $97\%$ of the reduction (Appendix~\ref{si:relaxation}).
The advantage is possible because the local rule's stability term has created basins of attraction: a finite change of the synapses can correct an error by switching the basin in which the relaxation ends.
This effectiveness in reducing a terminal loss through local plasticity depends on the dynamics that the local rule has shaped: in networks trained by BPTT, the descent directions remove more of both losses (Appendix~\ref{si:relaxation}).

Together with the last two subsections, these results show that with dendritic branches our local rule can reach competitive performance with BPTT, while learning different collective dynamics: rather than differentiating a terminal loss function through time, it creates task-informed attractors and makes the right one reachable from a given input.

\subsection{Persistent activity enables distributed learning}
\label{sec:coordination}
\begin{figure}[t]
\centering
\includegraphics{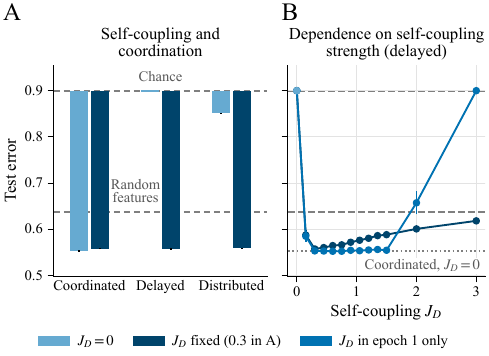}
\caption{\textbf{Self-coupling supports learning with delayed and distributed plasticity.}
Networks with discrete states ($N = 256$, $R = 64$) trained on CIFAR-10 in the coordinated, delayed or distributed protocol (Fig.~\ref{fig:model}C), with a delay of $10$ steps in the delayed protocol and independently randomized delays up to $10$ steps in the distributed protocol.
In the units of section~\ref{sec:rm}, where the recurrent drive has unit variance, the self-couplings of this figure are $\sqrt{R}=8$ times larger.
\textbf{(A) Test error in the three protocols}, without a self-coupling and with a fixed one ($J_D = 0.3$).
Each bar runs from chance down to the test error.
Without a self-coupling, the delayed and the distributed protocol stay at or near chance; with one, they come within $0.6$ percentage points of the networks of Fig.~\ref{fig:local_bptt_performance} (coordinated protocol, $J_D = 0$; Appendix, Fig.~\ref{fig:si_three_n}; dotted in B).
\textbf{(B) Test error against the self-coupling $J_D$ (its first-epoch value), in the delayed protocol.}
With a moderate self-coupling, the error nearly equals that of the coordinated protocol (dotted), even when $J_D$ acts only in the first epoch.
Means and standard errors over $3$ training runs.}
\label{fig:coordination}
\end{figure}

In the coordinated protocol of section~\ref{sec:protocol}, all neurons share one supervised window and undergo plasticity by the local rule exactly at its end (Fig.~\ref{fig:model}C).
Without self-coupling, the shared window is not strictly needed for good performance (Appendix, Fig.~\ref{fig:si_coordination_delays}), but it is important that plasticity happens without any delay (Fig.~\ref{fig:coordination}).
Relaxing this constraint matters for physical implementations of learning, in brains or in hardware, where the supervisory signal and the plasticity it triggers cannot be assumed to share a clock~\cite{gerstner2018}.
Here we show that a self-coupling removes this constraint, so that the local rule approaches the performance of section~\ref{sec:local_bptt} even when the supervised window and the delay before the update of every neuron are drawn independently at random.
We relate this to a form of short-term memory, held in the network's activity itself, which is supported by the self-coupling initially, and by the basins carved by training later on.

The analysis of section~\ref{sec:rm} suggests why a self-coupling might help: above the convergence threshold, the dynamics is expected to settle in the rare, dense regions of fixed points of the RM, rather than at an isolated fixed point~\cite{badalotti2025,baldassi2015,baldassi2016}.
With large enough self-coupling, the untrained network indeed stays close to the imposed state after supervision is removed (Appendix, Fig.~\ref{fig:si_field_removal}A).
Plasticity can then carve new task-informed basins through the stability term of the local rule, even after a delay.

To test whether a self-coupling makes delayed plasticity effective, we trained networks with the delayed and distributed protocols of section~\ref{sec:protocol}, in which plasticity need not occur exactly at the end of supervision (Fig.~\ref{fig:model}C; Materials and Methods).
Without a self-coupling, the test error of the delayed protocol stays close to chance, and that of the distributed protocol rises toward chance as the delays grow (Fig.~\ref{fig:coordination}; Appendix, Fig.~\ref{fig:si_coordination_delays}).
With a self-coupling held fixed during training, both protocols come within $0.6$ percentage points of the test error of the networks of section~\ref{sec:local_bptt} (Fig.~\ref{fig:coordination}A), and their error changes little with the delay, up to $20$ steps (Appendix, Fig.~\ref{fig:si_coordination_delays}).
Continuous states behave in the same way (Appendix~\ref{si:single_self_coupling}).
In a variant of the delayed protocol, a soft winner-take-all loop through the output neurons replaces the self-coupling during both training and inference, at similar test error (Appendix~\ref{si:single_self_coupling}).

The self-coupling is mainly needed in the first phases of training: setting it to zero after the first epoch largely preserves the performance of both protocols (Fig.~\ref{fig:coordination}B for the delayed protocol; Appendix, Fig.~\ref{fig:si_coordination_delays}).
A likely reason is that, once class-specific basins have formed, learning can proceed by reinforcing them and improving access to the appropriate basin from each input.
The basins themselves can then provide the persistence initially supported by the self-coupling, allowing the local rule to make progress without it.
Consistent with this, after training, the network holds the class prototype without a self-coupling, but not a random pattern imposed with the same strength.
It also returns to the prototype after a fraction of its signs are reversed (Appendix, Fig.~\ref{fig:si_field_removal}).
The two forms of persistence are thus distinct: the self-coupling holds any imposed state, so that new basins can form, while the learned basins hold only the states acquired in training.

\subsection{The local rule extends to spatial hierarchies and binary synapses}
\label{sec:modules}
\begin{figure}[t]
\centering
\includegraphics{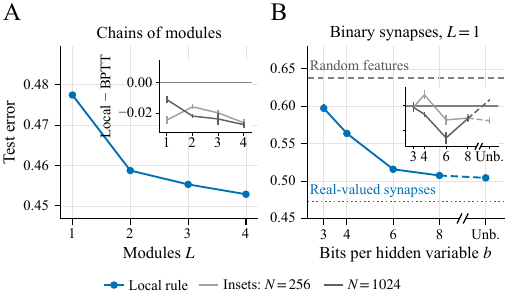}
\caption{\textbf{The local rule benefits from depth and tolerates binary synapses.}
Test error of the local rule after $50$ epochs on CIFAR-10 with the architecture of section~\ref{sec:modules} and discrete states ($N = 256$, $R=256$).
Insets: test error of the local rule minus that of BPTT in the same architecture (lower is better for the local rule), also at $N = 1024$.
The local rule is read after $10$ inference steps in A and after $2$ in B, BPTT at time $2$.
\textbf{(A) Chains of modules.} Test error against the number of modules $L$ (Eq.~\ref{eq:gated_drive}).
The error falls with depth, and the local rule is competitive with BPTT or beats it.
\textbf{(B) Binary synapses, $L = 1$.} Test error against the bits $b$ per hidden variable, with a real-valued readout; the unbounded hidden variable has no rounding or range.
Already with $3$ bits the error is below that of random features, and from $6$ bits on it approaches the unbounded case.
The local rule is competitive with BPTT or beats it.
Means and standard errors over $3$ training runs, or pairs of runs for the differences.}
\label{fig:extensions}
\end{figure}
We then extended the local rule to a spatial hierarchy of recurrent networks and to binary synapses.
Throughout this section, in place of the additive input field of Eq.~\ref{eq:dynamics}, the input gates the dendritic branches multiplicatively.
In a chain of $L$ such networks, the input gates of module $\ell > 1$ also read $K$ random neurons of module $\ell - 1$, so that the recurrent drive of Eq.~\ref{eq:drive} in module $\ell$ becomes
\begin{equation}
\begin{aligned}
h^{(\ell)}_i &= \sum_{r=1}^{R} a_{ir}\, G\big(u^{(\ell)}_{ir}\big)\, \psi\big(g_{ir}(\bm s^{(\ell)})\big), \\
u^{(\ell)}_{ir} &= \frac{1}{\sqrt{2}} \sum_{k=1}^{K} \Big[ U_{irk}\, \big(W^{\mathrm{in}}_{\ell} \bm x\big)_{c_{irk}} + V_{irk}\, s^{(\ell-1)}_{d_{irk}} \Big],
\end{aligned}
\label{eq:gated_drive}
\end{equation}
where $G(u) \propto 1 + \tanh u$, $\bm s^{(\ell)}$ is the state of module $\ell$, and the indices $c_{irk}$ and $d_{irk}$ select $K$ random components of the module's own input projection $W^{\mathrm{in}}_{\ell} \bm x$ and $K$ random neurons of module $\ell - 1$.
For $\ell = 1$, we drop the term in $V_{irk}$ and the factor $1/\sqrt{2}$ from $u^{(1)}_{ir}$.
The input-gate weights $U_{irk}$ and $V_{irk}$ can be learned in the same way as the synapses, according to Eq.~\ref{eq:rule} (Appendix~\ref{si:chains}).
With the local rule, each module also receives the label through its own $W^{\mathrm{back}}_{\ell}$, and the readout of the last module gives the output.
BPTT directly minimizes the cross-entropy of the last module's readout.
We tuned the hyperparameters of the local rule and of BPTT on a single dendritic network with input gates ($L = 1$; CIFAR-10, $N = 256$, $R = 256$), separately for each state type, and transferred them to $L = 2$, $3$, $4$ and $N = 1024$ (Materials and Methods).

From one module to four, the test error of the local rule falls by $1.4$ to $3.3$ percentage points on CIFAR-10, depending on state type and network size (Fig.~\ref{fig:extensions}; Appendix, Table~\ref{tab:si_chains}).
Readouts trained on each module of a four-module chain show that deeper modules separate the classes progressively better (Appendix, Fig.~\ref{fig:si_chain_modules}).
At every depth, with both state types and at both network sizes, the test error of the local rule is equal to or lower than that of BPTT (Fig.~\ref{fig:extensions}A, inset; Appendix, Table~\ref{tab:si_chains}).
These results show that, with dendritic neurons and supervision supplied to each module, our algorithm can learn effectively in a spatial hierarchy of recurrent networks.
We leave a systematic exploration of modular architectures within our framework for future work.

We now turn to binary synapses, focusing on discrete states in the $L = 1$ architecture on CIFAR-10.
Each synapse carries a hidden variable $w_{irj}$, and the network uses only its sign, $J_{irj} = \sign(w_{irj})/\sqrt{K}$.
The hidden variable takes one of $2^b$ evenly spaced values, symmetric about zero, so it can be stored in $b$ bits.
We do the same for the input-gate weights.
A change of the hidden variable that keeps its sign leaves the synapse unchanged, but changes how readily it will flip~\cite{baldassi2007efficient}.
The readout can be made binary as well, at a slightly higher test error (Materials and Methods).

Both the local rule and BPTT train the hidden variables $w_{irj}$ as their parameters, with a surrogate $\operatorname{sech}^2(w_{irj}/\omega)$ for the derivative of the sign, and after each update $w_{irj}$ is rounded to the nearest allowed value.
The surrogate, of width $\omega$, slows the hidden variables far from zero and stabilizes the signs.
We considered hidden variables of $b = 3$, $4$, $6$ and $8$ bits and, for comparison, unbounded hidden variables.
We tuned the spacing of the allowed values and the width $\omega$ on CIFAR-10 for both methods and in each case at $N = 256$, and transferred them to $N = 1024$.

Both methods stay below the test error of random features in every case, by $4$ to $5$ percentage points at $3$ bits and by $10$ to $14$ from $6$ bits on, and the local rule beats BPTT in eight of the ten cases (Fig.~\ref{fig:extensions}; Appendix, Table~\ref{tab:si_binary_results}).
With the local rule, $6$ bits per hidden variable bring the test error to about $1.2$ points above that with an unbounded hidden variable, at both network sizes, and from $6$ bits on a gap of $3.2$ to $4.4$ points to real-valued synapses remains.
These results show that our algorithm can be effectively adapted to work with binary synapses and states, motivating implementations in low-precision hardware~\cite{hubara2016,hirtzlin2020}.

\subsection{Dynamics length and neuronal structure affect the attractor storage capacity}
\label{sec:capacity}
With the class-prototype supervision of the experiments above, all the inputs of a class share one target attractor.
However, for other purposes we may want the representation of each input to preserve some of its identity.
We then ask how much a network of dendritic neurons can store when each input must reach a distinct attractor: how many random inputs can be driven in $T$ updates to stable fixed points that carry a random label.
With discrete states, $R\to\infty$ branches with a leaky rectifier of slope $\gamma$ ($\gamma=0$ is the rectifier, $\gamma=1$ a point neuron) and $P$ random pairs of inputs $\bm x\in\{\pm1\}^N$ and labels $y=\pm1$, we require that the dynamics started from $\bm s^0=\bm x$, with the field $\lambda_x\bm x$, reaches a fixed point $\bm s^T$ with fixed-point margin $k_0$ and a majority vote of at least $k_{\mathrm{out}}$ for the label (the readout margin).

\begin{figure}[t]
\centering
\includegraphics[width=\columnwidth]{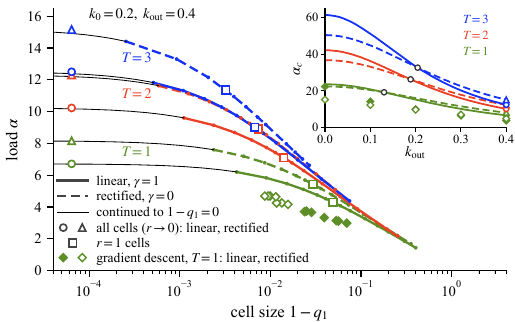}
\caption{\textbf{Capacity and size of the solution cells.} Main panel: largest load $\alpha$ at
which cells of size $1-q_1$ are still exponentially many ($q_1$: overlap of two solutions in the same cell), at
$k_{\mathrm{out}}=0.4$, for $T=1,2,3$ (green, red, blue), with linear (solid) and rectifier
(dashed) branches. Open circles and triangles: $\alpha_c$ (zero cell size); thin lines: interpolation to zero cell size;
squares: the cells that carry most of the volume; diamonds: gradient-descent solutions at
$T=1$, at the size of their own cell. Inset: $\alpha_c$ against $k_{\mathrm{out}}$; circles:
crossings of the linear and rectifier curves; diamonds: gradient descent at $T=1$, $N=800$, $R=10$.
$k_0=0.2$, $\lambda_x=0.25$, $J_D=0.6$. Details in the Appendix.}
\label{fig:capacity}
\end{figure}

In \emph{class} solutions all the inputs of a class reach the same attractor; for $T\ge2$ they are expected to exist at any load $P/N$ (Appendix).
Here, we focus on \emph{homogeneous} solutions, in which every input has an attractor of its own.
We count them by imposing conditions on the couplings that prevent a uniform component of the drives (Methods) and taking states uncorrelated across inputs apart from the readout magnetization.
Following~\cite{monasson1995}, we split the volume of the solutions into disjoint cells, one for each set of trajectories $\bm s^1,\dots,\bm s^T$, which act as internal representations; the capacity $\alpha_c=P/N$ is the load at which the non-empty cells stop being exponentially many (Methods; Appendix~\ref{si:capacity}).
The capacity counts every cell, however small; we also ask up to which load cells of a given size remain exponentially many.
At $k_0=0.2$, $\lambda_x=0.25$ and $J_D=0.6$ we find (Fig.~\ref{fig:capacity}):
\begin{itemize}\setlength{\itemsep}{0.5\itemsep}\setlength{\parskip}{0.5\parskip}
\item \emph{The capacity grows with $T$ and decreases with the readout margin}: with linear branches, $\alpha_c=23.7$, $42.2$ and $61.4$ for $T=1,2,3$ at $k_{\mathrm{out}}=0$, and $6.7$, $10.2$ and $12.5$ at $k_{\mathrm{out}}=0.4$; one step of replica symmetry breaking lowers $\alpha_c$ by at most $2.3\%$ at $T=1$ and $0.3\%$ at $T=3$.
\item \emph{Rectifier branches store more at large readout margins}: their capacity exceeds that of linear branches above $k_{\mathrm{out}}\approx0.13$, $0.19$ and $0.21$ for $T=1$, $2$ and $3$ (Fig.~\ref{fig:capacity}, inset).
\item \emph{Only rectifier branches use labels carried by input correlations}: when the inputs of the two classes differ only in their pairwise correlations, the capacity of linear branches is unchanged.
The capacity of rectifier branches grows with the strength of the correlations, by about $7\%$ at the largest strength ($T=2,3$, $k_{\mathrm{out}}=0.2$).
\item \emph{The capacity gain from longer dynamics is carried by small cells}: more updates make more trajectories reachable, but the added ones tend to be realized by smaller volumes of synapses.
Extra updates raise the largest load at which cells of a given size exist, but by less for larger cells (Fig.~\ref{fig:capacity}).
From $T=1$ to $T=3$ the cells that carry most of the volume of the solutions (squares in Fig.~\ref{fig:capacity}) shrink $7$ to $22$ times.
\item \emph{A gradient-based search on the synapses stays below capacity and away from the largest cells}: at $T=1$ it almost always reaches $0.6$--$0.7\,\alpha_c$, in cells $2$ to $6$ times smaller than the largest ones at the same load (measured at $k_{\mathrm{out}}=0.4$).
\end{itemize}

\section{Conclusions}
We have shown that a local rule that makes task-informed states stable and reachable trains asymmetric recurrent networks to classification errors comparable to those of BPTT.
What makes the rule effective is the interplay of plasticity, dynamics and neuronal structure.
Nonlinear dendritic branches, which gate both recurrent signals and synaptic updates, are essential: with linear branches, the same rule does not improve on random features.
The dynamics contributes in two ways.
The attractors built by the rule make its local updates globally effective, although they do not follow the gradient of a terminal loss.
Persistent activity, at first built into the network and later provided, selectively, by the learned attractors, lets plasticity act without global coordination.
The trained networks tolerate noise, and the rule extends to chains of modules and to binary synapses.

These results suggest that a local rule should be studied together with the neurons and the dynamics it acts on, rather than as a method for training arbitrary architectures.
Extending these findings beyond the tasks and protocols studied, and establishing the biological realization and the hardware costs of these mechanisms, are natural next steps toward learning systems designed around this interplay.

\methodstext{All the technical details for reproducibility of what follows are reported in the Appendix.

\subsection*{Analytical methods and numerics}
We characterized the fixed-point landscape using statistical-mechanics methods~\cite{mezard2009}. The first-moment calculation yielded the annealed entropy, while the replica method under the replica-symmetric (RS) ansatz provided an estimate of the quenched entropy in the thermodynamic limit. We checked the local stability of the RS solution throughout the parameter region analyzed. The Franz-Parisi potential method~\cite{franz1995recipes} was used to estimate the distance from a sampled fixed point beyond which other fixed points are exponentially many. To identify maximally dense regions of fixed points, we computed the local entropy within the one-step replica-symmetry-breaking (1RSB) formalism, reweighting states toward regions with the largest internal entropy at each prescribed distance~\cite{baldassi2016}.

We investigated the convergence threshold using dynamical mean-field theory (DMFT)~\cite{sompolinsky1987relaxational}, which describes the random-network dynamics through an effective single-neuron stochastic process with self-consistent temporal correlations. Threshold estimates were obtained by extrapolating the stationary spin-flip activity to zero, assuming a continuous transition. We compared these predictions with direct numerical simulations of the network dynamics, examining convergence times and residual activity across network sizes, numbers of branches, and input strengths.

The belief-propagation estimates come from density evolution of the replica-symmetric equations and check their numerical solution; the distance beyond which other fixed points are exponentially many (section~\ref{sec:rm}) is the replica-symmetric value.
The convergence thresholds of section~\ref{sec:rm} were estimated from simulations at $N=12{,}288$ and $R=128$, as the boundary of the region where all four sampled trajectories reach a fixed point within $2{,}048$ steps.
In the Appendix, Fig.~\ref{si:fig:entropy}A, this boundary is interpolated between the sampled values of $\lambda_x$, and the shading at larger $J_D$ is an illustrative continuation, not an infinite-system threshold.
In panel B, the local entropy is continued analytically where it is non-monotonic or negative.

For the constrained capacity calculation of section~\ref{sec:capacity}, we considered distinct attractors for individual inputs.
Let $\mu_i(\bm s)=J_D\,s_i+h_i(\bm s)+\lambda_x x_i$ be the total drive of neuron $i$, with $h_i$ the recurrent drive of Eq.~\ref{eq:drive}, and let the dynamics be $s_i^{t}=\sign\,\mu_i(\bm s^{t-1})$, with $\bm s^0=\bm x$.
The weight volume, written as a sum over the trajectories $\mathcal T=\{\bm s^1,\dots,\bm s^T\}$ of the inputs, is
\begin{multline}
V=\sum_{\mathcal T}\int \mathrm dJ\prod_{(\bm x,y)}\bigg\{\Theta\big(y\,m(\bm s^{T})-k_{\mathrm{out}}\big)\\
\times\prod_{i}\Big[\prod_{t=1}^{T}\Theta\big(s_i^{t}\mu_i(\bm s^{t-1})\big)\Big]
\Theta\big(s_i^{T}\mu_i(\bm s^{T})-k_0\big)\bigg\},
\label{eq:cap_volume}
\end{multline}
where $m(\bm s)=N^{-1}\sum_is_i$ and $\mathrm dJ$ is uniform over the normalized synapses that satisfy the conditions below.
Each term is the volume of a cell; the cells are disjoint, each factorizes over the neurons apart from the last condition below, and the trajectories act as internal representations~\cite{monasson1995}.
We computed the entropy of the non-empty cells, $\Sigma_{\mathrm{IR}}$, with the replica method, assuming Gaussian drives ($R\to\infty$), statistically equivalent neurons and inputs (which excludes the class solutions), and replica symmetry over the cells; $\alpha_c$ is the load at which $\Sigma_{\mathrm{IR}}$ vanishes.

The synapses sum to zero on each branch, $\sum_{j\in B_{ir}}J_{irj}=0$, the branch weights are balanced, $\sum_ra_{ir}=0$, and the couplings that each neuron sends to the others sum to zero, $\sum_i a_{ir(i,j)}J_{ir(i,j)j}=0$.
The branches then do not respond to the magnetization of the state, and (for linear branches) the recurrent drive has no uniform component.
Without these conditions a common mean of the couplings, at negligible entropic cost, makes the uniform states attractors and amplifies a weak label magnetization produced by the first update; for $T\ge2$ and $k_0<J_D$ the count then has no finite threshold.
To resolve the cells by size we weight each with its volume to the power $r$, $\sum_{\mathcal T}V(\mathcal T)^r=e^{N^2\phi(r)}$: $r\to0$ gives $\Sigma_{\mathrm{IR}}$ and $r=1$ the total volume to the leading exponential order.
The selected cells have size $1-q_1(r)$, with $q_1$ the overlap of two solutions in the same cell, and stop being exponentially many where $\phi(r)=r\phi'(r)$; this load gives the lines of Fig.~\ref{fig:capacity}.

Gradient searches ($T=1$, $N\le800$, $R=10$) used full-batch Adam with a straight-through sign and projection onto the conditions; low-rank class solutions were discarded, and cells were sampled by hit-and-run.

\subsection*{Networks and training}
We studied learning in simulations of the networks of section~\ref{sec:model}, trained by the local rule or by BPTT.
Unless stated otherwise, the experiments of section~\ref{sec:experiments} used the settings of this subsection.
We used the standard training and test splits of CIFAR-10 and Fashion-MNIST, with images flattened and standardized feature by feature, and no data augmentation.
Networks had $K = 62$ synapses per branch, each branch reading a random subset of the other neurons, and $R$ from $1$ to $256$ branches per neuron.
Section~\ref{sec:local_bptt} states the number of neurons $N$ in each analysis ($N = 256$, $1024$ or $4096$ in Fig.~\ref{fig:local_bptt_performance}); sections~\ref{sec:dendrites} and~\ref{sec:coordination} used $N = 256$, and section~\ref{sec:modules} used $N = 256$ and $1024$.
Branch synapses were initialized as independent Gaussian variables of variance $1/K$, the input projection and the readout as independent Gaussian matrices of variance $1/D$ and $1/N$, and the branch weights were fixed at $\pm 1/R$, half of each sign.
The dendritic activation was the rectifier, shifted and rescaled as in section~\ref{sec:rm}.
The class prototypes had independent entries, $+1$ or $-1$ with equal probability; they and the input projection were fixed.
The input field had strength $\lambda_x = 1/\sqrt{R}$, the standard deviation of the recurrent drive at initialization with discrete states.

The local rule used the coordinated protocol without a self-coupling ($J_D = 0$), with a training relaxation of $2$ steps of $\tau = 1$: $S_i = 0$ and $P_i = E_i = T = 2$.
The supervisory signal had strength $\lambda_y = 20$; at the end of the relaxation, the synapses were updated by Eq.~\ref{eq:rule}, and the readout by the delta rule.
At inference, the network relaxed for $2$ steps of $\tau = 1$, so that the readout time was $2$.
BPTT unrolled $8$ steps of $\tau = 0.25$, to the same readout time, and minimized the cross-entropy of the readout at that time by stochastic gradient descent on the synapses and the readout.
With discrete states, BPTT replaced the derivative of the sign function by $\beta\operatorname{sech}^2(\beta f)$ in the backward pass.

Both methods used updates averaged over minibatches of $16$ images and constant learning rates.
For both methods, the learning rate of the synapses ($\eta$ in Eq.~\ref{eq:rule} for the local rule) was a base rate, the same for every $R$, multiplied by $\sqrt{R}/K$.
Networks were trained for $50$ epochs and the error on the full test set was measured after the last epoch; we report means and standard errors over three training runs.
For random features, a linear readout was trained on $\bm s^0$ alone, with the same protocol as the readout of the local rule.

\subsection*{Hyperparameter selection}
Hyperparameters were selected at $R = 64$ and $N = 256$ on CIFAR-10 by random and Bayesian search on a validation split of the training set, separately for each method and state type, and transferred to the other values of $R$ and $N$ and to Fashion-MNIST.
Where the training error did not decrease monotonically with the transferred values, we halved the learning rate until it did, and kept the rate with the lowest test error among those tried.
This lowered the learning rate only for a few BPTT runs with $R \leq 4$.
For section~\ref{sec:modules}, we selected the hyperparameters of both methods again, on a single input-gated module ($L = 1$, $N = 256$, $R = 256$) on CIFAR-10, by Bayesian search on a validation split, separately for each method and state type.
We used them unchanged for chains of up to four modules and for $N = 1024$; the same check lowered no learning rate.

\subsection*{Fixed points of trained networks}
The networks of Fig.~\ref{fig:local_bptt_performance}E were trained as those of Fig.~\ref{fig:local_bptt_performance}C at $R = 64$, with two changes that leave the test error unchanged within $0.5$ percentage points: the local rule used $\kappa_{\mathrm{S}} = 0.5$ instead of $0.99$, and BPTT used steps of $\tau = 1$ instead of $0.25$.
To count fixed points, we added a self-coupling $J_D$ equal to $0.4$ times the standard deviation of the recurrent drive at a random state, and relaxed each network from a test image until it reached a fixed point, or for $256$ steps.
Belief propagation then estimated the entropy of fixed points as a function of the distance from the final state, the reference.

\subsection*{Inference dynamics and noise in the synapses}
The networks of Fig.~\ref{fig:local_bptt_performance} with $N = 4096$ and $R = 64$ relaxed from each test image to time $64$, each with its own step size, with the trained readout applied at every step.
In the same networks, we multiplied each branch synapse $J_{irj}$ by $1 + \epsilon \chi_{irj}$, with the $\chi_{irj}$ independent standard Gaussian variables drawn once per network.
We report the increase in test error over the noiseless network, averaged over three draws of the noise.
The BPTT baselines used their terminal-readout training objective, without additional training for persistent predictions.

\subsection*{Comparison with the gradient}
We trained networks of $N = 4096$ neurons with continuous states and $R = 64$ on CIFAR-10 and Fashion-MNIST for one epoch, by the local rule or by BPTT.
For each of $1{,}024$ training images, we changed the branch synapses along the update of the local rule for that image, or along the descent direction of one of two losses, the hinge loss toward the class prototype and the cross-entropy of the readout, both evaluated at time $64$ of the inference relaxation (Appendix~\ref{si:relaxation}).
In the locally trained networks, the dynamics had already converged by this time, both before and after the weight changes used to estimate the effect of one training update.
We measured the fraction of the loss removed against the size of the change, in units of one training update.

\subsection*{Training protocols and self-coupling}
In the experiments of Fig.~\ref{fig:coordination}, all relaxations used steps of $\tau = 1$ and inference lasted $10$ steps.
Outside the sweep of Fig.~\ref{fig:coordination}B, $J_D = 0.3$, the smallest value of that sweep whose test error is within half a percentage point of the sweep's lowest.
In the delayed protocol, a shared supervised window of $10$ steps was followed by a free relaxation of $10$ steps.
In the distributed protocol, the start of the window of each neuron, its length and the delay before the update were drawn uniformly from the integers $0$ to $9$, $1$ to $10$ and $0$ to $10$, independently for each neuron and each image.
Each update took effect at once; the distributed protocol used minibatches of one image, with both learning rates divided by $16$.
These schedules randomize supervision and plasticity timing within discrete-time network dynamics.

\subsection*{Input-gated branches and chains of modules}
The input gate of Eq.~\ref{eq:gated_drive} is normalized so that $\mathbb{E}[G(u)^2] = 1$ for a standard Gaussian variable $u$, and the factor $1/\sqrt{2}$ keeps the variance of its argument when the argument sums two terms.
The weights of the input gates were initialized and trained like the branch synapses.
The local rule used the coordinated protocol with a self-coupling $J_D$, selected with the other hyperparameters and kept at inference, and the network was read after $10$ inference steps; BPTT read the last module at time $2$, as above.
Readouts trained on the lower modules of a chain read the state of their module and took no part in training.

\subsection*{Binary synapses}
The hidden variables took the values $(k + 1/2)\,\vartheta$, for integers $k$ from $-2^{b-1}$ to $2^{b-1} - 1$, and each started at the value nearest to its real-valued initial synapse.
Each update of a hidden variable was rounded to a multiple of the spacing $\vartheta$, and the hidden variable was then clipped to the allowed range; the unbounded hidden variable had neither rounding nor range.
The readout can be real-valued or binary, its hidden variables handled as those of the synapses with their own spacing, width and learning rate; a binary readout gives a slightly higher test error with both methods.
For each method and number of bits, the spacing $\vartheta$ and the width $\omega$ were selected by Bayesian search on a validation split of CIFAR-10 at $N = 256$, with the other hyperparameters of the module with real-valued synapses.
The local rule was read after $2$ inference steps.

\subsection*{Use of generative artificial intelligence}
The authors used large language models (Claude Opus 4.8, Claude Opus 5.5, Claude Fable 5.2 and GPT-6 Astra) to assist with writing code, cross-checking analysis, tracking and monitoring experiments, and editing the manuscript for readability.}
\printmethods{}

\thankstext{We thank N. Brunel, R. Burioni, D. Badalotti and M. M\'ezard for discussions. We also thank Bocconi's Collaborative AI lab (CAIL) for making computational resources available.}

\printthanks{}

\bibliography{references}

\preprintappendices

\section{Entropy of fixed points as a function of self-coupling and input strength}
\label{si:sec:total}

We compute the entropy per neuron of fixed points of the random, fully asymmetric network, first by the annealed (first-moment) estimate and then by the replica method and belief propagation (BP). All logarithms are natural. Each neuron has a binary state $s_i\in\{-1,+1\}$. For two states, $q(\bm s,\bm s')=N^{-1}\bm s\cdot\bm s'$ and $d(\bm s,\bm s')=(1-q)/2$.

\begin{figure}[htbp]
\centering
\includegraphics[width=.70\linewidth]{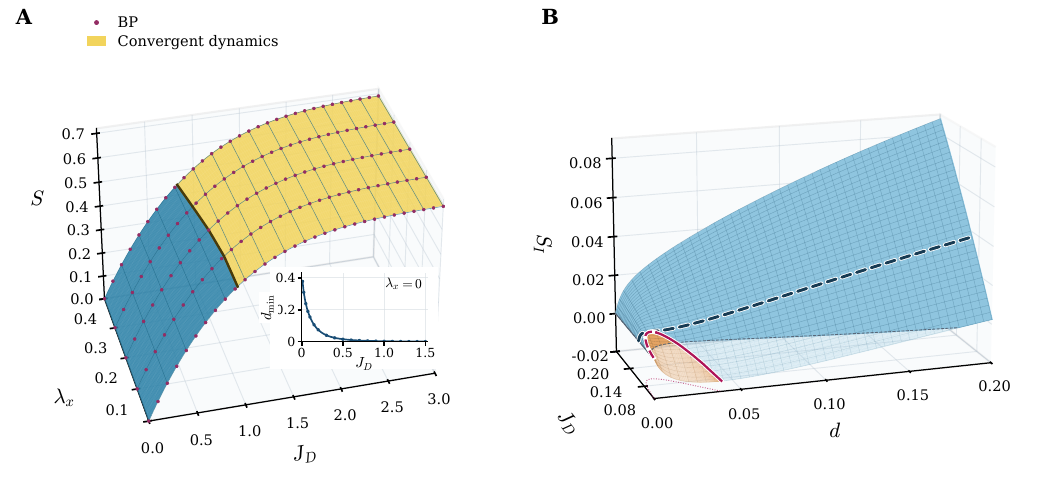}
\caption{\textbf{Entropy and local entropy of fixed points.}
Results for the fully connected network with centered, normalized
ReLU dendrites in the large-$R$ limit, with a quenched Gaussian input
field of mean zero and variance $\lambda_x^2$.
\textbf{(A)} Entropy $S$ as a function of self-coupling $J_D$ and input
strength $\lambda_x$. The surface shows the replica-symmetric prediction;
the small red points are independent belief-propagation
density-evolution estimates. Yellow shading marks the region above
the empirical convergence boundary, estimated from simulations with
$N=12{,}288$ and $R=128$ and by DMFT.
The inset shows the replica-symmetric estimate of the normalized
Hamming distance $d_{\min}$ from a uniformly sampled reference fixed
point to its nearest distinct fixed point, as a function of $J_D$
at $\lambda_x=0$.
\textbf{(B)} Local entropy $S_I$ as a function of normalized Hamming
distance $d$ and self-coupling $J_D$, at $\lambda_x=0.2$.
Light blue and ochre identify regions where $S_I$ increases and
decreases with $d$, respectively. The prominent dark dashed curve
marks $J_D^{\mathrm{mono}}\simeq0.1005$, above which the profiles
$S_I(d)$ are monotonic throughout the plotted distance range.
The magenta curve satisfies $\partial S_I/\partial d=0$,
with its dotted projection shown on the lower plane.
The grey dashed curve marks $S_I=0$; translucent coloring denotes
the negative-entropy region, where the formal analytical continuation
is retained. The fine surface grid follows sections of constant
$d$ and $J_D$.
}
\label{si:fig:entropy}
\end{figure}

\subsection{Ensemble and field covariance}
The recurrent drive, stability indicator, and number of fixed points are
\begin{equation}
 h_i(\bm s)=\sum_{r=1}^R a_{ir}\psi_c\!\left(\sum_{j\ne i}J_{irj}s_j\right),
 \qquad \chi_i(\bm s)=\Theta\!\left(J_D+s_i[h_i(\bm s)+\lambda_x x_i]\right),
 \qquad \mathcal N=\sum_{\bm s}\chi(\bm s),\quad \chi=\prod_i\chi_i .
\end{equation}
Here $\Theta(u)=1$ for $u>0$ and zero otherwise. The independent quenched variables have distributions $J_{irj}\sim\mathcal N(0,1/N)$, $a_{ir}\sim\mathcal N(0,1/R)$, and $x_i\sim\mathcal N(0,1)$. Reciprocal weights are independent. The self-coupling is added at the soma, outside the activation. We use the centered, unit-variance rectifier
\begin{equation}
 \psi_c(u)=\frac{\max(0,u)-c_1}{c_2},\qquad
 c_1=\frac1{\sqrt{2\pi}},\qquad
 c_2^2=\frac{\pi-1}{2\pi}.
 \label{si:eq:activation}
\end{equation}
In the large-$N$, large-$R$ Gaussian limit, the recurrent drives of two states of overlap $q$ have covariance
\begin{equation}
 C(q)=\frac{\sqrt{1-q^2}+(\pi-\arccos q)q-1}{\pi-1},\qquad
 C'(q)=\frac{\pi-\arccos q}{\pi-1},\qquad
 C''(q)=\frac1{(\pi-1)\sqrt{1-q^2}}.
 \label{si:eq:kernel}
\end{equation}
Thus $C(0)=0$, $C(1)=1$, and $J_D,\lambda_x$ are measured in recurrent standard-deviation units. The same input is used in every state, giving total covariance $K(q)=C(q)+\lambda_x^2$. For a linear activation, $C(q)=q$. The uncentered rectifier instead has marginal variance $1/2$; its value $1/(2\pi)$ at zero overlap is a covariance, not a marginal variance.

\subsection{Annealed entropy: the first-moment estimate}
The annealed estimate uses the first moment $\SIE[\mathcal N]$ of the fixed-point count and takes its logarithm after averaging over the disorder. Write $\SIph(t)=e^{-t^2/2}/\sqrt{2\pi}$, $\SID t=\SIph(t)\SIdd t$, and $\SIPh(u)=\int_{-\infty}^u\SID t$. For a specified state, each independent receiving row is stable with probability $\SIPh[J_D/\sqrt{1+\lambda_x^2}]$. Summing over states gives
\begin{equation}
 S_{\mathrm{ann}}=\lim_{N\to\infty}\frac1N\log\SIE[\mathcal N]
 =\log\!\left[2\SIPh\!\left(\frac{J_D}{\sqrt{1+\lambda_x^2}}\right)\right].
 \label{si:eq:annealed}
\end{equation}
Averaging the weights while keeping a typical input vector quenched gives the tighter bound
\begin{equation}
 S_{\mathrm{ann}\mid\mathrm{input}}=\int\SID t\,\log[\SIPh(J_D+\lambda_x t)+\SIPh(J_D-\lambda_x t)],
 \qquad S\le S_{\mathrm{ann}\mid\mathrm{input}}\le S_{\mathrm{ann}}.
\end{equation}
Here $S$ denotes the typical quenched exponential entropy. The replica continuation below describes that branch; a finite sample with $\mathcal N=0$ requires a separate prescription for $\log\mathcal N$.

\subsection{Replica-symmetric entropy}
The replica method estimates the disorder-averaged logarithm of the number of fixed points by introducing $n$ copies of the network state with the same couplings and input, calculating $\SIE[\mathcal N^n]$, and analytically continuing the result to $n\to0$~\cite{mezard2009}.
The indices $a,b=1,\ldots,n$ label these copies, and $s_i^{(a)}$ is the state of neuron $i$ in copy $a$. Their overlaps are $Q_{ab}=N^{-1}\sum_i s_i^{(a)}s_i^{(b)}$, with $Q_{aa}=1$; the auxiliary multipliers $\widehat Q_{ab}$ enforce these overlap values.
After averaging the quenched weights and input, each receiving neuron contributes a factor $\mathcal Z_n$. In this factor, $s^{(a)}=\pm1$ denotes its state in copy $a$, with the neuron index suppressed; the sum runs over all $2^n$ choices. Its drives without the self-coupling, $h_i(\bm s^{(a)})+\lambda_x x_i$, form a zero-mean Gaussian vector $\bm v=(v_1,\ldots,v_n)$ with covariance $\SIE_{\bm v}[v_av_b]=K(Q_{ab})=C(Q_{ab})+\lambda_x^2$. The symbol $\SIE_{\bm v}$ denotes this Gaussian average. Integrating over all off-diagonal overlaps and their multipliers gives
\begin{align}
 \SIE[\mathcal N^n]&\asymp\int\SIdd Q\,\SIdd\widehat Q\,
 \exp\!\left\{N\left[-\sum_{a<b}Q_{ab}\widehat Q_{ab}+\log\mathcal Z_n\right]\right\},\\
 \mathcal Z_n&=\sum_{s^{(1)},\ldots,s^{(n)}=\pm1}
 e^{\sum_{a<b}\widehat Q_{ab}s^{(a)}s^{(b)}}
       \SIE_{\bm v}\!\left[\prod_{a=1}^n\Theta(J_D+s^{(a)}v_a)\right].
 \label{si:eq:replicafactor}
\end{align}
Here $\asymp$ means equality at the leading exponential order in $N$. Each state $s^{(a)}$ remains coupled to its own fixed-point condition inside $\mathcal Z_n$.

Under replica symmetry (RS), all off-diagonal overlaps equal $q$ and their multipliers equal $\widehat q$. Gaussian integration and the limit $n\to0$ give
\begin{align}
 u&=\sqrt{C(q)+\lambda_x^2}\,w,\qquad \omega=\sqrt{\widehat q}\,t,\qquad
 \Delta=1-C(q),\nonumber\\
 P_s&=\SIPh\!\left(\frac{J_D+s u}{\sqrt\Delta}\right),\qquad
 A=\sum_{s=\pm1}e^{s\omega}P_s,\qquad
 S_{\mathrm{RS}}=\SIextr_{q,\widehat q}
 \left[\frac{\widehat q}{2}(q-1)+\SIE_{w,t}[\log A]\right].
 \label{si:eq:rsentropy}
\end{align}
The expectation is over independent standard normals $w,t$; $\SIextr$ means that derivatives with respect to $q,\widehat q$ vanish. The field $u$ is common to the replicas, while the remaining Gaussian field components are independent across replicas and have variance $\Delta$; $\omega$ is the auxiliary field associated with the overlap multiplier. With all single-state sums taken over $s=\pm1$, define the state probabilities and responses
\begin{equation}
 p_s=\frac{e^{s\omega}P_s}{A},\qquad
 m=\partial_\omega\log A=p_+-p_-,\qquad
 g=\partial_u\log A
 =\sum_s p_s
       \frac{s\SIph(a_s)}{\sqrt\Delta\,\SIPh(a_s)},
 \qquad a_s=\frac{J_D+s u}{\sqrt\Delta}.
 \label{si:eq:channel}
\end{equation}
Differentiating this entropy expression, including the $q$ dependence of both the common field variance and the variance of the independent components, yields
\begin{equation}
 q=\SIE[m^2],\qquad \widehat q=C'(q)\SIE[g^2].
 \label{si:eq:rsequations}
\end{equation}
These two equations determine the entropy surface. At $\lambda_x=0$, the symmetric branch has $q=\widehat q=0$ and $S_{\mathrm{RS}}=\log[2\SIPh(J_D)]$. At $J_D=0$, $\widehat q=0$, $S_{\mathrm{RS}}=0$, and $q=(2/\pi)\arcsin[(C(q)+\lambda_x^2)/(1+\lambda_x^2)]$.

\subsection{BP density evolution and numerical checks}
For the random ensemble, BP density evolution iterates the two right-hand sides of~\eqref{si:eq:rsequations}~\cite{mezard2009}. Its stationary Bethe entropy is
\begin{equation}
 S_{\mathrm{BP}}=\SIE\!\left[-\sum_s p_s\log p_s+
                         \sum_s p_s\log P_s\right]
                 +\frac{\widehat q}{2}(1-q).
 \label{si:eq:deentropy}
\end{equation}
It equals~\eqref{si:eq:rsentropy} at a saddle, since
$\SIE[\omega m]=\widehat q(1-q)$. The BP points in Fig.~\ref{si:fig:entropy}A are therefore density-evolution estimates for the random ensemble, rather than finite-instance measurements.

We initialized $q=\widehat q=0$, retained half the old values at each update, and required the maximum \emph{undamped} residual to be below $2\times10^{-12}$ within 2,000 iterations. We used normalized Gauss--Hermite quadrature with 40 nodes per Gaussian, which agreed with 64 nodes to within $2\times10^{-9}$. An independent root solver used segmented Gaussian integration around the physical-field thresholds. For numerical stability, we evaluated $\log P_s$, all sums and $g$ in logarithmic form, and rejected solutions outside $0\le q<1$, $\widehat q\ge0$.

We tested local RS stability separately from iterative convergence. With derivatives taken at fixed $\Delta$,
\begin{equation}
 A_r=\SIE[(1-m^2)^2],\quad B_r=C'(q)\SIE[(\partial_um)^2],\quad
 D_r=C'(q)^2\SIE[(\partial_ug)^2]+C''(q)\SIE[g^2],\quad
 \Lambda_r=1-B_r-\sqrt{A_rD_r}.
 \label{si:eq:replicon}
\end{equation}
A positive $\Lambda_r$ indicates stability to infinitesimal replicon perturbations, without excluding a discontinuous competing saddle. On the 3,146-point grid $J_D=0,0.025,\ldots,3$ and $\lambda_x=0,0.02,\ldots,0.5$, the minimum of $\Lambda_r$ is $0.53$, so the RS solution is locally stable over the range of Fig.~\ref{si:fig:entropy}A. The RS and BP entropies agree to within $10^{-13}$. The largest difference between the annealed and RS entropies is $1.22\times10^{-3}$ nats per neuron. For reference, $J_D=0.5,\lambda_x=0.2$ gives $(q,\widehat q,S)=(0.0163,0.00289,0.319)$.

\section{Distance from a typical fixed point to its nearest distinct fixed points}
\label{si:sec:fp}

We choose a reference uniformly among the fixed points of each random network and compute the quenched number of neighboring fixed points. With $p=1-2d$,
\begin{equation}
 \Omega(\widetilde{\bm s},d)=\sum_{\bm s}\chi(\bm s)
       \SIind\{N^{-1}\bm s\cdot\widetilde{\bm s}=p\},\qquad
 V(d)=\lim_{N\to\infty}\frac1N\SIE\!\left[
 \frac{\sum_{\widetilde{\bm s}}\chi(\widetilde{\bm s})
             \log\Omega(\widetilde{\bm s},d)}{\mathcal N}\right].
 \label{si:eq:fpdefinition}
\end{equation}
This is the Franz--Parisi construction~\cite{franz1995recipes}, applied to isolated binary solutions as in Huang and Kabashima~\cite{huang2014origin}. Uniform sampling differs from sampling an attractor by the dynamics, which weights its basin.

\subsection{Zero-input saddle}
The replica construction uses $n$ reference replicas and $\ell$ neighboring replicas:
\[
\lim_{n\to0}\partial_\ell\SIE[\mathcal N^{n-1}\sum_{\widetilde{\bm s}}
\chi(\widetilde{\bm s})\Omega^\ell]_{\ell=0}.
\]
The $d_{\min}$ curve in Fig.~\ref{si:fig:entropy}A is computed at $\lambda_x=0$. On its symmetric branch, the reference RS overlap and the overlaps with auxiliary reference replicas vanish. Three unknowns remain: the neighbor--neighbor overlap $r$, its multiplier $\widehat r$, and a field $b$ imposing the reference overlap $p$.

We multiply the local reference field and the neighboring fields by the reference state, so that the reference state becomes $+1$. The transformed reference field $v$ has conditional density
$\SIph(v)\SIind\{v>-J_D\}/\SIPh(J_D)$. Let
\begin{align}
 c&=C(p),\qquad k=C(r),\qquad
 U=cv+\sqrt{k-c^2}\,w,\qquad \Xi=b+\sqrt{\widehat r}\,t,\nonumber\\
 P_s&=\SIPh\!\left(\frac{J_D+s U}{\sqrt{1-k}}\right),
 \qquad A=\sum_s e^{s\Xi}P_s,\qquad
 \langle O\rangle_{\mathrm{ref}}
 =\frac1{\SIPh(J_D)}\int_{-J_D}^{\infty}\SID v\int\SID w\,\SID t\,O .
 \label{si:eq:fpfields}
\end{align}
The common neighbor covariance conditional on $v$ is $k-c^2$; the field component independent for each neighbor has variance $1-k$. The RS potential and its saddle equations are
\begin{align}
 V(p)&=\SIextr_{r,\widehat r,b}
 \left[\frac{\widehat r}{2}(r-1)-bp+\langle\log A\rangle_{\mathrm{ref}}\right],
 \label{si:eq:fpentropy}\\
 r&=\langle m^2\rangle_{\mathrm{ref}},\qquad
 \widehat r=C'(r)\langle g^2\rangle_{\mathrm{ref}},\qquad
 p=\langle m\rangle_{\mathrm{ref}},
 \label{si:eq:fpequations}
\end{align}
where $m=\partial_\Xi\log A$ and $g=\partial_U\log A$ use~\eqref{si:eq:channel}. We required $C(r)\ge C(p)^2$, $r<1$, and $\widehat r\ge0$, and checked that $r\ge p^2$. At $p=0$ the solution gives $V=\log[2\SIPh(J_D)]$. At $J_D\to\infty$, $\widehat r=0$, $b=\operatorname{arctanh}p$, $r=p^2$, and
$V=\SIhb(d)=-d\log d-(1-d)\log(1-d)$. These limits check the reference normalization and the sign of the overlap term. For $\lambda_x>0$, the biased reference and additional cross overlaps must be retained; the displayed equations are the zero-input reduction.

\subsection{Distance threshold and numerical procedure}
The RS estimate $d_{\min}$ is the first positive zero where $V(d)$ enters its nonnegative branch. The isolated self-contribution at $d=0$ is excluded. A negative continued potential indicates absence of a typical exponential shell count; it is not a finite logarithm of an empty set. The crossing estimates the onset of exponentially many neighbors of a typical reference, rather than the closest pair in a finite network, and does not exclude exceptional subexponential neighbors.

For each trial $d$, we solved~\eqref{si:eq:fpequations} and evaluated~\eqref{si:eq:fpentropy}. We continued the saddle in $d$ until $V$ changed sign and located the crossing by Brent's method, reconverging the saddle at every trial $d$. The reference integral used Gaussian-weighted Legendre rules on $[-J_D,12]$, split around $v=\pm J_D/c$ when $c>0$, and the two common Gaussian fields $w$ and $t$ used Hermite quadrature. We repeated the complete crossing calculation at three precision levels, with 40, 72, and 112 Hermite nodes for $w$ and 16, 24, and 36 Legendre nodes per reference interval. We also checked the calculation against an independent direct triple quadrature on finer grids.

The 20-point curve covers $0.01\le J_D\le1.5$. Representative values are
\begin{equation}
 \begin{array}{c|rrrr}
 J_D&0.1&0.5&1.0&1.5\\\hline
 d_{\min}&0.154&0.0152&0.00225&0.000313
 \end{array}
\end{equation}
The largest change between the last two precision levels was $1.7\times10^{-10}$; we retain a conservative numerical precision of $10^{-8}$. The constrained-sector replicon response radius is below $0.653$ at these crossings. These are checks of the numerical RS solution, not bounds on finite-size errors or on competing saddles. Geometric isolation alone does not determine basin size.

\section{Local entropy from one-step replica symmetry breaking}
\label{si:sec:local}

We use the local-entropy reweighting of Baldassi et al.~\cite{baldassi2015} in the mutual-overlap formulation adopted by Badalotti et al.~\cite{badalotti2025}. The dendritic generalization replaces the core-model physical covariance $q$ by $C(q)$; the overlap-enforcing terms retain $q$ itself. A quenched input adds $\lambda_x^2$ to the common physical covariance.

\subsection{Constrained groups and their reweighted entropy}
For integer $y\ge2$, we count groups of $y$ fixed points at prescribed mutual overlap $q_1=1-2d$:
\begin{equation}
 \mathcal Z_y(q_1)=
 \sum_{\bm s^{(1)},\ldots,\bm s^{(y)}}\prod_{a=1}^y\chi(\bm s^{(a)})
 \prod_{a<b}\SIind\{N^{-1}\bm s^{(a)}\cdot\bm s^{(b)}=q_1\}.
 \label{si:eq:tuple}
\end{equation}
We replicate this group $n$ times and take $n\to0$. The one-step replica-symmetry-breaking (1-RSB) ansatz assigns overlap $q_1$ within a group and $q_0$ between groups, with multipliers $\widehat q_1,\widehat q_0$. After integrating the Gaussian field components that are independent across replicas, the single-neuron terms are
\begin{align}
 u&=\sqrt{C(q_0)+\lambda_x^2}\,w_0+\sqrt{C(q_1)-C(q_0)}\,w_1
       \equiv u_0+\sqrt{v_1}\,w_1,\nonumber\\
 \omega&=\sqrt{\widehat q_0}\,t_0+\sqrt{\widehat q_1-\widehat q_0}\,t_1
       \equiv \omega_0+\sqrt\delta\,t_1,\qquad
 \Delta_1=1-C(q_1),\\
 P_s&=\SIPh\!\left(\frac{J_D+s u}{\sqrt{\Delta_1}}\right),
 \qquad A=\sum_s e^{s\omega}P_s,\qquad
 I(w_0,t_0)=\SIE_1[A^y],\qquad
 \langle O\rangle_y=\frac{\SIE_1[A^yO]}{I}.
 \label{si:eq:1rsbfields}
\end{align}
All four Gaussian variables are independent standard normals. $\SIE_0$ averages over $w_0,t_0$, and $\SIE_1$ over $w_1,t_1$; the normalized inner average is formed separately for each $w_0,t_0$. The real representation requires $0\le q_0\le q_1<1$ and $0\le\widehat q_0\le\widehat q_1$.

Counting within- and between-group pairs in~\eqref{si:eq:replicafactor} gives the reweighted entropy per neuron, $G_y=\lim_{N\to\infty}N^{-1}\SIE[\log\mathcal Z_y]$:
\begin{equation}
 G_y(q_1)=\SIextr_{q_0,\widehat q_0,\widehat q_1}
 \left[-\frac{y\widehat q_1}{2}
 -\frac{y(y-1)\widehat q_1q_1}{2}
 +\frac{y^2\widehat q_0q_0}{2}
 +\SIE_0[\log I]\right].
 \label{si:eq:1rsbentropy}
\end{equation}
Using $m=\partial_\omega\log A$ and $g=\partial_u\log A$ as in~\eqref{si:eq:channel}, its three saddle equations are
\begin{equation}
 q_1=\SIE_0[\langle m^2\rangle_y],\qquad
 q_0=\SIE_0[\langle m\rangle_y^2],\qquad
 \widehat q_0=C'(q_0)\SIE_0[\langle g\rangle_y^2].
 \label{si:eq:1rsbequations}
\end{equation}
The first equation determines $\widehat q_1$ at the prescribed $q_1$. There is no stationarity condition in $q_1$, which is fixed. In particular, the pair field enforcing the distance is generally nonzero:
$\lambda_{\mathrm{pair}}=\widehat q_1-C'(q_1)\SIE_0[\langle g^2\rangle_y]$.
For $\lambda_x=0$, $C(q)=q$, and $q_0=\widehat q_0=0$, the outer fields disappear and~\eqref{si:eq:1rsbentropy}--\eqref{si:eq:1rsbequations} reduce to the core-model calculation of Badalotti et al.

\subsection{Internal entropy and branch selection}
Continuing $y$ to real values, we define the internal and external entropies at fixed $q_1$ by $\SIinternal=\partial_yG_y$ and $\SIexternal=G_y-y\SIinternal$. Stationarity eliminates derivatives of the saddle variables, giving
\begin{align}
 \SIinternal&=-\frac{\widehat q_1}{2}
       -\frac{(2y-1)\widehat q_1q_1}{2}
       +y\widehat q_0q_0+\SIE_0[\langle\log A\rangle_y],\label{si:eq:SI}\\
 \SIexternal&=\frac{y^2}{2}(\widehat q_1q_1-\widehat q_0q_0)
       +\SIE_0[\log I]-y\SIE_0[\langle\log A\rangle_y] .
 \label{si:eq:SE}
\end{align}
The plotted dense-region branch solves~\eqref{si:eq:1rsbequations} together with $\SIexternal=0$, with $y>1$: four equations for $q_0,\widehat q_0,\widehat q_1,y$ at each $J_D,\lambda_x,d$. We report $\SIinternal$, checking $\SIinternal=G_y/y$. The zero-$\SIexternal$ condition selects the endpoint of the reweighting continuation before its external entropy becomes negative. For the mutual-distance count, this is a branch-selection prescription, and the stability of the selected branch against further replica-symmetry breaking is not established, including at $\lambda_x=0.2$ (Fig.~\ref{si:fig:entropy}B). Identifying $\SIexternal$ with a count of disjoint pure states requires an additional interpretation.

\subsection{Meaning of the distance}
In~\eqref{si:eq:tuple}, $d$ is the distance between members of a group. Counting solutions at radius $d_r$ from an optimized binary center is a distinct construction:
\begin{equation}
 \Omega(\bm\rho,d_r)=\sum_{\bm s}\chi(\bm s)
        \SIind\{d(\bm s,\bm\rho)=d_r\},\qquad
 Y_y(d_r)=\sum_{\bm\rho}w(\bm\rho)\,\Omega(\bm\rho,d_r)^y .
 \label{si:eq:center}
\end{equation}
Here $w=1$ allows any binary center and $w=\chi$ restricts centers to fixed points. The derivative $N^{-1}\partial_y\log Y_y$ averages the shell entropy under this reweighting. It requires a separate center sector in the replica calculation. Even independent uniformly chosen points on a shell of radius $d_r$ have typical mutual distance $2d_r(1-d_r)$, rather than $d_r$. Fig.~\ref{si:fig:entropy}B uses the mutual-distance calculation above; Sections~\ref{si:sec:fp} and \ref{si:sec:bp} instead prescribe an actual reference state.

\subsection{Numerical evaluation}
The inner averages in~\eqref{si:eq:1rsbequations}--\eqref{si:eq:SE} were normalized by $I$ separately at each node of the outer quadrature. We solved the four equations for $q_0,\widehat q_0,\widehat q_1,y$ by continuation in $d$, rejecting solutions with invalid variances. At $\lambda_x=0$, the symmetric restriction $q_0=\widehat q_0=0$ reduces the problem to $\widehat q_1,y$. For example, at $J_D=0.1,d=0.02$, it gives $\widehat q_1=0.274$, $y=5.50$, and $\SIinternal=4.08\times10^{-3}$.

At short distance, large $y$ shifts the inner conjugate Gaussian far from the origin, and we resolved this shift explicitly. We define
\begin{equation}
 v=\omega+\tfrac12\log(P_+/P_-),\qquad
 R_y(v)=\frac{(2\cosh v)^y}{2\cosh(yv)},\qquad
 \log R_y=y\log(1+e^{-2|v|})-\log(1+e^{-2y|v|}).
\end{equation}
The identity $A^y=(e^{y\omega}P_+^y+e^{-y\omega}P_-^y)R_y(v)$ and Gaussian completion of the square give the exact, noninteger-$y$ formula
\begin{align}
 I&=e^{y^2\delta/2}\widetilde I,\qquad
 \widetilde I=\sum_{s=\pm1}e^{sy\omega_0}
        \SIE_1[P_s(u)^yR_y(v_s)],\\
 \omega_s&=\omega_0+s y\delta+\sqrt\delta\,t_1,\qquad
 v_s=\omega_s+\tfrac12\log(P_+/P_-).
 \label{si:eq:shifted}
\end{align}
Weighted observables were evaluated at $(u,\omega_s)$ in the same sign sum and then divided by $\widetilde I$, with all sums performed in logarithms. The shift places the Gaussian nodes around the reweighted mass.

The reweighted entropy $G_y$ and internal entropy $\SIinternal$ can then be evaluated in forms that avoid cancellation:
\begin{align}
 G_y&=y(y-1)\widehat q_1d-\frac{y^2\widehat q_0}{2}(1-q_0)
          +\SIE_0[\log\widetilde I],\label{si:eq:stableG}\\
 \SIinternal&=\widehat q_1d+\SIE_0[\langle e\rangle_y]
       +\widehat q_1(y-1)(2d-D_1)+y\widehat q_0(q_0-Q_0),\label{si:eq:stableSI}\\
 e&=\log A-\omega m=-\sum_s p_s\log p_s+
                   \sum_s p_s\log P_s,\nonumber\\
 D_1&=\SIE_0[\langle4p_+p_-\rangle_y],\qquad
 Q_0=\SIE_0[\langle m\rangle_y^2].\nonumber
\end{align}
The last two terms of~\eqref{si:eq:stableSI} vanish at a saddle but were retained during root finding, and the distance equation was solved in the equivalent form $D_1=2d$. Likewise, the small physical variance was evaluated without subtracting two nearly equal numbers:
\begin{equation}
 \Delta_1=\frac{2\pi d-(\sin\theta-\theta\cos\theta)}{\pi-1},
 \qquad\theta=2\arcsin\sqrt d,\qquad
 \sin\theta-\theta\cos\theta=\frac{\theta^3}{3}
       -\frac{\theta^5}{30}+\frac{\theta^7}{840}+O(\theta^9).
\end{equation}

The physical-field integral was split at $w_1=(\pm J_D-u_0)/\sqrt{v_1}$ and at offsets of up to 12 times $\sqrt{\Delta_1/v_1}$, the width over which $P_s$ varies, and evaluated on $[-12,12]$ with Gaussian-weighted Legendre rules. The quadrature orders, starting from 16 nodes per outer Gaussian variable, 12 per interval and 20 for the shifted conjugate Gaussian, were increased until the entropies and the saddle-point residuals stabilized. The equations were solved to scaled residuals below $2\times10^{-6}$, with $\log[D_1/(2d)]$ as the residual of the distance equation. At moderate distances, direct Hermite integration provided a check on~\eqref{si:eq:shifted}.

At zero input, the short-distance limit provides an additional check. With $b_0=2\SIPh(J_D)-1$, $L=1-b_0+2b_0e^T$, and $W=2b_0e^T/L$, for $0<b_0<1/2$ the positive root $T$ of $\log L-TW=0$ gives $Y=2TW$, $B=\tfrac12\log(2W)$ and
\begin{equation}
 y\sim Y/d,\qquad y\widehat q_1\sim\tfrac12\log(1/d)+B,\qquad
 \SIinternal\sim d\,[\tfrac12\log(1/d)+B+\tfrac12].
\end{equation}
This asymptote tests the short-distance limit; it need not be accurate at the finite-distance example above. We also checked the stability of the symmetric restriction: at $J_D=0.1$, its between-group response radius rises from $0.822$ at $d=0.05$ to $1.21$ at $d=0.2$, so the latter point cannot be taken as a stable $q_0=0$ solution.

\section{Dynamical mean-field estimate of the convergence threshold}
\label{si:sec:dmft}

For the untrained fully asymmetric binary ensemble, dynamical mean-field theory (DMFT) replaces the recurrent drive by a temporally correlated Gaussian process~\cite{sompolinsky1988chaos,sompolinsky1987relaxational}:
\begin{equation}
 s^{t+1}=\sign[J_Ds^t+\eta^t+\lambda_x x],\qquad
 \SIE[\eta^t\eta^u]=C(Q(t,u)),\qquad Q(t,u)=\SIE[s^ts^u] .
 \label{si:eq:dmft}
\end{equation}
Initial neuron states $s^0=\pm1$ are drawn independently with equal probability. Each path retains one quenched $x\sim\mathcal N(0,1)$ throughout. Full asymmetry removes the additional retarded interaction from reciprocal couplings; the explicit self-coupling remains. No independent-noise or stationary-covariance approximation is made.

\begin{table}[htbp]
\centering\small
\caption{DMFT convergence-threshold estimates. Ranges measure sensitivity to population corrections and fitting choices, and are not confidence intervals.}
\label{si:tab:dmft}
\begin{tabular}{ccc}\toprule
Input strength $\lambda_x$ & Median $J_D^c$ & Range across accepted fits\\\midrule
$0$ & $1.002$ & $0.992$--$1.009$\\
$0.1$ & $0.993$ & $0.989$--$1.004$\\
$0.2$ & $0.970$ & $0.967$--$0.974$\\
$0.4$ & $0.893$ & $0.885$--$0.897$\\\bottomrule
\end{tabular}
\end{table}

We integrated~\eqref{si:eq:dmft} with $M$ sampled histories, constructing the time covariance from their empirical $Q_M$ by successive Cholesky rows. Given the previous factor $L^{(t)}$ (starting from $L_{00}=1$) and $k_u=C(Q_M(t,u))$ for $u<t$, we solved
\begin{equation}
 L^{(t)}\bm\ell=\bm k,\qquad v_t=1-\|\bm\ell\|^2,\qquad
 \eta_\alpha^t=\sum_{u<t}\ell_u\nu_\alpha^u+\sqrt{v_t}\,\nu_\alpha^t,
 \label{si:eq:dmftcholesky}
\end{equation}
where the $\nu_\alpha^u$ are independent standard-normal innovations. All earlier correlations were retained, and a nonpositive conditional variance outside absorption was flagged rather than repaired by adding noise. The population size $M$ controls the integration error and is distinct from the physical network size $N$.

The activity and its late-window average are
\begin{equation}
 a_M(t)=\frac1{2M}\sum_\alpha[1-s_\alpha^{t+1}s_\alpha^t],
 \qquad A_M(T)=\frac2T\sum_{t=T/2}^{T-1}a_M(t).
\end{equation}
The desired limit takes $M\to\infty$ before $t\to\infty$. A finite population can miss rare flips and become absorbing, so its first zero activity is not a threshold estimate. The main scans started at $M=131{,}072$ with two seeds, and checks reached $M=4{,}194{,}304$ for 2,048 updates (one seed) and $T=4{,}096$ updates with up to $M=1{,}048{,}576$.

We used three population corrections: the largest-$M$ value, and the intercepts of $A_M=A_\infty+b/M$ and $A_M=A_\infty+b/\sqrt M$, fitted with squared-residual weights proportional to $M$ times the number of seeds. All populations in a fit shared one time window, the latest among $[2048,4096)$, $[1024,2048)$, and $[512,1024)$ with two resolved populations; a single available population supplied only a largest-$M$ estimate. We required at least 40 changing paths per update and excluded an entire population group if any of its seeds absorbed, rather than keeping only the surviving seeds.

For the long-time fit, we retained couplings whose longest suitable large-population check had no absorbed seeds, at least 40 flips per update, and $0.8\le A_M(T)/A_M(T/2)\le1.25$, preferring $T\ge4096$ and $M\ge524{,}288$ where available. We fitted the positive activity to
\begin{equation}
 a_{\mathrm{stat}}(J_D,\lambda_x)=B(\lambda_x)[J_D^c(\lambda_x)-J_D]^\beta .
 \label{si:eq:criticalfit}
\end{equation}
We minimized logarithmic residuals, comparing $\beta=2$ with a free exponent. We repeated the fit for lower coupling cutoffs $0.7,0.75,0.8,0.85$, with and without the closest point to the boundary, and for all three population corrections, requiring at least four points. Bounds were $0.4\le\beta\le5$, $-25\le\log B\le25$, and $J_{\max}+10^{-6}\le J_D^c\le J_{\max}+0.4$, where $J_{\max}$ is the largest fitted coupling. We retained fits with logarithmic RMS residual below $0.1$. Table~\ref{si:tab:dmft} reports their median and full range.

\begin{samepage}
The extrapolation assumes that the stationary activity vanishes continuously at the transition, and slow late-time decay remains possible. Removing one seed changes the median threshold by at most $0.002$. As a check, the first-step activity matched its exact mean, $\SIE[a_M(0)]=\SIPh[-J_D/\sqrt{1+\lambda_x^2}]$. These DMFT estimates differ from the finite-network boundary in Fig.~\ref{si:fig:entropy}A, obtained from four trajectories at $N=12{,}288$, $R=128$ over 2,048 updates.
\par
\end{samepage}

\section{Entropy around inference states: belief propagation and Monte Carlo}
\label{si:sec:bp}

For each saved network and exemplar $\bm x$, we keep the weights, branch masks, and input $b_i=\lambda_x(W^{\mathrm{in}}\bm x)_i$ fixed. The reference $\bm\rho$ is the state at the end of the relaxation of the test image under the conditions of the count (Materials and Methods): at a fixed point, or after $256$ steps. We compute the surrounding fixed-point entropy for both local-rule and BPTT training. The reference is checked separately: the zero-distance shell contains one state only if $\chi(\bm\rho)=1$.

\subsection{Tilted ensemble and protocol}
Introduce a field $\lambda$ conjugate to agreement with the reference:
\begin{equation}
 Z_\rho(\lambda)=\sum_{\bm s}\chi(\bm s)e^{\lambda\sum_j\rho_js_j},
 \qquad \phi_\rho=\frac1N\log Z_\rho,\qquad
 p_\rho=\partial_\lambda\phi_\rho,\qquad
 d_\rho=\frac{1-p_\rho}{2},\qquad S_\rho=\phi_\rho-\lambda p_\rho .
 \label{si:eq:tilt}
\end{equation}
$S_\rho$ is the Shannon entropy per neuron of this tilted measure. It equals a fixed-shell entropy when distance concentrates and the ensembles are equivalent; a $\lambda$ scan can skip a nonconcave part of a shell profile. We compute $190$ profiles: the first test image of each class, for the untrained network and for both training methods at nine epochs (Table~\ref{si:tab:bpprotocol}). Over these images, the profile of the local rule reaches $d=0.001$ in 87 of the 90 trained cases, and its reference is a fixed point in 88 of the 90; the reference of BPTT is never a fixed point, and its profile starts between $d=0.011$ and $0.030$, against $0.014$ to $0.022$ before training. Without the self-coupling, belief propagation gives no valid estimate at any distance.
Reproduction requires the actual checkpoints, input map, masks, and exemplars, in addition to these parameters.

\begin{table}[htbp]
\centering\small
\caption{Protocol for the trained-network geometry in Fig.~\ref{fig:local_bptt_performance}E.}
\label{si:tab:bpprotocol}
\begin{tabular}{p{.29\linewidth}p{.64\linewidth}}\toprule
Quantity & Value or procedure\\\midrule
Architecture & $N=4096$, $R=64$ branches per neuron, $K=62$ inputs per branch; saved neuron- and branch-specific masks\\
Soma and self-coupling & Frozen $a_{ir}=\pm1/R$; $J_D=0$ in training; in the relaxation of the reference and in the count, $J_D$ equal to $0.4$ times the standard deviation of the recurrent drive at a random state, and the input field scaled to that standard deviation\\
Training updates & As in Fig.~\ref{fig:local_bptt_performance} (Materials and Methods); local rule with $\kappa_{\mathrm S}=0.5$; BPTT with $2$ steps of $\tau=1$\\
References & First test exemplar of each class; persistent input; end of the relaxation with steps of $\tau=1$ (fixed point, or $256$ steps)\\
Profiles & Initialization and epochs 1, 2, 3, 5, 10, 20, 30, 40, 50, both methods; $0.001\le d\le0.08$ where BP converges\\\bottomrule
\end{tabular}
\end{table}

\subsection{BP equations and Gaussian factor approximation}
The factor graph has one variable node for each neuron state $s_j$ and one factor $\chi_i$ for each stability constraint. Write $\partial i$ for the neuron indices entering constraint $i$, including $i$ itself, and $\partial j$ for the constraints depending on $s_j$. Normalized BP messages obey
\begin{align}
 \eta_{j\to i}(s_j)&\propto e^{\lambda\rho_js_j}
          \prod_{\ell\in\partial j\setminus i}\widehat\eta_{\ell\to j}(s_j),\\
 \widehat\eta_{i\to j}(s_j)&\propto
       \sum_{\bm s_{\partial i\setminus j}}\chi_i(\bm s)
           \prod_{k\in\partial i\setminus j}\eta_{k\to i}(s_k).
 \label{si:eq:bp}
\end{align}
Parameterize $\eta_{j\to i}(s)=(1+m_{j\to i}s)/2$ and
$\widehat\eta_{i\to j}(s)=e^{u_{i\to j}s}/(2\cosh u_{i\to j})$. Then
\begin{equation}
 m_{j\to i}=\tanh\!\left(\lambda\rho_j+\sum_{\ell\in\partial j\setminus i}u_{\ell\to j}\right),
 \qquad m_j=\tanh\!\left(\lambda\rho_j+\sum_{\ell\in\partial j}u_{\ell\to j}\right).
 \label{si:eq:bpm}
\end{equation}
The factor, variable, and edge normalizers give the Bethe entropy:
\begin{align}
 Z_i^f&=\sum_{\bm s_{\partial i}}\chi_i(\bm s)
                 \prod_{j\in\partial i}\eta_{j\to i}(s_j),\qquad
 Z_j^v=\sum_s e^{\lambda\rho_js}
                 \prod_{i\in\partial j}\widehat\eta_{i\to j}(s),\nonumber\\
 Z_{ij}^e&=\sum_s\eta_{j\to i}(s)\widehat\eta_{i\to j}(s),\qquad
 S_B=\frac{\sum_i\log Z_i^f+\sum_j\log Z_j^v-\sum_{(i,j)}\log Z_{ij}^e}{N}
          -\frac{\lambda}{N}\sum_j\rho_jm_j .
 \label{si:eq:bethe}
\end{align}
Every normalizer is evaluated at the same converged messages. In particular,
$Z_{ij}^e=(1+m_{j\to i}\tanh u_{i\to j})/2$. The consistency bound is $S_B\le\SIhb(d)$.

To evaluate a high-degree factor, approximate each branch input by a Gaussian with cavity mean and variance
\begin{equation}
 \omega_{ir}=\sum_jJ_{irj}m_{j\to i},\qquad
 V_{ir}=\sum_jJ_{irj}^2(1-m_{j\to i}^2).
\end{equation}
The sums retain the saved branch masks. For a Gaussian input of mean $\omega$ and variance $V$, set $a=\omega/\sqrt V$ and use
\begin{align}
 M_1&=\sqrt V\,\SIph(a)+\omega\SIPh(a),\qquad
 M_2=(V+\omega^2)\SIPh(a)+\omega\sqrt V\,\SIph(a),\nonumber\\
 F_1(\omega,V)&=(M_1-c_1)/c_2,\qquad
 F_2(\omega,V)=(M_2-M_1^2)/c_2^2,\\
 M_i&=b_i+\sum_r a_{ir}F_1(\omega_{ir},V_{ir}),\qquad
 W_i=\sum_r a_{ir}^2F_2(\omega_{ir},V_{ir}).
 \label{si:eq:moments}
\end{align}
This closure also neglects cross-covariances between branches sharing presynaptic neurons. The two possible values of neuron $i$ in its own constraint are summed explicitly:
\begin{equation}
 Q_i(s)=\SIPh\!\left(\frac{J_D+s M_i}{\sqrt{W_i}}\right),
 \qquad A_i=\sum_s\frac{1+m_{i\to i}s}{2}Q_i(s),
 \qquad Z_i^f\simeq A_i,\qquad
 u_{i\to i}=\tfrac12\log[Q_i(+)/Q_i(-)].
\end{equation}
For a message to a different neuron $j\ne i$, expand the logarithm of the factor contribution to second order in the branch-input shifts caused by changing $s_j$:
\begin{equation}
 u_{i\to j}\simeq D_{ij}\log A_i-m_{j\to i}D_{ij}^2\log A_i,
 \qquad D_{ij}=\sum_rJ_{irj}\partial_{\omega_{ir}},\quad j\ne i .
 \label{si:eq:relaxedbp}
\end{equation}
The derivative holds the branch variances $V_{ir}$ and the cavity probabilities of $s_i$ fixed. It differentiates both $M_i$ and $W_i$. For $L=\log A_i$, $c=DM_i$, $e=D^2M_i$, $v=DW_i$, and $w=D^2W_i$,
\begin{equation}
 DL=L_Mc+L_Wv,\qquad
 D^2L=L_{MM}c^2+2L_{MW}cv+L_{WW}v^2+L_Me+L_Ww .
\end{equation}
Eq.~\eqref{si:eq:moments} determines all these derivatives, either analytically or by automatic differentiation. Contributions from branches sharing neuron $j$ are summed before squaring. The companion supplies the explicit derivatives and finite-difference checks. The implementation floors $V_{ir},W_i$ at $10^{-9}$, clips $|u|$ at 30 and $|m_{j\to i}|$ at $1-10^{-7}$.

At each iteration, adjust $\lambda$ at fixed $h_j^{(0)}=\sum_i u_{i\to j}$ to solve
\begin{equation}
 d=\frac1N\sum_j\frac1{1+\exp[2(\lambda+\rho_jh_j^{(0)})]}.
\end{equation}
We use 48 bisection steps, with brackets extending 30 units beyond the signed fields. Start near $d=0.02$ with cavity means $0.98\rho_j$; retain $0.8$ of each old message for up to 500 iterations, retrying with retention $0.95$ for up to 1,000. Acceptance requires maximum undamped cavity residual below $2\times10^{-5}$, distance error below $5\times10^{-7}$, finite entropy, and the binary-entropy bound. Continue in both distance directions, rolling back and halving failed steps down to $1.25\times10^{-4}$. We also sweep the range from both ends, outward from $d=0.001$ and inward from $d=0.08$, with the same step control and acceptance, and plot at each distance the largest accepted estimate. Only accepted nonnegative estimates are plotted. Failure of continuation is not evidence of a physical distance gap.

\subsection{Monte Carlo normalization and short-distance checks}
Monte Carlo evaluates the original nonlinear fields and exact inequalities. It is convenient to remove the constant reference weight:
\begin{equation}
 \widetilde Z_\rho(\lambda)=e^{-N\lambda}Z_\rho(\lambda)
     =\sum_{\bm s}\chi(\bm s)e^{-2\lambda k},\qquad
 k=Nd(\bm s,\bm\rho),\qquad
 F_\rho=N^{-1}\log\widetilde Z_\rho,\qquad
 S_\rho=F_\rho+2\lambda d_\rho .
 \label{si:eq:shiftedZ}
\end{equation}
A hard-constraint chain proposes to reverse the state of a uniformly chosen neuron, rejects it if any affected inequality fails, and otherwise accepts with probability $\min(1,e^{-2\lambda\Delta k})$. One sweep is $N$ proposals. Fields are float64, with a complete refresh every ten sweeps. Four chains, started at the reference, scan 15 decreasing tilts from 8 to $0.9325$, the tilt of BP at $d=0.02$, using 200 burn-in and 600 measurement sweeps per tilt. A second pass, initialized from neighboring lower-tilt endpoints, uses the same numbers of sweeps.

Since $\partial_\lambda F_\rho=-2d_\rho$, entropy follows by thermodynamic integration:
\begin{equation}
 S_\rho(\lambda)-S_\rho(\lambda_0)
       =2\int_{\lambda_0}^{\lambda}\ell\,\SIdd d_\rho(\ell)
       \simeq\sum_j(\lambda_{j+1}+\lambda_j)(d_{j+1}-d_j).
 \label{si:eq:mcTI}
\end{equation}
Integrate each chain before averaging. If the reference is feasible, an independent anchor is
\begin{equation}
 1\le\widetilde Z_\rho(\lambda_0)\le(1+e^{-2\lambda_0})^N,\qquad
 2\lambda_0d_\rho\le S_\rho(\lambda_0)
       \le2\lambda_0d_\rho+\log(1+e^{-2\lambda_0}).
 \label{si:eq:anchor}
\end{equation}
At $\lambda_0=8$ its width is $1.13\times10^{-7}$ nats per neuron. Single-neuron moves subject to the stability constraints can remain in the reference's feasible component, so this integration need not recover other components.

\begin{figure}[htbp]
\centering
\includegraphics[width=.70\linewidth]{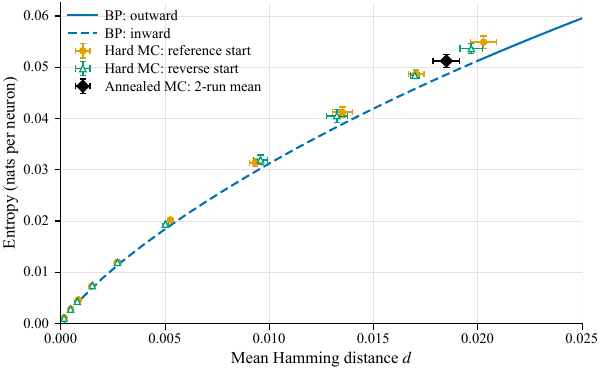}
\caption{Short-distance entropy around an inference state.
Fixed-point entropy around the reference of Fig.~\ref{fig:local_bptt_performance}E for the local-rule
network after 50 training epochs (Fashion-MNIST class 5).
Lines show outward and inward BP continuation; orange and green symbols show
two hard-constraint Monte Carlo passes. The diamond shows the mean of two
sequential Monte Carlo normalizations. Each MC point is plotted at its measured mean distance. Error bars
denote one standard error across four chains (hard MC) or two runs
(sequential MC), excluding mixing and integration bias. Hard MC samples the
feasible component reachable from the reference.}
\label{si:fig:mc}
\end{figure}

We also obtain an independent absolute normalization by sequential Monte Carlo (SMC). Starting from a normalized product proposal $q(\bm s)$ of full support, define
\begin{equation}
 \pi_\alpha(\bm s)=Z_\alpha^{-1}q(\bm s)e^{\alpha v(\bm s)},\qquad
 v=-2\lambda k-\log q(\bm s)-20E(\bm s),\qquad
 E=\sum_i(1-\chi_i),\quad 0\le\alpha\le1.
 \label{si:eq:SMC}
\end{equation}
At each stage, weight particles by $w_a=e^{\Delta\alpha v(\bm s_a)}$, accumulate $\log(P^{-1}\sum_a w_a)$, and resample. Choose $\Delta\alpha$ for effective sample size $(\sum w)^2/\sum w^2\simeq0.9P$. Metropolis rejuvenation targets the new $\pi_\alpha$; its log target ratio is
$-2\alpha\lambda\Delta k+(1-\alpha)\Delta\log q-20\alpha\Delta E$, with a reverse-to-forward proposal correction for directed moves. At $\alpha=1$, the product proposal cancels. If $f_0$ is the endpoint feasible fraction,
\begin{equation}
 \widetilde Z_\rho=Z_1f_0,\qquad
 F_\rho=\frac1N\left[\sum_{\mathrm{stages}}\log\!\left(\frac1P\sum_aw_a\right)+\log f_0\right].
 \label{si:eq:smcnormalization}
\end{equation}
Measure distance among feasible endpoint particles and use~\eqref{si:eq:shiftedZ}. A run must reach $\alpha=1$; the softened normalizer without the projection $f_0$ is insufficient.

Two populations use $P=2{,}048$ and 16,000 single-neuron proposals per particle per stage. Uniform moves alternate with moves favoring violated neurons, including the proposal correction. Ancestor diversity, acceptance, feasibility, and field-cache errors are recorded.

Table~\ref{si:tab:mc} and Fig.~\ref{si:fig:mc} show approximate agreement near $d=0.02$ for the network and reference of Fig.~\ref{fig:local_bptt_performance}E after 50 epochs. It does not cover the other epochs and classes, or the BPTT profiles. A residual discrepancy between direct Bethe entropy and integration of the BP equation of state also remains; the comparison supports approximate short-distance agreement.

\begin{table}[htbp]
\centering\small
\caption{Local-rule network of Fig.~\ref{fig:local_bptt_performance}E, epoch 50, class-5 reference, at $\lambda=0.9325$. Distances are measured separately in each ensemble. Errors are one standard error over two SMC populations.}
\label{si:tab:mc}
\begin{tabular}{lcc}\toprule
Estimate & Mean distance & Entropy (nats per neuron)\\\midrule
BP & $0.0200$ & $0.0513$\\
SMC & $0.0185\pm0.0006$ & $0.0512\pm0.0013$\\
Hard MC, first pass & $0.0203$ & $0.0549$\\
Hard MC, second pass & $0.0197$ & $0.0536$\\\bottomrule
\end{tabular}
\end{table}

\subsection{A larger threshold $\kappa_{\mathrm S}$}
The networks of Fig.~\ref{fig:local_bptt_performance}E were trained with $\kappa_{\mathrm S}=0.5$, those of Fig.~\ref{fig:local_bptt_performance}A--D with $\kappa_{\mathrm S}=0.99$.
Table~\ref{si:tab:threshold} compares the two after 50 epochs, at the reference of the test image of Fig.~\ref{fig:local_bptt_performance}E, with the self-coupling of the count.
We describe each neuron by $t_i=\rho_i\mu_i(\bm\rho)$, its total drive times its state, in units of the standard deviation of the recurrent drive at a random state; in these units, $J_D=0.4$.
The reference is a fixed point when every $t_i$ is positive.
With the other neurons held, neuron $i$ satisfies its condition in both of its states, $+1$ and $-1$, when $0<t_i<2J_D$, so fixed points can lie one flip away.

For more flips, we bound the help that a neuron can receive.
Flipping neuron $l$ changes the preactivation $g_{ir}$ of each branch of neuron $i$ that contains $l$ by $-2J_{irl}\rho_l$.
Since $\psi$ is nondecreasing with slope at most $1/c_2$ ($c_2=(1/2-1/(2\pi))^{1/2}$ for the rectifier of Materials and Methods), this lowers $\rho_i h_i$ by at most
\begin{equation}
 U_{il}=\frac{2}{c_2}\sum_r|a_{ir}J_{irl}| ,
 \label{si:eq:flipbound}
\end{equation}
where the sum runs over the branches of neuron $i$ that contain $l$, on which the change lowers $\rho_i a_{ir}\psi(g_{ir})$, and which are active ($g_{ir}>0$) if this requires $\psi$ to decrease.
A neuron that flips together with $k-1$ others satisfies its condition in its new state only if $\rho_i h_i$ falls by more than $t_i-2J_D$.
This requires the sum of its $U_{il}$ over the others to exceed $t_i-2J_D$; the conditions of the neurons that do not flip are not used.
We remove, repeatedly, every neuron whose $k-1$ largest $U_{il}$ among the remaining neurons do not exceed $t_i-2J_D$.
A set of $k$ flips that reaches a fixed point survives this pruning, so if fewer than $k$ neurons remain, no other fixed point lies $k$ flips away.
The first $k$ for which $k$ neurons remain bounds the number of flips from below: with $\kappa_{\mathrm S}=0.99$ it is $51$, so no other fixed point lies within 50 flips of the reference.
BP gives no valid estimate near this reference, as every start converges to an entropy above $\log 2$.

\begin{table}[htbp]
\centering\small
\caption{The reference of the test image of Fig.~\ref{fig:local_bptt_performance}E after 50 epochs, for networks trained with the two thresholds (Fashion-MNIST, one training run each). $t_i$, the total drive times the state, is in units of the standard deviation of the recurrent drive, in which $J_D=0.4$.}
\label{si:tab:threshold}
\begin{tabular}{lcc}\toprule
 & $\kappa_{\mathrm S}=0.5$ & $\kappa_{\mathrm S}=0.99$\\\midrule
Test error & $0.1292$ & $0.1295$\\
$t_i$: smallest, 1st percentile, median & $0.01$, $0.16$, $1.48$ & $1.15$, $4.00$, $8.24$\\
Neurons stable in both states ($t_i<2J_D$) & $799$ & $0$\\
Fewest flips to another fixed point (lower bound) & $1$ & $51$\\
BP & fixed points from $d=0.001$ & no valid estimate\\\bottomrule
\end{tabular}
\end{table}

\section{The local rule}
\label{si:local_rule}
\subsection*{Effective couplings for a general dendritic activation}
\label{si:effective_couplings}

With rectifier branches, the drive of a dendritic neuron has the algebraic form of a point-neuron drive, with the linear responses $q_{ij}(\bm s)$ as couplings (main text).
Here we show that a drive of this form exists for any dendritic activation $\psi$, and we compare its couplings with the linear responses.

The drive of neuron $i$ is
\begin{equation}
h_i(\bm s) = \sum_{r=1}^{R} a_{ir}\, \psi\big(g_{ir}(\bm s)\big), \qquad g_{ir}(\bm s) = \sum_{j \in B_{ir}} J_{irj}\, s_j .
\label{eq:si_drive}
\end{equation}
For any $\psi$ that is continuous and piecewise continuously differentiable, such as the rectifier, the fundamental theorem of calculus gives
\begin{equation}
\psi(g) = \psi(0) + \bar\psi'(g)\, g , \qquad \bar\psi'(g) = \int_0^1 \psi'(u g)\, \SIdd u ,
\label{eq:si_secant}
\end{equation}
where $\bar\psi'(g)$ is the mean slope of $\psi$ between $0$ and $g$.
For $g \neq 0$, it equals the slope of the secant, $[\psi(g) - \psi(0)]/g$.
At $g = 0$, it equals $\psi'(0)$ when $\psi$ is differentiable at zero; otherwise any value can be used, since $\bar\psi'(0)$ multiplies $g = 0$.
Substituting Eq.~\ref{eq:si_secant} into Eq.~\ref{eq:si_drive} and collecting the terms of each presynaptic neuron gives, exactly,
\begin{equation}
h_i(\bm s) = \sum_{j \neq i} J^{\mathrm{eff}}_{ij}(\bm s)\, s_j + \psi(0) \sum_{r=1}^{R} a_{ir},
\label{eq:si_point_form}
\end{equation}
with the effective couplings
\begin{equation}
J^{\mathrm{eff}}_{ij}(\bm s) = \sum_{r:\, j \in B_{ir}} a_{ir}\, \bar\psi'(g_{ir})\, J_{irj} .
\label{eq:si_effective_couplings}
\end{equation}
The drive is thus a linear combination of the states with state-dependent couplings, plus a term that does not depend on the state.

The effective couplings have the same structure as the linear responses of the main text,
\begin{equation}
q_{ij}(\bm s) = \sum_{r:\, j \in B_{ir}} a_{ir}\, \psi'(g_{ir})\, J_{irj} .
\label{eq:si_linear_response}
\end{equation}
Both weight each synapse $J_{irj}$ by the branch weight $a_{ir}$ and by a slope of $\psi$ at the preactivation of its branch.
The only difference is the slope.
The effective coupling uses the mean slope between $0$ and $g_{ir}$, $\bar\psi'(g_{ir})$, and the linear response uses the slope at $g_{ir}$, $\psi'(g_{ir})$.

The two slopes are equal, $\bar\psi'(g) = \psi'(g)$ for every $g \neq 0$, if and only if $\psi'$ is constant on each side of zero, that is, if $\psi$ is linear on each side of zero.
For other activations, the two sets of couplings describe different things: the effective couplings give the drive in the state $\bm s$, while the linear responses give its change to first order when a few states change.

\subsection*{Derivation of the local rule}
\label{si:rule_derivation}

This subsection derives the margin of the main text (section~\ref{sec:rule}) from a perturbation of the states, computes its gradients for the dendritic neuron with a general activation $\psi$ (main text, section~\ref{sec:dendritic_rule}), and gives the change of the effective couplings caused by an update.
Neuron $i$ has the total drive $\mu_i(\bm s) = J_D\, s_i + h_i(\bm s) + \lambda_x (W^{\mathrm{in}} \bm x)_i$, with the drive $h_i$ and the linear responses $q_{ij}(\bm s) = \partial h_i / \partial s_j$ of Eqs.~\ref{eq:si_drive} and~\ref{eq:si_linear_response}.
The source state $\bm s$ and the binary target $\bm t$ are fixed throughout.

\subsubsection*{The perturbation and the exact margin}
The margin measures how reliably the total drive of neuron $i$ keeps the sign $t_i$ when the states it receives are corrupted.
To define it, we perturb the states of the other neurons,
\begin{equation}
\tilde s_j = s_j + \sqrt{\nu}\, \zeta_j , \qquad j \neq i ,
\label{eq:si_perturbation}
\end{equation}
where the $\zeta_j$ are independent standard Gaussian variables, and we hold $s_i$ and $\bm x$ fixed.
The perturbation only serves to define the objective: it is never applied to the network, and the perturbed states need not lie in $\mathbb{S}$.
The perturbed total drive, $\tilde u_i = J_D\, s_i + h_i(\tilde{\bm s}) + \lambda_x (W^{\mathrm{in}} \bm x)_i$, has the exact mean $\mu_{i,\nu} = \SIE[\tilde u_i]$ and variance $\sigma_{i,\nu}^2 = \operatorname{Var}(\tilde u_i)$.
Their ratio
\begin{equation}
m_{i,\nu}(\bm s,\bm t) = \frac{t_i\, \mu_{i,\nu}}{\sqrt{\mu_{i,\nu}^2 + \sigma_{i,\nu}^2}}
\label{eq:si_exact_margin}
\end{equation}
lies in $[-1, 1]$.
If $t_i \mu_{i,\nu} > 0$, Cantelli's inequality bounds the probability that the perturbed total drive has the wrong sign,
\begin{equation}
\mathbb{P}\big(t_i \tilde u_i \leq 0\big) \leq \frac{\sigma_{i,\nu}^2}{\mu_{i,\nu}^2 + \sigma_{i,\nu}^2} = 1 - m_{i,\nu}(\bm s,\bm t)^2 ,
\label{eq:si_cantelli}
\end{equation}
using only the first two moments.

\subsubsection*{Leading order in the perturbation variance}
The perturbation changes the input of branch $r$ by $\delta g_{ir} = \sqrt{\nu} \sum_{j} J_{irj}\, \zeta_j$.
These changes are jointly Gaussian, with zero mean and covariance
\begin{equation}
\operatorname{Cov}(\delta g_{ir}, \delta g_{ir'}) = \nu \sum_{j} J_{irj} J_{ir'j} ,
\label{eq:si_branch_cov}
\end{equation}
so branches that share inputs receive correlated perturbations.

Assume first that $\psi$ has a bounded second derivative, $|\psi''| \leq c$, as the hyperbolic tangent and the softplus do.
Taylor's theorem gives
\begin{equation}
\psi(g_{ir} + \delta g_{ir}) = \psi(g_{ir}) + \psi'(g_{ir})\, \delta g_{ir} + \varrho_{ir} , \qquad |\varrho_{ir}| \leq \tfrac{c}{2}\, \delta g_{ir}^2 .
\label{eq:si_taylor}
\end{equation}
Since $\SIE[\delta g_{ir}^2] = O(\nu)$ and $\SIE[\delta g_{ir}^4] = O(\nu^2)$, the remainder has $\SIE[\varrho_{ir}] = O(\nu)$ and $\operatorname{Var}(\varrho_{ir}) = O(\nu^2)$.
Taking the expectation of Eq.~\ref{eq:si_taylor} gives the mean,
\begin{equation}
\mu_{i,\nu} = \mu_i(\bm s) + O(\nu) .
\label{eq:si_mean}
\end{equation}
For the variance, the covariance of the outputs of branches $r$ and $r'$ is
\begin{equation}
\begin{aligned}
\operatorname{Cov}\big(\psi(\tilde g_{ir}), \psi(\tilde g_{ir'})\big) ={}& \psi'(g_{ir})\, \psi'(g_{ir'}) \operatorname{Cov}(\delta g_{ir}, \delta g_{ir'}) \\
&+ \psi'(g_{ir}) \operatorname{Cov}(\delta g_{ir}, \varrho_{ir'}) + \psi'(g_{ir'}) \operatorname{Cov}(\varrho_{ir}, \delta g_{ir'}) \\
&+ \operatorname{Cov}(\varrho_{ir}, \varrho_{ir'}) .
\end{aligned}
\label{eq:si_cov_expansion}
\end{equation}
By the Cauchy--Schwarz inequality, each covariance between a linear term and a remainder is $O(\nu^{3/2})$, and the covariance of two remainders is $O(\nu^2)$.
Weighting by the branch weights, summing over pairs of branches and using Eq.~\ref{eq:si_branch_cov} gives
\begin{equation}
\sigma_{i,\nu}^2 = \nu \sum_{j \neq i} \Big( \sum_{r} a_{ir}\, \psi'(g_{ir})\, J_{irj} \Big)^2 + O(\nu^{3/2}) = \nu\, \lVert \bm q_i(\bm s) \rVert^2 + O(\nu^{3/2}) .
\label{eq:si_variance}
\end{equation}
The same argument applies to any recurrent drive $h_i$ with bounded second derivatives in the states, with $\bm q_i = \partial h_i / \partial \bm s$.

For the rectifier, and for any $\psi$ that is linear on each side of zero, such as the leaky rectifier, consider a source state at which no branch input vanishes, $g_{ir} \neq 0$.
The drive is then affine in the perturbed states unless a branch input changes sign, an event of probability at most $\sum_r \SIPh\big(-|g_{ir}| / (\sqrt{\nu}\, \lVert \bm J_{ir} \rVert)\big)$, where $\SIPh$ is the standard normal distribution function and $\bm J_{ir}$ is the vector of synapses of branch $r$.
On this event, the drive differs from its affine form by at most a constant times $\sum_r |a_{ir}|\, |\delta g_{ir}|$, so the Cauchy--Schwarz inequality bounds the corrections to both moments by quantities that are exponentially small in $1/\nu$: the moments are $\mu_i(\bm s)$ and $\nu \lVert \bm q_i(\bm s) \rVert^2$ up to such corrections.
At a vanishing branch input, the linear responses do not give the leading-order moments: a single rectifier branch with $g_{ir} = 0$ has output variance $\nu \lVert \bm J_{ir} \rVert^2 \big(\tfrac{1}{2} - \tfrac{1}{2\pi}\big)$.

The argument uses only two properties of the perturbation: it scales as $\sqrt{\nu}$, and its fourth moment is finite.
Any fixed law of zero mean and unit variance for the $\zeta_j$ therefore gives the same leading-order moments, with corrections of the orders above (polynomial rather than exponential in $\nu$ for the rectifier).

\subsubsection*{The margin of the local rule and the role of the variance}
The margin of the main text (Eq.~\ref{eq:margin}) keeps the leading-order moments, $\mu_i(\bm s)$ and $\sigma_i(\bm s)^2 = \nu \lVert \bm q_i(\bm s) \rVert^2$.
By Eqs.~\ref{eq:si_mean} and~\ref{eq:si_variance}, $m_{i,\nu} = m_i + O(\nu)$ wherever $\mu_i(\bm s) \neq 0$, so the bound of Eq.~\ref{eq:si_cantelli} holds for $m_i$ to leading order in $\nu$.
Dividing the numerator and the denominator of the margin by $\sigma_i$ gives
\begin{equation}
m_i = \frac{r_i}{\sqrt{1 + r_i^2}} , \qquad r_i = \frac{t_i\, \mu_i(\bm s)}{\sigma_i(\bm s)} = \frac{1}{\sqrt{\nu}}\, \frac{t_i\, \mu_i(\bm s)}{\lVert \bm q_i(\bm s) \rVert} ,
\label{eq:si_snr}
\end{equation}
where $r_i$ is the signal-to-noise ratio of the total drive.
The margin is therefore an increasing function of the normalized stability $t_i \mu_i(\bm s) / \lVert \bm q_i(\bm s) \rVert$, and $\nu$ enters only by rescaling it.
This has three consequences for the update of Eq.~\ref{eq:rule} of the main text.
First, for each neuron and source state, the direction of the gradient, $\partial m_i / \partial \theta = (1 + r_i^2)^{-3/2}\, \partial r_i / \partial \theta$, does not depend on $\nu$, since $\partial r_i / \partial \theta$ is $\nu^{-1/2}$ times the gradient of the normalized stability.
Second, the threshold factor $\Theta(\kappa_X - m_i^X)$ is nonzero when the normalized stability is below $\kappa_X \sqrt{\nu / (1 - \kappa_X^2)}$, so $\nu$ and $\kappa_X$ set this threshold together.
With the values of Table~\ref{tab:si_hyper}, it is about $6.7$ and $6.8$ for the stabilization margin and $0.49$ and $0.34$ for the reachability margin, with discrete and continuous states, respectively.
Third, the factor $(1 + r_i^2)^{-3/2}$ weights the update of each neuron and source state by a function of the normalized stability that peaks at zero, with a width of order $\sqrt{\nu}$.
The variance $\nu$ thus sets how much the update concentrates on neurons whose total drive is small compared with $\lVert \bm q_i \rVert$; this weighting cannot be reproduced by changing $\kappa_X$ and $\eta$.
Since $\nu$ only rescales the normalized stability, Eq.~\ref{eq:margin} of the main text defines a margin at any $\nu$.
We treat $\nu$ as a hyperparameter, tuned with the others (Table~\ref{tab:si_hyper}), and the small-$\nu$ expansion motivates the form of the margin.

\subsubsection*{Gradients}
The update of Eq.~\ref{eq:rule} of the main text ascends $\sum_{X} \min\{ m_i^X, \kappa_X \}$, with the derivatives taken at fixed source states and target.
Where the moments are differentiable in a parameter $\theta$ of neuron $i$, the margin has the gradient of Eq.~\ref{eq:margin_grad} of the main text, with $\partial \sigma_i^2 / \partial \theta = 2 \nu \sum_k q_{ik}\, \partial q_{ik} / \partial \theta$.
For a dendritic synapse,
\begin{equation}
\frac{\partial \mu_i}{\partial J_{irj}} = a_{ir}\, \psi'(g_{ir})\, s_j , \qquad
\frac{\partial q_{ik}}{\partial J_{irj}} = a_{ir} \big[ \psi'(g_{ir})\, \delta_{kj} + \psi''(g_{ir})\, s_j\, J_{irk} \big] ,
\label{eq:si_dq}
\end{equation}
where $\delta_{kj}$ is the Kronecker delta.
The gradient is therefore
\begin{equation}
\frac{\partial m_i}{\partial J_{irj}} = \frac{t_i\, a_{ir}}{(\mu_i^2 + \sigma_i^2)^{3/2}} \Big[ \sigma_i^2\, \psi'(g_{ir})\, s_j - \nu\, \mu_i \Big( \psi'(g_{ir})\, q_{ij} + \psi''(g_{ir})\, s_j \sum_k J_{irk}\, q_{ik} \Big) \Big] ,
\label{eq:si_grad_j}
\end{equation}
with every quantity evaluated at the source state.
The term in $\psi''$ accounts for the change in the sensitivity of a branch caused by the update of its synapses.
For a $\psi$ that is linear on each side of zero, $\psi'' = 0$ away from $g_{ir} = 0$, and Eq.~\ref{eq:si_grad_j} reduces to Eq.~\ref{eq:rule_relu} of the main text.
This includes the shifted and rescaled rectifier of the simulations (Materials and Methods), whose offset enters only $\mu_i$.

\subsubsection*{Change of the effective couplings}
For the rectifier with fixed branch weights, the effective couplings of neuron $i$ at a state $\bm s'$ are $q_{ij}(\bm s') = \sum_{r:\, j \in B_{ir}} a_{ir}\, \Theta\big(g_{ir}(\bm s')\big)\, J_{irj}$.
An update $\Delta J_{irj} = \eta\, a_{ir}\, \Theta\big(g_{ir}(\bm s)\big)\, \partial m_i / \partial q_{ij}$, made at the source state $\bm s$, changes them by
\begin{equation}
\Delta q_{ij}(\bm s') = \sum_{r:\, j \in B_{ir}} a_{ir}\, \Theta\big(g_{ir}(\bm s')\big)\, \Delta J_{irj} = \eta\, \frac{\partial m_i}{\partial q_{ij}} \sum_{r:\, j \in B_{ir}} a_{ir}^2\, \Theta\big(g_{ir}(\bm s')\big)\, \Theta\big(g_{ir}(\bm s)\big) ,
\label{eq:si_effective_update}
\end{equation}
provided that the update changes none of the gates $a_{ir}\Theta(g_{ir}(\bm s'))$; this is Eq.~\ref{eq:effective_update} of the main text for $\gamma = 0$.
A point neuron has a single linear branch, so the sum equals $a_{i1}^2$ at every pair of states, and an update made at $\bm s$ changes the couplings by the same amount at every state.
For a dendritic neuron, the sum vanishes when no branch is active at both $\bm s$ and $\bm s'$, so the update leaves the effective couplings at $\bm s'$ unchanged.
With the frozen gates $a_{ir}\Theta(g^0_{ir})$ of section~\ref{si:gating}, $\Theta(g^0_{ir})$ replaces $\Theta(g_{ir})$ in the drive and in the update.
These gates do not depend on the synapses that learn, so Eq.~\ref{eq:si_effective_update} with $\Theta(g^0_{ir})$ in place of $\Theta(g_{ir})$ holds for updates of any size.

\subsubsection*{Discrete and continuous states}
With discrete states, the stabilization margin is evaluated at its own target, $\bm s^T = \bm t$.
If $m_i(\bm t, \bm t) > 0$ for every neuron, each total drive has the sign of the target, and $\bm t$ is a fixed point of the dynamics without supervision for any step size $\tau$: a membrane potential with the sign of $t_i$ relaxes toward $\mu_i(\bm t)$, which has the same sign.
A margin close to $1$ makes this alignment robust to the perturbation of Eq.~\ref{eq:si_perturbation}.
With continuous states, the target $\bm t = \sign(\bm s^T)$ keeps the signs of $\bm s^T$, and the stabilization margin rewards total drives at $\bm s^T$ that have these signs robustly.
The rule constrains the signs of the states, not their values.
The reachability margin rewards total drives that point toward the target at the state where the relaxation starts, $\sigma(W^{\mathrm{in}} \bm x)$; it acts on the first step of the relaxation and does not by itself guarantee that the relaxation reaches the target.

\section{Benchmarks}
\label{si:benchmarks}
\subsection*{Hyperparameters of the benchmarks}
\label{si:benchmark_protocol}

Table~\ref{tab:si_hyper} lists the values used in the benchmarks of the main text (section~\ref{sec:local_bptt}, Fig.~\ref{fig:local_bptt_performance}), for the local rule and for BPTT with discrete and continuous states.
The search of Materials and Methods tuned the base learning rate and the step size $\tau$ of each method, the margin thresholds $\kappa_{\mathrm{S}}$ and $\kappa_{\mathrm{R}}$ and the perturbation variance $\nu$ of the local rule, and the slope $\beta$ of the surrogate derivative of BPTT with discrete states.
The same values serve every network size, number of branches and data set.
Unless stated otherwise, the analyses of this appendix use the networks of the benchmarks with $N = 256$.
Materials and Methods describe the training and inference protocols of the benchmarks.
The protocols that need a self-coupling are in section~\ref{si:single_self_coupling}.

\begin{figure}[h]
\centering
\includegraphics[width=\linewidth]{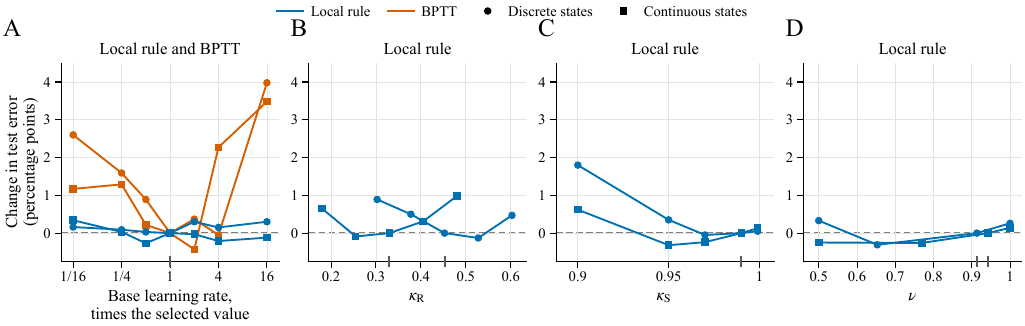}
\caption{The test error against each hyperparameter, at the setting where the hyperparameters were selected.
Each line is one method and state type, and each point one network trained with only the hyperparameter of its panel changed from its value in Table~\ref{tab:si_hyper}: (A) the base learning rate of both methods; (B) $\kappa_{\mathrm{R}}$, (C) $\kappa_{\mathrm{S}}$ and (D) $\nu$ of the local rule.
BPTT appears in panel A only, as a reference.
The vertical axis gives the test error after $50$ epochs minus that with the selected values; the horizontal axis of A is logarithmic.
Gray strokes on the horizontal axes mark the selected values: for discrete and continuous states, $0.45$ and $0.33$ in B, $0.91$ and $0.94$ in D.
$R = 64$, $N = 256$, $K = 62$, CIFAR-10, without the input field.
One training run per network.}
\label{fig:si_hyper_sensitivity}
\end{figure}

We changed one hyperparameter at a time at $R = 64$ on CIFAR-10, where the values were selected, and trained each network once.
These networks have no input field; removing it changes the mean test error of either method in this setting by less than half a percentage point.
Multiplying the base learning rate by $1/16$ to $16$ changed the test error of the local rule by less than $0.4$ percentage points, and that of BPTT by up to $4.0$ (Fig.~\ref{fig:si_hyper_sensitivity}A).
For the other hyperparameters of the local rule, the test error changed by at most $1.8$ percentage points with $\kappa_{\mathrm{R}}$ shifted by up to $\pm 0.15$, $\kappa_{\mathrm{S}}$ between $0.9$ and $0.999$, and $\nu$ between $0.5$ and $1$ (Fig.~\ref{fig:si_hyper_sensitivity}B--D).

We tested whether the training error of each configuration decreases monotonically.
We consider it monotonic unless, in at least two of the three training runs, its average over five consecutive epochs rises by more than one percentage point above its earlier minimum within the $50$ epochs.
The local rule passed this test in every configuration.
Where BPTT failed it, we halved its learning rate until the training error was monotonic, and used the rate with the lowest test error among those tested.
The procedure lowered the learning rate of BPTT only in a few configurations, all with continuous states and $R \leq 4$ (Table~\ref{tab:si_retuned}).

\begin{table}[h]
\centering
\caption{Hyperparameters of the benchmarks (Fig.~\ref{fig:local_bptt_performance} of the main text and this appendix). The relaxations are given as the number of steps and the step size $\tau$. The learning rate of the synapses at a given $R$ ($\eta$ in Eq.~\ref{eq:rule} of the main text, for the local rule) is the base learning rate times $\sqrt{R}/K$; the learning rates of BPTT lowered by the monotonicity test are in Table~\ref{tab:si_retuned}.}
\label{tab:si_hyper}
\begin{tabular}{llcccc}
\toprule
 & & \multicolumn{2}{c}{local rule} & \multicolumn{2}{c}{BPTT} \\
\cmidrule(lr){3-4} \cmidrule(lr){5-6}
 & & discrete & continuous & discrete & continuous \\
\midrule
$N$ & neurons & \multicolumn{4}{c}{$256$, $1024$, $4096$ (Fig.~\ref{fig:local_bptt_performance}); $256$ in the selection and, unless stated otherwise, in this appendix} \\
$K$, $B$ & synapses per branch, minibatch & \multicolumn{4}{c}{$62$, $16$} \\
$D$ & input dimension & \multicolumn{4}{c}{$3072$ (CIFAR-10), $784$ (Fashion-MNIST)} \\
$\sigma$ & state function & $\sign$ & $\tanh$ & $\sign$ & $\tanh$ \\
\midrule
$\lambda_y$ & supervision strength & $20$ & $20$ & -- & -- \\
 & supervised steps (training), $\tau$ & $2$, $1$ & $2$, $1$ & -- & -- \\
 & inference steps, $\tau$ & $2$, $1$ & $2$, $1$ & $8$, $0.25$ & $8$, $0.25$ \\
$J_D$ & self-coupling & \multicolumn{4}{c}{$0$} \\
$\lambda_x$ & strength of the input field & \multicolumn{4}{c}{$1/\sqrt{R}$} \\
\midrule
$\kappa_{\mathrm{S}}$, $\kappa_{\mathrm{R}}$ & margin thresholds & $0.99$, $0.45$ & $0.99$, $0.33$ & -- & -- \\
$\nu$ & perturbation variance of the margin & $0.91$ & $0.94$ & -- & -- \\
$\beta$ & surrogate derivative of the sign & -- & -- & $1.9$ & -- \\
\midrule
 & base learning rate of the synapses & $7.5$ & $2.2$ & $39$ & $148$ \\
 & learning rate of the readout & \multicolumn{4}{c}{$0.03/\sqrt{N}$} \\
 & epochs & \multicolumn{4}{c}{$50$} \\
\bottomrule
\end{tabular}
\end{table}

\begin{table}[h]
\centering
\caption{Learning rates of BPTT lowered by the monotonicity test (text): the base learning rate of BPTT with continuous states, $148$ in Table~\ref{tab:si_hyper}, in the configurations where the test lowered it. $K = 62$.}
\label{tab:si_retuned}
\begin{tabular}{lccc}
\toprule
data set & $N$ & $R$ & base learning rate \\
\midrule
CIFAR-10 & $256$ & $2$ & $37$ \\
CIFAR-10 & $1024$ & $2$ & $37$ \\
CIFAR-10 & $1024$ & $4$ & $74$ \\
Fashion-MNIST & $256$ & $2$ & $74$ \\
\bottomrule
\end{tabular}
\end{table}

\subsection*{Network size}
\label{si:scaling}
\begin{figure}[h]
\centering
\includegraphics[width=\linewidth]{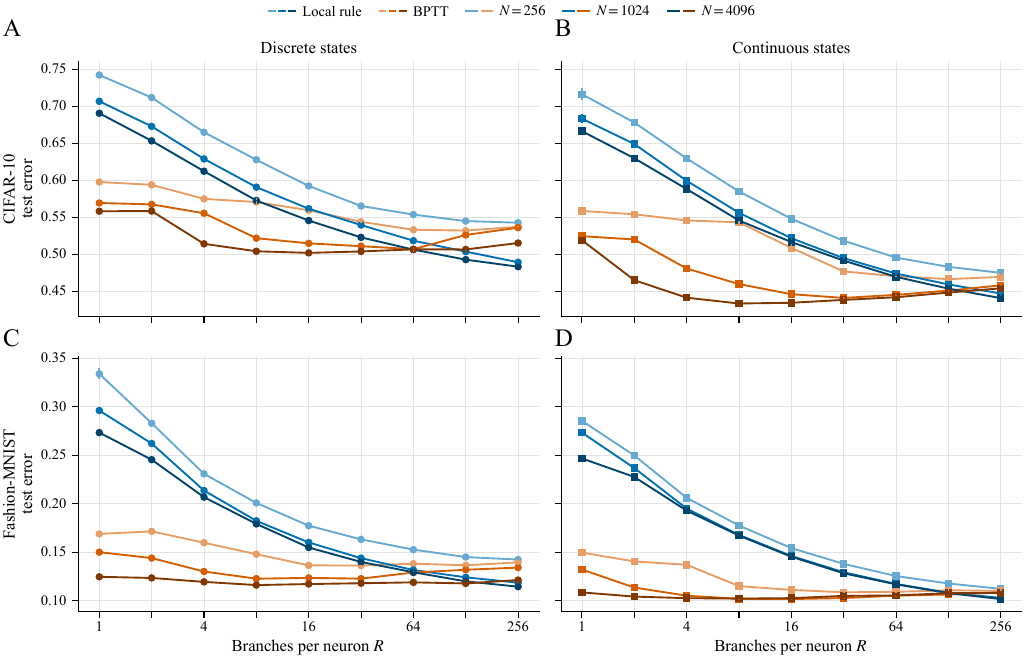}
\caption{The benchmarks at three network sizes.
Test error after $50$ epochs against the number of branches per neuron $R$ on (A, B) CIFAR-10 and (C, D) Fashion-MNIST, with (A, C) discrete and (B, D) continuous states, for networks of $N = 256$, $1024$ and $4096$ neurons trained by the local rule and by BPTT.
These are the networks of Fig.~\ref{fig:local_bptt_performance} of the main text, which shows the test errors at $N = 4096$ and the differences between the two methods.
$K = 62$ and the hyperparameters of Table~\ref{tab:si_hyper} at every size, with the learning rates of BPTT of Table~\ref{tab:si_retuned} where listed there.
Means and standard errors over $3$ training runs; error bars are smaller than the symbols where not visible.}
\label{fig:si_three_n}
\end{figure}

Fig.~\ref{fig:local_bptt_performance} of the main text shows the test errors of the two methods at $N = 4096$ neurons and their difference at $N = 256$, $1024$ and $4096$.
Fig.~\ref{fig:si_three_n} shows the test errors at all three sizes.
The test error of the local rule falls as $N$ grows at every $R$.
At large $R$ it falls more than that of BPTT: from $N = 256$ to $4096$ at $R = 256$, by $1.1$ to $5.9$ percentage points, against $0.2$ to $2.2$ for BPTT.

\begin{figure}[h]
\centering
\includegraphics[width=\linewidth]{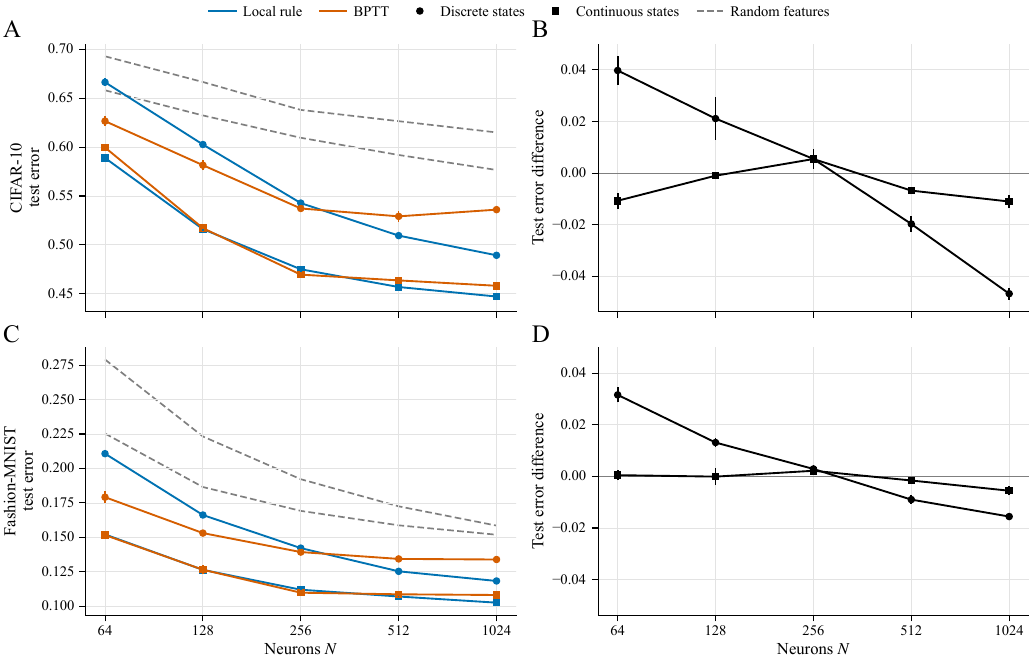}
\caption{The benchmarks against the number of neurons.
(A, C) Test error after $50$ epochs against the number of neurons $N$ on (A) CIFAR-10 and (C) Fashion-MNIST, for the local rule and BPTT with discrete and continuous states; the upper line of random features is for discrete states.
(B, D) Test error of the local rule minus that of BPTT; below zero, the local rule has the lower error.
$R = 256$, $K = 62$ and the hyperparameters of Table~\ref{tab:si_hyper} at every $N$.
Means and standard errors over $3$ training runs, or pairs of runs for the differences; error bars are smaller than the symbols where not visible.}
\label{fig:si_scaling_n}
\end{figure}

From $N = 64$ to $1024$ in the network with $R = 256$ branches of $K = 62$ synapses (Fig.~\ref{fig:si_scaling_n}), the test error of the local rule is within about half a percentage point of that of BPTT, or lower, at every $N$ with continuous states; with discrete states it falls faster than that of BPTT, and the difference changes sign between $N = 256$ and $512$.
The dependence on the number of synapses per branch $K$, in the same network, is in section~\ref{si:leaky}.

\subsection*{The simplified rule}
\label{si:rule_variants}
The simplified rule holds the denominator of the margin fixed when differentiating (main text, section~\ref{sec:dendritic_rule}).
For a source state $\bm s$ and target $\bm t$, it replaces the gradient $\partial m_i(\bm s,\bm t)/\partial J_{irj}$ in the synaptic update by
\[
\frac{t_i\,a_{ir}\,\psi'\bigl(g_{ir}(\bm s)\bigr)\,s_j}{\sqrt{\mu_i(\bm s)^2+\sigma_i(\bm s)^2}}\,.
\]
The denominator is evaluated at the current parameters, and the thresholds on the two margins are unchanged.
This removes the variance correction and changes the prefactor of the Hebbian term from $\sigma_i^2/(\mu_i^2+\sigma_i^2)^{3/2}$ to $(\mu_i^2+\sigma_i^2)^{-1/2}$.
We trained both rules with the benchmark input field and the hyperparameters of the full rule, without retuning.
The simplified rule reaches a mean test error within $1.5$ percentage points of the full rule in all four conditions (Table~\ref{tab:si_variants}).

\begin{table}[h]
\centering
\caption{The simplified rule. Test error after $50$ epochs of the full rule and of the simplified rule, which holds the margin's denominator fixed when differentiating. The difference is simplified minus full. $N = 256$, $R = 64$, $K = 62$ and input-field strength $\lambda_x = 1/\sqrt{R}$, with the hyperparameters of the full rule (Table~\ref{tab:si_hyper}). Means and standard errors over $3$ training runs, paired by seed for the differences.}
\label{tab:si_variants}
\begin{tabular}{llccc}
\toprule
data set & states & full rule & simplified rule & difference \\
\midrule
CIFAR-10 & discrete & $0.5537 \pm 0.0002$ & $0.5568 \pm 0.0011$ & ${+}0.0031 \pm 0.0012$ \\
CIFAR-10 & continuous & $0.4956 \pm 0.0016$ & $0.5093 \pm 0.0018$ & ${+}0.0137 \pm 0.0023$ \\
Fashion-MNIST & discrete & $0.1525 \pm 0.0004$ & $0.1563 \pm 0.0012$ & ${+}0.0038 \pm 0.0008$ \\
Fashion-MNIST & continuous & $0.1252 \pm 0.0003$ & $0.1398 \pm 0.0019$ & ${+}0.0146 \pm 0.0015$ \\
\bottomrule
\end{tabular}
\end{table}

\subsection*{The two terms of the rule}
\label{si:term_ablation}
The update of the local rule, Eq.~\ref{eq:rule} of the main text, is the sum of two terms, the gradients of the stabilization margin and of the reachability margin.
We trained the network with both terms, with the stabilization term only, with the reachability term only, and with neither, by removing the omitted terms from the update.
In every case the readout was trained on the supervised state, as with both terms, so that with neither term it is the only part of the network that learns.
The setting and the hyperparameters are those of Table~\ref{tab:si_variants}, not retuned for the variants.
We read the networks after inference relaxations of $64$ steps, instead of the $2$ steps of the benchmarks, because with the reachability term only the test error still changes after the second step.
With both terms the two readings differ by at most $0.2$ percentage points, and after $2$ steps every network trained with a single term is at chance.

Neither term alone improves on random features (Table~\ref{tab:si_term_ablation}).
With the stabilization term only, the test error is at chance at every step of the inference relaxation.
With the reachability term only, the test error after one step equals that of both terms or is at most $0.7$ percentage points lower, and after the second step it is at chance.
Later in the relaxation, the test error of these networks partly recovers, more with continuous states than with discrete states.
With continuous states the networks come to rest, whereas with discrete states they do not.

\begin{table}[h]
\centering
\caption{The two terms of the rule. Test error after $50$ epochs of networks trained by the local rule with both terms, with one of them, or with neither, read after inference relaxations of $64$ steps. Chance is a test error of $0.9$. Random features: a readout trained on the initial state alone. $N = 256$, $R = 64$, $K = 62$ and input-field strength $\lambda_x = 1/\sqrt{R}$, with the hyperparameters of the benchmarks (Table~\ref{tab:si_hyper}), not retuned for the variants. Means and standard errors over $3$ training runs.}
\label{tab:si_term_ablation}
\begin{tabular}{lcccc}
\toprule
 & \multicolumn{2}{c}{CIFAR-10} & \multicolumn{2}{c}{Fashion-MNIST} \\
 & discrete & continuous & discrete & continuous \\
\midrule
random features & $0.6380 \pm 0.0010$ & $0.6095 \pm 0.0012$ & $0.1922 \pm 0.0008$ & $0.1692 \pm 0.0011$ \\
\midrule
both terms & $0.5533 \pm 0.0015$ & $0.4979 \pm 0.0002$ & $0.1528 \pm 0.0008$ & $0.1261 \pm 0.0006$ \\
stabilization only & $0.9034 \pm 0.0014$ & $0.9081 \pm 0.0022$ & $0.9181 \pm 0.0045$ & $0.9080 \pm 0.0082$ \\
reachability only & $0.8750 \pm 0.0006$ & $0.6196 \pm 0.0088$ & $0.7838 \pm 0.0141$ & $0.1971 \pm 0.0120$ \\
neither & $0.9060 \pm 0.0034$ & $0.9072 \pm 0.0023$ & $0.9056 \pm 0.0249$ & $0.8942 \pm 0.0307$ \\
\bottomrule
\end{tabular}
\end{table}

\section{Inference dynamics and the update against the gradient}
\label{si:relaxation}

This section follows the inference relaxation of the networks of Fig.~\ref{fig:local_bptt_performance} of the main text, for both state types and data sets, and adds the growth of a perturbation and the reversal of a fraction of the neurons (Fig.~\ref{fig:si_relaxation}).
It measures the effect of noise in the synapses in the same way (Fig.~\ref{fig:si_synapse_noise}), and then compares the update of the local rule with the gradient (Fig.~\ref{fig:si_update_gradient}).

\subsection*{Relaxation beyond the readout time}
We analyzed the networks of Fig.~\ref{fig:local_bptt_performance} of the main text with $N = 4096$ neurons and $R = 64$ branches, three training runs for each method, state type and data set.
BPTT is trained, and both methods are read out, at time $2$ of the inference relaxation, the readout time (Materials and Methods): the local rule reaches it in $2$ steps of $\tau = 1$, and BPTT in $8$ steps of $\tau = 0.25$.
We continued the inference relaxation of each network to time $64$, with its own step size, and applied the trained readout at every step to the $10{,}000$ test images.
We also measured the fraction of neurons whose state changes sign between consecutive steps.
Divided by the step size, it gives a rate per unit time that can be compared between the two methods.

In all four settings, the networks trained by the local rule settle.
At time $64$, their rate of sign changes is below $10^{-5}$ per unit time, and their test error is within one percentage point of its value at time $2$ (Fig.~\ref{fig:si_relaxation}).
In the networks trained by BPTT, the state keeps changing, and the test error, lowest near the readout time, rises to between $0.66$ and $0.77$ at time $64$.

\subsection*{Growth of a perturbation}
For each of $1{,}000$ test images, $100$ per class, we reversed the membrane potentials of $41$ neurons drawn at random, $1\%$ of the network, at a given time of the inference relaxation.
This reverses their states, for discrete and continuous states alike.
We continued the relaxation from the perturbed state and measured the fraction of neurons whose sign differs from that in the unperturbed relaxation.
The growth of the perturbation is this fraction $64$ time units later, averaged over the images and divided by its initial value, $41/4096$.
Perturbations were made at times $0$, $1$, $2$, $4$, $8$, $16$ and $32$.
A perturbation made at time $16$ or later dies out in the networks trained by the local rule; in those trained by BPTT, it grows with discrete states and shrinks with continuous states (Fig.~\ref{fig:si_relaxation}C, G, K, O).

\subsection*{Reversing a fraction of the neurons}
\begin{figure}[tbp]
\centering
\includegraphics[width=\linewidth]{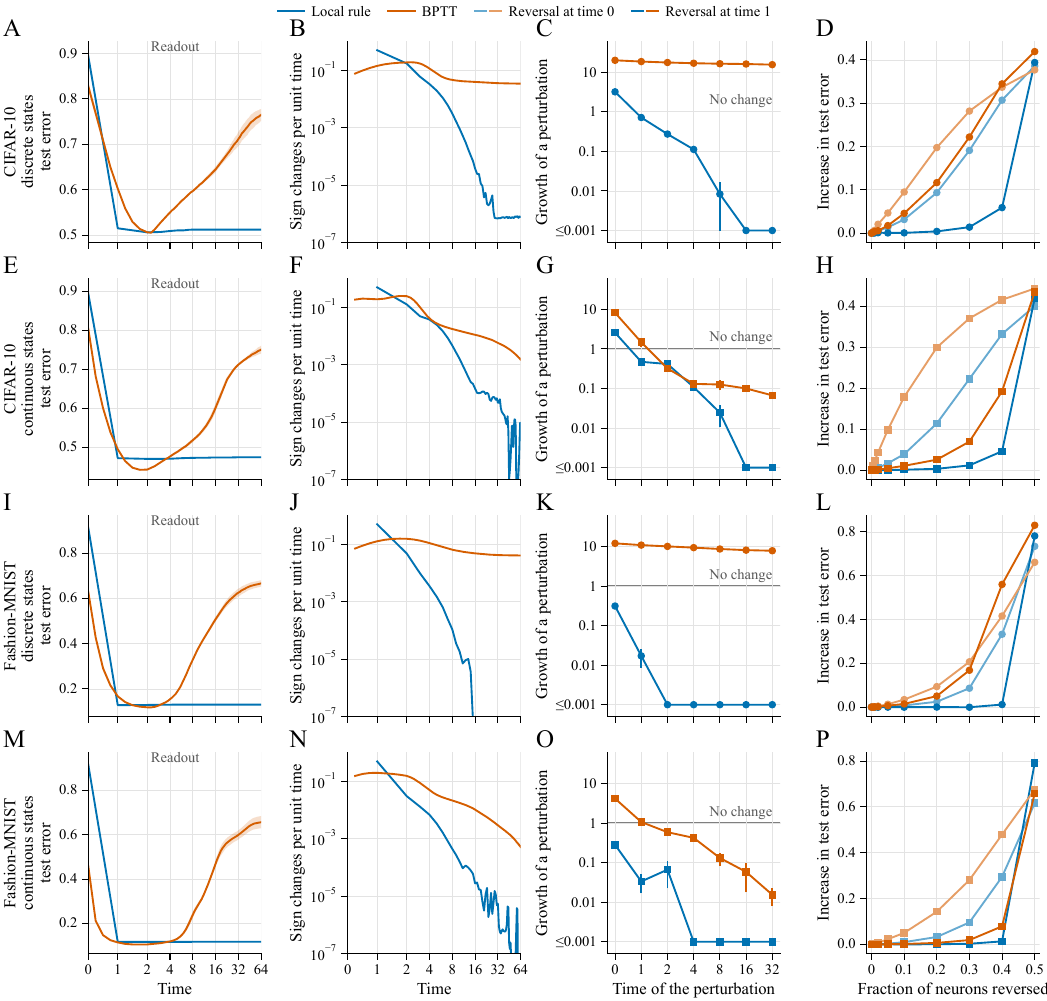}
\caption{Inference dynamics of the networks trained by the local rule and by BPTT.
(A, E, I, M) Test error and (B, F, J, N) fraction of neurons changing sign per unit time, against the time of the inference relaxation (readout time $2$: dotted line; axis linear up to $2$, logarithmic beyond); rates below $10^{-7}$, including zero, are off the axis.
(C, G, K, O) Growth of a perturbation of $1\%$ of the neurons over $64$ time units, against the time it is made (evenly spaced on the axis).
(D, H, L, P) Increase in test error at the readout time after reversing a random fraction of neurons at time $0$ or $1$.
$N = 4096$, $R = 64$, $K = 62$.
Means and standard errors over $3$ training runs (B, F, J, N: means); error bars are smaller than the symbols where not visible.}
\label{fig:si_relaxation}
\end{figure}

For each of the $10{,}000$ test images, we reversed the membrane potentials of a random fraction of the neurons, from $0.5\%$ to $50\%$, at time $0$ or $1$ of the inference relaxation, and continued the relaxation to the readout time with each method's own step size.
With half of the neurons reversed, the perturbed state is uncorrelated with the unperturbed one.
From $10\%$ to $40\%$ of the neurons, the test error at the readout time increases more for BPTT than for the local rule in all four settings and at both times (Fig.~\ref{fig:si_relaxation}D, H, L, P).
With BPTT's step size, the leak carries about a third of a membrane potential reversed at time $1$ to the readout; with the local rule's step size of $1$, the next step replaces it.

\subsection*{Noise in the synapses}
We multiplied each branch synapse $J_{irj}$ by $1 + \epsilon\chi_{irj}$, with $\chi_{irj}$ an independent standard Gaussian variable drawn once per synapse, for $\epsilon$ from $0.25$ to $2$ in steps of $0.25$ (Materials and Methods).
The branch weights, the input projection and the readout were unchanged.
The noise was held for every image and every step of the inference relaxation, which ran with each method's own step size to the readout time.
It reverses the sign of a fraction $\SIPh(-1/\epsilon)$ of the synapses, where $\SIPh$ is the standard normal distribution function (upper axis of Fig.~\ref{fig:si_synapse_noise}).
Up to $\epsilon = 0.5$, both increases in test error stay below $1.6$ percentage points; from $\epsilon = 0.75$ on, the increase is smaller for the local rule than for BPTT in all four settings, and at $\epsilon = 2$ it is smaller by $29$ to $32\%$ on CIFAR-10 and by $56$ to $68\%$ on Fashion-MNIST (Fig.~\ref{fig:si_synapse_noise}).
On a logarithmic grid up to $\epsilon = 10$, where both methods approach chance, the order varies: BPTT's increase is the smaller one from $\epsilon = 3.16$ on CIFAR-10 with discrete states and from $\epsilon = 5.62$ on Fashion-MNIST.

\subsection*{The update against the gradient}
We compared the update of the local rule with the descent directions of two losses evaluated at time $64$ of the inference relaxation: the hinge loss toward the class prototype and the cross-entropy of the trained readout (Materials and Methods).
The losses were evaluated after $256$ steps of $\tau = 0.25$, on $1{,}024$ training images.
The hinge loss is $\sum_i \max(0, \kappa - \xi^y_i f_i)$, with $\kappa = 0.011$, $\bm\xi^y$ the prototype of the class of the image and $\bm f$ the membrane potentials after these steps.
Descent directions were taken with respect to the branch synapses, by backpropagation through the relaxation, and the sizes of weight changes, relative to the norm of the branch synapses, ranged from $10^{-7}$ to $1$.
For each image, we changed the weights along the update of the local rule for that image, or along the descent direction of its loss, and recomputed the loss.
Over the images with a positive loss before the change, the fraction removed is one minus the ratio of the summed loss after the change to the summed loss before it.
The size of one training update, against which the sizes of the changes are read, is the median norm of the minibatch updates of the local rule on these images.
The comparison concerns the dynamics that the local rule has itself shaped: the networks were trained for one epoch by the local rule.
We continued the inference relaxations to time $256$, both at the original weights and after synaptic changes of the two sizes bracketing one training update.
We considered a relaxation settled once every membrane potential remained within $10^{-5}$ of its value at time $256$.
All $6{,}144$ relaxations at the original weights had settled by time $39.5$, and all those after the changes by time $48.75$.

\begin{figure}[p]
\centering
\includegraphics[width=\linewidth]{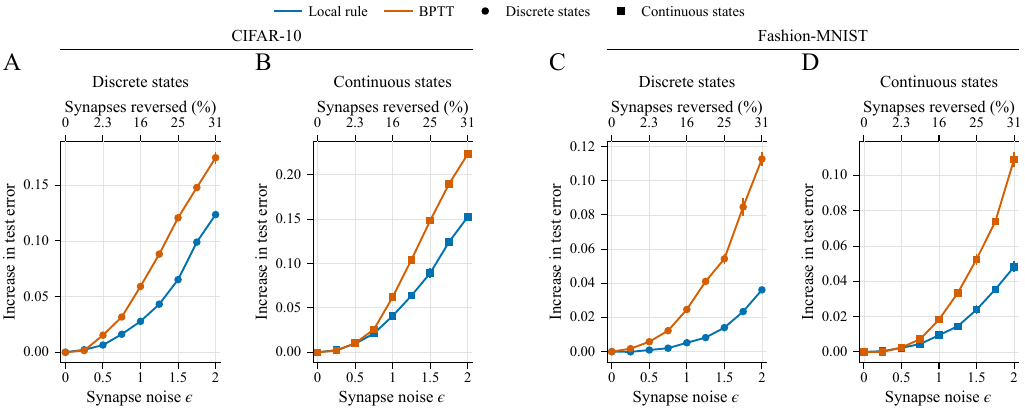}
\caption{Noise in the synapses of the networks trained by the local rule and by BPTT.
Increase in test error at the readout time, over that of the noiseless network, when each synapse $J_{irj}$ of the branches is multiplied by $1 + \epsilon\chi_{irj}$, with $\chi_{irj}$ an independent standard Gaussian variable drawn once per synapse, against $\epsilon$: (A) CIFAR-10, discrete states; (B) CIFAR-10, continuous states; (C) Fashion-MNIST, discrete states; (D) Fashion-MNIST, continuous states.
The upper axis gives the percentage of synapses whose sign is reversed by the noise injection.
Networks of $N = 4096$ neurons with $R = 64$ branches of $K = 62$ synapses.
Means and standard errors over $3$ training runs, each averaged over $3$ draws of the noise; error bars are smaller than the symbols where not visible.}
\label{fig:si_synapse_noise}

\vspace{2em}
\includegraphics[width=\linewidth]{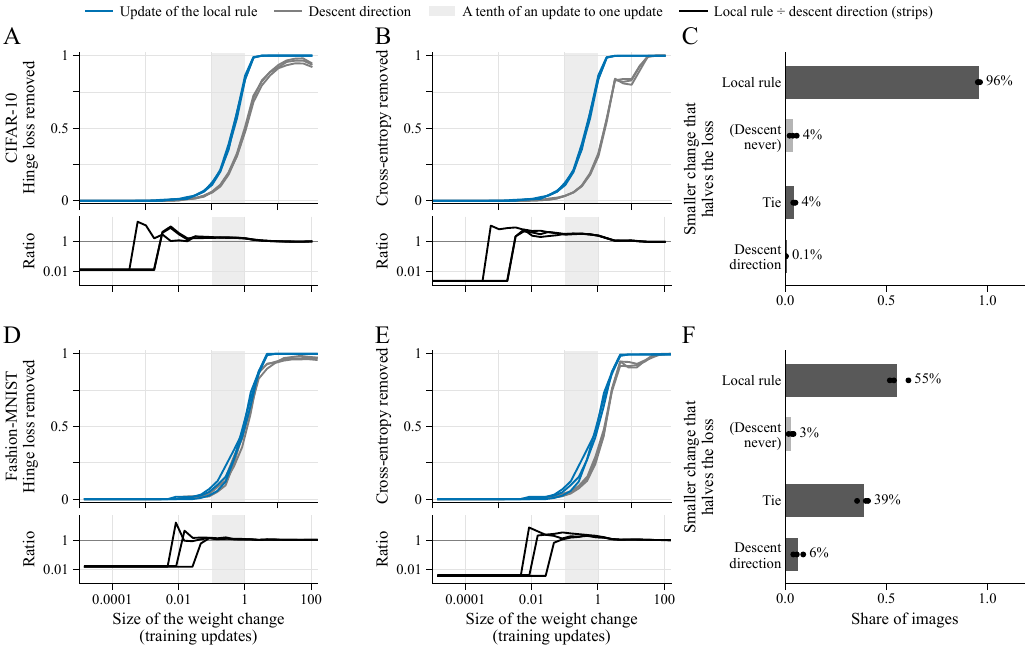}
\caption{The update of the local rule against the gradient, in networks with continuous states trained for one epoch by the local rule on (A--C) CIFAR-10 and (D--F) Fashion-MNIST.
(A, D) Fraction of the hinge loss and (B, E) of the cross-entropy removed by a weight change along the update of the local rule or along the descent direction of that loss, one line per training run, against the norm of the change in units of the run's own training update; the shaded band runs from a tenth of one update to one update.
The strip under each of these panels divides, for each run, the fraction removed along the update of the local rule by the fraction removed along that run's descent direction.
(C, F) Share of the images with a positive hinge loss for which a smaller change halves the loss along the update of the local rule (in parentheses, those that the descent direction never halves), along both within one step of the grid of sizes, a factor $10^{1/4}$ (tie), or along the descent direction.
Losses at time $64$ of the inference relaxation.
$N = 4096$, $R = 64$, $K = 62$; $3$ training runs (C, F: bars, means; points, single runs).}
\label{fig:si_update_gradient}
\end{figure}

The update of the local rule is nearly orthogonal to both descent directions, with a median cosine similarity below $0.02$.
Yet, at every size from a tenth of one training update up to one update, a weight change along the update of the local rule removes at least as much of either loss as a change of the same size along the descent direction of that loss, in every run, against that run's own descent direction (Fig.~\ref{fig:si_update_gradient}A, B, D, E).
At one training update, a change along the update of the local rule removes $83\%$ of the hinge loss and $84\%$ of the cross-entropy on CIFAR-10, against $48\%$ and $31\%$ along their descent directions; on Fashion-MNIST, it removes $53\%$ and $52\%$, against $47\%$ and $32\%$.
Up to one update, the update of the local rule removes less only at sizes below $0.002$ of an update on CIFAR-10 and $0.05$ on Fashion-MNIST; at the smallest sizes, the descent direction is the steepest by construction.
This advantage is specific to the dynamics that the local rule has shaped.
In networks trained for one epoch by BPTT and measured in the same way, the update of the local rule removes less of the hinge loss than the descent direction at every size up to one update of the local rule, in every run (at that size, $26\%$ against $49\%$ on CIFAR-10 and $18\%$ against $49\%$ on Fashion-MNIST), and the cross-entropy of the trained readout rises along it.

Per image, the update of the local rule removes half of the hinge loss at a smaller size than the descent direction for $95\%$ to $96\%$ of the images with a positive hinge loss on CIFAR-10, and for $52\%$ to $61\%$ on Fashion-MNIST (Fig.~\ref{fig:si_update_gradient}C, F).
The images whose cross-entropy it does not halve at any size already have a cross-entropy near zero (median $0.003$ on CIFAR-10 and $0.005$ on Fashion-MNIST, against $7.9$ and $7.6$ for the other images).

The losses fall abruptly when the local update corrects a classification.
We compared the first size that corrected each error with the preceding size, smaller by a factor of $1.78$.
Across the six locally trained networks, the hinge loss fell from above $90\%$ to at most $10\%$ of its initial value in all $1{,}867$ corrections, and the cross-entropy in $1{,}859$.
In networks trained by BPTT, neither loss fell this sharply in any of the $619$ corrections.

In the locally trained networks, we projected each update onto the subspace orthogonal to both loss gradients and restored its norm.
At the original weights, each loss therefore has zero slope along the projected direction.
We tested whether a finite change in that direction still reduced the losses.
With and without projection, we measured the fraction of each loss removed across images at two update norms ($0.56234\%$ and $1\%$ of the norm of the branch synapses).
In each run, the median norm of the minibatch updates lay between these values.
We estimated the fraction removed at the size of one training update by interpolating linearly between the two measurements on a logarithmic scale for the update norm.
At one training update, projection preserved $97.64\%$ to $99.99\%$ of the loss reduction.
The projected update still removed more of each loss than descent in every run.

The local update's advantage came from correcting errors that descent missed.
When both directions corrected the classification or neither did, descent removed more of each loss in total.
Across images, losses and the two measured sizes, the local update alone corrected the error in $3{,}530$ comparisons and descent alone in two.

In each of the $3{,}532$ comparisons, we recorded the membrane potentials at convergence before and after the synaptic change that corrected the error.
Both relaxations started from the same state with the same image.
We then held the image fixed and restarted the dynamics twice.
With the original weights, we started from the potentials reached after the change and obtained the correct class.
With the updated weights, we started from the potentials reached before the change and obtained the original incorrect class.
Thus, both sets of weights supported attractors for both classes.
The synaptic change switched which attractor the input selected.

\section{Dendrites and gating}
\label{si:dendrites_gating}
\subsection*{The point neuron: tuning and dynamics}
\label{si:point_neuron_search}

\begin{figure}[h]
\centering
\includegraphics{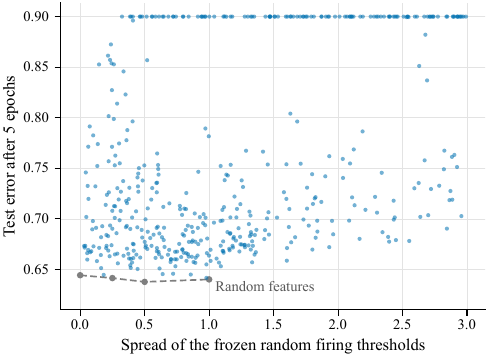}
\caption{Tuning the point neuron does not improve on random features.
Test error on CIFAR-10 of networks of $N = 256$ point neurons with all-to-all couplings and discrete states, trained by the local rule for $5$ epochs, one point per setting of the search ($464$ settings), against the spread of the frozen random firing thresholds; a test error of $0.9$ is chance.
Random features, at four spreads of the thresholds, use the same training of the readout as the networks.
Random features: means and standard errors over $3$ training runs (search: one run per setting); error bars are smaller than the symbols where not visible.}
\label{fig:si_point_neuron_search}
\end{figure}

We trained networks of $N = 256$ point neurons with all-to-all couplings and discrete states on CIFAR-10 with the local rule, and tuned eight hyperparameters by random and Bayesian search~\cite{bergstra2011,akiba2019}: the learning rate, the supervision strength, the self-coupling in training, the two margin thresholds, the perturbation variance, the number of relaxation steps, and the spread of a frozen random firing threshold per neuron.
The threshold $\theta_i$ of neuron $i$ is drawn once from a Gaussian distribution with zero mean and this spread, and the state is $s_i = \sign(f_i - \theta_i)$.
The threshold breaks the symmetry $\bm s \to -\bm s$ of the point neuron, under which the reversed pattern of every fixed point is also a fixed point (main text, section~\ref{sec:dendrites}); a spread of zero gives the point neuron without thresholds.
The thresholds also change random features, $\bm s^0 = \sign(W^{\mathrm{in}} \bm x - \bm\theta)$, so we compare with random features at the same spread.
No setting of the search improves on random features (Fig.~\ref{fig:si_point_neuron_search}).

\subsubsection*{Where the relaxations end}
We took the networks of $N = 256$ neurons with $R = 256$ branches of $K = 62$ synapses and discrete states, trained by the local rule with rectifier or with linear branches (main text, section~\ref{sec:dendrites}).
We continued their inference relaxation for $256$ steps, from $1{,}000$ test images ($100$ per class, input field on) and from $1{,}000$ random states (input field off).
We classified the end of each relaxation from the states of its last $64$ steps: a fixed point at a class prototype $\bm\xi^y$, at a reversed prototype $-\bm\xi^y$, or elsewhere; a cycle; or no settling.
With discrete states and the step $\tau = 1$ of these networks, the dynamics is a deterministic map of the state, so these categories are exact.

With rectifier branches, $99.9\%$ or more of the relaxations from test images end at a class prototype, and $99.6\%$ or more of those from random states (Table~\ref{tab:si_endpoints}).
With linear branches, many end at reversed prototypes or at other fixed points; from random states, each network reaches more than a hundred distinct other fixed points, against at most four with rectifier branches.
These other fixed points lie far from every prototype: none lies within $12$ neurons of a prototype or of its reversed pattern, the nearest is $26$ to $35$ neurons away, and the median distance is $58$ to $59$ neurons, against $113$ for a random state (all four settings of data set and start).
They lie close to mixtures of three prototypes, the spurious states of the Hopfield model~\cite{hopfield1982,amit1985}: the medians of their overlaps with the three closest prototypes are $0.54$, $0.47$ and $0.40$, and the sign of the signed sum of these three prototypes matches a median of $91$ to $100\%$ of their neurons.
The $16$ other fixed points reached by rectifier networks, in $12{,}000$ relaxations, are mixtures of the same kind.
Without the input field, the drive of linear branches is odd in the state, so that the reversed pattern of every fixed point is also a fixed point; from random states, prototypes and reversed prototypes are about equally frequent.
From test images, the input field breaks this symmetry partly, more on Fashion-MNIST than on CIFAR-10.

Rectifier branches also lead more relaxations to the prototype of the correct class (Table~\ref{tab:si_selection}).
Of the relaxations from test images that end at a prototype, $45\%$ reach the correct one with rectifier branches and $33\%$ with linear branches on CIFAR-10, and $87\%$ and $80\%$ on Fashion-MNIST.
If every relaxation of the networks with linear branches ended at a prototype, with the same fraction correct, the accuracy at the end of the relaxation would rise from $24\%$ to $33\%$ on CIFAR-10 and from $72\%$ to $80\%$ on Fashion-MNIST, still below the $45\%$ and $87\%$ of rectifier branches.

\begin{table}[h]
\centering
\caption{Where inference relaxations end after $256$ steps, in networks of $N = 256$ neurons with discrete states trained by the local rule, with linear branches (equivalent to point neurons) and with rectifier branches. Percent of $1{,}000$ relaxations per network; means over $3$ training runs (standard errors at most $1.3$ points). In parentheses: relaxations that end at the prototype of the correct class. No relaxation remained unsettled.}
\label{tab:si_endpoints}
\begin{tabular}{lllcccc}
\toprule
data set & start & branches & prototype & reversed & other fixed point & cycle \\
\midrule
CIFAR-10 & test images & linear & $49.2$ ($16.3$) & $32.4$ & $16.7$ & $1.6$ \\
 & & rectifier & $100$ ($45.2$) & $0$ & $0$ & $0$ \\
 & random states & linear & $38.1$ & $43.6$ & $16.9$ & $1.4$ \\
 & & rectifier & $99.9$ & $0$ & $0.1$ & $0$ \\
Fashion-MNIST & test images & linear & $86.5$ ($69.1$) & $7.6$ & $5.7$ & $0.3$ \\
 & & rectifier & $100$ ($86.5$) & $0$ & $0$ & $0$ \\
 & random states & linear & $41.3$ & $43.0$ & $14.5$ & $1.3$ \\
 & & rectifier & $99.6$ & $0$ & $0.4$ & $0$ \\
\bottomrule
\end{tabular}
\end{table}

\begin{table}[h]
\centering
\caption{Which prototype the relaxations of Table~\ref{tab:si_endpoints} reach from test images. At a prototype: percent of $1{,}000$ relaxations that end at the prototype of some class; correct among them: percent of these that reach the prototype of the image's class; accuracy at the end: percent of images that the trained readout classifies correctly at the end of the relaxation (after $256$ steps, not at the readout time of the protocol). Means over $3$ training runs (standard errors at most $0.9$ points).}
\label{tab:si_selection}
\begin{tabular}{llccc}
\toprule
data set & branches & at a prototype & correct among them & accuracy at the end \\
\midrule
CIFAR-10 & linear & $49.2$ & $33.1$ & $23.7$ \\
 & rectifier & $100$ & $45.2$ & $45.2$ \\
Fashion-MNIST & linear & $86.5$ & $79.9$ & $71.7$ \\
 & rectifier & $100$ & $86.6$ & $86.5$ \\
\bottomrule
\end{tabular}
\end{table}

\subsubsection*{Random firing thresholds}
To test whether the reversed prototypes explain the failure of the point neuron, we retrained the networks with linear branches with a frozen random firing threshold for each neuron, $\theta_i = \sigma z_i$ with $z_i$ drawn once from a standard Gaussian distribution, in the dynamics and in the rule, for spreads $\sigma$ from $0.06$ to $5$ (one training run per spread and data set; for comparison, the standard deviation of the field at inference after training is about $4$ to $5$ at $\sigma = 0$).
As $\sigma$ grows, the thresholds remove the reversed prototypes, to at most $7\%$ of the relaxations at $\sigma = 1.7$, and most of these relaxations end at a prototype instead (Table~\ref{tab:si_thresholds}).
At $\sigma = 5$ no relaxation ends exactly at a prototype: most end within five neurons of one, and the neurons that differ are among those with the largest thresholds.
Up to $\sigma = 1.7$ the test error changes by at most $3$ percentage points; at $\sigma = 5$ it rises by $5$ (CIFAR-10) and $10$ (Fashion-MNIST) points; at every spread it stays above that of random features without thresholds.
Among the relaxations from test images that end at a prototype, the fraction at the prototype of the correct class stays between $31$ and $33\%$ on CIFAR-10 and between $75$ and $79\%$ on Fashion-MNIST up to $\sigma = 1.7$, as without thresholds: the relaxations moved away from reversed prototypes mostly reach the prototype of another class.

\begin{table}[h]
\centering
\caption{Networks with linear branches and a frozen random firing threshold of spread $\sigma$ for each neuron, trained by the local rule ($N = 256$, $R = 256$, $K = 62$, discrete states, one training run per row). Test error after $50$ epochs, and where $1{,}000$ inference relaxations of $256$ steps end, in percent, from test images and from random states: at a class prototype (P), at a reversed prototype (R), at another fixed point (F), on a cycle (C); none remained unsettled. Random features, without thresholds: test error $0.638$ (CIFAR-10) and $0.192$ (Fashion-MNIST).}
\label{tab:si_thresholds}
\small
\setlength{\tabcolsep}{3.5pt}
\begin{tabular}{llcrrrrrrrr}
\toprule
 & & & \multicolumn{4}{c}{from test images} & \multicolumn{4}{c}{from random states} \\
\cmidrule(lr){4-7} \cmidrule(lr){8-11}
data set & $\sigma$ & test error & P & R & F & C & P & R & F & C \\
\midrule
CIFAR-10 & $0$ & $0.711$ & $48.4$ & $33.4$ & $16.5$ & $1.7$ & $38.4$ & $44.5$ & $15.7$ & $1.4$ \\
 & $0.06$ & $0.710$ & $63.2$ & $17.1$ & $18.6$ & $1.1$ & $44.9$ & $37.7$ & $16.4$ & $1.0$ \\
 & $0.19$ & $0.695$ & $73.0$ & $7.6$ & $17.6$ & $1.8$ & $52.1$ & $32.7$ & $14.0$ & $1.2$ \\
 & $0.56$ & $0.682$ & $78.3$ & $5.4$ & $14.7$ & $1.6$ & $55.4$ & $27.8$ & $14.7$ & $2.1$ \\
 & $1.7$ & $0.696$ & $74.3$ & $0.2$ & $23.6$ & $1.9$ & $61.6$ & $7.4$ & $28.6$ & $2.4$ \\
 & $5$ & $0.762$ & $0$ & $0$ & $97.7$ & $2.3$ & $0$ & $0$ & $96.3$ & $3.7$ \\
Fashion-MNIST & $0$ & $0.251$ & $85.7$ & $9.0$ & $5.3$ & $0$ & $40.2$ & $44.5$ & $13.7$ & $1.6$ \\
 & $0.06$ & $0.249$ & $89.8$ & $4.9$ & $5.0$ & $0.3$ & $47.4$ & $37.7$ & $13.9$ & $1.0$ \\
 & $0.19$ & $0.244$ & $90.7$ & $2.6$ & $6.4$ & $0.3$ & $58.1$ & $27.1$ & $13.1$ & $1.7$ \\
 & $0.56$ & $0.251$ & $92.7$ & $2.6$ & $4.5$ & $0.2$ & $61.7$ & $23.7$ & $13.4$ & $1.2$ \\
 & $1.7$ & $0.269$ & $92.9$ & $0$ & $6.8$ & $0.3$ & $69.7$ & $0$ & $28.8$ & $1.5$ \\
 & $5$ & $0.349$ & $0$ & $0$ & $98.7$ & $1.3$ & $0$ & $0$ & $96.0$ & $4.0$ \\
\bottomrule
\end{tabular}
\end{table}

\subsection*{The role of gating}
\label{si:gating}

Table~\ref{tab:si_gates} compares networks with $N = 256$ neurons and $R = 256$ branches of $K = 62$ synapses, trained by the local rule with the protocol and the hyperparameters of the benchmarks (main text, section~\ref{sec:local_bptt}; Table~\ref{tab:si_hyper}).
In a rectifier branch, the gate $a_{ir}\Theta(g_{ir})$ has two roles: it selects the branches that contribute to the drive, and the branches whose synapses the update changes (main text, section~\ref{sec:dendritic_rule}).
Every other network changes one property of this gate. The first three, the frozen gates, compute the gate as a rectifier branch would, but with synapses that training does not change.
Except where stated, their branches are linear and multiplied by a gate $a_{ir} \chi_{ir}$, with $\chi_{ir} \in \{0, 1\}$ a function of the state that does not depend on the synapses of the branch, and $a_{ir} \chi_{ir}$ also replaces $a_{ir}\Theta(g_{ir})$ in the update of these synapses.
An open branch has the output of an active rectifier branch, so that the networks differ only in which branches are open.

\begin{itemize}
\item \textit{Frozen gate, initial synapses}: $\chi_{ir} = \Theta(g^0_{ir})$, where $g^0_{ir}$ is the branch preactivation computed with the initial synapses.
\item \textit{Frozen gate, random synapses}: $\chi_{ir} = \Theta(u_{ir})$, where $u_{ir}$ is computed from the same inputs as $g_{ir}$ through a second set of synapses, drawn independently from the distribution of the initial synapses and never trained. Two variants, $\chi_{ir} = \Theta(u_{ir} - \theta)$, open a quarter and three quarters of the time, with the threshold $\theta$ set for a standard Gaussian $u_{ir}$.
\item \textit{Frozen gate, trained synapses}: $\chi_{ir} = \Theta(g^\star_{ir})$, where $g^\star_{ir}$ is computed with the final synapses of the rectifier network of the same data set, state type and training run, trained by the local rule or by BPTT; the synapses $\bm J_{ir}$ are retrained from their initial values.
\item \textit{Gate in the drive only}: rectifier branches, whose update replaces the gate $a_{ir}\Theta(g_{ir})$ with its mean at initialization, $a_{ir}/2$, so that every branch learns.
\item \textit{Gate in the update only}: linear branches, whose update uses the gate $2a_{ir}\Theta(g_{ir})$ in place of $a_{ir}$, so that only the active branches learn, with the same mean gate.
\item \textit{Even gate}: $\chi_{ir} = \Theta(|u_{ir}| - \theta)$, open half of the time; it is the same at $\bm s$ and $-\bm s$.
\item \textit{Hash gate}: $\chi_{ir} = \Theta\big(1/2 - \mathrm{frac}(20\, u_{ir})\big)$, open half of the time; a fixed function of the state that changes when any single input of the branch changes, so that similar states have unrelated gates.
\item \textit{Gate of the next branch}: $\chi_{ir} = \Theta(g_{i,r+1})$, the gate of another rectifier branch of the same neuron, which learns.
\end{itemize}

The fraction of gates changed by training is the fraction of triples of neuron, branch and image for which $\Theta(g_{ir})$ at the initial state $\bm s^0$ differs between the initial and the trained synapses, over $10{,}000$ test images; it is $34$ to $42\%$ in the four settings.
These switches matter: with the trained synapses and the initial gates, the drive of a neuron at these states has the opposite sign of its drive in the trained network for $9$ to $27\%$ of the pairs of image and neuron.
The fraction of the gain of a network is $(e_{\mathrm{lin}} - e)/(e_{\mathrm{lin}} - e_{\mathrm{rect}})$, where $e$, $e_{\mathrm{lin}}$ and $e_{\mathrm{rect}}$ are the test errors of the network, of linear branches and of rectifier branches in the same training run.
With continuous states, the thresholds of the quarter, three-quarter and even gates are multiplied by the root mean square of the current state, so that each gate is open its nominal fraction of the time at every state; with discrete states this factor is $1$.

With either state type, every network whose gates are half-space gates of the branch inputs, frozen or learned, recovers $90\%$ of the gain or more, whatever the fraction of open gates between one quarter and three quarters and whatever the synapses that compute the gates.
Frozen gates computed with the synapses of a rectifier network trained by the local rule recover nearly the whole gain.
The two networks with a gate in only one of its roles perform like linear branches.
Table~\ref{tab:si_gate_endpoints} gives where the inference relaxations of every network end, with discrete states (the probe of section~\ref{si:point_neuron_search}): every network that recovers $90\%$ of the gain or more ends nearly every relaxation at a class prototype, from test images and from random states alike; the two networks with a gate in only one role end like linear branches, in nearly the same proportions; with the even gate and the hash gate, almost no relaxation from random states settles within $256$ steps, nor, on CIFAR-10, from test images.

\begin{table}[h]
\centering
\caption{Gates and the local rule. Test error after $50$ epochs of networks with $N = 256$ neurons and $R = 256$ branches of $K = 62$ synapses, trained by the local rule, with discrete and continuous states on CIFAR-10 and Fashion-MNIST. The gates are defined in the text; with continuous states, the thresholds of the quarter, three-quarter and even gates scale with the state. Random features: a readout trained on the initial state alone. Means and standard errors over $3$ training runs.}
\label{tab:si_gates}
\begin{tabular}{lcccc}
\toprule
 & \multicolumn{2}{c}{CIFAR-10} & \multicolumn{2}{c}{Fashion-MNIST} \\
network & discrete & continuous & discrete & continuous \\
\midrule
rectifier branches & $0.543 \pm 0.002$ & $0.475 \pm 0.003$ & $0.142 \pm 0.002$ & $0.112 \pm 0.000$ \\
frozen gate, initial synapses & $0.558 \pm 0.002$ & $0.488 \pm 0.004$ & $0.147 \pm 0.001$ & $0.116 \pm 0.000$ \\
frozen gate, random synapses & $0.555 \pm 0.003$ & $0.485 \pm 0.003$ & $0.146 \pm 0.001$ & $0.116 \pm 0.000$ \\
\quad open a quarter of the time & $0.559 \pm 0.002$ & $0.493 \pm 0.003$ & $0.145 \pm 0.002$ & $0.117 \pm 0.001$ \\
\quad open three quarters of the time & $0.559 \pm 0.002$ & $0.490 \pm 0.002$ & $0.146 \pm 0.002$ & $0.117 \pm 0.001$ \\
frozen gate, trained by the local rule & $0.545 \pm 0.002$ & $0.476 \pm 0.004$ & $0.142 \pm 0.001$ & $0.113 \pm 0.000$ \\
frozen gate, trained by BPTT & $0.557 \pm 0.001$ & $0.484 \pm 0.002$ & $0.147 \pm 0.001$ & $0.115 \pm 0.001$ \\
gate in the drive only & $0.706 \pm 0.002$ & $0.669 \pm 0.003$ & $0.252 \pm 0.002$ & $0.224 \pm 0.002$ \\
gate in the update only & $0.707 \pm 0.002$ & $0.676 \pm 0.003$ & $0.253 \pm 0.001$ & $0.228 \pm 0.002$ \\
even gate & $0.741 \pm 0.006$ & $0.646 \pm 0.008$ & $0.175 \pm 0.001$ & $0.132 \pm 0.000$ \\
hash gate & $0.872 \pm 0.006$ & $0.866 \pm 0.011$ & $0.705 \pm 0.030$ & $0.824 \pm 0.039$ \\
gate of the next branch & $0.551 \pm 0.003$ & $0.484 \pm 0.003$ & $0.147 \pm 0.001$ & $0.116 \pm 0.001$ \\
linear branches & $0.705 \pm 0.003$ & $0.669 \pm 0.003$ & $0.250 \pm 0.001$ & $0.223 \pm 0.001$ \\
\midrule
random features & $0.638$ & $0.610$ & $0.192$ & $0.169$ \\
\bottomrule
\end{tabular}
\end{table}

\begin{table}[h]
\centering
\caption{Where inference relaxations end in the networks of Table~\ref{tab:si_gates} with discrete states, after $256$ steps (the probe of section~\ref{si:point_neuron_search}). Percent of $1{,}000$ relaxations per network, from test images and from random states: at a class prototype (P), at a reversed prototype (R), at another fixed point (F), on a cycle (C), not settled (U). Means over $3$ training runs (standard errors at most $1.7$ points).}
\label{tab:si_gate_endpoints}
\small
\setlength{\tabcolsep}{3.5pt}
\begin{tabular}{lrrrrrrrrrr}
\toprule
 & \multicolumn{5}{c}{CIFAR-10} & \multicolumn{5}{c}{Fashion-MNIST} \\
\cmidrule(lr){2-6} \cmidrule(lr){7-11}
network & P & R & F & C & U & P & R & F & C & U \\
\midrule
\multicolumn{11}{l}{\textit{From test images}} \\
rectifier branches & $100$ & $0$ & $0$ & $0$ & $0$ & $100$ & $0$ & $0$ & $0$ & $0$ \\
frozen gate, initial synapses & $100$ & $0$ & $0$ & $0$ & $0$ & $100$ & $0$ & $0$ & $0$ & $0$ \\
frozen gate, random synapses & $100$ & $0$ & $0$ & $0$ & $0$ & $100$ & $0$ & $0$ & $0$ & $0$ \\
\quad open a quarter of the time & $100$ & $0$ & $0$ & $0$ & $0$ & $100$ & $0$ & $0$ & $0$ & $0$ \\
\quad open three quarters of the time & $100$ & $0$ & $0$ & $0$ & $0$ & $100$ & $0$ & $0$ & $0$ & $0$ \\
frozen gate, trained by the local rule & $100$ & $0$ & $0$ & $0$ & $0$ & $100$ & $0$ & $0$ & $0$ & $0$ \\
frozen gate, trained by BPTT & $100$ & $0$ & $0$ & $0$ & $0$ & $100$ & $0$ & $0$ & $0$ & $0$ \\
gate in the drive only & $47.5$ & $35.1$ & $16.0$ & $1.4$ & $0$ & $86.3$ & $7.4$ & $5.7$ & $0.7$ & $0$ \\
gate in the update only & $50.4$ & $36.0$ & $12.1$ & $1.5$ & $0$ & $86.7$ & $7.5$ & $5.5$ & $0.3$ & $0$ \\
even gate & $4.0$ & $0.2$ & $0$ & $0$ & $95.8$ & $78.9$ & $0.3$ & $0$ & $0$ & $20.8$ \\
hash gate & $0$ & $0$ & $0$ & $0$ & $100$ & $6.6$ & $0$ & $0$ & $0$ & $93.4$ \\
gate of the next branch & $100$ & $0$ & $0$ & $0$ & $0$ & $100$ & $0$ & $0$ & $0$ & $0$ \\
linear branches & $49.2$ & $32.4$ & $16.7$ & $1.6$ & $0$ & $86.5$ & $7.6$ & $5.7$ & $0.3$ & $0$ \\
\midrule
\multicolumn{11}{l}{\textit{From random states}} \\
rectifier branches & $99.9$ & $0$ & $0.1$ & $0$ & $0$ & $99.6$ & $0$ & $0.4$ & $0$ & $0$ \\
frozen gate, initial synapses & $100$ & $0$ & $0$ & $0$ & $0$ & $100$ & $0$ & $0$ & $0$ & $0$ \\
frozen gate, random synapses & $100$ & $0$ & $0$ & $0$ & $0$ & $100$ & $0$ & $0$ & $0$ & $0$ \\
\quad open a quarter of the time & $100$ & $0$ & $0$ & $0$ & $0$ & $100$ & $0$ & $0$ & $0$ & $0$ \\
\quad open three quarters of the time & $100$ & $0$ & $0$ & $0$ & $0$ & $100$ & $0$ & $0$ & $0$ & $0$ \\
frozen gate, trained by the local rule & $100$ & $0$ & $0$ & $0$ & $0$ & $100$ & $0$ & $0$ & $0$ & $0$ \\
frozen gate, trained by BPTT & $100$ & $0$ & $0$ & $0$ & $0$ & $100$ & $0$ & $0$ & $0$ & $0$ \\
gate in the drive only & $38.4$ & $44.4$ & $15.8$ & $1.5$ & $0$ & $40.6$ & $43.8$ & $14.2$ & $1.4$ & $0$ \\
gate in the update only & $41.2$ & $44.6$ & $12.3$ & $1.8$ & $0$ & $43.4$ & $43.5$ & $12.2$ & $0.9$ & $0$ \\
even gate & $0.1$ & $0.1$ & $0$ & $0$ & $99.9$ & $1.2$ & $1.2$ & $0$ & $0$ & $97.7$ \\
hash gate & $0$ & $0$ & $0$ & $0$ & $100$ & $0$ & $0$ & $0$ & $0$ & $100$ \\
gate of the next branch & $100$ & $0$ & $0$ & $0$ & $0$ & $100$ & $0$ & $0$ & $0$ & $0$ \\
linear branches & $38.1$ & $43.6$ & $16.9$ & $1.4$ & $0$ & $41.3$ & $43.0$ & $14.5$ & $1.3$ & $0$ \\
\bottomrule
\end{tabular}
\end{table}

\subsubsection*{Training and test images}
In each run of Fig.~\ref{fig:dendrites}B of the main text, all networks saw the same $100$ training and $100$ test images per class.
We applied the trained readout at every step and verified separately that the correct prototype remained fixed under each image field.

\begin{figure}[!t]
\centering
\includegraphics[width=\textwidth]{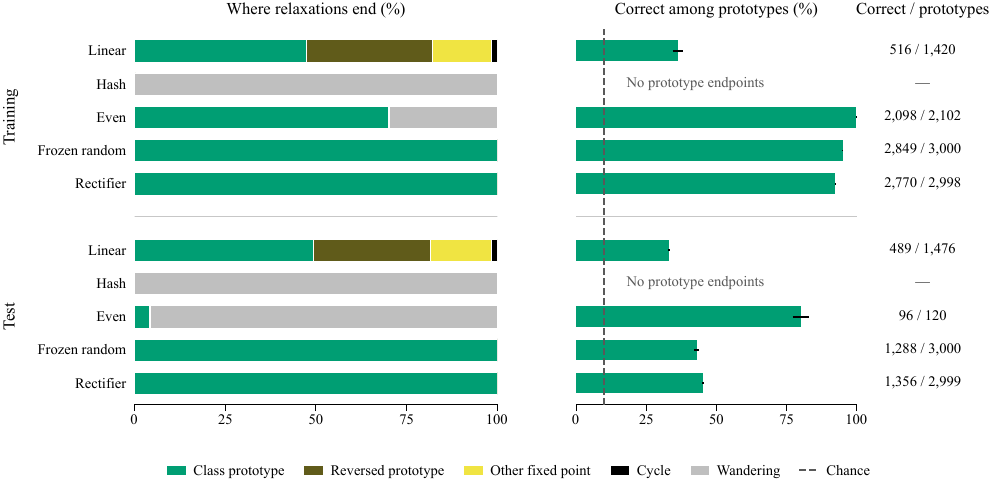}
\caption{Where the dynamics end for the networks in Fig.~\ref{fig:dendrites}B of the main text.
Left, outcomes at step $256$.
Wandering indicates that the state at step $256$ differed from all $64$ preceding states.
In each such trajectory nearly half the neurons changed state per step on average over this interval.
Right, fraction correct among prototype endpoints, undefined for hash gates.
The dashed line marks chance ($10\%$).
Bars give means over three runs, with standard errors on the right.
Counts pool the runs.}
\label{fig:si_gate_trajectories}
\end{figure}

With even gates, $120$ of $3{,}000$ test trajectories ended at a prototype, $96$ at the correct one (Fig.~\ref{fig:si_gate_trajectories}).
To test the subsequent dynamics, we repeated the first step with even gates and continued from the same states in either the original network or a separately trained network with frozen random gates.
We kept the image field, input projection, neuron ordering and prototypes fixed.
With frozen random gates all trajectories ended at a prototype and $28.9\%$ at the correct one, against $3.2\%$ with even gates throughout.

\subsubsection*{Interference between reachability and stabilization}
Let $\bm r$ and $\bm p$ denote the presynaptic parts of the input-driven state and the prototype.
Write $\bm v(\bm u)$ for the margin gradient with respect to the effective couplings at $\bm u$.
For rectifiers, Eq.~\ref{eq:effective_update} of the main text gives the effect of a reachability update on stabilization.
\begin{equation}
\Delta_{\mathrm R}m_i^{\mathrm S}
=\eta\sum_j v_j(\bm p)v_j(\bm r)
\sum_{k:\,j\in B_{ik}} a_{ik}^2\,
\Theta\big(g_{ik}(\bm p)\big)\Theta\big(g_{ik}(\bm r)\big)
+O(\eta^2).
\label{eq:si_gate_interference}
\end{equation}
The same sum gives the converse effect to first order.
A negative sum indicates interference.

Take $n\geq 4$ presynaptic signs, overlap $-1/2\leq\rho=(\bm r\cdot\bm p)/n\leq 0$, target sign $+1$, zero self-coupling and no sustained field.
Choose a point neuron with unit coupling vector $\bm q$ satisfying $\bm q\cdot\bm r=\bm q\cdot\bm p=-b$, where $0<b\leq\sqrt{n}/4$.
The required projection onto the span of $\bm r$ and $\bm p$, $-b(\bm r+\bm p)/[n(1+\rho)]$, has norm less than one.
Both margins are negative and Eq.~\ref{eq:rule_relu} of the main text gives
\begin{equation}
\bm v(\bm r)\cdot\bm v(\bm p)=c_i^2(n\rho-b^2)<0,\qquad
\lVert\bm v(\bm r)\rVert^2=\lVert\bm v(\bm p)\rVert^2=c_i^2(n-b^2).
\label{eq:si_point_interference}
\end{equation}
Both states have the same coefficient $c_i$.
At $\rho=-1/2$ and $b=\sqrt{n}/4$, each update cancels $60\%$ of the other's first-order gain.

Initialize four independently trainable rectifier branches with synapses $\pm\bm w_+$ and $\pm\bm w_-$ and corresponding branch weights $\pm1/\sqrt{2}$, where
\begin{equation}
\bm w_{\pm}=(\bm q\pm\bm d)/\sqrt{2},\qquad
\bm d=(\bm r-\bm p)/\lVert\bm r-\bm p\rVert.
\label{eq:si_opposite_pairs}
\end{equation}
Since $\max(z,0)-\max(-z,0)=z$, the initial drive matches the point neuron's at every state.
The projections of $\bm r$ and $\bm p$ onto $\bm d$ have opposite signs and magnitude at least $\sqrt{n/2}$.
Thus $\bm r$ and $\bm p$ activate disjoint sets of branches with squared weights summing to one at each state.
Each update retains its full first-order effect on its own margin and has none on the other.

\subsubsection*{Transfer to nearby states}
Each branch has unit norm since $\bm q$ and $\bm d$ are orthogonal.
Its input has magnitude at least $(\sqrt{n/2}-b)/\sqrt{2}$ at either source.
Reversing $h\leq n/64$ signs changes it by at most $2\sqrt{h}$, preserving all gates.
For a state $\bm u$ this close to $\bm r$ and the same target, the first-order margin change from a reachability update has the sign of
\begin{equation}
\bm r\cdot\bm u+b\,\bm q\cdot\bm u\ \geq\ n-2h-b\sqrt{n}\ >0.
\label{eq:si_nearby_transfer}
\end{equation}
The same holds for stabilization near $\bm p$.
This construction establishes beneficial transfer for one update, without estimating its magnitude in trained networks.

For a frozen random gate and two fixed branch inputs at angle $\theta$, the probability of opening at the second given that it opens at the first is $1-\theta/\pi$.
The projected Gaussian normal has uniform direction in their plane, where the active semicircles overlap over $\pi-\theta$.

\subsubsection*{From margins to basins}
For rectifier branches with discrete states, unit step size and zero self-coupling, changing $\bm s$ to $\bm u$ and the input field by $\Delta I_i$ gives
\begin{equation}
\mu_i(\bm u)-\mu_i(\bm s)
=\bm q_i(\bm s)\cdot(\bm u-\bm s)+\Delta I_i+
\sum_{k\in\mathcal S_i} a_{ik}|g_{ik}(\bm u)|.
\label{eq:si_gate_switches}
\end{equation}
The sum runs over branches that switch activity, for which $|g(\bm u)|\leq|g(\bm u)-g(\bm s)|$.
A neuron preserves its response sign if the change in drive has magnitude below $|\mu_i(\bm s)|$.

If all neurons meet this condition throughout a neighborhood of a fixed prototype, all states there return in one step.
For a training image and an unseen image of the same class, $k$ violations imply at most $k$ different signs in their first responses.
The unseen image reaches the correct prototype if the Hamming ball of radius $k$ around the training response lies in its basin under the new field.

We reversed one random initial sign at fixed image field (eight trials per training image, three runs).
On average, $6.6$ of $256$ signs changed in the first response with rectifiers, $13.5$ with frozen random gates, $21.1$ with even gates and $45.7$ with hash gates.
With linear branches only $11.0$ changed, but the unperturbed response already differed from the correct prototype in $98.8$ signs, against $30.7$ with rectifiers.
Fig.~\ref{fig:si_field_removal}B shows recovery from prototype perturbations with $64$ branches per neuron.

\subsection*{Restricting the state dependence of the effective couplings}
\label{si:leaky}

We varied three parameters of the network of $N = 256$ neurons with $R = 256$ rectifier branches of $K = 62$ synapses, one at a time, with the protocol and the hyperparameters of the benchmarks (Table~\ref{tab:si_hyper}, with the learning rates of BPTT of Table~\ref{tab:si_retuned} where listed there).
Two are the number of branches $R$, as in the benchmarks, and the number of synapses per branch $K$.
The third is the slope $\gamma$ of the leaky rectifier $\psi(g) = \max(g, \gamma g)$ (main text, section~\ref{sec:model}), from $0$ (the rectifier) to $1$ (linear branches), shifted and rescaled like the rectifier (Materials and Methods).

At $\gamma = 1$ the branches are linear, and the drive $h_i(\bm s) = \sum_{j \neq i} \big(\sum_{r:\, j \in B_{ir}} a_{ir} J_{irj}\big) s_j$ has effective couplings that do not depend on the state, so each neuron is equivalent to a point neuron at every $R$ and $K$.
At $R = 1$, the single-branch neuron has one gate, which multiplies all its effective couplings (main text, section~\ref{sec:dendritic_rule}): the state changes their size, between two values in the ratio $\gamma$, but not their direction.
At $K = 1$ and with discrete states, each branch $r$ reads one input $s_j = \pm 1$ through one synapse $J_{irj}$.
The branch output $\psi(J_{irj} s_j) = \tfrac{1}{2}\big[\psi(J_{irj}) + \psi(-J_{irj})\big] + \tfrac{1}{2}\big[\psi(J_{irj}) - \psi(-J_{irj})\big]\, s_j$ is then linear in $s_j$, so the drive is exactly that of a point neuron plus a constant.
Small $R$ and $K$ also reduce the inputs of each neuron, to $62$ at $R = 1$ and to about $160$ distinct ones at $K = 1$ (the expected number when each of the $256$ branches reads one of the $255$ other neurons at random), against $255$ at $R = 256$ and $K = 62$.
The slope changes neither the inputs nor the number of synapses.

\begin{figure}[h]
\centering
\includegraphics[width=\linewidth]{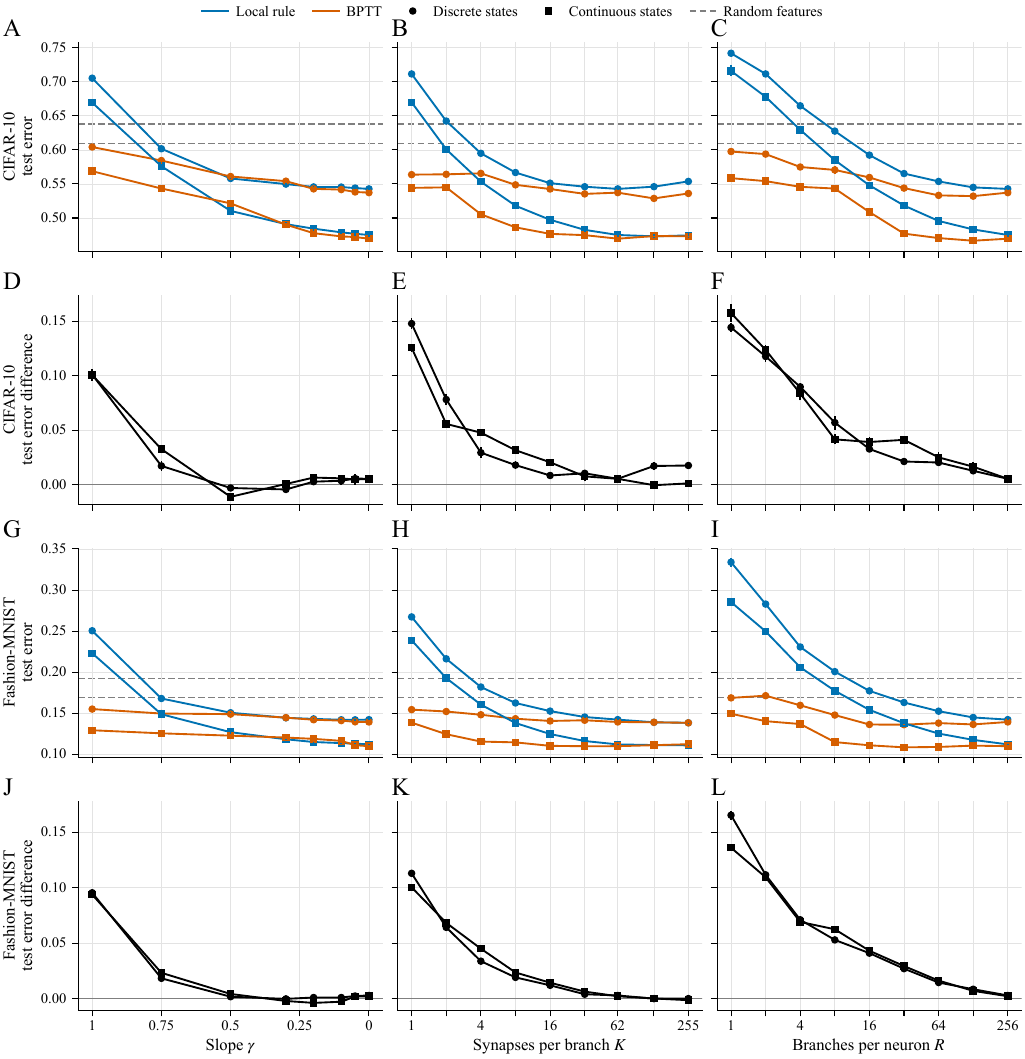}
\caption{Three parameters that restrict how the effective couplings depend on the state.
Test error after $50$ epochs on (A--C) CIFAR-10 and (G--I) Fashion-MNIST of networks of $N = 256$ neurons trained by the local rule and by BPTT, against (A, G) the slope $\gamma$ of the leaky rectifier, (B, H) the number of synapses per branch $K$ and (C, I) the number of branches $R$, each varied from the network with $\gamma = 0$, $K = 62$ and $R = 256$; the slope axis runs from $1$ to $0$, so that the restricted limit is on the left.
The upper line of random features is for discrete states.
(D--F, J--L) Test error of the local rule minus that of BPTT for the same networks; below zero, the local rule has the lower error.
Means and standard errors over $3$ training runs, or pairs of runs for the differences; error bars are smaller than the symbols where not visible.}
\label{fig:si_routes}
\end{figure}

As each parameter restricts the state dependence of the effective couplings, the local rule falls behind BPTT (Fig.~\ref{fig:si_routes}).
In the network with $R = 256$ rectifier branches of $K = 62$ synapses, the test error of the local rule is within about half a percentage point of that of BPTT.
Along the slope, the test errors of the two methods stay within about one percentage point of each other up to $\gamma = 0.5$.
At each limit, the local rule has a higher test error than random features, whereas BPTT stays below them.
Replacing the rectifiers at $R = 1$ and at $K = 1$ with linear branches, which makes each neuron equivalent to a point neuron on the same inputs, changes the test error of the local rule by at most $1.5$ percentage points ($0.8$ at $K = 1$).

\section{The self-coupling and coordination}
\label{si:single_self_coupling}

\subsection*{The protocols and their values}
In the benchmarks of section~\ref{sec:local_bptt} of the main text, the local rule uses the coordinated protocol, without a self-coupling: all neurons update at the end of a supervised window that they share (section~\ref{si:benchmark_protocol}).
We call the networks trained in these benchmarks the benchmark networks.
Section~\ref{sec:coordination} of the main text removes this coordination in two protocols: the delayed protocol, with a free relaxation between the shared window and the update, and the distributed protocol, with a supervised window and an update time of its own for each neuron (main text, section~\ref{sec:protocol} and Fig.~\ref{fig:model}C; timing in Materials and Methods).
For the networks of Fig.~\ref{fig:coordination} of the main text, all relaxations used steps of $\tau = 1$ and inference lasted $10$ steps.
In the coordinated protocol with a self-coupling, all neurons were supervised during the first $10$ steps and updated at their end: $S_i = 0$ and $P_i = E_i = T = 10$.
The free relaxation of the delayed protocol and the largest delay of the distributed protocol were $10$ steps, except where the delay is varied (below).
The training relaxation had a fixed length, equal to the latest possible update time.
The update of neuron $i$ took effect at once, so that the relaxation continued with the updated synapses; it took its target and its stabilization margin from $\bm s^{P_i}$, while the reachability margin kept its source state $\sigma(W^{\mathrm{in}} \bm x)$.
The readout was updated once per image, from the final state $\bm s^T$.
The distributed protocol used a batch size of $1$ instead of $16$, with both learning rates divided by $16$, so that each image changes the weights as much as in a batch of $16$.
In Fig.~\ref{fig:coordination} of the main text, the dotted line is the network of Fig.~\ref{fig:local_bptt_performance} of the same size, which the coordinated protocol of this section without a self-coupling (the first bar of panel A) matches within $0.4$ percentage points.
Apart from this timing and the batch size, the hyperparameters are those of the benchmarks (Table~\ref{tab:si_hyper}), except for continuous states with a fixed self-coupling, whose values were selected on a validation split of the training set in the delayed protocol (Table~\ref{tab:si_coordination_values}).

\begin{table}[h]
\centering
\caption{\textbf{(A)} Values of the local rule selected on a validation split of the training set, in the delayed protocol and with $J_D$ kept fixed, for the class prototype as the supervisory signal with continuous states and for the error-based supervisory signal. In parentheses: the values selected in the same way for the error-based signal in the coordinated protocol, where they differ. The other values are those of Table~\ref{tab:si_hyper}, in whose units the base learning rate is given.
\textbf{(B)} Output loop in the delayed protocol.
Values selected separately for discrete and continuous states.
The base learning rate is in the units of Table~\ref{tab:si_hyper}.}
\label{tab:si_coordination_values}
\begin{tabular}{llccc}
\toprule
\textbf{(A)} & & class prototype & \multicolumn{2}{c}{error-based signal} \\
\cmidrule(lr){3-3} \cmidrule(lr){4-5}
 & & continuous & discrete & continuous \\
\midrule
$J_D$ & self-coupling & $2.08$ & $0.62$ & $2.49$ \\
$\lambda_y$ & supervision strength & $20$ & $7.4$ & $21.1$ \\
$\tau$ & step size in training & $1$ & $0.97$ ($0.96$) & $0.98$ ($0.84$) \\
$\kappa_{\mathrm{S}}$ & stabilization threshold & $0.987$ & $0.61$ ($0.74$) & $0.88$ ($0.85$) \\
$\kappa_{\mathrm{R}}$ & reachability threshold & $0.376$ & $0.67$ ($0.62$) & $0.53$ ($0.55$) \\
$\nu$ & perturbation variance of the margin & $0.90$ & $0.35$ & $0.16$ \\
 & base learning rate of the synapses & $164$ & $11.5$ & $188$ \\
\midrule
\textbf{(B)} & & & \multicolumn{2}{c}{output loop} \\
\cmidrule(lr){4-5}
 & & & discrete & continuous \\
\midrule
$\lambda$ & feedback strength & & $6.41$ & $15.2$ \\
$\tau_o$ & output step size & & $0.5$ & $1$ \\
$\kappa_{\mathrm{S}}$ & stabilization threshold & & $-0.389$ & $0.566$ \\
$\kappa_{\mathrm{R}}$ & reachability threshold & & $0.467$ & $0.447$ \\
$\nu$ & perturbation variance of the margin & & $0.720$ & $0.138$ \\
 & base learning rate of the synapses & & $12.9$ & $151$ \\
\bottomrule
\end{tabular}
\end{table}

\subsection*{The strength of the self-coupling}
\begin{figure}[tbp]
\centering
\includegraphics[width=\linewidth]{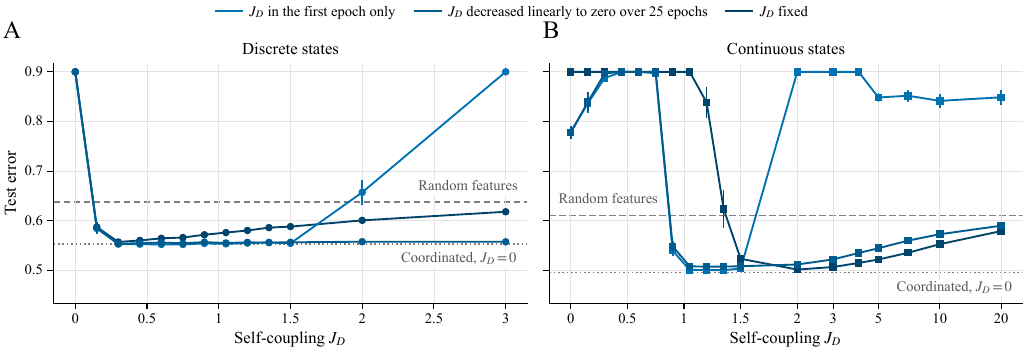}
\caption{A self-coupling confined to the first epoch supports delayed learning.
Test error after $50$ epochs on CIFAR-10 against the self-coupling $J_D$, for networks with (A) discrete and (B) continuous states trained by the local rule in the delayed protocol with a free relaxation of $10$ steps.
A repeats Fig.~\ref{fig:coordination}B of the main text and adds the linear decrease of $J_D$ over $25$ epochs.
The horizontal axis gives $J_D$ in the first epoch; in B, it is linear up to $2$ and logarithmic above.
In B, the curve for a fixed $J_D$, including $J_D = 0$, uses the values of Table~\ref{tab:si_coordination_values}; the other curves use those of the benchmarks.
The coordinated protocol with $J_D = 0$ is the network of Fig.~\ref{fig:local_bptt_performance} of the main text at $N = 256$, $R = 64$; $0.9$ is chance.
$N = 256$, $R = 64$, $K = 62$, $\lambda_y = 20$.
Means and standard errors over $3$ training runs; error bars are smaller than the symbols where not visible.}
\label{fig:si_self_coupling}
\end{figure}

We varied $J_D$ in the delayed protocol, with $10$ supervised steps, a free relaxation of $10$ steps and $10$ inference steps of $\tau = 1$ (Fig.~\ref{fig:si_self_coupling}).
The same $J_D$ acts in the training relaxation, in the inference relaxation and in the margins.
It is kept fixed, set to zero after the first epoch, or decreased linearly to zero over $25$ epochs.
Without a self-coupling, learning fails.
With $J_D$ set to zero after the first epoch, the test error is within $0.3$ percentage points of that of the coordinated protocol without a self-coupling (the benchmark networks with $N = 256$) for $J_D$ from $0.3$ to $1.5$ with discrete states, and $0.5$ to $0.8$ points above it for $J_D$ from $1.05$ to $1.5$ with continuous states.
With $J_D$ kept fixed, the lowest test error is $0.4$ points above it with discrete states ($J_D = 0.3$) and $0.6$ points above it with continuous states ($J_D = 2$).
Decreasing $J_D$ linearly makes the test error less sensitive to its initial value: it stays within $0.5$ points of the coordinated protocol for every initial value from $0.3$ to $3$ with discrete states, and within $1.7$ points from $1.05$ to $2$ with continuous states.
The self-coupling is needed only early in training.
It gives the untrained network a dynamics robust enough to hold the supervised state, so that supervision is effective without global coordination; as learning proceeds, the learned synapses provide the same robustness, and the self-coupling can be removed (see the training dynamics at the end of this section).

\subsection*{Delays and continuous states}
\begin{figure}[tbp]
\centering
\includegraphics[width=\textwidth]{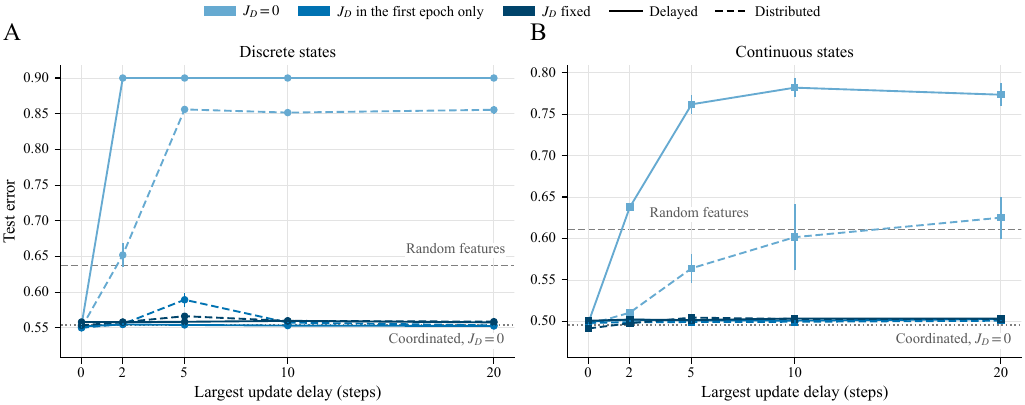}
\caption{The test error against the delay between supervision and plasticity, for the three schedules of the self-coupling of Fig.~\ref{fig:coordination} of the main text.
Test error after $50$ epochs against the largest delay between the end of a neuron's supervised window and its update, for (A) discrete and (B) continuous states.
A fixed $J_D$ is $0.3$ with discrete states and $2.08$ with continuous states, the latter with the values of Table~\ref{tab:si_coordination_values}; $J_D$ in the first epoch only is $0.3$ and $1.25$.
In the delayed protocol, all neurons share one window and one delay; at a largest delay of zero, the delayed protocol is the coordinated protocol.
The coordinated protocol with $J_D = 0$ is the network of Fig.~\ref{fig:local_bptt_performance} of the main text at $N = 256$, $R = 64$.
CIFAR-10, $N = 256$, $R = 64$, $K = 62$, $\lambda_y = 20$.
Means and standard errors over $3$ training runs; error bars are smaller than the symbols where not visible.}
\label{fig:si_coordination_delays}

\vspace{2em}
\includegraphics{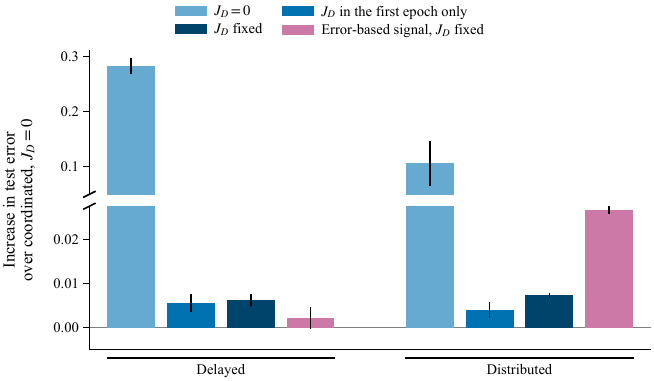}
\caption{With continuous states too, and the class prototype as the supervisory signal, a self-coupling removes the need for coordination.
The delayed and the distributed protocol of Fig.~\ref{fig:coordination}A of the main text, for continuous states, with the first-epoch schedule and the error-based supervisory signal added, shown as differences: test error minus that of the network of Fig.~\ref{fig:local_bptt_performance} of the main text at $N = 256$, $R = 64$ (coordinated, $J_D = 0$, class prototype; zero line; broken axis), in the delayed protocol (free relaxation of $10$ steps; $5$ for the error-based signal) and the distributed protocol (largest delay of $10$ steps).
Blue bars: the class prototype as the supervisory signal.
The bars with $J_D$ kept fixed use the values of Table~\ref{tab:si_coordination_values} other than $J_D$, at $\lambda_y = 20$ for the error-based signal, and the other bars those of the benchmarks; the text gives each bar's $J_D$.
CIFAR-10, $N = 256$, $R = 64$, $K = 62$.
Means and standard errors over $3$ training runs, or pairs of runs for the differences; error bars are smaller than the symbols where not visible.}
\label{fig:si_coordination_continuous}
\end{figure}

Fig.~\ref{fig:si_coordination_delays} shows the test error against the largest delay between supervision and plasticity, for both state types and the three schedules of the self-coupling of Fig.~\ref{fig:coordination} of the main text.
With $J_D$ fixed, both protocols are within one percentage point of the coordinated protocol with the same self-coupling at every delay.
With $J_D$ set to zero after the first epoch, the same holds except for the distributed protocol with discrete states at a largest delay of $5$ steps ($3.7$ points).
In a larger network ($N = 1024$, $R = 256$, discrete states, largest delay of $10$ steps, $J_D = 0.15$, scaled as $1/\sqrt{R}$), the distributed protocol is likewise within one percentage point of the benchmark network of the same size (Fig.~\ref{fig:si_three_n}): $0.7 \pm 0.1$ points above it with $J_D$ fixed and $0.4 \pm 0.1$ with $J_D$ set to zero after the first epoch, at epoch $45$, the last at which these runs were evaluated (means and standard errors over $3$ pairs of runs at that epoch).
Without a self-coupling, the test error rises with the delay, less with continuous states than with discrete states.
For continuous states, Fig.~\ref{fig:si_coordination_continuous} shows the delayed and the distributed protocol of Fig.~\ref{fig:coordination}A of the main text as differences from the coordinated protocol, with the first-epoch schedule and the error-based supervisory signal added.
In the delayed protocol, each bar with a self-coupling is at the smallest $J_D$ of its sweep within half a percentage point of the sweep's lowest test error ($1.05$, $2$ and $2.49$); the distributed protocol uses the $J_D$ of Fig.~\ref{fig:si_coordination_delays}, and $2.49$ for the error-based signal.
With a self-coupling, every bar is within one percentage point of the coordinated protocol without one, except the error-based signal in the distributed protocol ($2.7$ points; next subsection).
Without a self-coupling, per-neuron supervision windows can still be effective, but only if plasticity happens exactly at the end of each neuron's window (largest delay zero in Fig.~\ref{fig:si_coordination_delays}); the training dynamics at the end of this section show why.

\subsection*{A supervisory signal driven by the output error}
We also trained with an error-based supervisory signal, $\lambda_y W^{\mathrm{back}}(\bm y - \bm p)$, where $\bm p$ is the softmax of $(W^{\mathrm{back}})^{\top} \bm s / \sqrt{N}$, with a self-coupling kept fixed throughout training.
In the delayed protocol, the training relaxation consisted of $5$ time units without supervision, $5$ with it and $5$ of free relaxation, each rounded to a whole number of steps of the selected step size $\tau$ (Table~\ref{tab:si_coordination_values}), and inference of $5$ steps of $\tau = 1$.
The coordinated protocol was the same without the free relaxation.
The distributed protocol used the per-neuron windows and delays specified in Materials and Methods, and $10$ inference steps of $\tau = 1$.
This signal pushes the state toward the prototype of the correct class and away from the prototypes of the classes that the readout $(W^{\mathrm{back}})^{\top}$ currently favors, and it vanishes as the probability of the correct class approaches one.
The matrix $W^{\mathrm{back}}$ is frozen and used in both directions: it carries the supervisory signal into the network, and its transpose reads the class, $\arg\max_c (\bm\xi^c)^{\top} \bm s$, so that the readout is symmetric to the supervisory signal without any transport of learned weights.
As for the other networks of this paper, we report the test error of the trained readout $W^{\mathrm{out}}$; the frozen readout gives equal or slightly lower test error (Table~\ref{tab:si_error_teacher}).
The values of the local rule for this signal were selected on a validation split of the training set, with the search procedure of the benchmarks, in the delayed protocol and, separately, in the coordinated protocol (Table~\ref{tab:si_coordination_values}); both include $J_D = 0.62$ and $2.49$ for discrete and continuous states.
Each protocol with its own values matches the benchmark networks (Table~\ref{tab:si_error_teacher}).
With the values of the coordinated protocol in both, the delayed protocol is within $0.25$ percentage points of the coordinated one.
In the delayed protocol, with its values at strength $\lambda_y = 20$, the test error is within $0.6$ percentage points of that of the benchmark networks for $J_D$ from $0.45$ to $1.05$ with discrete states, and within $0.9$ points for $J_D$ from $2$ to $5$ with continuous states; without a self-coupling, learning fails.
At the smallest $J_D$ of this sweep within half a percentage point of its lowest test error, $0.6$ and $2.49$, the delayed protocol matches the benchmark networks of Table~\ref{tab:si_error_teacher}, with discrete and continuous states (Fig.~\ref{fig:si_coordination_continuous}).
In the distributed protocol, at these $J_D$ and a largest delay of $10$ steps, the test error is $1.9$ (discrete states) and $2.7$ (continuous states) percentage points above that of the benchmark networks, against $0.6$ and $0.7$ with the class prototype: this signal tolerates per-neuron timing less well, with values selected in the delayed protocol.
The values selected on CIFAR-10 transfer to Fashion-MNIST, at the selected strengths and at $\lambda_y = 20$: the test error matches that of the benchmark networks with discrete states and is $0.6$ points lower with continuous states.

\begin{table}[h]
\centering
\caption{Test error on CIFAR-10 at $R = 64$ after $50$ epochs of the local rule, read by the trained readout $W^{\mathrm{out}}$ and by the frozen readout $(W^{\mathrm{back}})^{\top}$. Rows: the benchmark networks with $N = 256$ (class prototype as the supervisory signal, coordinated protocol, no self-coupling), and the error-based supervisory signal with a self-coupling kept fixed, in the coordinated protocol and in the delayed protocol, each with the values selected for it (Table~\ref{tab:si_coordination_values}). Means and standard errors over $3$ training runs.}
\label{tab:si_error_teacher}
\begin{tabular}{llcc}
\toprule
supervision, protocol & states & trained readout & frozen readout \\
\midrule
prototype, coordinated & discrete & $0.5537 \pm 0.0002$ & $0.5536 \pm 0.0001$ \\
 & continuous & $0.4956 \pm 0.0016$ & $0.4950 \pm 0.0006$ \\
error, coordinated & discrete & $0.5547 \pm 0.0025$ & $0.5499 \pm 0.0022$ \\
 & continuous & $0.4939 \pm 0.0010$ & $0.4868 \pm 0.0017$ \\
error, delayed & discrete & $0.5537 \pm 0.0009$ & $0.5475 \pm 0.0009$ \\
 & continuous & $0.4945 \pm 0.0017$ & $0.4923 \pm 0.0016$ \\
\bottomrule
\end{tabular}
\end{table}

\subsection*{The fixed points reached with the two supervisory signals}
\begin{figure}[tbp]
\centering
\includegraphics[width=\textwidth]{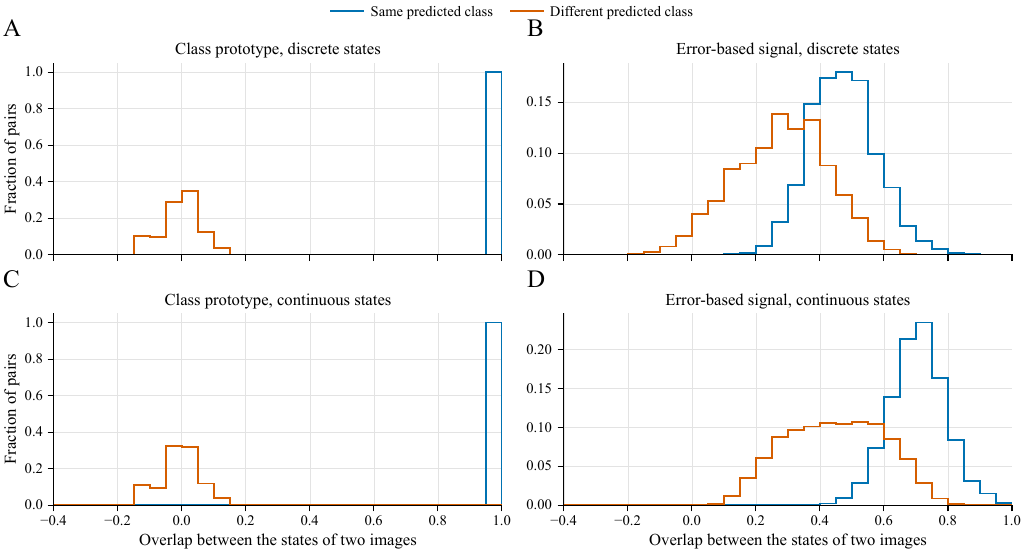}
\caption{With the error-based signal, different images end at different states, which are closer within a class.
Distribution, over pairs of CIFAR-10 test images, of the overlap (the cosine of the angle) between the states that the two images reach after $20$ inference steps, for pairs with the same and with different predicted class.
(A, C) Class prototype as the supervisory signal (benchmark networks, $N = 256$, $R = 64$): images with the same predicted class end at the same prototype.
(B, D) Error-based signal, coordinated protocol (Table~\ref{tab:si_error_teacher}): every image ends at a state of its own.
One training run per panel, $10{,}000$ test images, bins of width $0.05$.}
\label{fig:si_end_states}
\end{figure}

The class prototype sets the same target for every input of a class, and the error-based signal sets no common one, since it vanishes once the frozen readout gives the label.
We therefore compared the states that the trained networks reach from different images.
We continued the inference relaxations of the networks of Table~\ref{tab:si_error_teacher} to $20$ steps on the $10{,}000$ test images of CIFAR-10, for the benchmark networks and for those trained with the error-based signal in the coordinated protocol.
The overlap between two states is the cosine of the angle between them (Fig.~\ref{fig:si_end_states}).

With the class prototype, the relaxations end at the prototypes, as in section~\ref{sec:dendrites} of the main text.
All but at most $9$ of the $10{,}000$ images of a network end at one of the $10$ prototypes, so that the states of two images are equal when their predicted class is the same and nearly orthogonal when it differs.
With the error-based signal and discrete states, every relaxation ends at a fixed point, no two images share one, and none is a prototype.
The fixed points of two images have a mean overlap of $0.47$ when their predicted class is the same and of $0.28$ when it differs, against $0.09$ and $-0.01$ for their input-driven states.
Learning thus brings all states closer together than the input-driven states, and those of a class more, without merging them.
With continuous states the picture is the same, although the states still change slowly after $20$ steps.

\subsection*{Training dynamics}
We followed the training of networks with the coordinated and the distributed protocols of section~\ref{sec:coordination} of the main text, to show how the state set by the supervisory signal is held before and after learning.
The networks have $N = 256$ neurons and $R = 64$ branches and are trained on CIFAR-10 with the class prototype as the supervisory signal, of strength $\lambda_y = 20$, with $J_D = 0.3$ (discrete states) or $1.25$ (continuous states) in the first epoch, or without a self-coupling.
In the distributed protocol, windows and delays up to $10$ steps are drawn for each neuron and each image.
We measured the quantities of Fig.~\ref{fig:si_training_dynamics} every $320$ training images through the first epoch of $50{,}000$ images, together with how long the neurons keep the sign of the class prototype after their window and whether inference relaxations settle, and repeated these measurements after epochs $1$, $10$ and $50$; at initialization and after these epochs, we also recorded where the inference relaxations end.

\subsubsection*{The coordinated protocol}
Without a self-coupling, the untrained network does not hold the state set by the supervisory signal.
One and ten steps after the window, $49$ and $50\%$ of the neurons have the sign of the class prototype, the level of chance, and the free relaxation does not settle within $64$ steps (Fig.~\ref{fig:si_training_dynamics}A, D).
Learning supplies this persistence quickly.
With discrete states, after $320$ training images every neuron keeps the sign of the prototype $64$ steps after the window and every relaxation settles; with continuous states this takes between $8{,}000$ and $16{,}000$ training images.
With a self-coupling in the first epoch, the state persists from the start: at initialization, $92\%$ of the neurons keep the sign of the prototype $64$ steps after the window with discrete states and $70\%$ with continuous states, and all of them after $320$ and $16{,}000$ training images.
After training, in every network of the coordinated protocol, fewer than $0.3\%$ of the neurons change sign after the update, the relaxations settle, and $99$ to $100\%$ of the inference relaxations of the test images end at a class prototype.

\subsubsection*{The distributed protocol}
\begin{figure}[tbp]
\centering
\includegraphics[width=\textwidth]{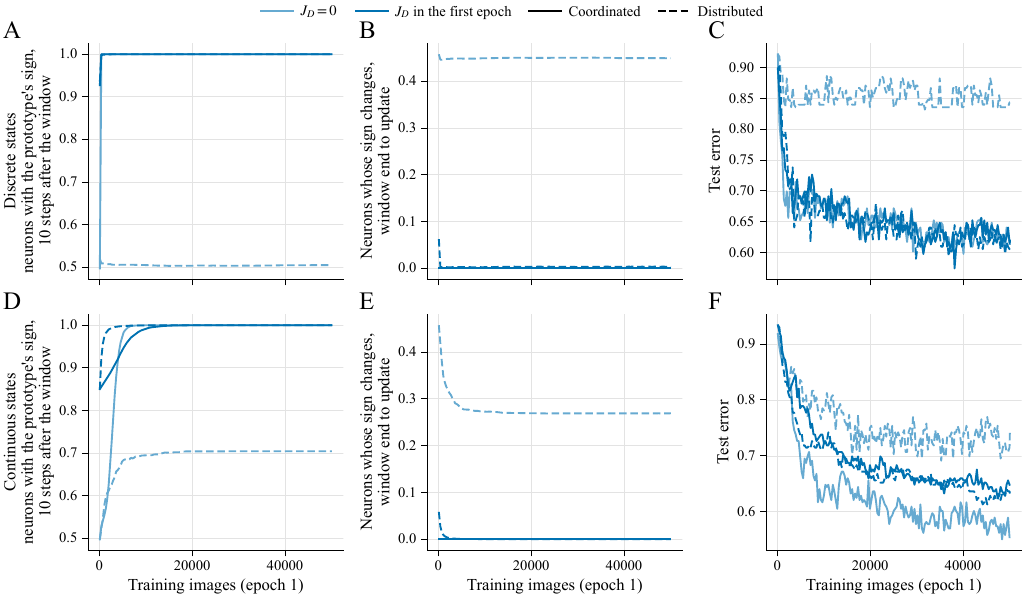}
\caption{A self-coupling holds the supervised state from the start of training.
Measurements every $320$ training images through the first epoch, for (A--C) discrete and (D--F) continuous states; $J_D$ in the first epoch is $0.3$ (discrete) and $1.25$ (continuous), and the distributed protocol has windows and delays up to $10$ steps.
(A, D) Fraction of neurons with the sign of the class prototype $10$ steps after the end of their supervised window, in a free relaxation without the supervisory signal; without a self-coupling, learning makes the supervised state persist in the coordinated protocol but not in the distributed one.
(B, E) Fraction of the neurons whose sign differs between the end of their window and their update, zero by construction in the coordinated protocol.
(C, F) Test error of the trained readout on $256$ test images.
CIFAR-10, $N = 256$, $R = 64$, $K = 62$, $\lambda_y = 20$; $256$ training images per measurement.
One training run per setting.}
\label{fig:si_training_dynamics}
\end{figure}

With a self-coupling in the first epoch, $94\%$ of the neurons have the sign of the prototype at their update at initialization, and at least $99\%$ after $320$ training images with discrete states and after $960$ with continuous states.
From then on, the state at the end of a neuron's window and at its update differ in at most $1\%$ of the neurons (Fig.~\ref{fig:si_training_dynamics}B, E).
Without a self-coupling, $54\%$ of the neurons have the sign of the prototype at their update at initialization, and learning barely changes this: with discrete states the fraction stays at $55\%$ through training, and with continuous states it reaches $73\%$ after the first epoch and $76\%$ after $50$.
The relaxations of these networks settle, but at states other than the class prototypes: with discrete states, half of the neurons lose the sign of the prototype after their window even after training, and no inference relaxation ends at a class prototype.
Plasticity then takes as targets signs that the supervisory signal did not set, and the test error stays high (Fig.~\ref{fig:si_training_dynamics}C, F).

\subsection*{Holding an imposed state}
\begin{figure}[tbp]
\centering
\includegraphics[width=\textwidth]{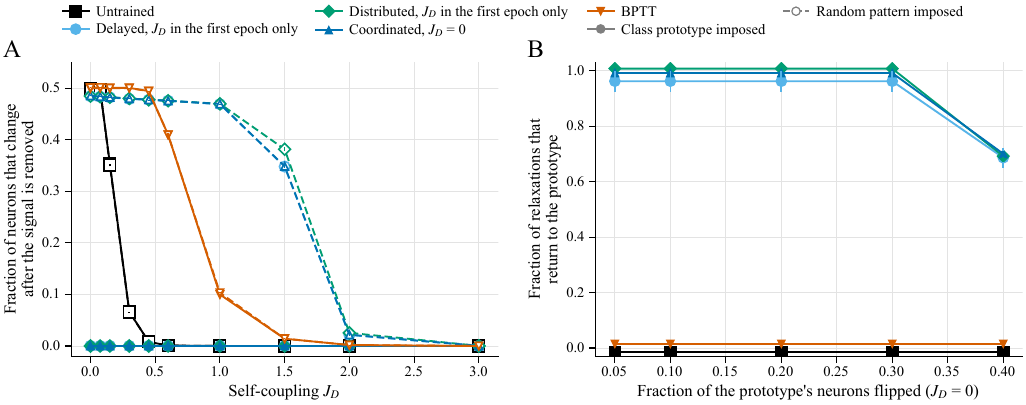}
\caption{After training by the local rule, the network holds the class prototypes without a self-coupling, but not random patterns.
CIFAR-10, $N = 256$, $R = 64$, $K = 62$, discrete states: untrained networks; networks trained by the local rule in the delayed and the distributed protocols with $J_D = 0.3$ in the first epoch only, and in the coordinated protocol without a self-coupling (section~\ref{sec:coordination} of the main text); and BPTT networks of the same size (Fig.~\ref{fig:local_bptt_performance} of the main text), relaxed with their step size $\tau = 0.25$.
(A) Fraction of neurons that change after the supervisory signal is removed, when it has imposed the class prototype (solid lines, filled markers) or a random $\pm 1$ pattern (dashed lines, open markers) at strength $\lambda_y = 20$, against the self-coupling $J_D$ of the relaxations.
Where no fixed point is reached within $256$ time units, the state at that time is used.
(B) At $J_D = 0$, fraction of the relaxations from the class prototype with a random fraction of its neurons reversed that return exactly to it; curves that coincide are offset vertically by up to $0.015$ (untrained and BPTT at $0$; distributed and coordinated at $1$ up to $0.3$).
$1{,}024$ test images.
Means and standard errors over $3$ training runs; error bars are smaller than the symbols where not visible.}
\label{fig:si_field_removal}
\end{figure}

We measured which states a network holds once the supervisory signal is removed, before and after training, with the networks of section~\ref{sec:coordination} of the main text and the BPTT networks of the benchmarks at the same size (Fig.~\ref{fig:si_field_removal}).
The supervisory channel imposed a state at strength $\lambda_y = 20$, either the class prototype of the image or a random $\pm 1$ pattern; the network relaxed to a fixed point, the signal was removed, and the network relaxed again.
Without a self-coupling, the untrained network holds neither state; with one, it holds the prototype and the random pattern alike (Fig.~\ref{fig:si_field_removal}A).
After training by the local rule, the network holds the class prototype without a self-coupling, and the prototype of another class as well, but not a random pattern, which it leaves for a state at or near a class prototype.
Holding a random pattern again needs a self-coupling, larger than in the untrained network because training makes the recurrent drive about ten times larger.
Starting from a class prototype with up to $30\%$ of its neurons reversed, the trained networks return to it on $96$ to $100\%$ of the test images (Fig.~\ref{fig:si_field_removal}B).
The BPTT networks hold either state only from $J_D \approx 1.5$.

\subsection*{Delayed learning with feedback from the output neurons}
We asked whether feedback from the output neurons could preserve the label until the local rule acts.
We set the self-coupling to zero and added one output neuron per class.
These neurons read the overlaps of the state with the class prototypes and compete through a soft winner-take-all mechanism.
The output potentials start at zero.
After each update of the network state, the output neurons integrate their inputs with step size $\tau_o$ according to
\[
\bm o^{t+1} = (1-\tau_o)\bm o^t + \frac{\tau_o}{\sqrt{N}}(W^{\mathrm{back}})^\top \bm s^{t+1}.
\]
The feedback has strength $\lambda$.
In place of the supervisory term in Eq.~\ref{eq:dynamics} of the main text, neuron $i$ receives
\[
\lambda (W^{\mathrm{back}}\bm r^t)_i,\qquad
\bm r^t = \begin{cases}
\bm 0 & t=0,\\
\bm y & \text{during supervision},\\
\operatorname{softmax}(4\bm o^t) & \text{otherwise}.
\end{cases}
\]
During supervision, the network thus receives the prototype of the correct class.
Once supervision ends, the output neurons feed back a weighted sum of the prototypes, giving the greatest weight to the prototype of the most active output neuron.

We used $10$ steps before supervision, $10$ supervised steps and $10$ free steps, all with $\tau = 0.5$.
The local rule acts at the end of the free relaxation and excludes the feedback from both margins.
At inference the same loop operates without supervision, with either $10$ steps of $\tau = 0.5$ or $5$ steps of $\tau = 1$.
We selected the hyperparameters of the output loop on a validation split (Table~\ref{tab:si_coordination_values}B), scoring each configuration by the lower of its two inference errors.
The output step size remained fixed across training and inference.

After training, we repeated the three phases on $2{,}000$ training images per network.
We read the class from the prototype with the largest scalar product with the state.
Just before supervision, this readout gives the correct class on $67$ to $71\%$ of the images, depending on the network.
At the end of supervision and at every step of the free relaxation, it gives the correct class on every image in all six networks.

With the same step size in training and inference, the output loop gives slightly lower mean test errors than a fixed self-coupling for both state types (Table~\ref{tab:si_output_loop}).
The two sets of networks differ in their training schedules and hyperparameters.

\begin{table}[htbp]
\centering
\caption{Test error of the trained readout in the delayed protocol.
We trained networks with $N = 256$, $R = 64$ and $K = 62$ on CIFAR-10 with the class prototype as the supervisory signal.
The fixed self-coupling was $0.3$ for discrete states and $2$ for continuous states (Fig.~\ref{fig:si_self_coupling}).
The last two rows give the errors of the same networks at two inference step sizes.
Means and standard errors over three training runs of $50$ epochs.}
\label{tab:si_output_loop}
\begin{tabular}{llcc}
\toprule
mechanism & inference & discrete states & continuous states \\
\midrule
fixed self-coupling & $10$ steps, $\tau = 1$ & $0.5574 \pm 0.0016$ & $0.5019 \pm 0.0004$ \\
output loop & $10$ steps, $\tau = 0.5$ & $0.5556 \pm 0.0017$ & $0.4902 \pm 0.0014$ \\
output loop & $5$ steps, $\tau = 1$ & $0.5464 \pm 0.0012$ & $0.4887 \pm 0.0027$ \\
\bottomrule
\end{tabular}
\end{table}

\section{Input gates and chains of modules}
\label{si:gates_chains}
\subsection*{Input-gated branches}
\label{si:gated_branches}

In the input-gate argument $u_{ir}$ of Eq.~\ref{eq:gated_drive} of the main text, the input-gate weights $U_{irk}$ are parameters of neuron $i$, and the indices $c_{irk}$ select the components of $W^{\mathrm{in}} \bm x$ that the gate reads.
The input gate multiplies the gate of branch $r$, so that the linear responses are $q_{ij} = \sum_{r:\, j \in B_{ir}} a_{ir}\, G(u_{ir})\, \psi'(g_{ir})\, J_{irj}$.
The local rule updates the input-gate weights by Eq.~\ref{eq:rule} of the main text, and $\mu_i$ and $\sigma_i^2 = \nu \lVert \bm q_i \rVert^2$ in Eq.~\ref{eq:margin_grad} depend on them through
\begin{equation}
\frac{\partial \mu_i}{\partial U_{irk}} = a_{ir}\, G'(u_{ir})\, \psi(g_{ir})\, (W^{\mathrm{in}} \bm x)_{c_{irk}},
\qquad
\frac{\partial q_{ij}}{\partial U_{irk}} = a_{ir}\, G'(u_{ir})\, \psi'(g_{ir})\, J_{irj}\, (W^{\mathrm{in}} \bm x)_{c_{irk}} .
\end{equation}

Table~\ref{tab:si_hyper_gated} lists the hyperparameters of the input-gated module of the main text (section~\ref{sec:modules}), selected on a single module with real-valued synapses as described in Materials and Methods and used for every chain, network size and number of bits.
The local rule keeps the coordinated protocol of the benchmarks, with a self-coupling $J_D$ in the training relaxation, in the margin and at inference.

\begin{table}[h]
\centering
\caption{Hyperparameters of the input-gated module (main text, section~\ref{sec:modules}), selected with $L = 1$, $N = 256$ and $R = 256$ on CIFAR-10. Rows as in Table~\ref{tab:si_hyper}; the base learning rate of the synapses also serves the input-gate weights.}
\label{tab:si_hyper_gated}
\begin{tabular}{llcccc}
\toprule
 & & \multicolumn{2}{c}{local rule} & \multicolumn{2}{c}{BPTT} \\
\cmidrule(lr){3-4} \cmidrule(lr){5-6}
 & & discrete & continuous & discrete & continuous \\
\midrule
$N$ & neurons & \multicolumn{4}{c}{$256$, $1024$} \\
$R$, $K$ & branches, synapses and input-gate weights per branch & \multicolumn{4}{c}{$256$, $62$} \\
$B$ & minibatch & \multicolumn{4}{c}{$16$} \\
\midrule
$\lambda_y$ & supervision strength & $20$ & $20$ & -- & -- \\
 & supervised steps (training), $\tau$ & $2$, $1$ & $2$, $1$ & -- & -- \\
 & inference steps, $\tau$ & \multicolumn{2}{c}{$2$, $1$ ($10$, $1$ in chains)} & $8$, $0.25$ & $8$, $0.25$ \\
$J_D$ & self-coupling & $0.036$ & $0.58$ & -- & -- \\
\midrule
$\kappa_{\mathrm{S}}$, $\kappa_{\mathrm{R}}$ & margin thresholds & $0.97$, $0.72$ & $0.99$, $0.36$ & -- & -- \\
$\nu$ & perturbation variance of the margin & $0.96$ & $0.96$ & -- & -- \\
$\beta$ & surrogate derivative of the sign & -- & -- & $2.1$ & -- \\
\midrule
 & base learning rate of the synapses & $1.8$ & $15$ & $141$ & $148$ \\
 & learning rate of the readout & \multicolumn{4}{c}{$0.03/\sqrt{N}$} \\
 & epochs & \multicolumn{4}{c}{$50$} \\
\bottomrule
\end{tabular}
\end{table}

Table~\ref{tab:si_gated} compares the input field with input gates whose weights are trained or frozen at their random initial values.
With frozen input gates, the network trains the same synapses as with the input field.
The input field is shown with the values of the benchmarks (Table~\ref{tab:si_hyper}), selected for it, and with those of the input-gated module (Table~\ref{tab:si_hyper_gated}).
With both methods, input gates give a lower test error than the input field, even with frozen weights; training the input-gate weights helps the local rule more than BPTT.

\begin{table}[h]
\centering
\caption{Input field and input gates on CIFAR-10, $N = 256$ and $R = 256$. Test error after $50$ epochs, read after $2$ inference steps (local rule) or at time $2$ (BPTT). The input field with the values of the benchmarks (Table~\ref{tab:si_hyper}) or of the input-gated module (Table~\ref{tab:si_hyper_gated}); the input gates with the values of the input-gated module. Means and standard errors over $3$ training runs.}
\label{tab:si_gated}
\begin{tabular}{llcccc}
\toprule
 & & \multicolumn{2}{c}{input field} & \multicolumn{2}{c}{input gates} \\
\cmidrule(lr){3-4} \cmidrule(lr){5-6}
method & states & benchmark values & module values & frozen & trained \\
\midrule
local rule & discrete & $0.5427 \pm 0.0016$ & $0.5423 \pm 0.0012$ & $0.5098 \pm 0.0018$ & $0.4728 \pm 0.0010$ \\
local rule & continuous & $0.4750 \pm 0.0025$ & $0.4823 \pm 0.0028$ & $0.4684 \pm 0.0018$ & $0.4520 \pm 0.0027$ \\
\midrule
BPTT & discrete & $0.5372 \pm 0.0008$ & $0.5225 \pm 0.0055$ & $0.4997 \pm 0.0050$ & $0.5019 \pm 0.0032$ \\
BPTT & continuous & $0.4696 \pm 0.0018$ & $0.4714 \pm 0.0028$ & $0.4641 \pm 0.0030$ & $0.4592 \pm 0.0018$ \\
\bottomrule
\end{tabular}
\end{table}

\subsection*{Chains of modules}
\label{si:chains}

From the second module $\ell$ of a chain on, the input-gate argument also sums the states $s^{(\ell-1)}_{d_{irk}}$ of $K$ neurons of the module below, with weights $V_{irk}$ that the local rule updates as it updates $U_{irk}$ (Eq.~\ref{eq:gated_drive} of the main text).
Both margins of a neuron are evaluated at a state of the whole chain: the stabilization margin at the final state $\bm s^T$ of every module, and the reachability margin at the input-driven state $\sigma(W^{\mathrm{in}} \bm x)$ of every module.
The recurrent drive of neuron $i$ thus also responds to the states of the module below, with linear responses $q^{\mathrm{b}}_{ij} = \partial h_i / \partial s^{(\ell-1)}_j$; these states are perturbed like those of the module, so that $\sigma_i^2 = \nu \big(\lVert \bm q_i \rVert^2 + \lVert \bm q^{\mathrm{b}}_i \rVert^2\big)$.

Table~\ref{tab:si_chains} gives the test error of the chains of Fig.~\ref{fig:extensions}A of the main text on CIFAR-10, for both methods, both state types and both network sizes, with the hyperparameters of Table~\ref{tab:si_hyper_gated}.
The local rule is read after the $10$ steps of the inference relaxation, BPTT at time $2$.

\begin{table}[h]
\centering
\caption{Chains of input-gated modules on CIFAR-10. Test error after $50$ epochs against the number of modules $L$, $R = 256$ and $K = 62$ per module. Means and standard errors over $3$ training runs.}
\label{tab:si_chains}
\begin{tabular}{lllcccc}
\toprule
$N$ & states & method & $L = 1$ & $L = 2$ & $L = 3$ & $L = 4$ \\
\midrule
$256$ & discrete & local rule & $0.4775 \pm 0.0006$ & $0.4588 \pm 0.0009$ & $0.4553 \pm 0.0002$ & $0.4529 \pm 0.0008$ \\
$256$ & discrete & BPTT & $0.5019 \pm 0.0032$ & $0.4746 \pm 0.0014$ & $0.4751 \pm 0.0021$ & $0.4792 \pm 0.0019$ \\
$256$ & continuous & local rule & $0.4582 \pm 0.0012$ & $0.4366 \pm 0.0003$ & $0.4282 \pm 0.0008$ & $0.4252 \pm 0.0020$ \\
$256$ & continuous & BPTT & $0.4592 \pm 0.0018$ & $0.4517 \pm 0.0010$ & $0.4526 \pm 0.0015$ & $0.4518 \pm 0.0023$ \\
\midrule
$1024$ & discrete & local rule & $0.4486 \pm 0.0023$ & $0.4407 \pm 0.0012$ & $0.4367 \pm 0.0016$ & $0.4343 \pm 0.0003$ \\
$1024$ & discrete & BPTT & $0.4598 \pm 0.0006$ & $0.4625 \pm 0.0008$ & $0.4604 \pm 0.0025$ & $0.4618 \pm 0.0019$ \\
$1024$ & continuous & local rule & $0.4329 \pm 0.0009$ & $0.4269 \pm 0.0016$ & $0.4204 \pm 0.0013$ & $0.4181 \pm 0.0009$ \\
$1024$ & continuous & BPTT & $0.4412 \pm 0.0006$ & $0.4401 \pm 0.0012$ & $0.4395 \pm 0.0012$ & $0.4406 \pm 0.0025$ \\
\bottomrule
\end{tabular}
\end{table}

\begin{figure}[h]
\centering
\includegraphics{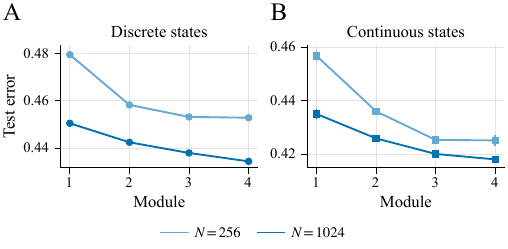}
\caption{Readouts along a chain of four modules, on CIFAR-10, with (A) discrete and (B) continuous states. Test error after $50$ epochs of training by the local rule, for a linear readout of the state of each module after $10$ steps of the inference relaxation; the readout of the fourth module is that of the network. Chains of input-gated modules as in Fig.~\ref{fig:extensions}A of the main text, at $N = 256$ and $1024$ ($R = 256$, $K = 62$ per module). Means and standard errors over $3$ training runs; error bars are smaller than the symbols where not visible.}
\label{fig:si_chain_modules}
\end{figure}

To locate the gain of a chain (main text, section~\ref{sec:modules}), we trained a linear readout on each module of the chain of four modules by the delta rule on the final state $\bm s^T$ of that module.
Each readout was evaluated after the $10$ steps of the inference relaxation.
The readouts of the first three modules take no part in training the network.
On CIFAR-10 their test error falls with depth, with both state types and at both network sizes (Fig.~\ref{fig:si_chain_modules}).

Each module receives its own projection of the image.
We asked whether the second also benefits from the dynamics of the first.
The two margins of the second module use the first module's initial state and its final state under supervision.
During ordinary inference, the input gates of the second module read the evolving state of the first.

In the two-module chains of Table~\ref{tab:si_chains} ($N = 256$), we supplied the initial state at every step.
This raises the test error of the second module by $3.22$ percentage points for discrete states and $2.51$ for continuous states (Table~\ref{tab:si_chain_states}A).
We also supplied the prototype with the largest scalar product with the first module's current state at each step from the second on.
This sequence of inferred prototypes recovers $93\%$ and $79\%$ of the gain from the evolving state, respectively.
Supplying the correct prototype using the test label lowers the error further.

We then trained new chains with and without randomizing the first module's state in both margins of the second.
We drew independent, equiprobable signs for each neuron, presentation and margin, leaving the supervised dynamics and inference unchanged.
For continuous states, this also raises the root mean square of the state in the reachability margin from about $0.61$ to $1$.
Randomization nearly eliminates the gain from the evolving state and removes the second module's advantage in mean test error (Table~\ref{tab:si_chain_states}B).

\begin{table}[htbp]
\centering
\caption{Test error on CIFAR-10 after $50$ epochs with the local rule (two modules, $N = 256$, $R = 256$, $K = 62$).
We trained and evaluated both readouts as in Fig.~\ref{fig:si_chain_modules}.
\textbf{(A)} Error of the second module.
We varied only the state supplied to its gates by the first module at steps $2$ to $10$.
\textbf{(B)} Separate training runs.
The gain is relative to repeating the initial state.
The advantage is the error of the first module minus that of the second in ordinary inference.
Means and standard errors over $3$ runs, with differences taken within runs.}
\label{tab:si_chain_states}
\begin{tabular}{llcc}
\toprule
\multicolumn{2}{l}{\textbf{(A)} State supplied to module $2$} & Discrete (\%) & Continuous (\%) \\
\midrule
\multicolumn{2}{l}{Initial state} & $49.10 \pm 0.14$ & $46.17 \pm 0.21$ \\
\multicolumn{2}{l}{Inferred prototype} & $46.09 \pm 0.08$ & $44.19 \pm 0.05$ \\
\multicolumn{2}{l}{Evolving state} & $45.88 \pm 0.09$ & $43.66 \pm 0.03$ \\
\multicolumn{2}{l}{Correct prototype} & $16.41 \pm 0.89$ & $6.04 \pm 0.82$ \\
\midrule
\textbf{(B)} Error reduction (points) & State during learning & Discrete & Continuous \\
\midrule
Gain from the evolving state & Original & $2.98 \pm 0.26$ & $2.51 \pm 0.09$ \\
Gain from the evolving state & Randomized & $0.05 \pm 0.06$ & $-0.01 \pm 0.04$ \\
Advantage of the second module & Original & $2.03 \pm 0.21$ & $1.91 \pm 0.15$ \\
Advantage of the second module & Randomized & $-0.06 \pm 0.14$ & $-0.40 \pm 0.31$ \\
\bottomrule
\end{tabular}
\end{table}

\section{Binary synapses}
\label{si:binary}

The hidden variables took the values $(k + 1/2)\,\vartheta$, for integers $k$ from $-2^{b-1}$ to $2^{b-1} - 1$, with spacing $\vartheta$.
Each started at the allowed value nearest to a Gaussian weight of variance $1/K$, so that the initial signs were those of the real-valued initialization.
Every branch synapse and every input-gate weight was binary.
The readout can be real-valued or binary; a binary readout gives a slightly higher test error with both methods (last paragraph of this section).
The readout was real-valued in Fig.~\ref{fig:extensions}B of the main text and in Tables~\ref{tab:si_binary} and~\ref{tab:si_binary_results}.
Both methods change each hidden variable by
\begin{equation}
\Delta w_{irj} = \operatorname{sech}^2\!\Big(\frac{w_{irj}}{\omega}\Big)\, \Delta J_{irj}
\end{equation}
before rounding, where $\Delta J_{irj}$ is the minibatch update of a real-valued synapse for the local rule (Eq.~\ref{eq:rule} of the main text), with the same learning rate, and the step of stochastic gradient descent on the cross-entropy for BPTT.
Rounding each change to a multiple of $\vartheta$ discards the changes smaller than $\vartheta/2$ (Materials and Methods).
The unbounded hidden variable (``Unb.'' in Fig.~\ref{fig:extensions}B of the main text) had no rounding and no range, and kept the factor $\operatorname{sech}^2(w_{irj}/\omega)$.

For each method and number of bits $b$, the spacing $\vartheta$ and the width $\omega$ were selected by Bayesian search on a validation split of CIFAR-10 at $N = 256$, with the other hyperparameters of the input-gated module (Table~\ref{tab:si_hyper_gated}); for the unbounded hidden variable, only $\omega$ was tuned.
For every method and number of bits, we then checked the learning rate, from $1/8$ to $8$ times that of the module, and adopted another rate only if it lowered the validation error by more than half a percentage point in two training runs, a margin comparable to the standard deviation of that error across training runs.
This changed only BPTT with an unbounded hidden variable, whose rate was doubled; every other setting kept the rate of the module.
The same values served at $N = 1024$ (Table~\ref{tab:si_binary}).
Table~\ref{tab:si_binary_results} lists the test errors of Fig.~\ref{fig:extensions}B of the main text, those of BPTT, and those at $N = 1024$.

A binary readout has weights $\pm 1/\sqrt{N}$, the signs of hidden variables of $b$ bits that start at the values nearest to the real-valued initialization and change as those of the synapses, with a spacing, a width and a learning rate of their own.
For $b = 4$ and $N = 256$, with the synapses' values of Table~\ref{tab:si_binary}, we selected these three by Bayesian search on the validation split, as for the synapses.
The binary readout then gives a test error of $0.5677 \pm 0.0034$ with the local rule and $0.5671 \pm 0.0062$ with BPTT, against $0.5637 \pm 0.0025$ and $0.5549 \pm 0.0022$ with the real-valued readout (Table~\ref{tab:si_binary_readout}).

\begin{table}[h]
\centering
\caption{Spacing $\vartheta$ and width $\omega$ of the hidden variables, selected for each method and number of bits $b$, in units of $1/\sqrt{K}$, the standard deviation of the initial synapses, and the learning rate relative to that of the module. The other hyperparameters are those of Table~\ref{tab:si_hyper_gated}, with discrete states.}
\label{tab:si_binary}
\begin{tabular}{llccccc}
\toprule
 & & $b = 3$ & $b = 4$ & $b = 6$ & $b = 8$ & unbounded \\
\midrule
local rule & $\vartheta$ & $0.0720$ & $0.0956$ & $0.0382$ & $0.0175$ & -- \\
 & $\omega$ & $0.22$ & $0.82$ & $1.00$ & $1.75$ & $1$ \\
 & learning rate & $\times 1$ & $\times 1$ & $\times 1$ & $\times 1$ & $\times 1$ \\
\midrule
BPTT & $\vartheta$ & $0.0584$ & $0.0422$ & $0.0260$ & $0.0072$ & -- \\
 & $\omega$ & $0.16$ & $0.26$ & $1.63$ & $8.05$ & $4$ \\
 & learning rate & $\times 1$ & $\times 1$ & $\times 1$ & $\times 1$ & $\times 2$ \\
\bottomrule
\end{tabular}
\end{table}

\begin{table}[h]
\centering
\caption{Binary synapses on CIFAR-10, a single input-gated module with discrete states ($L = 1$, $R = 256$, $K = 62$). Test error after $50$ epochs, read after $2$ inference steps (local rule) or at time $2$ (BPTT). Real-valued synapses: the same module; random features: a readout trained on the initial state. Means and standard errors over $3$ training runs.}
\label{tab:si_binary_results}
\begin{tabular}{lcccc}
\toprule
 & \multicolumn{2}{c}{$N = 256$} & \multicolumn{2}{c}{$N = 1024$} \\
\cmidrule(lr){2-3} \cmidrule(lr){4-5}
synapses & local rule & BPTT & local rule & BPTT \\
\midrule
binary, $b = 3$ & $0.5974 \pm 0.0053$ & $0.5984 \pm 0.0020$ & $0.5672 \pm 0.0024$ & $0.5684 \pm 0.0018$ \\
binary, $b = 4$ & $0.5637 \pm 0.0025$ & $0.5549 \pm 0.0022$ & $0.5336 \pm 0.0038$ & $0.5403 \pm 0.0046$ \\
binary, $b = 6$ & $0.5158 \pm 0.0007$ & $0.5271 \pm 0.0032$ & $0.4909 \pm 0.0040$ & $0.5167 \pm 0.0024$ \\
binary, $b = 8$ & $0.5075 \pm 0.0011$ & $0.5174 \pm 0.0042$ & $0.4823 \pm 0.0040$ & $0.4925 \pm 0.0024$ \\
binary, unbounded & $0.5043 \pm 0.0006$ & $0.5163 \pm 0.0022$ & $0.4786 \pm 0.0029$ & $0.4737 \pm 0.0022$ \\
\midrule
real-valued & $0.4728 \pm 0.0010$ & $0.5019 \pm 0.0032$ & $0.4465 \pm 0.0028$ & $0.4598 \pm 0.0006$ \\
random features & \multicolumn{2}{c}{$0.6380 \pm 0.0010$} & \multicolumn{2}{c}{$0.6150 \pm 0.0030$} \\
\bottomrule
\end{tabular}
\end{table}

\begin{table}[h]
\centering
\caption{Binary readout at $b = 4$ and $N = 256$: the spacing $\vartheta$ and width $\omega$ of its hidden variables, in units of $1/\sqrt{N}$, the standard deviation of the initial readout; its learning rate relative to that of the real-valued readout; and the test error after $50$ epochs with the binary and with the real-valued readout. The synapses are those of Table~\ref{tab:si_binary} at $b = 4$. Means and standard errors over $3$ training runs.}
\label{tab:si_binary_readout}
\begin{tabular}{lcc}
\toprule
 & local rule & BPTT \\
\midrule
$\vartheta$ & $0.115$ & $0.151$ \\
$\omega$ & $0.60$ & $0.60$ \\
learning rate & $\times 301$ & $\times 6.4$ \\
\midrule
test error, binary readout & $0.5677 \pm 0.0034$ & $0.5671 \pm 0.0062$ \\
test error, real-valued readout & $0.5637 \pm 0.0025$ & $0.5549 \pm 0.0022$ \\
\bottomrule
\end{tabular}
\end{table}

\section{Storage capacity of reachable fixed points}
\label{si:capacity}

This section gives the definitions, the derivations and the checks behind section~\ref{sec:capacity} of the main text, and the results that are not shown there. The notation is that of the main text: $\alpha=P/N$ is the number of input--label pairs per neuron, $\alpha_c$ its critical value, $\gamma$ the slope of the leaky rectifier for negative arguments, and $\delta$ the strength of the class-dependent correlations of the inputs. Sections~\ref{si:cap_volume}--\ref{si:cap_readout} treat independent inputs ($\delta=0$); Section~\ref{si:cap_delta} adds the correlations. Section~\ref{si:cap_breaking} tests the count of the cells against replica-symmetry breaking, Section~\ref{si:cap_size} counts the cells by their size (the main panel of Fig.~\ref{fig:capacity} of the main text), Section~\ref{si:cap_le} relates the largest cells to the dense regions of solutions, and Sections~\ref{si:cap_gd} and~\ref{si:cap_multi} describe the numerical searches. The calculation is approximate. It rests on a list of assumptions, each of which is stated where it is first used and then collected, with the arguments and the checks that support it, in Section~\ref{si:cap_approx}. Every threshold reported here is that of the homogeneous trajectory sector defined in Section~\ref{si:cap_IR}; unless stated otherwise, it is computed with replica symmetry over the cells.

\subsection{Model and constraints}
\label{si:cap_model}

\textbf{Network.} There are $N$ neurons with states $s_i=\pm1$. Neuron $i$ has $R$ branches; branch $r$ receives the set $B_{ir}$ of $K=(N-1)/R$ other neurons, and the sets of one neuron are disjoint, so that each neuron receives every other neuron exactly once. The recurrent drive is
\begin{equation}
h_i(\bm s)=\sum_{r=1}^{R}a_{ir}\,\psi\big(g_{ir}(\bm s)\big),\qquad g_{ir}(\bm s)=\sum_{j\in B_{ir}}J_{irj}\,s_j,\qquad
\sum_{j\in B_{ir}}J_{irj}^2=1,
\label{si:eq_drive}
\end{equation}
with fixed branch weights $a_{ir}=\pm R^{-1/2}$, half of each sign, so that $\sum_ra_{ir}=0$ (the balanced branch weights of the Methods). The branch activation is the leaky rectifier shifted and rescaled to zero mean and unit variance for a standard Gaussian argument,
\begin{equation}
\psi(g)=\frac{\max(g,\gamma g)-(1-\gamma)/\sqrt{2\pi}}{\sigma_\gamma},\qquad
\sigma_\gamma^2=\frac{1+\gamma^2}{2}-\frac{(1-\gamma)^2}{2\pi}.
\label{si:eq_psi}
\end{equation}
For $\gamma=1$ the branches are linear and the neuron is a perceptron with couplings $a_{ir}J_{irj}$; for $\gamma=0$ they are rectifiers. We write $a_{ir(i,j)}J_{ir(i,j)j}$ for the effective coupling from neuron $j$ to neuron $i$, with $r(i,j)$ the branch of neuron $i$ that receives from $j$, and impose two sets of linear conditions:
\begin{equation}
\sum_{j\in B_{ir}}J_{irj}=0\quad\text{for every branch},\qquad
\sum_{i\ne j}a_{ir(i,j)}J_{ir(i,j)j}=0\quad\text{for every neuron }j.
\label{si:eq_zerosum}
\end{equation}
The first, zero-sum synapses on every branch, matters only with a readout margin: without one the states carry no macroscopic magnetization and it changes nothing (Section~\ref{si:cap_readout}). The second, a zero population mean of the couplings, matters for $T\ge2$: without it a common field can send every input close to the uniform state of its label, and for $k_0<J_D$ the count of Section~\ref{si:cap_IR} has no finite threshold (Section~\ref{si:cap_labels}). For $T=1$ it is a restriction of the model, which can only lower the count (Section~\ref{si:cap_readout}); we keep it so that all $T$ refer to the same model. Since the first condition gives $\sum_ja_{ir(i,j)}J_{ir(i,j)j}=0$, the two together remove every component of the couplings along the uniform direction $(1,\dots,1)$, on either side. They are $NR+N$ linear conditions, with an entropy cost $o(N^2)$.

\textbf{Inputs.} The $P=\alpha N$ pairs $(\bm x,y)$ are drawn independently. The label is $y=\pm1$ with equal probability. Given the label, the input is
\begin{equation}
\bm x=\sign(\bm u),\qquad \bm u\sim\mathcal N\Big(0,\ I+\frac{\pi}{2}\,y\,\delta\,M\Big),
\label{si:eq_inputs}
\end{equation}
where $M$ is a symmetric $N\times N$ matrix with zero diagonal and independent Gaussian off-diagonal entries of variance $1/N$. It is drawn once and is the same for all the inputs. For large $N$ its eigenvalues fill the interval $[-2,2]$, so the covariance in Eq.~\ref{si:eq_inputs} is positive for both labels as long as $\delta\le1/\pi\approx0.318$. Since the diagonal of the covariance is one, every $x_j$ is $\pm1$ with equal probability in both classes. For two Gaussian variables of unit variance and correlation $c$, the signs have correlation $(2/\pi)\arcsin c$; here $c=\frac\pi2 y\delta M_{jk}$ is of order $N^{-1/2}$, so that
\begin{equation}
\SIE\big[x_j\,|\,y\big]=0,\qquad\SIE\big[x_jx_k\,|\,y\big]=y\,\delta\,M_{jk}\,\big[1+O(N^{-1})\big]\quad(j\ne k).
\label{si:eq_inputcorr}
\end{equation}
Three properties follow. For $\delta=0$ the bits are independent and unbiased, and the labels are independent of the inputs: these are the usual random patterns. For $\delta>0$ the two classes have opposite pair correlations, so that the correlations of the pooled inputs vanish, $\SIE[x_jx_k]=0$. And for every fixed vector $\bm c$ the sum $\sum_jc_jx_j$ has zero mean in both classes: the label is not in any linear function of the input, only in quadratic ones such as $\sum_{j\ne k}x_jM_{jk}x_k$, whose mean is $y\,\delta N$. Each pair correlation is small, of order $N^{-1/2}$, which is the largest size for which $N$ bits with a correlation matrix of this form exist; taken together the correlations are an effect of order one, since $I+y\delta M$ has eigenvalues between $1-2\delta$ and $1+2\delta$. Only Eq.~\ref{si:eq_inputcorr} enters the calculation. The construction of Eq.~\ref{si:eq_inputs} shows that such inputs exist for $\delta\le1/\pi$, and all the results are restricted to this range. Positivity of the correlation matrix alone would allow $\delta\le1/2$, but we have no construction of binary inputs with these correlations beyond $1/\pi$.

\textbf{Dynamics and constraints.} The input is the initial state, $\bm s^0=\bm x$, and it is also the input field, of amplitude $\lambda_x$. With the total drive
\begin{equation}
\mu_i(\bm s)=J_D\,s_i+h_i(\bm s)+\lambda_x\,x_i ,
\end{equation}
the network makes $T$ synchronous updates, $s_i^t=\sign\mu_i(\bm s^{t-1})$ for $t=1,\dots,T$. For every pair $(\bm x,y)$ we require
\begin{equation}
s_i^{T}\mu_i\big(\bm s^{T}\big)\ge k_0\quad\forall i,\qquad
y\,m(\bm s^{T})\ge k_{\mathrm{out}},\qquad m(\bm s)=\frac1N\sum_{i=1}^{N}s_i:
\label{si:eq_constraints}
\end{equation}
the state reached after $T$ updates is a fixed point with margin $k_0$, and the majority vote returns the label with margin $k_{\mathrm{out}}$. Three remarks:
\begin{itemize}
\item We take $\sign(0)=+1$. With this convention, for $k_0\ge0$ one more update leaves a fixed point unchanged, so a solution for $T$ updates is also one for $T+1$, and the threshold does not decrease with $T$. (Section~\ref{si:cap_negk}).
\item We fix the readout to the majority vote. A learned linear readout would add only $N$ parameters, but parameter counting alone does not show that the leading-order count is unchanged, and we do not consider it.
\item A readout margin of order $N^{-1/2}$ in units of $m(\bm s^T)$ costs nothing at order $N^2$, whereas a margin of order one lowers the count at that order (Section~\ref{si:cap_readout}). We therefore take $k_{\mathrm{out}}$ of order one.
\end{itemize}

\textbf{The frame of the input bit.} Multiply the conditions on neuron $i$ by its input bit $x_i$, and write
\begin{equation}
\hat s_t=x_i\,s_i^t\ (\hat s_0=1),\qquad F_t=x_i\,h_i(\bm s^t),\qquad t=0,\dots,T .
\end{equation}
$\hat s_t=+1$ means that the neuron agrees with its input bit after $t$ updates, $\hat s_t=-1$ that it disagrees. The conditions on neuron $i$ and input $\bm x$ become
\begin{equation}
\hat s_t\big(F_{t-1}+J_D\,\hat s_{t-1}+\lambda_x\big)\ge0\quad(t=1,\dots,T),\qquad
\hat s_T\big(F_T+\lambda_x\big)+J_D\ge k_0 .
\label{si:eq_types}
\end{equation}
The sequence $\hat{\bm s}=(\hat s_1,\dots,\hat s_T)$ is the \emph{type} of the neuron on that input. There are $2^T$ types, and each type requires the $T+1$ drives $\bm F=(F_0,\dots,F_T)$ to lie in one orthant (a region bounded by one threshold per drive). For $T=2$, with $a_1=-(\lambda_x+J_D)$, $c_1=a_1+2J_D$, $a_2=a_1+k_0$ and $b_2=a_1+2J_D-k_0$:
\begin{center}
\begin{tabular}{llll}
type $\hat{\bm s}$ & $F_0$ & $F_1$ & $F_2$\\
\hline
$(+,+)$ keeps its input bit & $\ge a_1$ & $\ge a_1$ & $\ge a_2$\\
$(+,-)$ changes at the second update & $\ge a_1$ & $<a_1$ & $\le b_2$\\
$(-,+)$ changes and returns & $<a_1$ & $\ge c_1$ & $\ge a_2$\\
$(-,-)$ changes at the first update & $<a_1$ & $<c_1$ & $\le b_2$
\end{tabular}
\end{center}
The self-coupling acts twice: it raises the threshold for leaving the current state, and it gives a neuron that has changed a margin $2J_D$ against returning. For $\gamma<1$ the map $\bm s\mapsto h_i(\bm s)$ is not odd, but exchanging the branches with positive and negative weights maps $h_i\to-h_i$ and leaves the joint law of the drives unchanged, so the input bit can be removed in this way for every $\gamma$.

\textbf{Large $R$.} We take $R\to\infty$ after $N\to\infty$. Consider two synaptic vectors of neuron $i$ with overlap $Q$ on each branch and two states with overlap $\rho=N^{-1}\bm s\cdot\bm s'$. Over independent random inputs ($\delta=0$), the drives are jointly Gaussian with
\begin{equation}
\SIE\big[h_i(\bm s)\,h_i'(\bm s')\big]=\Gamma_\gamma(Q\rho),\qquad
\Gamma_\gamma(Q)=\frac{1}{\sigma_\gamma^{2}}\Big[\Big(\frac{1+\gamma}{2}\Big)^{2}Q+\frac{(1-\gamma)^2}{2\pi}\Big(\sqrt{1-Q^2}+Q\arcsin Q-1\Big)\Big],
\label{si:eq_kernel}
\end{equation}
the covariance of $\psi(g)$ and $\psi(g')$ for standard Gaussians with correlation $Q$. It satisfies $\Gamma_\gamma(0)=0$, $\Gamma_\gamma(1)=1$ and $\Gamma_1(Q)=Q$, and its derivative is $\Gamma_\gamma'(Q)=\sigma_\gamma^{-2}[(1+\gamma)^2/4+(1-\gamma)^2\arcsin(Q)/2\pi]$; for example $\Gamma_0'(1)=\pi/(\pi-1)$. The reduction to $Q\rho$ assumes that, on every branch, the overlap of two states weighted by the synapses equals their ordinary overlap, as for delocalized synapses and the homogeneous states of Section~\ref{si:cap_IR}; together with the Gaussian law of the drives, this is the closure used throughout. For $\gamma=1$ no large-$R$ assumption is needed. For $\gamma=0$ an exact evaluation at $R=64$, with the branch fields kept explicitly, agrees with the Gaussian theory within 0--3\% for $T=1,2$ (plain replica symmetry, Section~\ref{si:cap_rs}). For $\delta>0$ the covariance is unchanged at large $R$ and the drives acquire a mean (Section~\ref{si:cap_delta}).

\subsection{The multistep Gardner volume and its cells}
\label{si:cap_volume}

The capacity is set by the volume of the synapses that satisfy all the constraints~\cite{gardner1988}. Let $\mathcal T$ denote a trajectory of the whole network, the states $\bm s^1,\dots,\bm s^T$ for every input. Then
\begin{equation}
V=\sum_{\mathcal T}V(\mathcal T),\qquad
V(\mathcal T)=\int\SIdd J\prod_{(\bm x,y)}\Theta\big(y\,m(\bm s^T)-k_{\mathrm{out}}\big)\prod_{i=1}^{N}\Big[\prod_{t=1}^{T}\Theta\big(s_i^t\mu_i(\bm s^{t-1})\big)\Big]\Theta\big(s_i^T\mu_i(\bm s^T)-k_0\big),
\label{si:eq_volume}
\end{equation}
where $\SIdd J$ is the uniform measure on the spheres $\sum_{j\in B_{ir}}J_{irj}^2=1$, restricted by the conditions of Eq.~\ref{si:eq_zerosum}, and $\Theta$ is the Heaviside function. The factors $t=1,\dots,T$ require $\mathcal T$ to be the trajectory that the synapses actually produce. Since the dynamics is deterministic, each $J$ produces one trajectory, and the cells $V(\mathcal T)$ are disjoint.

\textbf{Factorization.} Once $\mathcal T$ is fixed, every state is fixed, and the conditions on neuron $i$ involve only its own synapses. The exception is the zero population mean of Eq.~\ref{si:eq_zerosum}, which links the neurons through $N$ linear conditions; it is imposed with multipliers, which vanish without a readout margin (Section~\ref{si:cap_readout}). Leaving it aside,
\begin{equation}
V(\mathcal T)=\prod_{(\bm x,y)}\Theta\big(y\,m(\bm s^T)-k_{\mathrm{out}}\big)\ \prod_{i=1}^{N}V_i(\mathcal T),
\end{equation}
where $V_i(\mathcal T)$ is the Gardner volume of a single neuron with $T+1$ input vectors for each input, $\bm s^0,\dots,\bm s^T$, and one prescribed type, hence one orthant, for each input. The trajectory therefore plays the role of the internal representations of a multilayer network~\cite{monasson1995}, with one difference: here the trajectory labels the cell of neuron $i$ and, at the same time, provides the inputs of all the other neurons.

\textbf{Choice of partition.} Any partition of the solutions into labeled cells decides whether solutions exist, and a coarser partition has a smaller first moment of the number of cells. A finer partition can multiply the cells without creating new solutions, so it does not by itself improve a lower bound. The trajectory is the coarsest labeling for which $V$ factorizes over the neurons, because all the states $\bm s^1,\dots,\bm s^T$ enter as inputs. Labeling by $\bm s^T$ alone would require nested counts, and is not used.

\subsection{Entropy of internal representations}
\label{si:cap_IR}

\textbf{Counting the cells.} Following Monasson and Zecchina~\cite{monasson1995}, the cells are counted with
\begin{equation}
Z(n)=\sum_{\mathcal T}V(\mathcal T)^{n},\qquad \phi(n)=\lim_{N\to\infty}\frac{1}{N^2}\,\SIE[\log Z(n)].
\label{si:eq_Zn}
\end{equation}
At $n=1$, $Z(1)=V$ is the Gardner volume. As $n\to0$ every non-empty cell counts once, $Z(0^+)=\mathcal N_{\mathrm{IR}}$ is the number of realizable trajectories, and $\Sigma_{\mathrm{IR}}=\phi(0^+)$ is the entropy of the internal representations. Solutions exist as long as $\mathcal N_{\mathrm{IR}}\ge1$. We take as threshold the load at which the realizable trajectories stop being exponentially many in $N^2$,
\begin{equation}
\Sigma_{\mathrm{IR}}(\alpha_c)=0 ;
\end{equation}
beyond it, subexponentially many cells may survive. The volume of the cells plays no role in this criterion: the typical cells shrink as $n\to0$, but they are not empty. The cells of a given size are counted at finite $n$ in Section~\ref{si:cap_size}.

\textbf{Replica symmetry over cells.} The average of $\log Z(n)$ is computed with $m\to0$ copies of $Z(n)$, each of which contains $n$ copies of the synapses inside one cell. We assume that two synaptic vectors of a neuron overlap by $Q_1$ when they belong to the same cell and by $Q_0$ when they belong to different cells (replica symmetry over cells), and take $n\to0$ with $1-Q_1=n\chi$, so that the size of a cell vanishes at the rate needed to count it once. This choice selects the branch of shrinking cells; it does not follow from $\lim_{n\to0}V^n=1$ alone. The states enter through their overlaps on the same input: inside a cell, $\rho_{tt'}=N^{-1}\bm s^t\cdot\bm s^{t'}$, which is fixed by the fractions $p_{\hat{\bm s}}$ of the types, $\rho_{tt'}=\sum_{\hat{\bm s}}p_{\hat{\bm s}}\hat s_t\hat s_{t'}$ (with $\hat s_0=1$); between two cells, $\rho^0_{tt'}$, the overlap of $\bm s^t$ in one cell with $\bm s^{t'}$ in the other. Since $\bm s^0=\bm x$ is common to all cells, the overlap matrix between cells has entries $T^0_{00}=1$, $T^0_{0t}=\rho_{0t}$ and $T^0_{tt'}=\rho^0_{tt'}$ for $t,t'\ge1$. We assume that these order parameters are the same for all neurons and inputs (a homogeneous sector), that the states carry no macroscopic magnetization, and that the states of different inputs overlap by $O(N^{-1/2})$; this structure is assumed, not derived. The result is
\begin{equation}
\Sigma_{\mathrm{IR}}(\alpha)=\min_{Q_0,\chi}\ \SIextr_{\rho,\lambda,\rho^0,\hat U}\Big\{G_S(Q_0,\chi)+\alpha\Big[\Psi-\lambda\cdot\rho-\frac12\sum_{t,t'\ge1}\hat U_{tt'}\big(\SIind_{\{t=t'\}}-\rho^0_{tt'}\big)\Big]\Big\},
\label{si:eq_SigmaIR}
\end{equation}
\begin{equation}
G_S(Q_0,\chi)=\frac12\log\Big(1+\frac{1-Q_0}{\chi}\Big)+\frac{Q_0}{2\,(1-Q_0+\chi)} ,
\label{si:eq_GS}
\end{equation}
\begin{equation}
\begin{gathered}
\Psi=\SIE_{\bm F^0,\bm h}\Big[\log\sum_{\hat{\bm s}}e^{\omega_{\hat{\bm s}}(\bm h)}\,I_{\hat{\bm s}}(\bm F^0)\Big],\qquad
\omega_{\hat{\bm s}}(\bm h)=\lambda\cdot\varphi(\hat{\bm s})+\bm h\cdot\hat{\bm s}-\frac12\sum_{t\ne t'}\hat U_{tt'}\hat s_t\hat s_{t'},\\
I_{\hat{\bm s}}(\bm F^0)=\SIE_{\bm\eta}\big[e^{-\Delta_{\hat{\bm s}}(\bm F^0+\bm\eta)/2\chi}\big].
\end{gathered}
\label{si:eq_Psi}
\end{equation}
Here $\varphi(\hat{\bm s})$ collects the products $\hat s_t\hat s_{t'}$ ($t<t'$) and $\lambda$ the corresponding multipliers, which fix the overlaps $\rho$ inside a cell. The drives of a neuron are split into a part $\bm F^0\sim\mathcal N(0,C^0)$, $C^0_{tt'}=\Gamma_\gamma(Q_0T^0_{tt'})$, shared by different cells, and a part $\bm\eta\sim\mathcal N(0,C-C^0)$, $C_{tt'}=\Gamma_\gamma(\rho_{tt'})$, proper to each cell. The overlaps $\rho^0$ between cells enter through their conjugates $\hat U$, by way of the Gaussian field $\bm h\sim\mathcal N(0,\hat U)$. Finally, $\Delta_{\hat{\bm s}}(\bm F)$ is the squared distance from $\bm F$ to the orthant of type $\hat{\bm s}$,
\begin{equation}
\Delta_{\hat{\bm s}}(\bm F)=\min_{\bm F'\in O_{\hat{\bm s}}}\big(\bm F'-\bm F\big)^{\!\top}\mathcal M^{-1}\big(\bm F'-\bm F\big),\qquad \mathcal M_{tt'}=\rho_{tt'}\,\Gamma_\gamma'(\rho_{tt'}),
\label{si:eq_dist}
\end{equation}
measured with the covariance $\mathcal M$ of the changes of the drives under a small random change of the synapses. The factor $e^{-\Delta/2\chi}$ in $I_{\hat{\bm s}}$ is the limit, as $n\to0$, of the $n$-th power of the probability that a point of the cell satisfies the constraints.

\textbf{Saddle point.} Let $\langle\cdot\rangle_*$ be the average over the type $\hat{\bm s}$ and the private part $\bm\eta$ of the drives with the weight
\begin{equation}
\SIdd\pi_*(\hat{\bm s},\bm\eta\,|\,\bm F^0,\bm h)=\frac{e^{\omega_{\hat{\bm s}}(\bm h)-\Delta_{\hat{\bm s}}(\bm F^0+\bm\eta)/2\chi}}{\mathcal Z(\bm F^0,\bm h)}\,\SIdd\mathcal N_{C-C^0}(\bm\eta),
\end{equation}
where $\mathcal Z$ is the sum inside the logarithm of Eq.~\ref{si:eq_Psi}, and let $\SIE$ include the average over $\bm F^0$ and $\bm h$. With $J=\SIE[\nabla\log\mathcal Z\,\nabla\log\mathcal Z^{\!\top}]$, $\nabla$ the gradient with respect to $\bm F^0$, Gaussian integration by parts gives $\partial\Psi/\partial C^0=-\frac12J$ at fixed $C$, $\mathcal M$ and $\chi$. The stationarity conditions are
\begin{gather}
\frac{Q_0}{(1-Q_0+\chi)^2}=\alpha\big[T^0\circ\Gamma_\gamma'(Q_0T^0)\big]:J,\qquad
\alpha\,\SIE[\langle\Delta\rangle_*]=\frac{\chi(1-Q_0)}{1-Q_0+\chi}+\frac{\chi^2Q_0}{(1-Q_0+\chi)^2},\label{si:eq_saddle_Q}\\
\rho_{ab}=\SIE[\langle\hat s_a\hat s_b\rangle_*]\ \ (0\le a<b\le T),\qquad
\rho^0_{ab}=\SIE\big[\langle\hat s_a\rangle_*\langle\hat s_b\rangle_*\big],\qquad
\hat U_{ab}=Q_0\,\Gamma_\gamma'\big(Q_0\rho^0_{ab}\big)J_{ab}\ \ (a,b\ge1),\\
\lambda_{ab}=\Gamma_\gamma'(\rho_{ab})\,\mathcal B_{ab}+\frac{\Gamma_\gamma'(\rho_{ab})+\rho_{ab}\Gamma_\gamma''(\rho_{ab})}{\chi}\,\mathcal V_{ab}-\SIind_{\{a=0\}}\,Q_0\Gamma_\gamma'(Q_0\rho_{0b})J_{0b}\ \ (a<b),\label{si:eq_saddle_lambda}
\end{gather}
with $A\!:\!B=\operatorname{tr}(A^{\!\top}B)$, $\circ$ the entrywise product, $\mathcal B=\SIE[\nabla^2\mathcal Z/\mathcal Z]$, $\mathcal V=\SIE[\langle\bm v\bm v^{\!\top}\rangle_*]$, $\bm v=\mathcal M^{-1}(\bm u_*-\bm F)$, $\bm F=\bm F^0+\bm\eta$, and $\bm u_*$ the projection of $\bm F$ on the selected orthant. The first two equations fix $Q_0$ and $\chi$. Two different cells share $\bm F^0$ and $\bm h$ but choose their types independently, which gives $\rho^0$. The equation for $\lambda$ differentiates both the covariance $C$ and the metric $\mathcal M$; its last term arises because $T^0_{0b}=\rho_{0b}$. At a boundary optimum the corresponding one-sided conditions apply; $C^0$, $C-C^0$ and $\hat U$ must be positive semi-definite, and the overlaps must be realizable by distributions of trajectories. If $\mathcal M$ were singular, the projection in Eq.~\ref{si:eq_dist} would have to be restricted to $\bm F'-\bm F\in\mathrm{Range}(\mathcal M)$; it is nonsingular at all our solutions. At $Q_0=0$ the functional reduces to the annealed level of Section~\ref{si:cap_ann}, and
\begin{equation}
\frac{\SIdd\Sigma_{\mathrm{IR}}}{\SIdd Q_0}\Big|_{Q_0=0}=-\frac\alpha2\,\Gamma_\gamma'(0)\,\big(\bm u^{\!\top}\bm g_0\big)^2\le0,\qquad \bm u=\big(1,\langle\hat s_1\rangle,\dots,\langle\hat s_T\rangle\big),
\end{equation}
with $\bm g_0=\nabla\log\mathcal Z$ at the annealed saddle point. Strict negativity needs $\bm u^{\!\top}\bm g_0\ne0$; numerically $Q_0>0$ at every computed point.

\textbf{Numerics and checks.} The averages over $\bm F^0$ and $\bm h$ use Gauss--Hermite quadrature (8 and 5 nodes per dimension). The integrals $I_{\hat{\bm s}}$ are computed exactly: each orthant is split into cones according to which of its constraints are active at the nearest point, and each cone contributes a Gaussian-weighted orthant probability in up to four dimensions. An inner fixed point for $(\rho,\lambda,\rho^0,\hat U)$ alternates with an outer minimization over $(Q_0,\log\chi)$, whose gradient follows from the stationarity of the other variables; $\lambda$ is obtained as $\partial\Psi/\partial\rho$ by central finite differences with $C$, $C^0$ and $\mathcal M$ recomputed, which is equivalent to Eq.~\ref{si:eq_saddle_lambda}; $\Sigma_{\mathrm{IR}}=0$ is solved by Newton's method in $\alpha$, using $\partial\Sigma_{\mathrm{IR}}/\partial\alpha=(\Sigma_{\mathrm{IR}}-G_S)/\alpha$ at the saddle point. Checks: for $T=1$ the code reproduces an independent implementation to all printed digits; at $Q_0=0$ it vanishes at the zero of the first moment; the identity for $\partial\Psi/\partial Q_0$ agrees with finite differences; more quadrature nodes change $\Psi$ by less than $10^{-6}$.

\textbf{Results.} On the 24 parameter points of Table~\ref{si:tab_grid}, $\alpha_{\mathrm{IR}}$ lies 0--6.4\% below the annealed level for $T=1$, 0--5.3\% for $T=2$ and 0--4.8\% for $T=3$. The difference shrinks as $k_0$ grows ($Q_0\to0$) and grows with $\lambda_x$, which makes the cells of different trajectories strongly correlated.

\begin{table}[ht]
\centering
\caption{Estimates of the capacity per neuron on a grid of parameters (large $R$, $k_{\mathrm{out}}=0$): point of instability of plain RS (AT), IR entropy (IR), annealed level (ann) and plain RS (RS). On this grid the instability was not computed for $T=3$; Table~\ref{si:tab_at} gives it at the parameters of the main text. For $\gamma=0$ the AT values include the curvature term.}
\label{si:tab_grid}
\footnotesize
\begin{tabular}{rrrr|rrrr|rrrr|rrr}
 & & & & \multicolumn{4}{c|}{$T=1$} & \multicolumn{4}{c|}{$T=2$} & \multicolumn{3}{c}{$T=3$}\\
$\gamma$ & $\lambda_x$ & $J_D$ & $k_0$ & AT & IR & ann & RS & AT & IR & ann & RS & IR & ann & RS\\
\hline
1 & 0 & 0 & 0 & 2.56 & 5.65 & 5.87 & 7.74 & 2.97 & 8.18 & 8.30 & 14.6 & 10.2 & 10.3 & 20.4 \\
1 & 0 & 0 & 0.5 & 1.23 & 2.73 & 2.78 & 3.67 & 1.47 & 3.98 & 4.01 & 6.75 & 5.04 & 5.05 & 9.34 \\
1 & 0 & 0 & 1 & 0.513 & 1.38 & 1.39 & 1.80 & 0.556 & 1.95 & 1.95 & 2.72 & 2.41 & 2.41 & 3.23 \\
1 & 0 & 0 & 2 & 0.0981 & 0.424 & 0.425 & 0.473 & 0.0833 & 0.569 & 0.569 & 0.537 & 0.688 & 0.688 & 0.552 \\
1 & 0 & 0.5 & 0 & 7.61 & 18.3 & 18.9 & 29.1 & 12.9 & 33.5 & 33.9 & 81.2 & 49.9 & 50.0 & 159 \\
1 & 0 & 0.5 & 0.5 & 3.18 & 6.95 & 7.08 & 9.72 & 5.01 & 11.3 & 11.4 & 22.6 & 15.3 & 15.3 & 37.8 \\
1 & 0 & 0.5 & 1 & 1.33 & 2.97 & 2.99 & 3.90 & 1.80 & 4.39 & 4.39 & 7.73 & 5.47 & 5.47 & 11.1 \\
1 & 0 & 1 & 0 & 26.6 & 59.2 & 60.3 & 130 & 63.7 & 134 & 135 & 540 & 242 & 243 & 1540 \\
1 & 0 & 1 & 1 & 2.73 & 6.17 & 6.22 & 8.25 & 4.08 & 8.81 & 8.81 & 15.7 & 10.8 & 10.8 & 22.6 \\
1 & 0.5 & 0 & 0.5 & 2.56 & 4.71 & 4.90 & 8.06 & 3.10 & 6.54 & 6.70 & 13.8 & 7.98 & 8.11 & 17.7 \\
1 & 0.5 & 0.5 & 0.5 & 7.62 & 14.2 & 14.6 & 27.3 & 12.1 & 21.7 & 22.0 & 61.1 & 27.7 & 27.9 & 97.8 \\
1 & 1 & 0 & 0 & 19.4 & 30.2 & 32.2 & 89.4 & 25.4 & 44.6 & 47.1 & 184 & 56.4 & 59.2 & 262 \\
0 & 0 & 0 & 0 & 2.82 & 5.77 & 5.87 & 10.2 & 3.03 & 7.63 & 7.67 & 17.6 & 8.99 & 9.00 & 22.8 \\
0 & 0 & 0 & 0.5 & 1.39 & 2.88 & 2.92 & 5.01 & 1.56 & 3.91 & 3.92 & 8.54 & 4.75 & 4.75 & 11.2 \\
0 & 0 & 0 & 1 & 0.617 & 1.52 & 1.53 & 2.51 & 0.669 & 2.04 & 2.04 & 3.69 & 2.45 & 2.45 & 4.35 \\
0 & 0 & 0 & 2 & 0.135 & 0.514 & 0.515 & 0.677 & 0.124 & 0.655 & 0.655 & 0.773 & 0.771 & 0.771 & 0.800 \\
0 & 0 & 0.5 & 0 & 7.87 & 17.4 & 17.7 & 35.0 & 12.2 & 28.5 & 28.7 & 86.4 & 39.2 & 39.3 & 152 \\
0 & 0 & 0.5 & 0.5 & 3.47 & 6.99 & 7.07 & 12.4 & 5.10 & 10.7 & 10.7 & 27.2 & 13.9 & 13.9 & 43.8 \\
0 & 0 & 0.5 & 1 & 1.52 & 3.15 & 3.17 & 5.25 & 2.00 & 4.44 & 4.45 & 10.2 & 5.46 & 5.46 & 14.5 \\
0 & 0 & 1 & 0 & 26.0 & 54.8 & 55.4 & 145 & 53.6 & 109 & 109 & 488 & 179 & 179 & 1166 \\
0 & 0 & 1 & 1 & 3.10 & 6.47 & 6.51 & 10.8 & 4.58 & 9.01 & 9.01 & 20.2 & 11.0 & 11.0 & 29.4 \\
0 & 0.5 & 0 & 0.5 & 2.82 & 4.93 & 5.09 & 10.3 & 3.24 & 6.47 & 6.62 & 16.4 & 7.69 & 7.83 & 20.4 \\
0 & 0.5 & 0.5 & 0.5 & 8.07 & 14.1 & 14.4 & 33.4 & 12.0 & 20.6 & 20.9 & 69.9 & 25.9 & 26.0 & 108 \\
0 & 1 & 0 & 0 & 18.7 & 28.7 & 30.2 & 100 & 21.9 & 38.5 & 40.4 & 177 & 46.0 & 48.1 & 228 \\
\end{tabular}
\end{table}

\textbf{What the threshold is.} The zero of Eq.~\ref{si:eq_SigmaIR} is the threshold of the homogeneous, unmagnetized trajectory sector, within replica symmetry over cells and the Gaussian closure in which each neuron sees the states of the others through their overlaps; the main text calls it $\alpha_c$ (it could be written $\alpha_{\mathrm{hom}}$). It is not an existence threshold: the label attractors of Section~\ref{si:cap_labels} lie outside this sector and survive for $T\ge2$. The same holds for the annealed level, for plain RS and for the calculations with broken replica symmetry below.

\subsection{Annealed level}
\label{si:cap_ann}

The level $Q_0=0$ of the same calculation is its annealed level~\cite{mitchison1989}:
\begin{equation}
\Sigma_{\mathrm{ann}}(\alpha)=\max_{\bm p}\,\min_{\chi}\Big\{\frac12\log\Big(1+\frac1\chi\Big)+\alpha\Big[H(\bm p)+\sum_{\hat{\bm s}}p_{\hat{\bm s}}\log\SIE_{\bm F}\big[e^{-\Delta_{\hat{\bm s}}(\bm F)/2\chi}\big]\Big]\Big\},
\label{si:eq_ann}
\end{equation}
with $\bm F\sim\mathcal N(0,C)$ and $H(\bm p)=-\sum_{\hat{\bm s}}p_{\hat{\bm s}}\log p_{\hat{\bm s}}$ the entropy of the type fractions. $H(\bm p)$ counts the trajectories with given type fractions, and the bracket is the rate at which one neuron realizes its row of types. This is the annealed level of the closure, not the exact first moment of the recurrent problem: the neurons share the random inputs, and the factorization of $V(\mathcal T)$ at fixed inputs does not survive the average over them, $\SIE\big[\prod_i\SIind_{\{V_i(\mathcal T)>0\}}\big]\ne\prod_i\SIE\big[\SIind_{\{V_i(\mathcal T)>0\}}\big]$. Within the closure, $\SIE[\log\mathcal N_{\mathrm{IR}}]\le\log\SIE[\mathcal N_{\mathrm{IR}}]$ gives $\alpha_{\mathrm{IR}}\le\alpha_{\mathrm{ann}}$; neither threshold is a rigorous bound on the existence of solutions. The rate of a single neuron is evaluated with Gardner's formula. For linear branches and non-negative thresholds ($\gamma=1$, $\lambda_x=J_D=0$, $k_0\ge0$) the constraints at fixed trajectory are half-spaces, but their intersection with the product of the branch spheres is not a convex Euclidean set, and the inputs of different neurons are correlated, so the formula is not certified there either; for $\gamma<1$ or $\lambda_x+J_D>0$ it is a replica-symmetric estimate. For a single perceptron with independent random inputs it reproduces Cover's count of dichotomies~\cite{cover1965}. At $\lambda_x=J_D=k_0=0$ and $\gamma=1$ the average in Eq.~\ref{si:eq_ann} has a closed form: with $s=\sqrt{\chi/(1+\chi)}$, $\SIE_{\bm F}[e^{-\Delta/2\chi}]=\sum_kv_k\,s^{T+1-k}$, where $v_k$ is the Gaussian probability that the nearest point of the orthant lies on one of its $k$-dimensional faces. This is a local identity for Gaussian cones, not a proof of the global count. In general each orthant is again split into cones, and the result agrees with Monte Carlo sampling within its statistical error. At the origin we checked that the maximum over $\bm p$ and the minimum over $\chi$ can be exchanged.

\subsection{Plain replica symmetry of the volume}
\label{si:cap_rs}

\textbf{Calculation.} The usual replica treatment of $V$ takes a single overlap $Q$ between replicas of the synapses of a neuron. Since the sum over trajectories now sits inside the volume of each neuron, it needs a closure: each neuron sees the states of the others as fixed inputs, characterized by their overlaps, and the correlations between $a_{ir(i,j)}J_{ir(i,j)j}$ and $a_{jr(j,i)}J_{jr(j,i)i}$ and the loops of the network are neglected. The type fractions are fixed by multipliers $\lambda_{\hat{\bm s}}$, and
\begin{equation}
\phi_{\mathrm{RS}}=\SIextr_Q\,\min_{\bm\lambda}\Big\{\frac12\log(1-Q)+\frac{Q}{2(1-Q)}+\alpha\Big[\Big\langle\log\sum_{\hat{\bm s}}e^{\lambda_{\hat{\bm s}}}P_{\hat{\bm s}}(\bm F)\Big\rangle_{\bm F}-\bm\lambda\cdot\bm p\Big]\Big\},
\end{equation}
with $\bm F\sim\mathcal N(0,\Gamma_\gamma(QT))$, $T_{tt'}=\rho_{tt'}$, and $P_{\hat{\bm s}}(\bm F)$ the probability that $\bm F$ plus an independent Gaussian of covariance $\Gamma_\gamma(T)-\Gamma_\gamma(QT)$ lies in $O_{\hat{\bm s}}$. As $Q\to1$, $\phi_{\mathrm{RS}}\simeq[1-\alpha\mathcal D(\bm p)]/2(1-Q)$, and solutions disappear when the coefficient changes sign:
\begin{equation}
\alpha_{\mathrm{RS}}=\max_{\bm p}\frac{1}{\mathcal D(\bm p)},\qquad
\mathcal D(\bm p)=\max_{\bm\lambda}\Big\{\Big\langle\min_{\hat{\bm s}}\big[\Delta_{\hat{\bm s}}(\bm F)-\lambda_{\hat{\bm s}}\big]\Big\rangle_{\bm F}+\sum_{\hat{\bm s}}\lambda_{\hat{\bm s}}p_{\hat{\bm s}}\Big\},\qquad \bm F\sim\mathcal N(0,C).
\label{si:eq_rs}
\end{equation}
$\mathcal D(\bm p)$ is the least mean squared displacement that brings a fraction $p_{\hat{\bm s}}$ of the inputs into orthant $\hat{\bm s}$, and $\lambda_{\hat{\bm s}}$ is the price of type $\hat{\bm s}$. The distance to an orthant follows from duality: with $\bm\sigma$ the orientation of the orthant, $\bm\theta$ its thresholds, $\bm e=\bm\sigma\circ(\bm\theta-\bm F)$ the required displacements and $\tilde{\mathcal M}=\operatorname{diag}(\bm\sigma)\mathcal M\operatorname{diag}(\bm\sigma)$,
\begin{equation}
\Delta_{\hat{\bm s}}(\bm F)=\max\Big\{\bm e_A^{\!\top}\tilde{\mathcal M}_{AA}^{-1}\bm e_A:\ A\subseteq\{0,\dots,T\},\ \tilde{\mathcal M}_{AA}^{-1}\bm e_A\ge0\Big\},
\end{equation}
the maximum over the sets $A$ of active constraints whose multipliers are non-negative (zero for $A=\emptyset$). This agrees with a general quadratic-programming solver to $10^{-8}$.

\textbf{Instability.} At fixed overlaps of the states, the replica-symmetric solution is stable as long as~\cite{dealmeida1978,annesi2025}
\begin{equation}
\alpha\,(1-Q)^2\,\SIE_{\bm F}\Big[\operatorname{tr}\big(K'HK'H\big)+\nabla f^{\!\top}K''\,\nabla f\Big]<1,\qquad
K'_{tt'}=\rho_{tt'}\Gamma_\gamma'(Q\rho_{tt'}),\quad K''_{tt'}=\rho_{tt'}^2\Gamma_\gamma''(Q\rho_{tt'}),
\end{equation}
where $f(\bm F)=\log\sum_{\hat{\bm s}}e^{\lambda_{\hat{\bm s}}}P_{\hat{\bm s}}(\bm F)$ and $H=\nabla^2f$. The second term comes from differentiating the covariance twice. It vanishes for linear branches and is non-negative for $\gamma<1$, since $\Gamma_\gamma''(Q)=(1-\gamma)^2/[2\pi\sigma_\gamma^2\sqrt{1-Q^2}]\ge0$ and $K''$ is positive semi-definite for $Q\ge0$; leaving it out overestimates $\alpha_{\mathrm{AT}}$ for the rectifier. The test concerns the closure used here; stability against the other overlap modes of the recurrent network would need a separate analysis. The Hessian $H$ contains, for every pair of types, a term $w_{\hat{\bm s}}w_{\hat{\bm s}'}(\bm g_{\hat{\bm s}}-\bm g_{\hat{\bm s}'})(\bm g_{\hat{\bm s}}-\bm g_{\hat{\bm s}'})^{\!\top}$, with $w$ the posterior weights of the types and $\bm g$ the gradients of $\log P$. Near a surface in the space of $\bm F$ where two types cost the same, both weights are of order one on a strip of width $O(1-Q)$, while the gradients differ by $O(1/(1-Q))$. Wherever competing types have different gradients and the drives have a nonzero density near such surfaces, the left-hand side therefore grows as $1/(1-Q)$, and the solution becomes unstable before $Q\to1$; this is the generic situation here. The choice of type acts as an internal representation, which is the mechanism that breaks replica symmetry in committee machines. The constraints that are active at the solution contribute $\alpha\langle k\rangle$ to the same test, with $\langle k\rangle$ the mean number of active constraints per input; at $\alpha_{\mathrm{RS}}$ this contribution alone is 3.9, 7.8 and 11.7 for $T=1,2,3$ at the origin ($\gamma=1$). With linear branches the point where the inequality fails, $\alpha_{\mathrm{AT}}$, lies at $0.20$--$0.34\,\alpha_{\mathrm{RS}}$ for $T=1$ and $0.12$--$0.26\,\alpha_{\mathrm{RS}}$ for $T=2$ (Table~\ref{si:tab_grid}). For the rectifier the curvature term lowers $\alpha_{\mathrm{AT}}$ by 11--19\% for $T=1$ and 9--20\% for $T=2$, to $0.18$--$0.29\,\alpha_{\mathrm{RS}}$ and $0.11$--$0.23\,\alpha_{\mathrm{RS}}$.

\textbf{With a readout margin.} With a readout margin (Section~\ref{si:cap_readout}) plain RS changes in the same three ways as the count of the cells: the weights of the types depend on the label $\xi$ in the frame of the input bit through the multipliers $\bm\lambda_m$ of the magnetizations; the overlaps of the states lose their part along the label, $T_\perp=T-\bm m\bm m^{\!\top}$; and the zero sum of the linear drives adds a price and a shift, computed with $\hat C_{\mathrm{RS}}=(1-Q)\,T_\perp$ in place of $\hat C$. The stability condition keeps its form,
\begin{equation}
\begin{gathered}
x_{\mathrm{AT}}\equiv\alpha\,(1-Q)^2\,\SIE_{\xi,\bm F}\Big[\operatorname{tr}\big(K'HK'H\big)+\nabla f^{\!\top}K''\,\nabla f\Big]<1,\\
K'_{tt'}=T_{\perp,tt'}\,\Gamma_\gamma'(u_{tt'}),\qquad K''_{tt'}=\frac{T_{\perp,tt'}^{\,2}}{\sqrt{v_tv_{t'}}}\,\Gamma_\gamma''(u_{tt'}),
\end{gathered}
\label{si:eq_AT}
\end{equation}
with $v_t=1-m_t^2$ and $u_{tt'}=Q\,T_{\perp,tt'}/\sqrt{v_tv_{t'}}$. The readout adds no term of its own. The price of the zero sum is linear in the overlaps of the synapses, and the shift of the drives of a replica depends only on the sum of its overlaps with the others; neither changes under the perturbations of the test, which leave these sums fixed. The margin enters only through the stationary point and through the average over $\xi$.

\textbf{At the parameters of the main text} (Table~\ref{si:tab_at}). At $k_0=0.2$ and $T=3$, $\alpha_{\mathrm{AT}}$ falls from 27.9 at $k_{\mathrm{out}}=0$ to 3.9 at $k_{\mathrm{out}}=0.4$ for linear branches, and from 24.3 to 4.2 for the rectifier. This is between 0.28 and 0.48 of the capacity $\alpha_c$ of the count of the cells, and the fraction decreases as the margin grows. One and two updates give similar fractions: from 0.46 at $k_{\mathrm{out}}=0$ to 0.35 at $k_{\mathrm{out}}=0.4$ (linear branches) and from 0.49 to 0.34 (rectifier) for $T=1$, and from 0.46 to 0.33 and from 0.49 to 0.30 for $T=2$. Plain RS is therefore unstable in the whole range of loads where the count places the capacity, at every readout margin. At the instability the overlap is moderate ($Q$ between 0.20 and 0.48), far from the limit $Q\to1$ in which $\alpha_{\mathrm{RS}}$ is computed. Numerics: the orthant probabilities and their gradients are exact, in up to four dimensions, and $H$ is a central difference of the exact gradient. The stationary point uses Gauss--Hermite nodes (10 per dimension for $T=3$), but the average in Eq.~\ref{si:eq_AT} uses $2^{15}$ quasi-random (scrambled Sobol) points, because its integrand is not smooth enough for Gauss--Hermite nodes: for $T=1$, $x_{\mathrm{AT}}$ at the same stationary point is 0.93, 1.03, 1.06, 1.02 and 0.99 with 8, 10, 12, 16 and 20 nodes per dimension, against 1.000 with 40 nodes and 0.998--1.000 with $2^{14}$ quasi-random points. At $k_{\mathrm{out}}=0$ the code reproduces the entries of Table~\ref{si:tab_grid} (2.974, 12.05 and 12.04 against 2.97, 12.1 and 12.0 at three points for $T=2$).

\begin{table}[ht]
\centering
\caption{Instability of plain RS (Eq.~\ref{si:eq_AT}) against the readout margin at $T=3$, $\lambda_x=0.25$, $J_D=0.6$, $k_0=0.2$ and large $R$: load $\alpha_{\mathrm{AT}}$, overlap $Q$ at that load, and ratio to the capacity $\alpha_c$ of the count of the cells (Table~\ref{si:tab_main}).}
\label{si:tab_at}
\small
\begin{tabular}{r|rrr|rrr}
 & \multicolumn{3}{c|}{linear branches ($\gamma=1$)} & \multicolumn{3}{c}{rectifier ($\gamma=0$)}\\
$k_{\mathrm{out}}$ & $\alpha_{\mathrm{AT}}$ & $Q$ & $\alpha_{\mathrm{AT}}/\alpha_c$ & $\alpha_{\mathrm{AT}}$ & $Q$ & $\alpha_{\mathrm{AT}}/\alpha_c$\\
\hline
0 & 27.93 & 0.48 & 0.45 & 24.25 & 0.44 & 0.48 \\
0.025 & 27.40 & 0.47 & 0.45 & 23.91 & 0.44 & 0.48 \\
0.05 & 25.92 & 0.47 & 0.44 & 22.94 & 0.44 & 0.47 \\
0.1 & 21.25 & 0.44 & 0.41 & 19.69 & 0.42 & 0.44 \\
0.15 & 16.21 & 0.40 & 0.39 & 15.79 & 0.39 & 0.40 \\
0.2 & 12.05 & 0.36 & 0.36 & 12.22 & 0.36 & 0.37 \\
0.25 & 8.95 & 0.32 & 0.34 & 9.32 & 0.32 & 0.34 \\
0.3 & 6.71 & 0.28 & 0.33 & 7.11 & 0.28 & 0.31 \\
0.35 & 5.11 & 0.24 & 0.32 & 5.46 & 0.24 & 0.30 \\
0.4 & 3.94 & 0.20 & 0.31 & 4.23 & 0.20 & 0.28 \\
\end{tabular}
\end{table}

\subsection{One step of replica-symmetry breaking of the volume}
\label{si:cap_1rsb}

\textbf{Calculation.} At one step of replica-symmetry breaking the solutions of the Gardner volume are grouped in blocks, and at the threshold the blocks shrink to points: the overlap of the synapses inside a block is $1-n\chi$, where $n\to0$ is now the Parisi parameter, the same scaling as for the copies inside a cell. In the recurrent network the solutions of a block do not share the states of the neurons. The overlap of their states on the same input is $\rho_{tt'}-n\,\Xi_{tt'}$, with $\Xi$ a symmetric positive semi-definite matrix on $t,t'=1,\dots,T$ (the input is common, $\Xi_{0t}=0$), and its conjugate, $\hat\Xi/n^2$, is of the same order as that of $\rho^0$. In this limit the free entropy has the entropic term $G_S(Q_0,\chi)$ of Eq.~\ref{si:eq_SigmaIR}, the energetic term
\begin{equation}
\Psi_{\mathrm{1RSB}}=\SIE_{\bm F^0,\bm h}\Big[\log\SIE_{\bm\eta,\bm g}\Big[\max_{\hat{\bm s}}\exp\Big(\omega^{\hat\Xi}_{\hat{\bm s}}(\bm h+\bm g)-\frac12\,\Delta^{\Xi}_{\hat{\bm s}}(\bm F^0+\bm\eta)\Big)\Big]\Big],\qquad \bm g\sim\mathcal N\big(0,\hat\Xi-\hat U\big),
\label{si:eq_1rsb}
\end{equation}
and, in place of the last term of Eq.~\ref{si:eq_SigmaIR}, $-\frac12\sum_{t,t'\ge1}\big[\hat\Xi_{tt'}\big(\SIind_{\{t=t'\}}+\Xi_{tt'}\big)-\hat U_{tt'}\rho^0_{tt'}\big]$. Here $\omega^{\hat\Xi}_{\hat{\bm s}}$ is $\omega_{\hat{\bm s}}$ of Eq.~\ref{si:eq_Psi} with $\hat\Xi$ in place of $\hat U$ in its last term, and $\Delta^{\Xi}_{\hat{\bm s}}$ is the distance of Eq.~\ref{si:eq_dist} with the metric $\big(\chi\,\mathcal M+\Gamma_\gamma'(\rho)\circ\Xi\big)^{-1}$ in place of $\mathcal M^{-1}$. With a readout margin (Section~\ref{si:cap_readout}), $\hat C$ becomes $\hat C+\Xi$. The functional is stationary in $\Xi$ and $\hat\Xi$ as well as in the variables of Eq.~\ref{si:eq_SigmaIR}.

\textbf{Two limits.} For $\Xi=0$ and $\hat\Xi=\hat U$ all the solutions of a block share the states of the neurons, the exponent in Eq.~\ref{si:eq_1rsb} is $\omega_{\hat{\bm s}}(\bm h)-\Delta_{\hat{\bm s}}(\bm F^0+\bm\eta)/2\chi$, and a block realizes on each input only its cheapest type, whereas the count of the cells adds all the types. This point is not stationary. Restricted to it, the functional gives thresholds 8--30\% below $\alpha_{\mathrm{IR}}$ (31.1 against 38.9 at $T=1$, $k_0=0$, $\gamma=1$, $\lambda_x=0.25$, $J_D=0.6$), and it recovers plain RS by asymptotic matching as $\chi\to\infty$, with the type multipliers of order $1/\chi$ (79.12 against 79.13 at $T=1$ and 258.3 against 258.8 at $T=2$, at the same parameters). For $\hat\Xi\to\infty$ the average over $\bm g$ turns the maximum into the sum over the types, $\Xi\to0$, and Eq.~\ref{si:eq_SigmaIR} is recovered exactly.

\textbf{Results.} The stationary $\hat\Xi$ is large (diagonal elements between 6 and 90), so the one-step threshold lies just below the count of the cells. At $\lambda_x=0.25$, $J_D=0.6$, $k_{\mathrm{out}}=0$ and with linear branches it is 38.91 against $\alpha_{\mathrm{IR}}=38.93$ ($T=1$, $k_0=0$), 23.65 against 23.67 ($T=1$, $k_0=0.2$), 11.91 against 11.92 ($T=1$, $k_0=0.5$), 18.89 against 18.91 ($T=2$, $k_0=0.5$) and 24.77 against 24.78 ($T=3$, $k_0=0.5$); at $k_0=0$ and $T=2,3$ the two agree to all the digits computed (75.9 and 120.0). At $T=3$ and $k_0=0.2$ they agree within 0.02\% for all $k_{\mathrm{out}}\le0.4$. With the rectifier the differences are smaller (22.443 against 22.445 at $T=1$, $k_0=0.2$). The largest difference found is 0.12\%. The count of the cells and the one-step calculation of the volume therefore give nearly the same threshold; neither is a rigorous bound. Breaking the symmetry over the cells themselves lowers the threshold slightly more (Section~\ref{si:cap_breaking}).

\textbf{Checks.} With $\Xi=0$ and $\hat\Xi=\hat U$ the code returns the restricted functional; the stationarity conditions agree with finite differences; an independent evaluation at finite Parisi parameter converges to the limit; and with the sum over the types in place of the maximum the code reproduces the count of the cells at its saddle point ($T=1$ and 3).

\subsection{Label attractors and robustness}
\label{si:cap_labels}

\textbf{Construction (heuristic).} For $T\ge2$ the constraints of Eq.~\ref{si:eq_constraints} also admit solutions of a different kind, which send every input to a fixed point determined by its label alone (the class solutions of the main text). Let $\bm\xi_0\in\{-1,+1\}^N$ be a fixed state with $k_{\mathrm{out}}\le m(\bm\xi_0)<1$, and $\bar{\bm\xi}_0=\bm\xi_0-m(\bm\xi_0)\,(1,\dots,1)$ its part orthogonal to the uniform state. By Eq.~\ref{si:eq_zerosum} the couplings can use only $\bar{\bm\xi}_0$, centered on every branch on the presynaptic side and over the receiving neurons on the postsynaptic side; these corrections are of relative order $K^{-1/2}$ and change nothing below. This is why $m(\bm\xi_0)<1$ is needed.
\begin{itemize}
\item A component of the couplings proportional to $\bar\xi_{0i}\bar\xi_{0j}$, of relative weight $\epsilon_1$ and at an entropy cost of order $\epsilon_1^2N^2$, gives neuron $i$ a drive of order $\epsilon_1\sqrt N$ with the sign of $\pm\xi_{0i}$ on the states $\pm\bm\xi_0$, which become fixed points with margin for every input field.
\item A weak label-aligned overlap after the first update, $y\,\bar{\bm\xi}_0\cdot\bm s^1/N\ge m_1$ on every input, is obtained by letting each neuron classify correctly a random fraction $\epsilon_2$ of the inputs, at a cost of order $\epsilon_2N^2$.
\item At the second update the drive $\epsilon_1\sqrt N\,m_1$ along $\bar{\bm\xi}_0$ must exceed the residual drives on all the $\alpha N^2$ neuron--input pairs, which are of order $\sqrt{\log N}$. With $\epsilon_1\asymp m_1\asymp\epsilon_2=L_N(\log N/N)^{1/4}$ and $L_N=\log\log N$, the signal is of order $L_N^2\sqrt{\log N}$, every input reaches $y\,\bm\xi_0$, and the readout gives $y\,m(\bm s^T)=m(\bm\xi_0)\ge k_{\mathrm{out}}$.
\end{itemize}
The costs, $O(L_N^2N^{3/2}\sqrt{\log N})$ and $O(L_NN^{7/4}(\log N)^{1/4})$, are both $o(N^2)$, so for $T\ge2$ the existence threshold is expected to be infinite; neither balanced branch weights nor the conditions of Eq.~\ref{si:eq_zerosum} prevent this. A proof would need two further ingredients: a construction giving the first-update overlap simultaneously on all $P$ inputs, with controlled correlations between neurons, and a bound on the residual second-update drives that is uniform over all neuron--input pairs. At finite $N$ the construction needs $\epsilon_1\sqrt N\,m_1\gg\sqrt{2\log(\alpha N^2)}$, that is $N$ in the thousands to tens of thousands at $\alpha=20$. For $T=1$ the fixed point is the first update itself, and sharing it among the inputs is, for each neuron, a perceptron problem of finite capacity: no such solutions exist.

\textbf{What the calculation counts.} The calculations of Sections~\ref{si:cap_IR}--\ref{si:cap_1rsb} and~\ref{si:cap_readout}--\ref{si:cap_le} assume states with no macroscopic component other than the readout magnetization (absent without a readout margin), which the zero-sum synapses hide from the branches, and otherwise overlaps of order $N^{-1/2}$ between the states of different inputs. Their thresholds are those of this homogeneous sector, and the label attractors are not counted. Whether the attractor sector has zero entropy at order $N^2$ requires a count of its intermediate states $\bm s^1,\dots,\bm s^{T-1}$, not only of its final attractors. For the collective version below this count gives a positive entropy at every load; for the attractors built on $\bar{\bm\xi}_0$ the same is expected, but it has not been computed. Numerically, gradient searches through several updates that are not restricted to the homogeneous sector end on low-rank solutions of this kind, at loads above $\alpha_c$ (Section~\ref{si:cap_multi}).

\textbf{A population mean.} A collective version of these attractors enters the count itself when the couplings have a population mean, $b_j=N^{-1}\sum_ia_{ir(i,j)}J_{ir(i,j)j}\ne0$. Every neuron then receives the common field $\bm b\cdot\bm s$. Its projections on the states after the input are free at leading order: fixing them costs $O(1)$ per input, whereas the count gains $O(N)$ per input. For $T\ge2$ a large common field at the second update sends every input close to the uniform state $y(1,\dots,1)$, with a fraction of errors that can be taken to zero, while all the internal representations of the first update are still counted. For $k_0<J_D$ and $k_{\mathrm{out}}<1$ the final states are fixed points with margin and meet the readout. For $T=2$ the entropy of this sector is
\begin{equation}
\Sigma_0(\alpha)=\min_{Q,\chi}\Big\{\frac12\log\Big(1+\frac{1-Q}{\chi}\Big)+\frac{Q}{2(1-Q+\chi)}+\alpha\,\SIE_F\Big[\log\Big(1+\sqrt{\frac{s}{s+v}}\;e^{-(F+\lambda_x+J_D)^2/2(s+v)}\Big)\Big]\Big\},
\end{equation}
with $F\sim\mathcal N(0,\Gamma_\gamma(Q))$, $v=1-\Gamma_\gamma(Q)$ and $s=\chi\,\Gamma_\gamma'(1)$. It is positive at every load, and at large load $\Sigma_0=\log\alpha+1-(\lambda_x+J_D)^2/2+\frac12\log\Gamma_\gamma'(1)+o(1)$. With a free population mean the count would therefore have no finite threshold for $T\ge2$. The zero population mean of Eq.~\ref{si:eq_zerosum} removes this sector; it does not affect the label attractors above, which use $\bar{\bm\xi}_0\ne0$.

\textbf{Robustness.} Three requirements are expected to exclude the label attractors:
\begin{enumerate}
\item a margin on the label overlap after the first update, which is where the label is decided and which costs an entropy of order $N^2$;
\item robustness to input noise: all inputs that differ from $\bm x$ in a fraction $\epsilon$ of the bits should reach the attractor of $y$. Such inputs change each first-update drive by order $\sqrt\epsilon$, much more than the label signal of order $N^{-1/4}$ (up to logarithms), so finite basins should force a label overlap of order one after the first update, which is requirement 1. This equivalence is not derived: the effect on the population overlap depends on cancellations and correlations, and robustness over all such inputs needs its own argument;
\item distinct fixed points: a lower bound on the overlap of $\bm s^T$ with $\bm x$, or an upper bound on the overlaps between the fixed points of different inputs beyond their common label part.
\end{enumerate}
A margin on the final state cannot replace the first requirement at the level of existence, since the label attractors meet it; in the count of trajectories it does have a cost (Section~\ref{si:cap_readout}). Robust classification is thus expected to be decided at the first update, which is the condition imposed by the reachability margin of the learning rule (Eq.~\ref{eq:rule} of the main text).

\subsection{Readout margin}
\label{si:cap_readout}

\textbf{A bound for $T=1$.} Let $\mathcal A_i$ be the set of rows $(s_i^1)$ of neuron $i$ over the inputs that occur in trajectories satisfying the dynamical and stability conditions; these sets depend on the inputs but not on the labels. For a fixed row, the overlap $m$ with uniformly random labels is binomially distributed, so the expected number of rows in $\mathcal A_i$ with overlap $m$ is at most $|\mathcal A_i|e^{-P\mathcal K(m)}$, with $\mathcal K(m)=\frac{1+m}{2}\log(1+m)+\frac{1-m}{2}\log(1-m)=\log2-\SIhb\big(\frac{1+m}{2}\big)$ and $\SIhb$ the binary entropy. The readout requires $N^{-1}\sum_im_i\ge k_{\mathrm{out}}$; with Markov's inequality, a union bound over neurons and overlaps, and the convexity of $\mathcal K$, this gives, with probability tending to one over the labels,
\begin{equation}
\frac{\log\mathcal N_{\mathrm{IR}}(k_{\mathrm{out}})}{NP}\le\frac{1}{NP}\sum_i\log|\mathcal A_i|-\mathcal K(k_{\mathrm{out}})+o(1).
\end{equation}
The readout margin therefore subtracts $\mathcal K(k_{\mathrm{out}})\simeq k_{\mathrm{out}}^2/2$ per neuron and input from the row-product envelope $(NP)^{-1}\sum_i\log|\mathcal A_i|$. Since the rows are correlated, the envelope overcounts the admissible trajectories, and the bound does not show that $\log\mathcal N_{\mathrm{IR}}(k_{\mathrm{out}})\le\log\mathcal N_{\mathrm{IR}}(0)-NP\,\mathcal K(k_{\mathrm{out}})$. For $T\ge2$ the argument extends by replacing $\mathcal A_i$ with label-independent sets of row histories $(s_i^1,\dots,s_i^T)$; it then bounds the full trajectory count, with a looser envelope.

\textbf{The count with a readout margin.} The constraint $y\,m(\bm s^T)\ge k_{\mathrm{out}}$ couples the neurons through the label magnetizations of the states, $m_t=\SIE[\xi\hat s_t]$, where $\xi=yx_i$ is the label in the frame of the input bit. With the synapses of every branch summing to zero, the branch inputs are centered,
\begin{equation}
g_{ir}^t=\sum_{j\in B_{ir}}J_{irj}\big(s_j^t-m_t\,y\big),
\end{equation}
with covariance $T_\perp=T-\bm m\bm m^{\!\top}$ between the states and variances $v_t=1-m_t^2$. By the homogeneity of the leaky rectifier, the covariance of the drives and the metric of Eq.~\ref{si:eq_dist} become, entrywise,
\begin{equation}
C=\sqrt{\bm v\bm v^{\!\top}}\circ\Gamma_\gamma\Big(\frac{T_\perp}{\sqrt{\bm v\bm v^{\!\top}}}\Big),\qquad
\mathcal M=T_\perp\circ\Gamma_\gamma'\Big(\frac{T_\perp}{\sqrt{\bm v\bm v^{\!\top}}}\Big).
\label{si:eq_CMperp}
\end{equation}
The mean of a branch output depends on $v_t$ only, is the same on all the branches of a neuron and cancels in the drive because $\sum_ra_{ir}=0$. By Eq.~\ref{si:eq_zerosum} the rows and the columns of the matrix of couplings $a_{ir(i,j)}J_{ir(i,j)j}$ sum to zero: no drive along the uniform direction is available, and the linear parts of the drives of all the neurons sum to zero on every state, $\sum_{i,j}a_{ir(i,j)}J_{ir(i,j)j}s_j=0$. The annealed level becomes
\begin{equation}
\Sigma_{\mathrm{ann}}(\alpha;k_{\mathrm{out}})=\min_\chi\SIextr_{\rho,\lambda,\bm m,\bm\lambda_m}\Big\{\frac12\log\Big(1+\frac1\chi\Big)+\alpha\big[\Psi_r-\lambda\cdot\rho-\bm\lambda_m\cdot\bm m\big]\Big\},
\end{equation}
\begin{equation}
\Psi_r=\min_{\bm\nu,\,\lambda_r\ge0}\Big\{\frac12\bm\nu^{\!\top}\hat C\bm\nu-\lambda_rk_{\mathrm{out}}+\SIE_\xi\Big[\log\sum_{\hat{\bm s}}e^{\lambda\cdot\varphi(\hat{\bm s})+\xi\bm\lambda_m\cdot\hat{\bm s}+\lambda_r\xi\hat s_T}\,I_{\hat{\bm s}}\big(\xi\hat\psi_1\hat C\bm\nu\big)\Big]\Big\},\qquad
\hat C=(1+\chi)\,T_\perp,
\end{equation}
with the following ingredients:
\begin{itemize}
\item $\lambda_r\ge0$ imposes the readout margin, and $\bm\lambda_m$ the magnetizations $\bm m$;
\item the multiplier $\bm\nu\in\mathbb R^{T+1}$, one component per state, imposes the zero sum of the linear drives on the states of every input, at the price $\frac12\bm\nu^{\!\top}\hat C\bm\nu$. It shifts the drives by $\xi\hat\psi_1\hat C\bm\nu$, where $\hat\psi_1=\SIE[\zeta\psi(\zeta)]$, for a standard Gaussian $\zeta$, is the linear part of $\psi$. Given the multiplier, the drives are taken Gaussian and independent across neurons;
\item $I_{\hat{\bm s}}(\xi\bm c)$ is the integral of Eq.~\ref{si:eq_Psi} with the drives shifted by $\xi\bm c$, and $C$ and $\mathcal M$ given by Eq.~\ref{si:eq_CMperp}.
\end{itemize}
Without a readout margin $\bm m=0$ and $\bm\nu=0$, and the count is that of Section~\ref{si:cap_IR}. The IR entropy with a readout margin adds to this the overlap $Q_0$ between cells, as in Section~\ref{si:cap_IR}. With $T^0_\perp=T^0-\bm m\bm m^{\!\top}$, the covariance of the shared part of the drives is $C^0=\sqrt{\bm v\bm v^{\!\top}}\circ\Gamma_\gamma\big(Q_0T^0_\perp/\sqrt{\bm v\bm v^{\!\top}}\big)$, the price and the shift of the zero sum are computed with $\hat C=(1+\chi)\,T_\perp-Q_0\,T^0_\perp$, and the conditions for $\hat U$ and $Q_0$ become $\hat U_{tt'}=Q_0\big[\Gamma_\gamma'(u_{tt'})J_{tt'}-\nu_t\nu_{t'}\big]$ and $Q_0/(1-Q_0+\chi)^2=\alpha\sum_{t,t'=0}^{T}T^0_{\perp,tt'}\big[\Gamma_\gamma'(u_{tt'})J_{tt'}-\nu_t\nu_{t'}\big]$, with $u_{tt'}=Q_0T^0_{\perp,tt'}/\sqrt{v_tv_{t'}}$. Checks: $k_{\mathrm{out}}\to0$ reproduces the counts without readout to all printed digits; at $Q_0=0$ the annealed level is recovered; for $T=1$ a direct maximization over the type fractions, with $m=k_{\mathrm{out}}$ imposed, gives the same result to $10^{-16}$.

\begin{figure}[ht]
\centering
\includegraphics[width=0.70\linewidth]{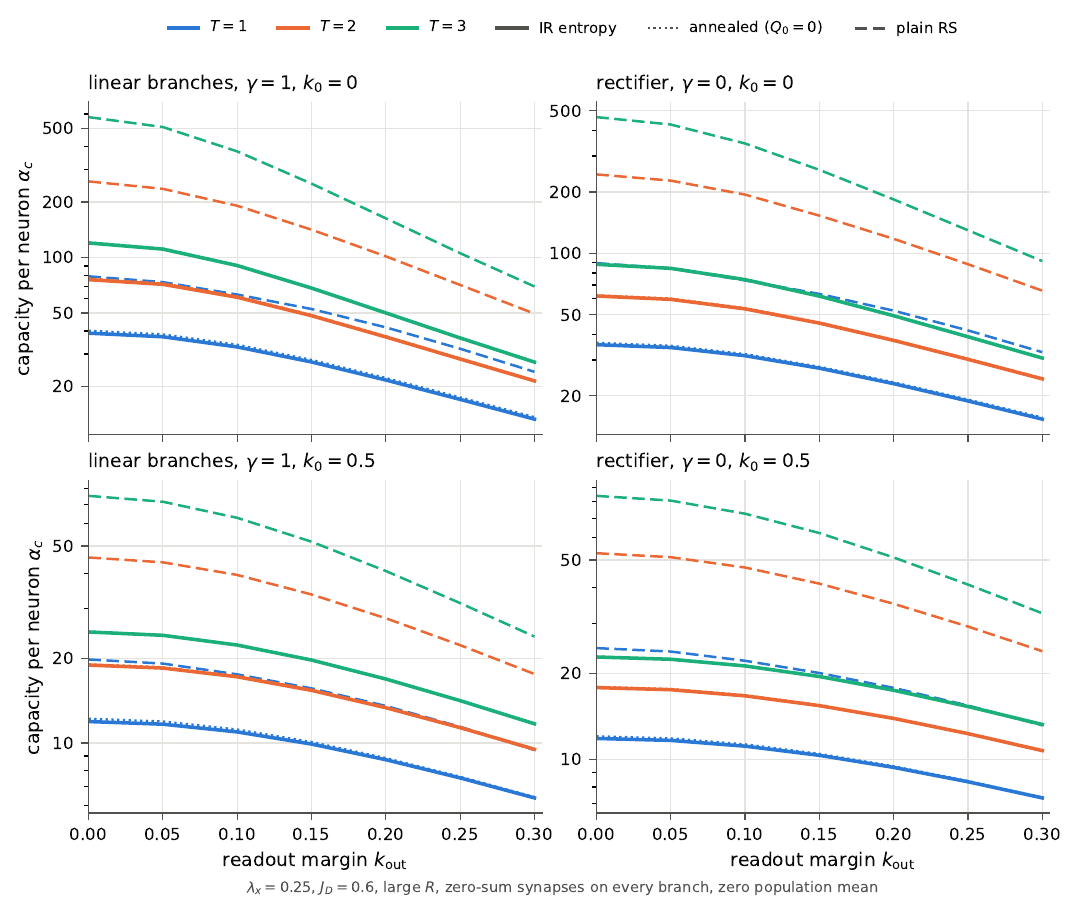}
\caption{\textbf{All estimates against the readout margin.} Capacity per neuron against $k_{\mathrm{out}}$ at $\lambda_x=0.25$, $J_D=0.6$ and large $R$, with the conditions of Eq.~\ref{si:eq_zerosum}. Rows, $k_0=0$ (top) and $k_0=0.5$ (bottom); columns, $\gamma=1$ (left) and $\gamma=0$ (right); colors and line styles as in Fig.~\ref{si:fig_k0}.}
\label{si:fig_kout}
\end{figure}

\textbf{Results} (Table~\ref{si:tab_readout} and Fig.~\ref{si:fig_kout}). Without a readout margin, linear branches store more, by a factor 1.09, 1.23 and 1.36 at $k_0=0$ for $T=1,2,3$. The rectifier keeps a larger fraction of its capacity at every $T$, $k_0$ and $k_{\mathrm{out}}$, and overtakes linear branches at $k_{\mathrm{out}}\approx0.144$, 0.194 and 0.208 ($k_0=0$), and 0.056, 0.146 and 0.161 ($k_0=0.5$); the annealed level gives 0.153, 0.195, 0.208 and 0.075, 0.146, 0.161. At the fixed-point margin of the main text, $k_0=0.2$, the factors without a readout margin are 1.05, 1.15 and 1.22, and the rectifier overtakes at $k_{\mathrm{out}}\approx0.130$, 0.189 and 0.205 (Table~\ref{si:tab_main}). In plain RS the rectifier is ahead at every $k_{\mathrm{out}}$, except for $T=2$ and 3 at $k_0=0$, where it overtakes at 0.085 and 0.140. Most of the difference comes from the zero sum of the linear drives: removing it as a diagnostic shows that it accounts for 62\% ($k_0=0$) and 88\% ($k_0=0.5$) of the difference between the fractions kept at $k_{\mathrm{out}}=0.2$ and $T=2$. For linear branches the whole drive is linear, whereas for the rectifier a fraction $1-\hat\psi_1^2=0.27$ of its variance is not and escapes the constraint.

\begin{table}[ht]
\centering
\caption{IR entropy with a readout margin (zero-sum synapses on every branch, zero population mean) at $\lambda_x=0.25$, $J_D=0.6$: capacity per neuron at $k_{\mathrm{out}}=0$, 0.1, 0.2 and 0.3.}
\label{si:tab_readout}
\small
\begin{tabular}{rrr|rrrr}
$T$ & $k_0$ & $\gamma$ & 0 & 0.1 & 0.2 & 0.3\\
\hline
1 & 0 & 1 & 38.93 & 32.78 & 21.69 & 13.31\\
1 & 0 & 0 & 35.65 & 31.47 & 22.95 & 15.37\\
1 & 0.5 & 1 & 11.92 & 10.95 & 8.73 & 6.39\\
1 & 0.5 & 0 & 11.83 & 11.12 & 9.37 & 7.32\\
2 & 0 & 1 & 75.93 & 60.93 & 37.14 & 21.46\\
2 & 0 & 0 & 61.76 & 53.42 & 37.42 & 24.23\\
2 & 0.5 & 1 & 18.91 & 17.18 & 13.35 & 9.51\\
2 & 0.5 & 0 & 17.84 & 16.69 & 13.91 & 10.73\\
3 & 0 & 1 & 120.0 & 90.52 & 50.11 & 27.13\\
3 & 0 & 0 & 88.34 & 74.35 & 49.44 & 30.65\\
3 & 0.5 & 1 & 24.78 & 22.27 & 16.87 & 11.71\\
3 & 0.5 & 0 & 22.84 & 21.25 & 17.46 & 13.25\\
\end{tabular}
\end{table}

\begin{table}[ht]
\centering
\caption{Capacity per neuron of the count of the cells (zero of the IR entropy) against the readout margin $k_{\mathrm{out}}$ at the parameters of the main text, $k_0=0.2$, $\lambda_x=0.25$, $J_D=0.6$, $\delta=0$ and large $R$, for linear branches ($\gamma=1$) and the rectifier ($\gamma=0$).}
\label{si:tab_main}
\small
\begin{tabular}{rr|rrrrrrrrr}
$T$ & $\gamma$ & 0 & 0.05 & 0.1 & 0.15 & 0.2 & 0.25 & 0.3 & 0.35 & 0.4\\
\hline
1 & 1 & 23.67 & 22.92 & 20.90 & 18.15 & 15.24 & 12.53 & 10.20 & 8.27 & 6.72\\
1 & 0 & 22.45 & 21.92 & 20.48 & 18.42 & 16.09 & 13.76 & 11.62 & 9.75 & 8.17\\
2 & 1 & 42.21 & 40.58 & 36.31 & 30.74 & 25.11 & 20.14 & 16.03 & 12.78 & 10.23\\
2 & 0 & 36.79 & 35.83 & 33.19 & 29.50 & 25.41 & 21.45 & 17.89 & 14.85 & 12.31\\
3 & 1 & 61.41 & 58.53 & 51.21 & 42.10 & 33.39 & 26.06 & 20.28 & 15.86 & 12.51\\
3 & 0 & 50.45 & 48.93 & 44.82 & 39.21 & 33.19 & 27.54 & 22.61 & 18.51 & 15.16\\
\end{tabular}
\end{table}

\textbf{Remark.} The zero row sums are needed as well. If they were left free, a coherent drive $\xi Am_t$ along the uniform direction would be allowed. At $T=2$, $k_0=0$ and $k_{\mathrm{out}}=0.2$ the count then has a local maximum at $A\approx1.5$--2, but at $A=8$ it jumps to a branch on which the inputs flow to the label attractors and the entropy is positive at every load, as with a population mean (Section~\ref{si:cap_labels}).

\textbf{A population mean at $T=1$.} All the results above are for the model of Eq.~\ref{si:eq_zerosum}, with zero population mean. For $T=1$ a population mean of the couplings, $q=|\bm b|^2>0$, leaves the threshold finite, and we have computed it as a separate closure, not part of the model: the direction of the mean is optimized over the inputs, its projections on the final states are free, and the readout inequality is imposed input by input (at $k_0=0.5$ it is inactive on about 1\% of the measure of the common input field). The capacity without a readout margin is unchanged, and with one it rises slightly: at $k_0=0$ and $k_{\mathrm{out}}=0.146$, $\alpha_c=29.31$ for linear branches and 28.93 for the rectifier, against 27.62 and 27.69 at zero mean, and at $k_0=0.5$ and $k_{\mathrm{out}}=0.057$, 11.74 and 11.69, against 11.59 for both. The crossovers move to $k_{\mathrm{out}}\approx0.161$ ($k_0=0$, at $\alpha_c=27.80$) and 0.089 ($k_0=0.5$, at $\alpha_c=11.49$), against 0.144 and 0.056 at zero mean. For $T\ge2$ the same mean opens the collective sector of Section~\ref{si:cap_labels}, and for $k_0<J_D$ the count has no finite threshold.

\subsection{Inputs with class-dependent correlations}
\label{si:cap_delta}

This section derives how the correlations of Eq.~\ref{si:eq_inputcorr} change the count. The result is simple to state. With linear branches nothing changes. With rectified branches the synapses can align with the matrix $M$, and every drive then acquires a mean along the label; the alignment costs entropy, and the balance between the two fixes its size.

\textbf{What a branch sees.} Branch $r$ of neuron $i$ receives the $K=(N-1)/R$ inputs of the set $B_{ir}$, and through them only the $K\times K$ block of $M$ on that set. The entries of the block have variance $1/N=1/(KR)$, so its eigenvalues lie in $[-2/\sqrt R,2/\sqrt R]$. Given the label, the branch input $g_{ir}(\bm x)=\sum_{j\in B_{ir}}J_{irj}x_j$ has zero mean and variance
\begin{equation}
\SIE\big[g_{ir}^2\,|\,y\big]=1+\frac{y\,\delta\,\Omega_{ir}}{\sqrt R},\qquad
\Omega_{ir}=\sqrt R\sum_{j\ne k\in B_{ir}}J_{irj}\,M_{jk}\,J_{irk},\qquad|\Omega_{ir}|\le2 .
\label{si:eq_branchvar}
\end{equation}
$\Omega_{ir}$ measures how much the synapses of the branch are aligned with the correlations: it is of order $K^{-1/2}$ for synapses chosen without regard to $M$, and reaches $\pm2$ when they lie along the extreme eigenvectors of the block. The branch input is a sum of many weakly correlated bits with weights of order $K^{-1/2}$, and we take it to be Gaussian (assumption D2 of Section~\ref{si:cap_approx}). For a Gaussian $g$ of zero mean and variance $v$, the leaky rectifier of Eq.~\ref{si:eq_psi} has mean
\begin{equation}
\SIE[\psi(g)]=c_\gamma\big(\sqrt v-1\big),\qquad c_\gamma=\frac{1-\gamma}{\sqrt{2\pi}\,\sigma_\gamma},
\label{si:eq_psimean}
\end{equation}
with $c_0=0.683$ and $c_1=0$. A linear branch has zero mean output whatever the variance of its input. A rectified branch has a larger mean output when its input is larger, because it passes the positive part of the input and suppresses the negative part. Inserting the variance of Eq.~\ref{si:eq_branchvar} and summing over the branches with their weights $a_{ir}=\epsilon_{ir}R^{-1/2}$, $\epsilon_{ir}=\pm1$,
\begin{equation}
\SIE\big[h_i(\bm x)\,|\,y\big]=y\,\ell_i,\qquad \ell_i=\frac{c_\gamma\,\delta}{2}\,\Omega_i,\qquad
\Omega_i=\frac1R\sum_{r=1}^{R}\epsilon_{ir}\,\Omega_{ir},
\label{si:eq_labelfield}
\end{equation}
up to corrections of order $R^{-1/2}$. The drive of neuron $i$ thus has a mean along the label, a \emph{label field} $\ell_i$, if the branches with positive weight are aligned with the directions in which the inputs of class $y=+1$ vary more ($\Omega_{ir}>0$) and the branches with negative weight with the directions in which those of class $y=-1$ vary more ($\Omega_{ir}<0$). The neuron then compares two variances, which is a quadratic function of the input. Three remarks:
\begin{itemize}
\item No rescaling of $\delta$ with $R$ is needed. Each branch changes its mean output by order $R^{-1/2}$ only, but the $R$ branches add coherently, and with the weights of order $R^{-1/2}$ the sum is of order one.
\item The fluctuations of the drive are unchanged at large $R$. The variance of each branch output, and its covariance between two sets of synapses, change by a relative amount of order $R^{-1/2}$ with a sign that alternates with $\epsilon_{ir}$, so the covariance $\Gamma_\gamma$ of Eq.~\ref{si:eq_kernel} and the metric of Eq.~\ref{si:eq_dist} are those of independent inputs. The correlations between the inputs of different branches would change the variance of the drive in a class-dependent way; this is a separate kind of alignment, which we set to zero and test below.
\item In the frame of the input bit the label field appears as $\xi\,\ell_i$, with $\xi=y\,x_i$ the label in that frame, as in Section~\ref{si:cap_readout}: the bit $x_i$ is independent of the other bits up to correlations of order $N^{-1/2}$, and the fluctuating part of the drive is Gaussian and therefore symmetric.
\end{itemize}

\textbf{Later states.} The drives $F_t$ with $t\ge1$ are produced by the states $\bm s^t$, whose correlations must be specified. Writing $s_j^t=\rho_{0t}\,x_j+(\text{remainder})$, with $\rho_{0t}$ the overlap between $\bm s^t$ and the input, we keep the correlations that the state inherits from the input and neglect those of the remainder (assumption D4):
\begin{equation}
\SIE\big[s_j^ts_k^t\,|\,y\big]-m_t^2\simeq\rho_{0t}^2\;y\,\delta\,M_{jk}\qquad(j\ne k).
\end{equation}
With zero-sum synapses the branch inputs are centered and have variance $v_t=1-m_t^2$ (Section~\ref{si:cap_readout}); the relative change of this variance is $y\delta\rho_{0t}^2\Omega_{ir}/(v_t\sqrt R)$, and by Eq.~\ref{si:eq_psimean}, with $\sqrt v$ now multiplying the whole branch output, the drive produced by $\bm s^t$ has the label field
\begin{equation}
\ell_i\,r_t,\qquad r_0=1,\qquad r_t=\frac{\rho_{0t}^2}{\sqrt{1-m_t^2}}\quad(t\ge1).
\label{si:eq_rt}
\end{equation}
The first update, which uses the input itself, is treated without this approximation. For $T=1$ it enters only the condition that the state reached is a fixed point.

\textbf{Cost of the alignment.} Aligned synapses are rarer than generic ones. To count them, collect the synapses of neuron $i$ in one vector $\bm w$, with $w_j=\sqrt K\,J_{irj}$ for $j\in B_{ir}$, so that $|\bm w|^2=N-1$, and write $\Omega_i=\bm w^{\!\top}\mathcal D_i\,\bm w/N$, where $\mathcal D_i$ is block diagonal, with the block of branch $r$ equal to $\epsilon_{ir}\sqrt R$ times the block of $M$. The entries of $\mathcal D_i$ are Gaussian with variance $R/N$ inside the blocks. In the replica calculation of Section~\ref{si:cap_IR} the matrix $M$ is part of the quenched disorder, and for replicas $\bm w^{(a)}$ of the synapses with overlaps $Q_{ab}$, taken equal on all the branches,
\begin{equation}
\SIE_M\Big[\exp\Big(\frac\tau2\sum_a(\bm w^{(a)})^{\!\top}\mathcal D_i\bm w^{(a)}\Big)\Big]=\exp\Big(\frac{N\tau^2}{4}\operatorname{tr}Q^2\Big).
\end{equation}
Imposing $\Omega_i=\Omega$ on each of the $n_{\mathrm{tot}}$ replicas with the conjugate variable $\tau$ multiplies the replicated volume by $\exp[-N\tau n_{\mathrm{tot}}\Omega/2+N\tau^2\operatorname{tr}Q^2/4]$, which at its stationary point $\tau=n_{\mathrm{tot}}\Omega/\operatorname{tr}Q^2$ equals $\exp[-Nn_{\mathrm{tot}}^2\Omega^2/(4\operatorname{tr}Q^2)]$. For a single vector this is the statement that $\Omega_i$ is Gaussian with variance $2/N$ over random synapses. With the overlaps of Section~\ref{si:cap_IR} (one within a replica, $1-n\chi$ inside a cell, $Q_0$ between cells) one finds $\operatorname{tr}Q^2/n_{\mathrm{tot}}=n\,(1+2\chi-Q_0^2)$ to leading order in $n$, and the entropic term of Eq.~\ref{si:eq_GS} becomes
\begin{equation}
G_S(Q_0,\chi)\ \longrightarrow\ G_S(Q_0,\chi)-\frac{\Omega^2}{4\,(1+2\chi-Q_0^2)} .
\label{si:eq_GSOmega}
\end{equation}
The cost is of order one per synapse, the same order as the count. It stays finite as $n\to0$: the alignment is a property of the cell, paid once, while its benefit is collected on every input. Eq.~\ref{si:eq_GSOmega} holds as long as the synapses do not concentrate on the extreme eigenvectors of the blocks, which requires $\Omega\,(1+\chi-Q_0)<1+2\chi-Q_0^2$; at all the points computed the left-hand side is at most 0.7 of the right-hand side.

\textbf{The count.} We take the same alignment $\Omega$ for all neurons (assumption D3). The IR entropy is the functional of Sections~\ref{si:cap_IR} and~\ref{si:cap_readout} with the entropic term of Eq.~\ref{si:eq_GSOmega} and with every drive shifted by its label field,
\begin{equation}
\Sigma_{\mathrm{IR}}(\alpha,\delta)=\max_{\Omega}\ \min_{Q_0,\chi}\ \SIextr\Big\{G_S(Q_0,\chi)-\frac{\Omega^2}{4(1+2\chi-Q_0^2)}+\alpha\,\big[\Psi_r(\ell)-\dots\big]\Big\},\qquad
\ell=\frac{c_\gamma\,\delta}{2}\,\Omega,
\label{si:eq_SigmaDelta}
\end{equation}
where $\Psi_r(\ell)$ is the energetic term of Section~\ref{si:cap_readout} with the argument of $I_{\hat{\bm s}}$ replaced by $\xi\,(\hat\psi_1\hat C\bm\nu+\ell\,\bm r)$, $\bm r=(r_0,\dots,r_T)$, and the dots stand for the same multiplier terms as there. The alignment is a property of the synapses, so it is optimized like the other order parameters; its stationarity condition is
\begin{equation}
\frac{\Omega}{2\,(1+2\chi-Q_0^2)}=\alpha\,\frac{c_\gamma\,\delta}{2}\,\frac{\partial\Psi_r}{\partial\ell},
\end{equation}
the marginal entropy cost on the left and the marginal gain on the right. Four consequences:
\begin{itemize}
\item For $\delta=0$ or $\gamma=1$ the right-hand side vanishes, $\Omega=0$, and the count is that of the previous sections.
\item For small $\delta$ the alignment is proportional to $\delta$ and the gain in capacity to $\delta^2$.
\item The label field helps only through the readout. Without a readout margin the constraints on the hidden neurons do not involve the label, $\Psi_r$ is even in $\ell$, and $\Omega=0$ is a stationary point; we did not examine its stability there, and all the results below are for $k_{\mathrm{out}}>0$.
\item $\alpha_c(\delta)$ is the zero of $\Sigma_{\mathrm{IR}}(\alpha,\delta)$. Near this zero $\Sigma_{\mathrm{IR}}$ is close to linear in $\alpha$ (at $T=2$, $k_0=0$, $k_{\mathrm{out}}=0.2$ its slope is $-0.111$ at $\delta=0$ and $-0.096$ at $\delta=0.3$).
\end{itemize}

\textbf{Linear branches.} For $\gamma=1$ and no thresholds, every update is an odd function of the state and of the input, so the map from the input to the trajectory is odd: $\bm x\to-\bm x$ reverses all the states. The distribution of the inputs within a class is even. A mean of a drive along the label would have to be odd in $\bm x$ and nonzero on average over an even distribution, which is impossible: there is no label field at any $T$, and the sign nonlinearity of the neurons does not help, because it is odd as well. What remains possible are effects of even order in $\delta$, in which an alignment of the synapses with $M$ changes the drives in opposite ways for the two classes. We examined two, for both slopes, at the 16 saddle points with $T=1,2$, $k_0=0$ and 0.5, $k_{\mathrm{out}}=0.2$ and 0.3. In both the terms of first order cancel between the classes, so that the benefit and the entropy cost are of the same order in the alignment and the question is whether the unaligned solution is stable:
\begin{itemize}
\item \emph{Alignment with the neuron's own row of $M$.} If a fraction $p$ of the squared norm of the synapses of neuron $i$ lies along $(M_{ij})_j$, the drives in the frame of the input bit shift by $y\,\delta\,\hat\psi_1\sqrt p\;\bm r$, towards the input bit for one class and away from it for the other. To first order in $p$ the entropy changes by $p\,[-1/(2B)+\frac\alpha2\delta^2\hat\psi_1^2H]$, with $B=1-Q_0+\chi$ and $H=\bm r^{\!\top}\SIE[\nabla\nabla\log\mathcal Z]\,\bm r$ the curvature of the energetic term under a uniform shift of the drives. $H$ is negative at 12 points; where it is positive ($T=2$, $k_0=0.5$) the bracket would change sign only at $\delta\ge1.7$, far outside the range $\delta\le1/\pi$.
\item \emph{Class-dependent variance of the drives.} If the whole synaptic vector is aligned with $M$, including the terms between different branches, with $\Omega^\times=\bm w^{\!\top}M\bm w/N$ proportional to the overlap for every pair of replicas, the covariances of the drives are multiplied by $1+y\,\delta\,\hat\psi_1^2\Omega^\times$ along $\bm r$. The entropy changes by $(\Omega^\times)^2[-\frac14+\frac\alpha2\delta^2H_v]$, with $H_v$ the second derivative of the energetic term with respect to this change of variance. We find $2\alpha H_v$ between $-0.8$ and $-2.1$ for $\gamma=1$ and between $-0.1$ and $-0.6$ for $\gamma=0$: a class-dependent variance lowers the count at every $\delta$.
\end{itemize}
Within these tests the capacity of linear branches does not depend on $\delta$, to second order included, and the unaligned starting point of the calculation for the rectifier is stable in the same two directions. The tests do not cover a general dependence of $\Omega^\times$ on the pair of replicas.

\textbf{Checks.} At $\delta=0$ the code returns the values of Section~\ref{si:cap_readout} to all digits. The stationarity conditions are satisfied to $10^{-8}$. The label field of Eq.~\ref{si:eq_labelfield} was compared with a direct simulation of one neuron ($N=4096$, $R=64$, $4\times10^5$ inputs per class, synapses with a prescribed alignment): for $\gamma=0$ and binary inputs generated by Eq.~\ref{si:eq_inputs}, the measured and predicted fields are $0.0193$ and $0.0202$, $0.0662$ and $0.0668$, $0.0407$ and $0.0388$, $0.1370$ and $0.1348$ (statistical error $0.0011$) at four combinations of $\delta$ and $\Omega_i$; for $\gamma=1$ the measured field is zero within the error. For synapses drawn at random, $N\operatorname{Var}(\Omega_i)=2.06$, against the value 2 that underlies Eq.~\ref{si:eq_GSOmega}.

\begin{figure}[ht]
\centering
\includegraphics[width=0.70\linewidth]{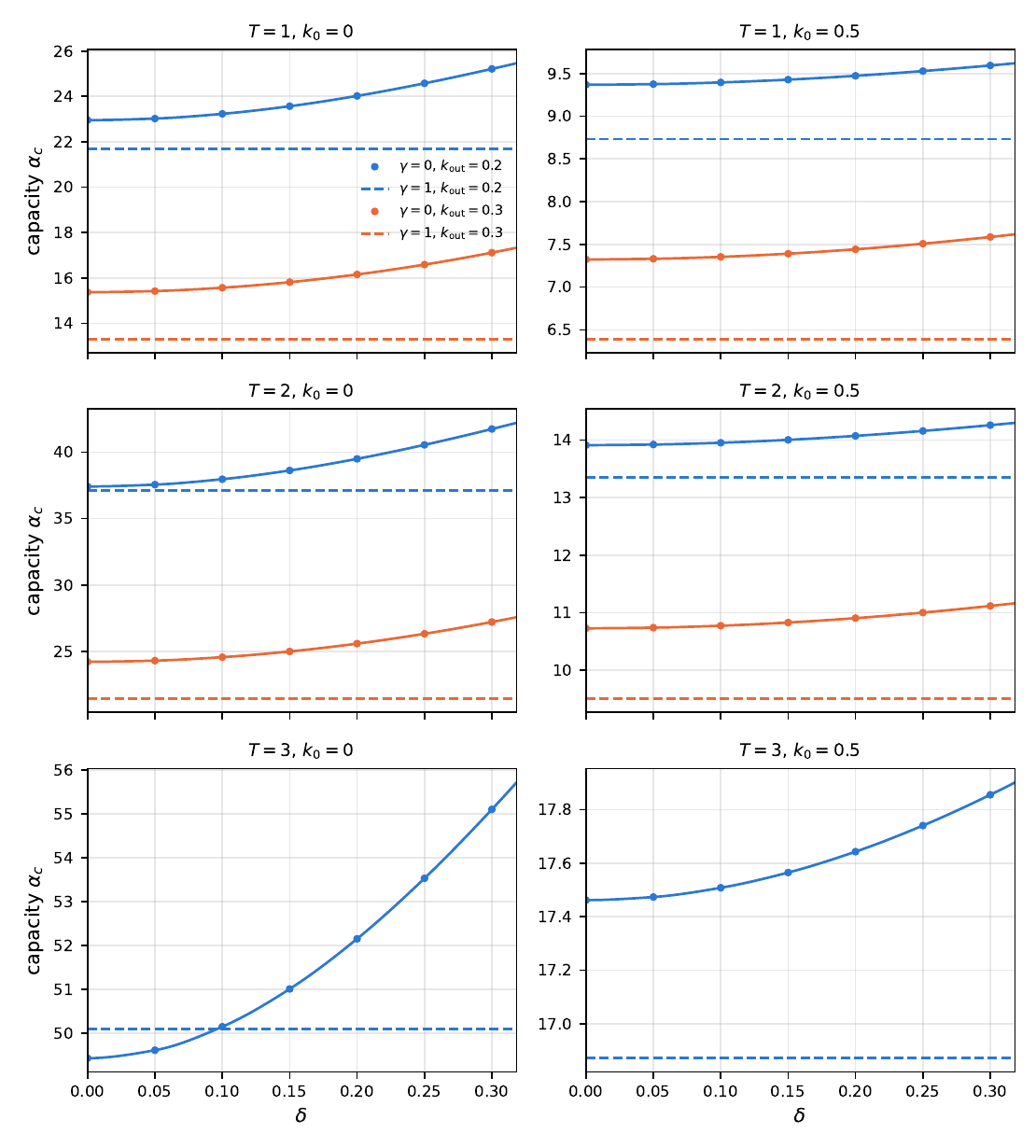}
\caption{\textbf{Capacity against the strength of the class-dependent correlations.} Capacity per neuron (IR entropy) against $\delta$ at $\lambda_x=0.25$, $J_D=0.6$ and large $R$, for $T=1$ (top) and $T=2$ (bottom), $k_0=0$ (left) and $k_0=0.5$ (right), and readout margins $k_{\mathrm{out}}=0.2$ and 0.3 (colors). Solid lines with markers: rectifier ($\gamma=0$); dashed: linear branches ($\gamma=1$), which do not depend on $\delta$. The axis ends at $\delta=1/\pi$, the largest value for which the inputs of Eq.~\ref{si:eq_inputs} exist; the last point of each curve is interpolated between computed points at $\delta=0.3$ and 0.35.}
\label{si:fig_delta}
\end{figure}

\textbf{Results} (Table~\ref{si:tab_delta} and Fig.~\ref{si:fig_delta}). For linear branches $\alpha_c$ is the value at $\delta=0$. For the rectifier it grows with $\delta$, faster at small fixed-point margins and at larger readout margins. At $T=2$, $k_{\mathrm{out}}=0.2$ and $\delta=0.3$ the ratio between the two capacities is 1.12 at $k_0=0$ (1.01 at $\delta=0$) and 1.07 at $k_0=0.5$ (1.04 at $\delta=0$); at $k_{\mathrm{out}}=0.3$ it is 1.27 and 1.17. The optimal alignment at $\delta=0.3$ is $\Omega=0.5$--$1.0$ and the label field $\ell=0.05$--$0.10$, to be compared with drives of unit variance. One and two updates give similar relative gains. At the margins of the main text, $k_0=k_{\mathrm{out}}=0.2$, where the two kinds of branches are close at $\delta=0$, the capacity of the rectifier grows from 25.41 to 27.05 at $\delta=0.3$ and 27.23 at $\delta=1/\pi$ for $T=2$, and from 33.19 to 35.32 and 35.57 for $T=3$, against 25.11 and 33.39 for linear branches; for $T=3$ the rectifier is ahead from $\delta\approx0.09$ on. This is the statement of the main text that rectified branches store more when the label is carried only by the correlations of the inputs.

\begin{table}[ht]
\centering
\caption{IR entropy with class-dependent correlations of the inputs (Section~\ref{si:cap_delta}) at $\lambda_x=0.25$, $J_D=0.6$ and large $R$: capacity per neuron for linear branches (any $\delta$) and for the rectifier at $\delta=0,\dots,0.3$ (the inputs of Eq.~\ref{si:eq_inputs} exist for $\delta\le1/\pi\approx0.318$).}
\label{si:tab_delta}
\small
\begin{tabular}{rrr|r|rrrr}
 & & & $\gamma=1$ & \multicolumn{4}{c}{$\gamma=0$, $\delta=$}\\
$T$ & $k_0$ & $k_{\mathrm{out}}$ & any $\delta$ & 0 & 0.1 & 0.2 & 0.3\\
\hline
1 & 0 & 0.2 & 21.69 & 22.95 & 23.23 & 24.02 & 25.21\\
1 & 0 & 0.3 & 13.31 & 15.37 & 15.57 & 16.15 & 17.12\\
1 & 0.5 & 0.2 & 8.73 & 9.37 & 9.40 & 9.47 & 9.59\\
1 & 0.5 & 0.3 & 6.39 & 7.32 & 7.35 & 7.44 & 7.59\\
2 & 0 & 0.2 & 37.14 & 37.42 & 37.97 & 39.50 & 41.74\\
2 & 0.1 & 0.2 & 30.70 & 30.92 & 31.26 & 32.21 & 33.61\\
2 & 0.2 & 0.2 & 25.11 & 25.41 & 25.61 & 26.19 & 27.05\\
2 & 0.3 & 0.2 & 20.40 & 20.81 & 20.93 & 21.27 & 21.79\\
2 & 0.4 & 0.2 & 16.51 & 17.01 & 17.08 & 17.28 & 17.59\\
2 & 0.5 & 0.2 & 13.35 & 13.91 & 13.95 & 14.07 & 14.26\\
2 & 0 & 0.3 & 21.46 & 24.23 & 24.58 & 25.60 & 27.22\\
2 & 0.5 & 0.3 & 9.51 & 10.73 & 10.77 & 10.91 & 11.12\\
3 & 0.2 & 0.2 & 33.39 & 33.19 & 33.45 & 34.20 & 35.32\\
\end{tabular}
\end{table}

\subsection{Negative fixed-point margin}
\label{si:cap_negk}

For $k_0<0$ the trajectories are still fixed by the sign updates, so the cells remain disjoint, but they are generally not convex. At $(\lambda_x,J_D,k_0)=(0.5,0.5,-0.5)$, linear branches / rectifier: plain RS 708.7 / 674.9 ($T=1$) and 3559 / 2291 ($T=2$); annealed level 248.6 / 194.3, 644.5 / 386.8 and 1328 / 598.9 ($T=1,2,3$); IR entropy 636.3 / 382.5 ($T=2$). Replica symmetry inside non-convex cells is an approximation, probably an overestimate, as for the perceptron with negative margin.

\subsection{Stability of the count and replica-symmetry breaking over the cells}
\label{si:cap_breaking}

The capacity of the main text assumes one overlap $Q_0$ and one matrix $\rho^0$ between any two cells (assumption B3 of Section~\ref{si:cap_approx}). This section tests the assumption at the parameters of Fig.~\ref{fig:capacity} of the main text, $\lambda_x=0.25$, $J_D=0.6$, $k_0=0.2$ and $\delta=0$: first against small differences between pairs of cells, then against a different organization of the cells, and finally by computing the capacity when the symmetry over the cells is broken at one step. The outcome is that for $T=3$ and small readout margins the symmetric count is the minimum up to its capacity, and that elsewhere one step of breaking lowers $\alpha_c$ by at most 2.3\% at $T=1$ and 0.3\% at $T=3$.

\textbf{Local stability.} The quantities carried by a pair of different cells $(c,c')$ are the overlap of the synapses, the overlaps of the states and their conjugates. We perturb them,
\begin{equation}
Q^{cc'}=Q_0+q^{cc'},\qquad\rho^{cc'}_{tt'}=\rho^0_{tt'}+\varrho^{cc'}_{tt'},\qquad\hat U^{cc'}_{tt'}=\hat U_{tt'}+\hat u^{cc'}_{tt'}\qquad(t,t'=1,\dots,T),
\label{si:eq_pert}
\end{equation}
each with zero sum over $c'\ne c$ for every cell $c$: these are the perturbations that change the pairs relative to each other without changing any cell on average~\cite{dealmeida1978}. The overlaps inside a cell, the magnetizations and the multipliers are carried by one cell and are not perturbed. To second order the exponent of the replicated count, per $N^2$, changes by one half of the sum over the pairs $c<c'$ of $\mathfrak Q\big(q^{cc'},\varrho^{cc'},\hat u^{cc'}\big)$, with
\begin{equation}
\mathfrak Q(q,\varrho,\hat u)=-\frac{q^2}{B^2}+\alpha\Big\{-2\,\hat u\!:\!\varrho+\SIE\operatorname{tr}\big[\varepsilon^{\!\top}\mathcal H\,\varepsilon\,\mathcal H\big]+q^2\,J\!:\!K''+2\,q\,\big(J\circ G-\bm\nu\bm\nu^{\!\top}\big)\!:\!\varrho+\big(J\circ L\big)\!:\!\big(\varrho\circ\varrho\big)\Big\},
\label{si:eq_Qform}
\end{equation}
\begin{equation}
\begin{gathered}
\varepsilon=\begin{pmatrix}K'q+\Lambda\circ\varrho&0\\ 0&\hat u\end{pmatrix},\qquad
K'_{tt'}=T^0_{\perp,tt'}\,\Gamma_\gamma'(u_{tt'}),\qquad \Lambda_{tt'}=Q_0\,\Gamma_\gamma'(u_{tt'}),\\
K''_{tt'}=\frac{(T^0_{\perp,tt'})^2}{\sqrt{v_tv_{t'}}}\,\Gamma_\gamma''(u_{tt'}),\qquad
G_{tt'}=\Gamma_\gamma'(u_{tt'})+u_{tt'}\Gamma_\gamma''(u_{tt'}),\qquad
L_{tt'}=\frac{Q_0^2}{\sqrt{v_tv_{t'}}}\,\Gamma_\gamma''(u_{tt'}).
\end{gathered}
\end{equation}
Here $B=1-Q_0+\chi$; $\mathcal Z(\bm F^0,\bm h)$ is the sum over the types inside the logarithm of the energetic term (Eq.~\ref{si:eq_Psi}, with the changes of Section~\ref{si:cap_readout}), and $\mathcal H$ is the matrix of the second derivatives of $\log\mathcal Z$ with respect to its $2T+1$ arguments; $\SIE$ is the average over $\xi$, $\bm F^0$ and $\bm h$, $J=\SIE[\nabla\log\mathcal Z\,\nabla\log\mathcal Z^{\!\top}]$ as in Section~\ref{si:cap_IR}, $u_{tt'}=Q_0T^0_{\perp,tt'}/\sqrt{v_tv_{t'}}$ as in Section~\ref{si:cap_readout}, and $\varrho_{tt'}$ is taken to vanish when $t=0$ or $t'=0$. The first term of $\mathfrak Q$ is entropic. The trace is the response of one cell to a change of what the cells share, squared and averaged. The terms with $K''$ and $L$ come from the curvature of the kernel and vanish for linear branches, and the term with $\bm\nu\bm\nu^{\!\top}$ is the only one that the readout adds.

The overlap $q$ belongs to a neuron, and $\varrho$ and $\hat u$ to an input. The perturbations are therefore of three kinds: those of single neurons at fixed states, those of single inputs at fixed synapses, and the collective ones, in which the overlaps of the synapses of all the neurons and the overlaps of the states on all the inputs change together; the term of $\mathfrak Q$ that mixes $q$ with $\varrho$ and $\hat u$ acts only on the averages over the neurons and over the inputs. The conjugate variables $\hat u$ are eliminated at their stationary value. Writing $\mathfrak Q=\bm p^{\!\top}\mathsf A\,\bm p+2\,\bm p^{\!\top}\mathsf E\,\hat u+\hat u^{\!\top}\mathsf C\,\hat u$ with $\bm p=(q,\varrho)$, and $\mathsf S=\mathsf A-\mathsf E\,\mathsf C^{-1}\mathsf E^{\!\top}$, the symmetric count is locally stable if
\begin{equation}
x_{\mathrm n}\equiv\alpha\,B^2\Big\{\SIE\operatorname{tr}\big[K'\mathcal H_{FF}K'\mathcal H_{FF}\big]+J\!:\!K''\Big\}<1,\qquad
x_{\mathrm c}\equiv1+B^2\Big[\mathsf S_{qq}-\mathsf S_{q\varrho}\,\mathsf S_{\varrho\varrho}^{-1}\,\mathsf S_{\varrho q}\Big]<1,
\label{si:eq_xc}
\end{equation}
where $\mathcal H_{FF}$ is the block of $\mathcal H$ in $\bm F^0$. The first condition concerns single neurons; it has the form of Eq.~\ref{si:eq_AT}, with $B$ in place of $1-Q$ and the response of the center of a cell in place of that of a replica. The second is the collective one, written for $\mathsf S_{\varrho\varrho}$ negative definite (which is the condition for single inputs): it includes the fact that, when the synapses of two cells become more similar, so do their states, on which all the neurons depend. Checks: the same sums give the second derivatives of the symmetric functional, which agree with finite differences to $10^{-6}$ for $T=1$ and to $1.5\times10^{-4}$ for $T=2$; at $x_{\mathrm c}=1$ the matrix of $\mathfrak Q$ changes signature from $(T^2,T^2+1)$ to $(T^2+1,T^2)$; and an independent evaluation from the second derivatives of the one-step functional below gives $x_{\mathrm c}=1.007$, 0.968 and 0.690 against 1.005, 0.969 and 0.691 at three points for $T=1$. Gauss--Hermite nodes are sufficient here: $x_{\mathrm c}$ changes by less than $10^{-3}$ between 6 and 40 nodes per dimension for $T=1$, and for $T=3$ the values with 6 nodes and with $2^{13}$ quasi-random points agree to $2\times10^{-4}$.

\textbf{Results of the local test} (Tables~\ref{si:tab_break1} and~\ref{si:tab_break3}). Without a readout margin the count is locally stable up to its capacity, and more updates stabilize it: at the capacity $x_{\mathrm c}=0.97$, 0.84 and 0.76 for $T=1,2,3$ with linear branches and 0.69, 0.64 and 0.58 with the rectifier. For $T=1$ it stays stable at the other fixed-point margins ($x_{\mathrm c}=0.903$ and 0.812 at $k_0=0.5$ and 1 for linear branches, 0.705, 0.657 and 0.608 at $k_0=0$, 0.5 and 1 for the rectifier), except for linear branches at $k_0=0$, where it is marginal ($x_{\mathrm c}=1.005$; the collective condition fails at $\alpha=38.81$, against a capacity of 38.93). Both indicators grow with the readout margin. For $T=3$ the condition for single neurons holds at the capacity at every margin ($x_{\mathrm n}$ grows from 0.12 to 0.90 for linear branches and from 0.14 to 0.98 for the rectifier between $k_{\mathrm{out}}=0$ and 0.4). The collective indicator reaches one at the capacity at $k_{\mathrm{out}}=0.038$ and 0.133 for $T=1$ (linear branches and rectifier), 0.099 and 0.163 for $T=2$, and about 0.16 and 0.22 for $T=3$. For larger margins the count becomes locally unstable at a load $\alpha_{\mathrm{inst}}<\alpha_c$. The instability is deep for few updates, down to $0.64\,\alpha_c$ for $T=1$ and to $0.73\,\alpha_c$ for $T=2$ (where $\alpha_{\mathrm{inst}}/\alpha_c=0.902$, 0.823, 0.767, 0.734, 0.736 and 0.790 at $k_{\mathrm{out}}=0.15$, 0.2, \dots, 0.4 for linear branches and 0.910, 0.818, 0.757, 0.726 and 0.735 at $k_{\mathrm{out}}=0.2$, 0.25, \dots, 0.4 for the rectifier), and shallow for $T=3$: at most 7\% below the capacity for linear branches, which are stable again at $k_{\mathrm{out}}=0.4$, and 10\% for the rectifier. In all cases it is the collective condition that fails first.

\begin{table}[ht]
\centering
\caption{Breaking of the symmetry over the cells against the readout margin at $T=1$, $\lambda_x=0.25$, $J_D=0.6$, $k_0=0.2$ and large $R$. $\alpha_c$: capacity of the symmetric count; $\alpha_{\mathrm{inst}}/\alpha_c$: load of its local instability ($x_{\mathrm c}=1$) in units of the capacity, 1 where the count is locally stable up to its capacity (a dash: unstable, load not computed); $\alpha_c^{(1)}$: one-step capacity, and its distance $1-\alpha_c^{(1)}/\alpha_c$ from $\alpha_c$.}
\label{si:tab_break1}
\small
\begin{tabular}{r|rrrr|rrrr}
 & \multicolumn{4}{c|}{linear branches ($\gamma=1$)} & \multicolumn{4}{c}{rectifier ($\gamma=0$)}\\
$k_{\mathrm{out}}$ & $\alpha_c$ & $\alpha_{\mathrm{inst}}/\alpha_c$ & $\alpha_c^{(1)}$ & change & $\alpha_c$ & $\alpha_{\mathrm{inst}}/\alpha_c$ & $\alpha_c^{(1)}$ & change\\
\hline
0 & 23.67 & 1 & 23.484 & 0.78\% & 22.45 & 1 & 22.429 & 0.07\% \\
0.05 & 22.92 & -- & 22.722 & 0.85\% & 21.92 & 1 & 21.903 & 0.10\% \\
0.1 & 20.90 & 0.917 & 20.676 & 1.06\% & 20.48 & 1 & 20.445 & 0.18\% \\
0.15 & 18.15 & 0.834 & 17.904 & 1.38\% & 18.42 & 0.958 & 18.355 & 0.35\% \\
0.2 & 15.24 & 0.758 & 14.976 & 1.74\% & 16.09 & 0.844 & 15.985 & 0.63\% \\
0.25 & 12.53 & 0.692 & 12.275 & 2.04\% & 13.76 & 0.751 & 13.629 & 0.97\% \\
0.3 & 10.20 & 0.635 & 9.969 & 2.22\% & 11.62 & 0.682 & 11.473 & 1.30\% \\
0.35 & 8.27 & 0.669 & 8.081 & 2.27\% & 9.75 & 0.657 & 9.604 & 1.53\% \\
0.4 & 6.72 & 0.714 & 6.568 & 2.20\% & 8.17 & 0.686 & 8.031 & 1.65\% \\
\end{tabular}
\end{table}

\begin{table}[ht]
\centering
\caption{Breaking of the symmetry over the cells against the readout margin at $T=3$, $\lambda_x=0.25$, $J_D=0.6$, $k_0=0.2$ and large $R$. $\alpha_c$: capacity of the symmetric count; $x_{\mathrm c}$: collective indicator at the capacity (stable below one); $\alpha_{\mathrm{inst}}$: load of the local instability, where it lies below the capacity; $\alpha_{\mathrm d}$: onset of the breaking, the load at which the minimum of the two-cell potential vanishes; $\alpha_c^{(1)}$: one-step capacity, and its distance from $\alpha_c$. A dash in the last three columns: the potential is positive and the symmetric count is the minimum up to its capacity. $^*$: overlaps inside a cell released by the second-order estimate described in the text. At $k_{\mathrm{out}}=0.175$ and 0.225 (linear branches), $\alpha_c^{(1)}=37.595^*$ and $29.483^*$ (0.035\% and 0.14\%); at 0.225 (rectifier), $30.288^*$ (0.002\%).}
\label{si:tab_break3}
\footnotesize
\begin{tabular}{r|rrrrrr|rrrrrr}
 & \multicolumn{6}{c|}{linear branches ($\gamma=1$)} & \multicolumn{6}{c}{rectifier ($\gamma=0$)}\\
$k_{\mathrm{out}}$ & $\alpha_c$ & $x_{\mathrm c}$ & $\alpha_{\mathrm{inst}}$ & $\alpha_{\mathrm d}$ & $\alpha_c^{(1)}$ & change & $\alpha_c$ & $x_{\mathrm c}$ & $\alpha_{\mathrm{inst}}$ & $\alpha_{\mathrm d}$ & $\alpha_c^{(1)}$ & change\\
\hline
0 & 61.41 & 0.76 & -- & -- & -- & -- & 50.45 & 0.58 & -- & -- & -- & -- \\
0.025 & 60.67 & 0.77 & -- & -- & -- & -- & 50.06 & 0.59 & -- & -- & -- & -- \\
0.05 & 58.53 & 0.80 & -- & -- & -- & -- & 48.93 & 0.62 & -- & -- & -- & -- \\
0.1 & 51.21 & 0.88 & -- & -- & -- & -- & 44.82 & 0.72 & -- & -- & -- & -- \\
0.15 & 42.10 & 0.98 & -- & 40.99 & 42.100$^*$ & 0.006\% & 39.21 & 0.84 & -- & -- & -- & -- \\
0.2 & 33.39 & 1.05 & 32.06 & 30.50 & 33.359$^*$ & 0.083\% & 33.19 & 0.96 & -- & -- & -- & -- \\
0.25 & 26.06 & 1.09 & 24.36 & 23.04 & 26.004$^*$ & 0.20\% & 27.54 & 1.06 & 26.27 & 26.17 & 27.534$^*$ & 0.015\% \\
0.3 & 20.28 & 1.08 & 18.97 & 17.81 & 20.221 & 0.28\% & 22.61 & 1.12 & 20.67 & 20.62 & 22.599 & 0.060\% \\
0.35 & 15.86 & 1.05 & 15.24 & 14.06 & 15.812$^*$ & 0.28\% & 18.51 & 1.14 & 16.73 & 16.62 & 18.487 & 0.10\% \\
0.4 & 12.51 & 0.98 & -- & 11.33 & 12.479 & 0.23\% & 15.16 & 1.12 & 13.94 & 13.71 & 15.148 & 0.11\% \\
\end{tabular}
\end{table}

\textbf{A discontinuous breaking: the two-cell potential.} A solution can also be lost without any local sign, if an organization of the cells far from the symmetric one gives a lower value of the functional. We look for it at one step of breaking over the cells. The cells are grouped in families of $\vartheta$ cells ($0<\vartheta\le1$ after continuation). Two cells of the same family have synaptic overlap $Q_a$ and state overlaps $\rho^a$, with conjugate $\hat U^a$; two cells of different families have $Q_0$, $\rho^0$ and $\hat U$ as before. With $D=1+\chi$ and $E=D-Q_a+\vartheta\,(Q_a-Q_0)$, the entropic term and the functional are
\begin{equation}
\begin{gathered}
G_1=-\frac12\log\chi+\frac12\Big[\Big(1-\frac1\vartheta\Big)\log(D-Q_a)+\frac1\vartheta\log E+\frac{Q_0}{E}\Big],\\
\Psi_1=\frac1\vartheta\,\SIE_{\xi,\bm F^0,\bm h}\Big[\log\SIE_{\bm F^1,\bm h^1}\Big[\mathcal Z_a\big(\bm F^0+\bm F^1,\bm h+\bm h^1\big)^{\vartheta}\Big]\Big],\\
\Sigma_1=G_1+\alpha\Big[\Psi_1-\lambda\cdot\rho-\bm\lambda_m\cdot\bm m-\frac12\operatorname{tr}\hat U^a+\frac{1-\vartheta}{2}\,\hat U^a\!:\!\rho^a+\frac\vartheta2\,\hat U\!:\!\rho^0\Big].
\end{gathered}
\label{si:eq_Sigma1}
\end{equation}
The drives of a cell now have three parts: $\bm F^0\sim\mathcal N(0,C^0)$ common to all the cells, $\bm F^1\sim\mathcal N(0,C^a-C^0)$ common to the cells of a family, and $\bm\eta\sim\mathcal N(0,C-C^a)$ proper to the cell, where $C^a$ is $C^0$ with $(Q_a,\rho^a)$ in place of $(Q_0,\rho^0)$; likewise $\bm h\sim\mathcal N(0,\hat U)$ and $\bm h^1\sim\mathcal N(0,\hat U^a-\hat U)$. $\mathcal Z_a$ is the sum $\mathcal Z$ with $\hat U^a$ in $\omega_{\hat{\bm s}}$ and with this private part, and the price and the shift of the zero sum of the linear drives are computed with $\hat C(\vartheta)=(1+\chi)\,T_\perp-(1-\vartheta)\,Q_aT^a_\perp-\vartheta\,Q_0T^0_\perp$, where $T^a_\perp$ is $T^0_\perp$ with $\rho^a$ in place of $\rho^0$. The factors $(1-\vartheta)/2$ and $\vartheta/2$ count the pairs of cells per cell inside a family and between families. The functional reduces to that of the symmetric count when the family variables equal the symmetric ones, and also at $\vartheta=1$ for every value of the family variables, since a family is then a single cell. Hence $\Sigma_1=\Sigma_{\mathrm{IR}}+(1-\vartheta)\,V+O\big((1-\vartheta)^2\big)$, with
\begin{equation}
\begin{aligned}
V=&-\frac12\Big[\log\frac{D-Q_a}{B}+\frac{Q_a-Q_0}{B}-\frac{Q_0\,(Q_a-Q_0)}{B^2}\Big]
-\alpha\,\Big[\mathcal E_1-\frac12\,\bm\nu^{\!\top}\big(Q_aT^a_\perp-Q_0T^0_\perp\big)\bm\nu\Big]\\
&+\frac\alpha2\,\big(\hat U^a\!:\!\rho^a-\hat U\!:\!\rho^0\big),\\
\mathcal E_1=&\ \SIE_{\xi,\bm F^0,\bm h}\Big[\frac{\SIE_1\big[\mathcal Z_a\log\mathcal Z_a\big]}{\SIE_1\big[\mathcal Z_a\big]}-\log\SIE_1\big[\mathcal Z_a\big]\Big]\ \ge0,
\end{aligned}
\label{si:eq_V}
\end{equation}
where $\SIE_1$ is the average over $\bm F^1$ and $\bm h^1$, and all the other variables are at their symmetric values. The family variables are fixed by stationarity: with $\langle\cdot\rangle_{\mathcal Z}$ the average over $\bm F^1,\bm h^1$ with the weight $\mathcal Z_a$, $\rho^a=\SIE\big\langle\langle\hat{\bm s}\rangle_*\langle\hat{\bm s}\rangle_*^{\!\top}\big\rangle_{\mathcal Z}$ and $\hat U^a_{tt'}=Q_a\big[\Gamma_\gamma'(u^a_{tt'})J^a_{tt'}-\nu_t\nu_{t'}\big]$, with $J^a=\SIE\big\langle\nabla\log\mathcal Z_a\nabla\log\mathcal Z_a^{\!\top}\big\rangle_{\mathcal Z}$.

$V$ is the cost of finding a second cell at overlap $Q_a$ from a typical one. The first bracket is the entropic price of confining its synapses, and $\alpha\,\mathcal E_1$ is what the inputs gain when the two cells share the part $\bm F^1$ of their drives. It is the analogue, for the cells, of the two-replica potential of glassy systems~\cite{franz1995recipes}. Its two ends are fixed: $V=0$ at $Q_a=Q_0$, and $V\to\Sigma_{\mathrm{IR}}$ for $Q_a\to1$, where the cells of a family coincide. Near the symmetric point $V\simeq(1-x_{\mathrm c})(Q_a-Q_0)^2/4B^2$, so the two tests are consistent. Since the functional is minimized over the overlaps of the synapses and over $\vartheta$, a negative $V$ at some $Q_a>Q_0$ means that the symmetric count is not the minimum, whatever its local stability. The load $\alpha_{\mathrm d}$ at which the minimum of $V$ over $Q_a$ first reaches zero is the onset of the breaking. At the onset the two entropies coincide and are positive; above it the entropy is lower than $\Sigma_{\mathrm{IR}}$. The corrected capacity therefore lies between $\alpha_{\mathrm d}$ and $\alpha_c$.

\begin{figure}[ht]
\centering
\includegraphics[width=0.70 \linewidth]{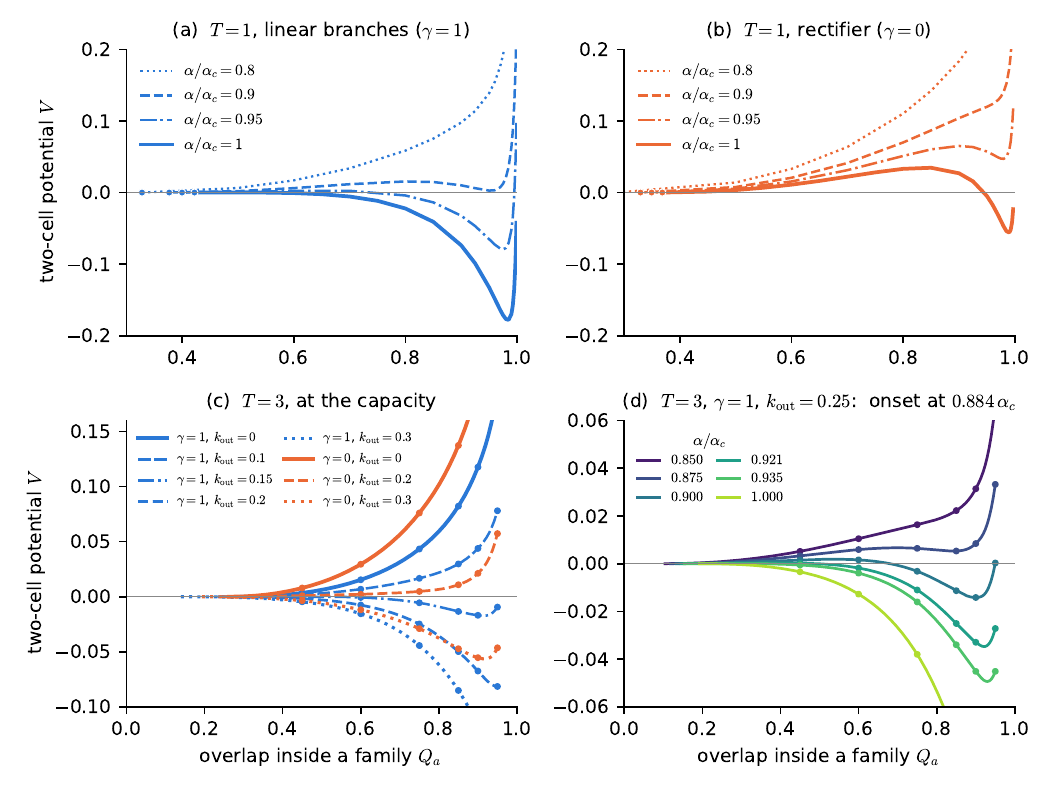}
\caption{\textbf{Two-cell potential of the count of the cells.} $V(Q_a)$ of Eq.~\ref{si:eq_V} at $\lambda_x=0.25$, $J_D=0.6$ and $k_0=0.2$, against the overlap $Q_a$ of the synapses of two cells of the same family. (a), (b): $T=1$ without a readout margin, for linear branches and the rectifier, at four loads in units of the capacity $\alpha_c$ of the symmetric count; the dot marks $Q_0$ at each load. (c): $T=3$ at the capacity, for several readout margins. (d): $T=3$, linear branches at $k_{\mathrm{out}}=0.25$, at loads around the onset. A negative value at some overlap means that the symmetric count is not the minimum of the one-step functional.}
\label{si:fig_potential}
\end{figure}

\textbf{Results for the potential} (Fig.~\ref{si:fig_potential}, Tables~\ref{si:tab_onestep} and~\ref{si:tab_break3}). For $T=1$ without a readout margin, the potential at $\alpha_c$ is negative at large overlaps for both kinds of branches, although the count is locally stable there ($x_{\mathrm c}=0.97$ and 0.69): the breaking is discontinuous. For linear branches $V$ is positive only up to $Q_a=0.51$ and its minimum is $-0.178$ at $Q_a=0.985$; for the rectifier it has a barrier of 0.035 at $Q_a=0.85$, changes sign at 0.94, and its minimum is $-0.056$ at 0.99. Beyond the minimum it rises again towards $\Sigma_{\mathrm{IR}}=0$. The onset is at $0.90\,\alpha_c$ for linear branches and at $0.97\,\alpha_c$ for the rectifier. For $T=2$ (linear branches, no readout margin, at $\alpha_c=42.21$) the potential increases with the overlap, to $+0.062$ at $Q_a=0.95$ and $+0.091$ at 0.99. For $T=3$ without a readout margin it is positive and increasing for both kinds of branches up to the largest overlap computed ($+0.39$ and $+0.57$ at $Q_a=0.99$). The state overlaps inside a family show why: at $Q_a=0.99$ two cells with almost the same synapses still differ in 3\% of their first states and in 5--6\% of the later ones, against 1.5\% for $T=1$, so that sharing the synapses gains less. With a readout margin the potential at the capacity decreases. For linear branches it is positive up to $k_{\mathrm{out}}=0.125$ and negative from 0.15 on, where the local test is still passed ($x_{\mathrm c}=0.98$); for the rectifier it is positive up to $k_{\mathrm{out}}=0.2$ and negative from 0.225 on. The onset leaves the capacity at $k_{\mathrm{out}}\simeq0.13$ for linear branches and 0.21 for the rectifier. For larger margins $\alpha_{\mathrm d}$ lies at 0.88--0.97 of $\alpha_c$ for linear branches, 5--8\% below the local instability and with the minimum of $V$ at $Q_a=0.85$--0.92, far from $Q_0$; for the rectifier it lies at 0.90--0.98 of $\alpha_c$, within 1.6\% of the local instability. At the margins not listed in Table~\ref{si:tab_break3}, $\alpha_{\mathrm d}=35.34$ and 26.41 for linear branches at $k_{\mathrm{out}}=0.175$ and 0.225, and 29.70 for the rectifier at 0.225. For $T=1$ and 2 with a readout margin the potential has not been computed, so a discontinuous onset may lie below the loads of the local instability.

\begin{table}[ht]
\centering
\caption{Discontinuous breaking over the cells at $T=1$, $\lambda_x=0.25$, $J_D=0.6$, without a readout margin. $\alpha_c$ and $x_{\mathrm c}$: capacity and collective indicator of the symmetric count. Potential of Eq.~\ref{si:eq_V} at $\alpha_c$: overlap above which it is negative, its minimum, and the overlap of the minimum. One-step solution at $\alpha_c$: the minimum of $\Sigma_1$ (Eq.~\ref{si:eq_Sigma1}) over $\vartheta$, $Q_a$, $Q_0$ and $\chi$, and the state overlap $\rho^a$ inside a family. $\alpha_c^{(1)}$: load at which that minimum vanishes, and its distance from $\alpha_c$.}
\label{si:tab_onestep}
\footnotesize\setlength{\tabcolsep}{4pt}
\begin{tabular}{rr|rr|rrr|rrrrr|rr}
 & & \multicolumn{2}{c|}{symmetric} & \multicolumn{3}{c|}{potential at $\alpha_c$} & \multicolumn{5}{c|}{one-step solution at $\alpha_c$} & \multicolumn{2}{c}{capacity}\\
$\gamma$ & $k_0$ & $\alpha_c$ & $x_{\mathrm c}$ & $V<0$ from & $\min V$ & at $Q_a$ & $\vartheta$ & $Q_a$ & $Q_0$ & $\rho^a$ & $\Sigma_1$ & $\alpha_c^{(1)}$ & change\\
\hline
1 & 0.2 & 23.67 & 0.969 & 0.51 & $-0.178$ & 0.985 & 0.72 & 0.991 & 0.376 & 0.975 & $-0.0306$ & 23.48 & 0.78\% \\
0 & 0.2 & 22.45 & 0.691 & 0.94 & $-0.056$ & 0.990 & 0.91 & 0.991 & 0.356 & 0.973 & $-0.0025$ & 22.43 & 0.07\% \\
1 & 0 & 38.93 & 1.005 & $Q_0$ & $-0.304$ & 0.990 & 0.64 & 0.995 & 0.379 & 0.976 & $-0.0723$ & 38.34 & 1.50\% \\
0 & 0 & 35.65 & 0.705 & 0.91 & $-0.144$ & 0.993 & 0.84 & 0.994 & 0.357 & 0.971 & $-0.0133$ & 35.53 & 0.32\% \\
\end{tabular}
\end{table}

\textbf{The one-step capacity.} Where the potential is negative, the count is the minimum of $\Sigma_1$ over $\vartheta$, $Q_a$, $Q_0$ and $\chi$, with all the other variables stationary, and the one-step capacity $\alpha_c^{(1)}$ is the load at which this minimum vanishes. The stationarity conditions are those of the symmetric count with two averages in place of one. With $\langle\cdot\rangle_\vartheta$ the average over $(\bm F^1,\bm h^1)$ with the weight $\mathcal Z_a^{\,\vartheta}$ and $\bm g=\nabla\log\mathcal Z_a$,
\begin{equation}
\begin{gathered}
\rho_{tt'}=\SIE\big\langle\langle\hat s_t\hat s_{t'}\rangle_*\big\rangle_\vartheta,\qquad
\rho^a=\SIE\big\langle\langle\hat{\bm s}\rangle_*\langle\hat{\bm s}\rangle_*^{\!\top}\big\rangle_\vartheta,\qquad
\rho^0=\SIE\Big[\big\langle\langle\hat{\bm s}\rangle_*\big\rangle_\vartheta\big\langle\langle\hat{\bm s}\rangle_*\big\rangle_\vartheta^{\!\top}\Big],\\
J^a=\SIE\big\langle\bm g\bm g^{\!\top}\big\rangle_\vartheta,\qquad J^0=\SIE\big[\langle\bm g\rangle_\vartheta\langle\bm g\rangle_\vartheta^{\!\top}\big],
\end{gathered}
\end{equation}
and $\hat U^a$ and $\hat U$ follow from $J^a$ and $J^0$ as in Section~\ref{si:cap_readout}: the average over the family part of the fields is outside the product for the overlaps inside a family and inside it for those between families.

For $T=1$ and $k_{\mathrm{out}}=0$ (Table~\ref{si:tab_onestep}) the minimum of $\Sigma_1$ at $\alpha_c$ is $-0.0306$ for linear branches and $-0.0025$ for the rectifier. The cells of a family have almost the same synapses ($Q_a=0.991$) and differ in the states of 1.3\% of the pairs of neuron and input ($\rho^a=0.975$ and 0.973), whereas two cells of different families differ in 22\% of them. The minimum vanishes at $\alpha_c^{(1)}=23.48$ and 22.43, which is 0.78\% and 0.07\% below $\alpha_c$; at $k_0=0$ the reductions are 1.5\% and 0.32\%. Against the readout margin (Table~\ref{si:tab_break1}) the correction for $T=1$ grows from 0.78\% to 2.3\% for linear branches and from 0.07\% to 1.65\% for the rectifier. For $T=3$ (Table~\ref{si:tab_break3}) the symmetry is broken only for $k_{\mathrm{out}}>0.13$ (linear branches) and $k_{\mathrm{out}}>0.21$ (rectifier), and the correction is at most 0.28\% and 0.11\%. The correction for $T=1$ is three to eight times larger, as expected from the deeper instability, but it stays small. Neither the order of the two kinds of branches nor the margin at which they exchange it is affected: for $T=1$ the one-step curves cross at $k_{\mathrm{out}}\simeq0.125$, against 0.130 for the symmetric count, and for $T=3$ the rectifier stays above by 6--21\% for $k_{\mathrm{out}}\ge0.25$. For $T=2$ the potential is positive without a readout margin, and the one-step capacity with a readout margin has not been computed. Together with the one-step calculation of the volume (Section~\ref{si:cap_1rsb}), which lies at most 0.12\% below the count of the cells, this gives the statement of the main text: in all the cases computed, one step of replica-symmetry breaking changes $\alpha_c$ by at most 2.3\% for $T=1$ and 0.3\% for $T=3$.

\textbf{Numerics.} The averages over $(\bm F^0,\bm h)$ use Gauss--Hermite nodes, as for the symmetric count. Those over $(\bm F^1,\bm h^1)$ need more care: as a function of $\bm F^1$ the integrand varies on the scale of the private part of the drives, whose covariance $C-C^a$ shrinks as $Q_a\to1$, whereas $\bm F^1$ has a spread of order one. For $T=1$ we use a uniform grid in $\bm F^1$ with Gaussian weights; with 64 to 240 nodes per dimension $\Sigma_1$ at $Q_a=0.99$ is the same to seven digits, whereas Gauss--Hermite nodes are not accurate enough at large overlaps, and a minimization that uses them is attracted towards $Q_a=1$ by their error. For $T=3$ the integrand is sharp in one direction only, that of the drive of the first update, whose private variance is $1-Q_a$; this direction is put on a uniform lattice and the others on Gauss--Hermite nodes along their principal axes. The scheme reproduces the $T=1$ potential to $3\times10^{-4}$, and for $T=3$ a finer lattice changes $V$ by less than $10^{-4}$. The onset $\alpha_{\mathrm d}$ is interpolated linearly in the load between the two computed loads that bracket it. For $T=3$ the overlaps inside a cell, $\rho$ and $\bm m$, cannot be kept at their symmetric values, since $\Sigma_1$ is maximal in them; they were solved jointly at three margins for each kind of branch, and at the other margins (starred in Table~\ref{si:tab_break3}) they are released by an estimate of second order, with an error of at most $10^{-4}\,\alpha_c$. For $T=1$ releasing them moves $\alpha_c^{(1)}$ by at most 0.005\%.

\textbf{What the tests mean, and what they do not cover.} There are three cases. (a) The indicators are below one at the capacity and the potential is positive: the entropy of the count vanishes while the symmetric solution is still the minimum, as for the binary perceptron~\cite{krauthmezard1989}. This is what we find for $T=3$ at small readout margins and, with linear branches, for $T=2$ without one. (b) The collective indicator is above one at the capacity, and the count becomes locally unstable at $\alpha_{\mathrm{inst}}<\alpha_c$. (c) The indicators are below one but the potential is negative at some overlap, and the count stops being the minimum without any local sign: this is what we find for $T=1$, and for $T=3$ with linear branches at $k_{\mathrm{out}}=0.15$ and 0.4. For $T=3$ the potential turns negative before the local instability also in case (b), so the load above which the symmetric count is not exact is $\alpha_{\mathrm d}$ at every margin above those of case (a). Three limitations remain. All the tests are made inside the closure and inside the homogeneous sector (assumptions A1 and B1). The search for a discontinuous breaking is limited to one step, to overlaps up to 0.95--0.99 and, for $T=3$, to the margins and loads of Table~\ref{si:tab_break3}; a second family of one-step solutions, with $\vartheta\to0$ and $Q_a\to1$, was examined only for $T=1$ with linear branches and no readout margin, where at $\vartheta=0.3$ it gives a capacity about 0.5\% below $\alpha_c$, above the value of Table~\ref{si:tab_onestep}. And replica symmetry inside a cell (assumption B4) has not been tested.

\subsection{Size of the cells}
\label{si:cap_size}

The capacity counts every non-empty cell once, whatever its size, and the cells that dominate the count at $\alpha_c$ are vanishingly small ($1-Q_1=n\chi\to0$, Section~\ref{si:cap_IR}). The main panel of Fig.~\ref{fig:capacity} of the main text asks a different question: up to which load do cells of a given size exist? The parameters are $\lambda_x=0.25$, $J_D=0.6$, $k_0=0.2$ and $\delta=0$.

\textbf{The count at finite exponent.} Write the volume of a cell as $V(\mathcal T)=e^{-N^2w}$, with $w\ge0$, and let $e^{N^2\Sigma(w)}$ be the number of cells with a given $w$. The generating function of Eq.~\ref{si:eq_Zn} is then a Legendre transform,
\begin{equation}
\phi(n)=\max_w\big[\Sigma(w)-n\,w\big],\qquad w(n)=-\phi'(n),\qquad \Sigma_n\equiv\Sigma\big(w(n)\big)=\phi(n)-n\,\phi'(n).
\label{si:eq_legendre}
\end{equation}
The exponent $n$ (called $r$ in the Methods of the main text; here $r$ labels the branches) selects the cells with $\Sigma'(w)=n$, and $\Sigma_n$ is the entropy of their number. As $n$ grows the selected cells are larger and fewer. The limit $n\to0$ selects the most numerous cells and gives $\Sigma_0=\Sigma_{\mathrm{IR}}$; $n=1$ selects the cells that carry most of the volume of the solutions; and the largest cells that are still exponentially many are those with $\Sigma_n=0$, that is $\phi(n)=n\phi'(n)$. We compute $\phi(n)$ with the assumptions of Section~\ref{si:cap_IR}, without taking the limit $n\to0$:
\begin{equation}
\begin{gathered}
\phi(n)=\SIextr\Big\{G_S^{(n)}(Q_0,Q_1)+\alpha\Big[\Psi_n-\lambda\cdot\rho-\frac12\sum_{t,t'\ge1}\hat U_{tt'}\big(\SIind_{\{t=t'\}}-\rho^0_{tt'}\big)\Big]\Big\},\\
G_S^{(n)}=\frac12\Big[(n-1)\log(1-Q_1)+\log B_n+\frac{n\,Q_0}{B_n}\Big],\qquad B_n=1-Q_1+n\,(Q_1-Q_0),\\
\Psi_n=\SIE_{\bm F^0,\bm h}\Big[\log\sum_{\hat{\bm s}}e^{\omega_{\hat{\bm s}}(\bm h)}\,I^{(n)}_{\hat{\bm s}}(\bm F^0)\Big],\qquad
I^{(n)}_{\hat{\bm s}}(\bm F^0)=\SIE_{\bm\eta}\Big[P_{\hat{\bm s}}\big(\bm F^0+\bm\eta\big)^{n}\Big],
\end{gathered}
\label{si:eq_phin}
\end{equation}
with $\bm\eta\sim\mathcal N(0,C^1-C^0)$, $C^1_{tt'}=\Gamma_\gamma(Q_1\rho_{tt'})$ the covariance of the drives of two solutions in the same cell, and $P_{\hat{\bm s}}(\bm G)$ the probability that $\bm G$ plus an independent Gaussian of covariance $C-C^1$ lies in the orthant $O_{\hat{\bm s}}$: the probability that a solution of a cell realizes the type $\hat{\bm s}$, to the power $n$, averaged over the centers of the cells. The readout margin is added as in Section~\ref{si:cap_readout}, and all the other variables satisfy the stationarity conditions of the count of the cells. For $n\to0$ with $1-Q_1=n\chi$, $G_S^{(n)}\to G_S$ and $P_{\hat{\bm s}}^{\,n}\to e^{-\Delta_{\hat{\bm s}}/2\chi}$, which gives back Eq.~\ref{si:eq_SigmaIR}. At finite $n$ the overlap of two solutions in the same cell, $q_1\equiv Q_1$, stays below one, and $1-q_1$ measures the size of the selected cells. At $n=1$ the functional is the logarithm of the Gardner volume and does not depend on $q_1$, since a single solution per cell does not see the partition into cells; the size of the $n=1$ cells is the limit of $1-q_1$ as $n\to1$.

\textbf{The lines of Fig.~\ref{fig:capacity}.} For each $n$ we solve $\Sigma_n=0$ for the load, together with the stationarity conditions. This gives the largest load $\alpha(n)$ at which cells of size $1-q_1(n)$ are still exponentially many. As $n\to0$, $\alpha(n)\to\alpha_c$ and $1-q_1=n\chi\to0$ (open symbols). At $n=1$ the load $\alpha_D=\alpha(1)$ is the one at which the cells that carry the volume stop being exponentially many (squares); above it the volume sits on a subexponential number of the largest cells. The thin lines of the figure join the computed points to $n=0$: $\alpha(n)$ and $\log\chi(n)$, with $\chi(n)=(1-q_1)/n$, are interpolated monotonically between $n=0$, where they take the values of the count of all the cells, and the first computed point ($n=0.2$). The lines stop at $n=3$ for $T=1$, between 2 and 2.75 for $T=2$, and at 2 for $T=3$.

\textbf{Results} (Table~\ref{si:tab_size}). Three features are used in the main text.
\begin{itemize}
\item Larger cells exist only at lower loads. The cells that carry the volume take a fraction $\alpha_D/\alpha_c$ of the capacity that grows with the number of updates at every margin: 0.73, 0.79 and 0.81 at $k_{\mathrm{out}}=0$, 0.70, 0.76 and 0.79 at 0.2, and 0.64, 0.69 and 0.72 at 0.4 for linear branches and $T=1,2,3$; 0.74, 0.79 and 0.81, 0.72, 0.77 and 0.79, and 0.67, 0.72 and 0.75 for the rectifier.
\item At equal size the lines of different $T$ approach each other as the cells grow. At $k_{\mathrm{out}}=0.4$ and $1-q_1=0.05$ the loads are 4.28, 4.95 and 5.16 for linear branches and $T=1,2,3$, against capacities of 6.72, 10.23 and 12.51; for the rectifier they are 4.69 and 5.17 for $T=1,2$, against 8.17 and 12.31, and for $T=3$ the line ends at $1-q_1=0.027$ ($n=2$).
\item At equal $n$ the cells shrink with the number of updates: $1-q_1$ at $n=1$ falls by a factor between 7 and 22 from $T=1$ to $T=3$, more at small margins.
\end{itemize}
The gain in capacity of longer dynamics is therefore carried by small cells.

\begin{table}[ht]
\centering
\caption{Capacity against the size of the cells at $\lambda_x=0.25$, $J_D=0.6$, $k_0=0.2$ and large $R$. $\alpha_c$: all the cells ($n\to0$). $\alpha_D$: largest load at which the cells that carry the volume of the solutions ($n=1$) are exponentially many, with its ratio to $\alpha_c$ and the size $1-q_1$ of these cells. Last two columns: the same load and size at $n=2$.}
\label{si:tab_size}
\small
\begin{tabular}{rrr|rrrr|rr}
 & & & & \multicolumn{3}{c|}{$n=1$} & \multicolumn{2}{c}{$n=2$}\\
$T$ & $\gamma$ & $k_{\mathrm{out}}$ & $\alpha_c$ & $\alpha_D$ & $\alpha_D/\alpha_c$ & $1-q_1$ & $\alpha$ & $1-q_1$\\
\hline
1 & 1 & 0   & 23.668 & 17.318 & 0.732 & $7.4\times10^{-3}$ & 10.944 & 0.038\\
1 & 1 & 0.2 & 15.241 & 10.736 & 0.704 & $1.5\times10^{-2}$ & 6.489 & 0.074\\
1 & 1 & 0.4 & 6.715  & 4.301  & 0.640 & $4.9\times10^{-2}$ & 2.442 & 0.199\\
1 & 0 & 0   & 22.445 & 16.535 & 0.737 & $5.9\times10^{-3}$ & 10.448 & 0.033\\
1 & 0 & 0.2 & 16.086 & 11.495 & 0.715 & $1.0\times10^{-2}$ & 6.929 & 0.058\\
1 & 0 & 0.4 & 8.166  & 5.429  & 0.665 & $3.0\times10^{-2}$ & 3.022 & 0.149\\
\hline
2 & 1 & 0   & 42.207 & 33.190 & 0.786 & $1.2\times10^{-3}$ & 23.296 & 0.006\\
2 & 1 & 0.2 & 25.115 & 19.046 & 0.758 & $3.0\times10^{-3}$ & 12.318 & 0.018\\
2 & 1 & 0.4 & 10.231 & 7.104  & 0.694 & $1.4\times10^{-2}$ & 3.878 & 0.091\\
2 & 0 & 0   & 36.794 & 28.981 & 0.788 & $1.0\times10^{-3}$ & 20.245 & 0.006\\
2 & 0 & 0.2 & 25.412 & 19.533 & 0.769 & $2.1\times10^{-3}$ & 12.867 & 0.012\\
2 & 0 & 0.4 & 12.312 & 8.898  & 0.723 & $7.3\times10^{-3}$ & 5.095 & 0.052\\
\hline
3 & 1 & 0   & 61.407 & 49.936 & 0.813 & $3.4\times10^{-4}$ & 37.331 & 0.002\\
3 & 1 & 0.2 & 33.389 & 26.203 & 0.785 & $1.1\times10^{-3}$ & 17.956 & 0.006\\
3 & 1 & 0.4 & 12.507 & 9.015  & 0.721 & $6.7\times10^{-3}$ & 4.381 & 0.075\\
3 & 0 & 0   & 50.445 & 40.976 & 0.812 & $3.3\times10^{-4}$ & 30.314 & 0.002\\
3 & 0 & 0.2 & 33.189 & 26.342 & 0.794 & $7.5\times10^{-4}$ & 18.331 & 0.004\\
3 & 0 & 0.4 & 15.164 & 11.358 & 0.749 & $3.2\times10^{-3}$ & 6.624 & 0.027\\
\end{tabular}
\end{table}

\textbf{Numerics and checks.} The kernel $I^{(n)}_{\hat{\bm s}}$ is an average over $T+1$ Gaussian fields of a power of an orthant probability. It is evaluated by quadrature in coordinates aligned with the covariance $C-C^1$, with its gradient computed exactly. Checks: for $n\to0$ the lines extrapolate to the capacities computed directly; at $n=1$ the functional does not depend on $q_1$ and equals the Gardner volume computed with exact orthant probabilities (to $4\times10^{-8}$ for $T=1$); the gradient of the kernel agrees with finite differences to $4\times10^{-11}$; the stationarity conditions are solved to $2\times10^{-8}$ ($T=1$) and $10^{-4}$ ($T=3$). For $T=3$ with a readout margin the cells are very thin and a quadrature factorized around one center underflows; these points are recomputed by a log-sum-exp over the whole grid, which agrees with a brute-force sum to $2\times10^{-13}$.

\textbf{What is not controlled.} (i) The count at finite $n$ assumes, like the count of all the cells, one overlap $Q_0$ between any two cells. We tested this for $T=1$ at $0.5\,\alpha_c$ and $k_{\mathrm{out}}=0$, with the two-cell potential of Section~\ref{si:cap_breaking} at exponent $n$ (families of cells, each weighted with $V^n$). For $n\le1.5$ the symmetric count is stable. Above $n_c\simeq1.60$ (linear branches) and 1.72 (rectifier) it is not: cells larger than those selected at $n_c$ come in groups, at mutual distance $1-Q_a\simeq0.04$--0.06, about twice their own size. The one-step count at finite $n$ changes the log-volume of the largest cells from $w_{\min}=2.147$ to 2.164 (linear branches) and from 2.240 to 2.249 (rectifier), and their size by less than 10\% ($1-q_1=0.029$ against 0.031, and 0.026 against 0.027). The right end of the lines ($n\gtrsim1.6$) is therefore an estimate; how much it moves at other loads, margins and numbers of updates has not been computed. (ii) For $\gamma<1$ the cells are not convex, and a single overlap $q_1$ inside a cell is an approximation. (iii) For linear branches at $T=3$ the overlap between cells vanishes near $k_{\mathrm{out}}\simeq0.385$, and the line at $k_{\mathrm{out}}=0.4$ is computed on the boundary $Q_0=0$; the admissible values of $Q_0$ form a narrow interval ($0\le Q_0\lesssim0.01$) over which the load changes by less than $10^{-3}$. (iv) For $T\ge2$ two expressions of the derivative of the functional with respect to $Q_0$, by finite differences and by Gaussian integration by parts, differ by $10^{-4}$ to $2\times10^{-3}$, while for $T=1$ they agree; we have not found the reason.

\subsection{Local entropy and the volume around a cell}
\label{si:cap_le}

This section supports the statement of the main text that the dense regions of solutions concentrate around the largest cells. It concerns $T=1$ at $\lambda_x=0.25$, $J_D=0.6$ and $k_0=0.2$. All the quantities below are logarithms of volumes of synapses divided by $N^2$, with the whole sphere as zero, so that they can be compared with the log-volume $-w$ of a cell and with that of all the solutions, $N^{-2}\log V$.

\textbf{Definitions.} Three quantities are used.
\begin{itemize}
\item \emph{Local entropy.} Take $\vartheta$ solutions with mutual overlap $q$ on every branch, and let $\Phi(\vartheta,q)$ be their free entropy per solution. This is the one-step functional of the Gardner volume with the overlap inside a block fixed at $q$ and the Parisi parameter $\vartheta$ free. The entropy of the number of such groups, $-\vartheta^2\partial_\vartheta\Phi$, vanishes at the minimum $\vartheta^*(q)$ of $\Phi$ over $\vartheta$, and $S_I(q)=\Phi\big(\vartheta^*(q),q\big)$ is the log-volume of the solutions at overlap $q$ with a reference solution chosen where this volume is largest~\cite{baldassi2015,baldassi2016}. We quote distances as $1-q$.
\item \emph{The cells of the dense region.} Replace each solution of the group by a cell weighted with $V^n$, and $q$ by the overlap $Q_a$ between the cells of a family (Section~\ref{si:cap_breaking}). At $n=1$ this functional coincides with $\Phi$ for every $q_1$. Its derivative with respect to $n$ at $n=1$ is minus the mean $w(q)$ of the cells of which the dense region is made, at the size $1-q_1(q)$ at which $w$ is stationary, and $\Sigma_{\mathrm{loc}}=S_I+w$ is the entropy of their number. Their position between the cells that carry the volume ($w_D$, $n=1$) and the largest ones ($w_{\min}$, $\Sigma_n=0$) is measured by $f_w=(w_D-w)/(w_D-w_{\min})$, which is zero for the former and one for the latter.
\item \emph{Volume around a cell.} Take a reference cell from the count at exponent $n$, and let $V_n(q)$ be the log-volume of the solutions at overlap $q$ with the solutions of that cell, a two-replica potential~\cite{franz1995recipes} with a cell as reference. $n=1$ gives the volume around a typical solution, and $n=n^*$, with $\Sigma_{n^*}=0$, that around one of the largest cells. A probe not tied to the reference gives back $N^{-2}\log V$, and a probe constrained to be one more solution of the cell gives back $-w(n)$ (to $10^{-5}$).
\end{itemize}

\textbf{Local entropy and the largest cells} (Table~\ref{si:tab_le}). At the distance equal to the size of the largest cells, the local entropy is close to their log-volume, and closer as the load grows. Above $\alpha_D=0.73\,\alpha_c$, where the volume is carried by the largest cells, the two agree within 0.01, which is the numerical accuracy; at all the loads of the table $S_I$ at that distance lies between $-w_{\min}$ and $N^{-2}\log V$ within this accuracy. With a readout margin, where fewer points are available, the difference falls with the load in the same way: $S_I+w_{\min}=+0.088$, $+0.063$, $+0.032$, $-0.004$ and $-0.033$ at $0.4,\dots,0.8\,\alpha_c$ (linear branches, $k_{\mathrm{out}}=0.2$).

\begin{table}[ht]
\centering
\caption{Local entropy at the distance equal to the size of the largest cells, plus their $w$: $S_I\big(q=q_1(n^*)\big)+w_{\min}$, against the load. $T=1$, $k_{\mathrm{out}}=0$, $k_0=0.2$, $\lambda_x=0.25$, $J_D=0.6$. The uniform offset of 0.003 of $S_I$ (see text) is not subtracted.}
\label{si:tab_le}
\small
\begin{tabular}{l|rrrrrrr}
$\alpha/\alpha_c$ & 0.3 & 0.4 & 0.5 & 0.6 & 0.7 & 0.8 & 0.84\\
\hline
linear branches ($\gamma=1$) & $+0.125$ & $+0.101$ & $+0.073$ & $+0.040$ & $+0.010$ & $-0.008$ & $-0.011$\\
rectifier ($\gamma=0$) & -- & -- & $+0.060$ & $+0.031$ & $+0.011$ & $+0.006$ & $+0.010$\\
\end{tabular}
\end{table}

\textbf{The cells that fill the dense region.} At the largest distances computed ($1-q=0.3$) the dense region is made of cells with the volume and the number of the $n=1$ cells: at $0.6\,\alpha_c$ (linear branches) $w=2.723$ against $w_D=2.742$, and $\Sigma_{\mathrm{loc}}=0.312$ against $0.333$. As the distance decreases the cells become larger and fewer. At the smallest distance reached, $f_w=0.65$, 0.60, 0.53 and 0.37 at 0.3, 0.4, 0.5 and $0.6\,\alpha_c$ for linear branches, and 0.69 and 0.50 at 0.5 and $0.6\,\alpha_c$ for the rectifier; there $1-q_1$ is 0.5--0.8 of $1-q$, so that the region holds only a few cells, of a volume intermediate between the $n=1$ cells and the largest ones. Near $\alpha_D$ the quantities $w$, $q_1$ and $\Sigma_{\mathrm{loc}}$ do not depend on the distance and equal those of the $n=1$ cells. Above $\alpha_D$ the measure is on the largest cells, and $w$ is within 0.03 of $w_{\min}$ wherever $\Sigma_{\mathrm{loc}}\ge0$. The same picture is found at $k_{\mathrm{out}}=0.2$ and 0.4.

\textbf{Volume around the largest cells} (Table~\ref{si:tab_fpcell}). At $0.5\,\alpha_c$ the volume around a typical solution is far below $S_I$ at every distance below $1-q=0.3$. Around the large cells it has a minimum at $1-q\simeq0.15$--0.3 and a second maximum close to the cell, at $1-q\simeq0.07$--0.09 (2.5--3 times the size of the cell), and at short distances it reaches the local entropy. For the rectifier the volume around a largest cell exceeds $S_I$ for $1-q\le0.1$, while at $1-q=0.15$--0.25 it lies below $S_I$ by 0.006--0.011, so at those scales the largest cells are not at the center of the densest regions. For linear branches the volume around a largest cell exceeds $N^{-2}\log V$ for $1-q\le0.15$, which no subset of the solutions can do: that reference is not valid, consistently with the instability of the count at finite exponent above $n_c\simeq1.6$ (Section~\ref{si:cap_size}), since at this load the largest cells have $n^*=1.86$. Around the cells at $n=1.75$ the volume stays below $N^{-2}\log V$; for linear branches it exceeds $S_I$ for $1-q\le0.2$, and for the rectifier it stays below $S_I$ down to $1-q=0.05$.

\begin{table}[ht]
\centering
\caption{Log-volume, divided by $N^2$, of the solutions at overlap $q$ with a reference, at $0.5\,\alpha_c$, $T=1$, $k_{\mathrm{out}}=0$, $k_0=0.2$, $\lambda_x=0.25$, $J_D=0.6$. Reference: one of the largest cells ($n^*=1.86$ for linear branches, 1.87 for the rectifier), a cell at $n=1.75$, a typical solution ($n=1$); last column, the local entropy $S_I$. For comparison, $N^{-2}\log V=-1.998$ (linear branches) and $-2.076$ (rectifier), $-w_{\min}=-2.147$ and $-2.240$, and the size of the largest cells is $1-q_1=0.031$ and 0.027. $^\dagger$: above $N^{-2}\log V$ for $1-q\le0.15$, not valid (see text).}
\label{si:tab_fpcell}
\small
\begin{tabular}{r|rrrr|rrrr}
 & \multicolumn{4}{c|}{linear branches ($\gamma=1$)} & \multicolumn{4}{c}{rectifier ($\gamma=0$)}\\
$1-q$ & largest$^\dagger$ & $n=1.75$ & typical & $S_I$ & largest & $n=1.75$ & typical & $S_I$\\
\hline
0.50 & $-2.002$ & $-2.002$ & $-2.009$ & --       & $-2.084$ & $-2.084$ & $-2.095$ & --\\
0.30 & $-2.007$ & $-2.011$ & $-2.050$ & --       & $-2.107$ & $-2.112$ & $-2.156$ & --\\
0.20 & $-2.002$ & $-2.011$ & $-2.089$ & $-2.013$ & $-2.119$ & $-2.129$ & $-2.212$ & $-2.108$\\
0.15 & --       & --       & --       & --       & $-2.121$ & $-2.136$ & $-2.250$ & $-2.114$\\
0.10 & $-1.984$ & $-2.003$ & $-2.159$ & $-2.024$ & $-2.117$ & $-2.140$ & $-2.302$ & $-2.124$\\
0.08 & $-1.982$ & $-2.004$ & $-2.183$ & $-2.029$ & --       & --       & --       & --\\
0.07 & --       & --       & --       & --       & $-2.114$ & $-2.142$ & $-2.345$ & $-2.133$\\
0.05 & $-1.996$ & --       & --       & $-2.045$ & $-2.117$ & $-2.149$ & --       & $-2.145$\\
\end{tabular}
\end{table}

\textbf{Summary and limits.} As the distance decreases, the region of high local entropy concentrates around the largest cells: the cells of which it is made move from those that carry the volume towards the largest ones, and the volume around the large cells reaches the local entropy at short distance. At larger distances the dense regions are made of cells close in volume and number to the $n=1$ ones. Four limits apply. The local entropy is computed with the hard constraints represented by a narrow Gaussian kernel, which makes the values of $S_I$ too high by 0.003, uniformly; the offset is not subtracted in the tables. The scans in $q$ stop where $\vartheta^*$ grows without bound, at $1-q$ between 0.035 and 0.15 at low loads, and the comparison with the largest cells at low loads uses the last computed points. Above $\alpha_D$, $\vartheta^*<1$ at large distances and $\Sigma_{\mathrm{loc}}<0$: the functional continues the volume with a negative number of cells, and the values quoted are those at the distances where $\Sigma_{\mathrm{loc}}\ge0$. And everything in this section assumes replica symmetry among the groups of solutions and among the probes, and has been computed for $T=1$ only.

\subsection{Gradient searches at one update}
\label{si:cap_gd}

\textbf{Network and constraints.} The network is that of the calculation, with $R=10$ branches per neuron (the calculation takes $R\to\infty$): branch weights $a_{ir}=\pm R^{-1/2}$, half of each sign, synapses normalized and with zero sum on every branch, zero population mean of the couplings (Eq.~\ref{si:eq_zerosum}), and no synapse from a neuron to itself. The dynamics uses the sign, with $\bm s^0=\bm x$ and the drive $J_Ds_i+h_i(\bm s)+\lambda_xx_i$, at $\lambda_x=0.25$, $J_D=0.6$ and $k_0=0.2$. A set of couplings is a solution if, for every input, the state after three updates is a fixed point with margin $k_0$ on every neuron and its magnetization along the label is at least $k_{\mathrm{out}}$, checked exactly in double precision. Since $k_0\ge0$, a fixed point reached at the first update stays; all the solutions of this section reach their fixed point at the first update, so they are solutions for $T=1$.

\textbf{Algorithm.} Full-batch Adam on a loss that penalizes the violations of the fixed-point margins, raised to $k_0+0.02$, and of the readout margin, raised to $k_{\mathrm{out}}+0.02$ (weight 2), with a straight-through sign whose surrogate derivative is $10/(1+|\mu|/w_s)^2$ in the drive $\mu$; the width $w_s$ is decreased from 0.1 to 0.01 during the run. After every step the couplings are projected back onto the linear conditions and each branch is normalized again. A run has $60{,}000$ steps, with the rate decreased exponentially by a factor $10^4$. The largest load is found by increasing $\alpha$ by factors 1.08 and then by bisection, to a relative precision of 1--2\%.

\textbf{Class solutions are excluded.} For the rectifier at $k_{\mathrm{out}}=0$ and 0.1 the search with initial rate 1 ends, from $N=200$--400 on, on low-rank solutions: a few singular values of the matrix of couplings $a_{ir(i,j)}J_{ir(i,j)j}$ lie between 4 and 8, against 2--2.6 for the other solutions. They are outside the homogeneous sector of the count (assumption A1). At these two margins we use a lower initial rate (0.5 for $N\le400$, 0.35 for $N=800$) and count as a failure any solution whose effective rank, $(\sum_ks_k^2)^2/(N\sum_ks_k^4)$ with $s_k$ the singular values, is below 0.35. All the solutions shown in Fig.~\ref{fig:capacity} are homogeneous.

\textbf{Largest loads} (Table~\ref{si:tab_grad}; diamonds in the inset of Fig.~\ref{fig:capacity}). At $N=800$ the largest loads are 0.58--0.68 of $\alpha_c$ for $k_{\mathrm{out}}\ge0.1$, and 0.95 (linear branches) and 0.68 (rectifier) of $\alpha_c$ at $k_{\mathrm{out}}=0$. The loads of the two kinds of branches cross between $k_{\mathrm{out}}=0.2$ and 0.3, against 0.13 for $\alpha_c$. From $N=400$ to $N=800$ the loads change by less than 8\%, in both directions.

\begin{table}[ht]
\centering
\caption{Largest load reached by the gradient search at $T=1$, $N=800$, $R=10$, $\lambda_x=0.25$, $J_D=0.6$, $k_0=0.2$: mean and standard error over five sets of inputs (a zero error means equal values on the bisection grid), the capacity $\alpha_c$ for $T=1$ and large $R$, and their ratio.}
\label{si:tab_grad}
\small
\begin{tabular}{r|rrr|rrr}
 & \multicolumn{3}{c|}{linear branches ($\gamma=1$)} & \multicolumn{3}{c}{rectifier ($\gamma=0$)}\\
$k_{\mathrm{out}}$ & $\alpha$ & $\alpha_c$ & ratio & $\alpha$ & $\alpha_c$ & ratio\\
\hline
0   & $22.40\pm0.00$ & 23.67 & 0.947 & $15.22\pm0.06$ & 22.45 & 0.678\\
0.1 & $14.23\pm0.00$ & 20.90 & 0.681 & $12.33\pm0.05$ & 20.48 & 0.602\\
0.2 & $10.08\pm0.03$ & 15.24 & 0.661 & $9.81\pm0.02$  & 16.09 & 0.610\\
0.3 & $6.59\pm0.01$  & 10.20 & 0.647 & $7.12\pm0.02$  & 11.62 & 0.613\\
0.4 & $3.91\pm0.01$  & 6.72  & 0.582 & $4.88\pm0.01$  & 8.17  & 0.598\\
\end{tabular}
\end{table}

\textbf{The cell of a gradient solution} (diamonds in the main panel of Fig.~\ref{fig:capacity}). At $k_{\mathrm{out}}=0.4$, for $N=200$ and 400 and four sets of inputs each, the search is repeated at the largest load of each set and the couplings are stored. The cell of a solution is the set of couplings that produce the same first state on every input, with that state a fixed point with margin $k_0$, and with normalized zero-sum branches. The zero population mean is not imposed in the sampling, so the sampled set contains the cell. It is sampled by hit-and-run along great circles, one branch at a time, with the exact feasible arc (for the rectifier, the connected piece of the circle that contains the current point). Two chains start from the solution, and $1-q_1$ is one minus the overlap between the two chains once it no longer changes: the runs stop when two successive blocks of $20{,}000$ sweeps differ by less than 1\% of $1-q_1$. For $N=400$ the value still drifts by about 1\% per block, and we estimate the final values to be 2--3\% higher. One solution for linear branches at $N=400$ is excluded, because its stored couplings violate nine fixed-point conditions. The results, with the size of the largest cells at the same load in brackets, are: for linear branches, $1-q_1=0.039$--0.070 [0.10--0.13] at $N=200$ ($\alpha=2.99$--3.33) and 0.024--0.028 [0.077--0.082] at $N=400$ ($\alpha=3.67$--3.74); for the rectifier, 0.012--0.016 [0.067--0.071] at $N=200$ ($\alpha=4.17$--4.26) and 0.009--0.012 [0.050--0.052] at $N=400$ ($\alpha=4.64$--4.69). All the points lie below the $T=1$ lines, as they must. The cells found by the gradient search are 2 to 6 times smaller than the largest cells at the same load, and the difference grows with $N$. The solution is not at the center of its cell: its distance from the samples exceeds $1-q_1$ by 0--35\%.

\subsection{Solutions that use several updates}
\label{si:cap_multi}

\textbf{Smoothed dynamics.} Through the sign dynamics, the straight-through gradient does not find homogeneous solutions that use two or three updates, except at small load. We therefore train a smoothed dynamics: states $\tanh[\beta\mu_i(\bm s)]$, with $\beta$ raised geometrically from 2 to 50 during the first half of the run, the exact gradient through the $T$ updates, the losses evaluated on the smoothed final state, and a saturation term $0.1\sum_{t,i}\max(0,\,0.95-|s_i^t|)$ on every state, without which the smoothed solutions are not solutions of the sign dynamics. Success is decided by the exact check with the sign dynamics and $T$ updates.

\textbf{Distinct trajectories at small load} (Table~\ref{si:tab_multi}). At $\alpha=1$, $N=200$, $R=10$ and $k_0=k_{\mathrm{out}}=0.2$ we trained, on the same set of inputs, three starting couplings for each $T=1,2,3$ and each kind of branch. All the solutions are homogeneous (effective rank 0.36--0.49, largest singular value 2.0--2.5). The solutions for $T=2$ store no input after one update, and their first state is never a fixed point; those for $T=3$ store no input after one or two updates. Every update changes the state of a finite fraction of the neurons, and the final state moves away from the input as $T$ grows. The solutions for $T>1$ are therefore not solutions for $T=1$ continued by idle updates.

\begin{table}[ht]
\centering
\caption{Solutions trained with $T=1,2,3$ updates at $\alpha=1$, $N=200$, $R=10$, $k_0=k_{\mathrm{out}}=0.2$, $\lambda_x=0.25$, $J_D=0.6$; means over three starting couplings (for $T=1$, sign and smoothed dynamics together). Fraction of the inputs stored when the couplings are run for 1, 2 and 3 updates; fraction of the neurons that change state at each update; overlap between the input and the final state.}
\label{si:tab_multi}
\small
\begin{tabular}{rr|rrr|rrr|r}
 & & \multicolumn{3}{c|}{inputs stored after} & \multicolumn{3}{c|}{neurons changing at update} & \\
$\gamma$ & $T$ & 1 & 2 & 3 & 1 & 2 & 3 & $N^{-1}\bm x\cdot\bm s^T$\\
\hline
1 & 1 & 1 & 1 & 1 & 0.22 & 0 & 0 & 0.56\\
1 & 2 & 0 & 1 & 1 & 0.22 & 0.09 & 0 & 0.43\\
1 & 3 & 0 & 0 & 1 & 0.21 & 0.12 & 0.05 & 0.35\\
0 & 1 & 1 & 1 & 1 & 0.21 & 0 & 0 & 0.58\\
0 & 2 & 0 & 1 & 1 & 0.21 & 0.11 & 0 & 0.44\\
0 & 3 & 0 & 0 & 1 & 0.20 & 0.12 & 0.06 & 0.36\\
\end{tabular}
\end{table}

\textbf{Large loads are not reached.} With the smoothed dynamics the largest loads at $N=200$ and $k_0=0.2$ (two sets of inputs) are, for $k_{\mathrm{out}}=0$, 0.1, \dots, 0.4: 6.36, 5.32, 4.16, 3.20 and 2.38 (linear branches) and 5.23, 4.55, 4.16, 3.32 and 3.15 (rectifier) for $T=2$; 5.49, 4.72, 3.45, 2.79 and 1.66, and 3.63, 3.10, 3.00, 2.28 and 2.38, for $T=3$. They are below those of the sign dynamics for $T=1$, and lower for $T=3$ than for $T=2$, the opposite of the order of the capacities. These loads say nothing about the capacities for $T=2$ and 3, which remain untested by numerics. Without the restriction to homogeneous solutions, the straight-through gradient through three updates does reach large loads (37 and more at $N=200$ and $k_{\mathrm{out}}=0.2$ with linear branches, above $\alpha_c=33.4$), but with low-rank couplings (two or three singular values near 6) and final states of different inputs overlapping by 0.5--0.7: these are class solutions of the kind described in Section~\ref{si:cap_labels}, outside the sector that we count.

\subsection{Results}
\label{si:cap_results}

\textbf{Parameters of the main text.} Table~\ref{si:tab_main} gives the capacity of the count of the cells against the readout margin at $k_0=0.2$, $\lambda_x=0.25$ and $J_D=0.6$: these are the values of the inset of Fig.~\ref{fig:capacity} and of the first two results of section~\ref{sec:capacity} of the main text. The capacity grows with the number of updates, by factors 1.78 and 2.59 from $T=1$ to $T=2$ and 3 for linear branches at $k_{\mathrm{out}}=0$, and 1.64 and 2.25 for the rectifier; the gain shrinks with the readout margin, to 1.52 and 1.86 for linear branches and 1.51 and 1.86 for the rectifier at $k_{\mathrm{out}}=0.4$. Without a readout margin linear branches store more, by a factor 1.05, 1.15 and 1.22 for $T=1,2,3$; the rectifier loses less to the margin and overtakes them at $k_{\mathrm{out}}\approx0.130$, 0.189 and 0.205, where $\alpha_c=19.3$, 26.3 and 32.6. The corrections to these values from replica-symmetry breaking are in Section~\ref{si:cap_breaking} (at most 2.3\% for $T=1$ and 0.3\% for $T=3$). The loads at which cells of a given size exist, which are the lines of the main panel of the figure, are in Section~\ref{si:cap_size}, and the numerical points in Section~\ref{si:cap_gd}.

\begin{figure}[ht]
\centering
\includegraphics[width=0.70 \linewidth]{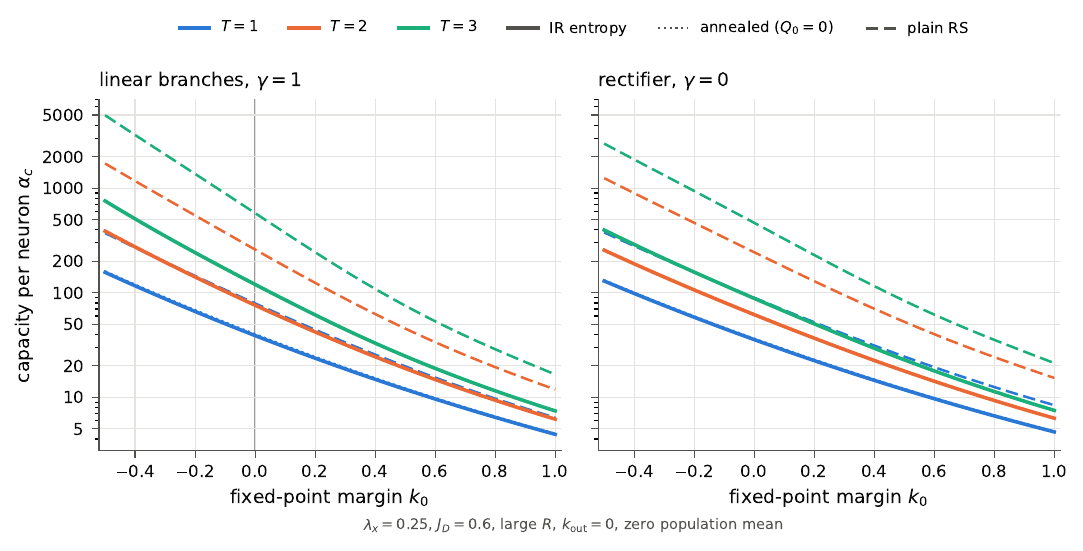}
\caption{\textbf{All estimates against the fixed-point margin.} Capacity per neuron against $k_0$ at $\lambda_x=0.25$, $J_D=0.6$, $k_{\mathrm{out}}=0$ and large $R$ (logarithmic scale). Left, linear branches ($\gamma=1$); right, the rectifier ($\gamma=0$). Colors: $T=1,2,3$. Solid: IR entropy; dotted: annealed level ($Q_0=0$); dashed: plain RS of the volume. The one-step threshold of the volume (Section~\ref{si:cap_1rsb}) lies within 0.12\% of the solid lines and is not drawn. The vertical line marks $k_0=0$.}
\label{si:fig_k0}
\end{figure}

\textbf{Fixed-point margin.} Fig.~\ref{si:fig_k0} and Table~\ref{si:tab_k0} give all the estimates at $\lambda_x=0.25$, $J_D=0.6$ and $k_{\mathrm{out}}=0$, on 61 values of $k_0$ between $-0.5$ and 1 for $T=1,2,3$ and both slopes. All 366 IR points were computed and converged to $|\Sigma_{\mathrm{IR}}|\le10^{-5}$. Linear branches store more than the rectifier below $k_0\approx0.55$, 0.84 and 0.91 for $T=1,2,3$ (annealed level: 0.59, 0.84, 0.91); in plain RS the rectifier is ahead at every $k_0$ for $T=1$ and above 0.12 and 0.29 for $T=2,3$.

\begin{table}[ht]
\centering
\caption{Capacity per neuron at $\lambda_x=0.25$, $J_D=0.6$, $k_{\mathrm{out}}=0$, large $R$: IR entropy, annealed level ($Q_0=0$) and plain RS, for linear branches ($\gamma=1$) and the rectifier ($\gamma=0$).}
\label{si:tab_k0}
\small
\begin{tabular}{rr|rrr|rrr|rrr}
 & & \multicolumn{3}{c|}{IR entropy} & \multicolumn{3}{c|}{annealed ($Q_0=0$)} & \multicolumn{3}{c}{plain RS}\\
$\gamma$ & $k_0$ & $T=1$ & 2 & 3 & 1 & 2 & 3 & 1 & 2 & 3\\
\hline
1 & $-0.5$ & 156.7 & 388.2 & 754.8 & 160.3 & 392.4 & 758.9 & 372.1 & 1722 & 4982\\
0 & $-0.5$ & 129.5 & 255.5 & 398.3 & 131.6 & 257.3 & 399.8 & 377.0 & 1247 & 2667\\
1 & 0 & 38.93 & 75.93 & 120.0 & 40.14 & 77.03 & 121.0 & 79.13 & 258.8 & 577.4\\
0 & 0 & 35.65 & 61.76 & 88.34 & 36.42 & 62.41 & 88.89 & 89.57 & 244.0 & 466.0\\
1 & 0.5 & 11.92 & 18.91 & 24.78 & 12.20 & 19.05 & 24.84 & 19.80 & 45.52 & 75.26\\
0 & 0.5 & 11.83 & 17.84 & 22.84 & 12.04 & 17.96 & 22.91 & 24.54 & 52.80 & 83.89\\
1 & 1 & 4.428 & 6.187 & 7.421 & 4.486 & 6.201 & 7.424 & 6.400 & 11.88 & 16.56\\
0 & 1 & 4.673 & 6.321 & 7.510 & 4.724 & 6.337 & 7.516 & 8.420 & 15.33 & 21.27\\
\end{tabular}
\end{table}

\textbf{A grid of parameters.} Table~\ref{si:tab_grid} compares the estimates on 24 points. Plain RS lies above the annealed level at 47 of the 48 entries for $T=1,2$. The exception is $T=2$ at $\gamma=1$, $\lambda_x=J_D=0$, $k_0=2$, where $\alpha_{\mathrm{RS}}\langle k\rangle=0.7<1$; at this point plain RS lies below the IR count for $T=2$ and 3.

\textbf{Class-dependent correlations.} Table~\ref{si:tab_delta} and Fig.~\ref{si:fig_delta} give the capacity against the strength $\delta$ of the correlations of the inputs (Section~\ref{si:cap_delta}), with a readout margin. The values for linear branches do not depend on $\delta$.

\subsection{Assumptions and approximations}
\label{si:cap_approx}

None of the thresholds of this section is a theorem. This section lists every assumption of the calculation. For each one it says what is assumed, why we consider it reasonable, what supports it, and what would change if it failed. The letters are those used in the text above.

\textbf{A. Which solutions are counted.}
\begin{enumerate}
\item[A1.] \emph{The homogeneous sector.} We count the trajectories in which the states of different inputs overlap by $O(N^{-1/2})$, apart from the magnetization that the readout requires, and in which the statistics of the states are the same for all neurons and all inputs. \emph{Why:} these are the solutions that keep the inputs apart, and the only ones for which each neuron sees the others through a few overlaps. \emph{What is left out:} for $T\ge2$ the label attractors of Section~\ref{si:cap_labels}, which are expected to exist at any load and not to resist input noise. \emph{Consequence:} $\alpha_c$ is the threshold of this sector, not the load beyond which no solution exists.
\item[A2.] \emph{The criterion.} $\alpha_c$ is the load at which the number of realizable trajectories stops being exponential in $N^2$. Beyond it a smaller number of trajectories may survive; the criterion does not see them.
\end{enumerate}

\textbf{B. How the count is computed.}
\begin{enumerate}
\item[B1.] \emph{Each neuron sees the others through their overlaps.} At fixed trajectory the volume factorizes exactly over the neurons. The approximation enters in the average over the inputs: the states that feed a neuron are described by their overlaps only, the dependence between $a_{ir(i,j)}J_{ir(i,j)j}$ and $a_{jr(j,i)}J_{jr(j,i)i}$ and the loops of the network are neglected, and the overlap of two states weighted by the synapses of a branch is taken equal to their ordinary overlap. \emph{Why:} every synapse is of order $K^{-1/2}$, so that no single neuron or short loop contributes at leading order, and the synapses of a solution are spread over all the inputs of a branch. \emph{Support:} none beyond the internal consistency of the results; the gradient searches for $T=1$, which stay below $\alpha_c$ whenever their solutions are homogeneous (up to $0.95\,\alpha_c$, Section~\ref{si:cap_gd}), are consistent with it but do not test it. \emph{If it failed:} all the estimates (IR entropy, annealed level, plain RS and the calculations with broken replica symmetry) would change together.
\item[B2.] \emph{Gaussian drives.} The $T+1$ drives of a neuron are taken jointly Gaussian with the covariance of Eq.~\ref{si:eq_kernel}. \emph{Why:} a drive is a sum of $R$ branch outputs, and of $N$ synaptic terms for linear branches. For $\gamma=1$ and independent inputs this needs no large $R$. \emph{Support:} for $\gamma=0$ an evaluation at $R=64$ with the branch fields kept explicitly agrees with plain RS within 0--3\% for $T=1,2$.
\item[B3.] \emph{Replica symmetry over cells.} Two sets of synapses in different cells of a neuron have the same overlap $Q_0$, whatever the cells, and the cells are counted in the limit in which they shrink, $1-Q_1=n\chi$. \emph{Why:} it is the simplest structure that counts the cells once each, and it reduces to the annealed level for $Q_0=0$. \emph{Support:} the annealed level lies within 0--6.4\% of it at all points, and the one-step calculation of the volume within 0.12\% (Section~\ref{si:cap_1rsb}). At the parameters of the main text the structure has been tested directly (Section~\ref{si:cap_breaking}). For $T=3$ it is locally stable, and the minimum of the one-step functional, up to its capacity for $k_{\mathrm{out}}<0.13$ (linear branches) and $k_{\mathrm{out}}<0.21$ (rectifier). Elsewhere the symmetry over the cells breaks below the capacity, and one step of breaking lowers $\alpha_c$ by at most 2.3\% for $T=1$ and 0.3\% for $T=3$. \emph{Not done:} the one-step capacity for $T=2$ with a readout margin, more than one step of breaking, overlaps inside a family closer to one than those scanned, and the same tests with correlated inputs or, for $T\ge2$, at other fixed-point margins. $\alpha_{\mathrm{IR}}$ is therefore an estimate, and neither it nor the annealed level bounds the threshold.
\item[B4.] \emph{The rate of a single neuron.} The probability that one neuron realizes its row of types is computed with Gardner's formula, that is with replica symmetry inside a cell. \emph{Why:} it is exact for a perceptron with independent inputs and convex constraints. Here the normalization of each branch, the rectifier and a positive $\lambda_x+J_D$ make the cells non-convex, and the inputs of different neurons are correlated. \emph{Support:} agreement with Cover's count for the perceptron and with Monte Carlo sampling of the Gaussian integrals. \emph{If it failed:} the single-neuron rate would be overestimated, as for the perceptron with negative margin; this is the likely situation for $k_0<0$ (Section~\ref{si:cap_negk}).
\item[B5.] \emph{Plain RS and its instability.} Plain RS of the volume is reported for comparison only. Its stability test (Section~\ref{si:cap_rs}) concerns the closure B1 at fixed overlaps of the states; it fails well below $\alpha_{\mathrm{RS}}$ at all the points examined, and at the parameters of the main text it fails at 0.28--0.49 of $\alpha_c$.
\item[B6.] \emph{Cells of a given size.} The count at finite exponent (Section~\ref{si:cap_size}) assumes one overlap $Q_0$ between cells and one overlap $q_1$ inside a cell. \emph{Support:} it reduces to the count of all the cells for $n\to0$ and to the Gardner volume at $n=1$. \emph{Limits:} for $T=1$ at half the capacity the symmetry among the cells breaks above $n_c\simeq1.6$--1.7, which changes the size of the largest cells by less than 10\%; for the rectifier the cells are not convex. The right end of the lines of Fig.~\ref{fig:capacity} of the main text is therefore an estimate, and the test has not been made at other loads, margins or numbers of updates.
\item[B7.] \emph{Local entropy.} The local entropy and the volume around a cell (Section~\ref{si:cap_le}) assume replica symmetry among the groups of solutions and among the probes, and are computed for $T=1$ only. The reference built on the largest cells is not valid at short distance for linear branches, where the count at finite exponent is unstable (B6).
\end{enumerate}

\textbf{C. Choices in the definition of the model.}
\begin{enumerate}
\item[C1.] \emph{Zero-sum synapses on every branch}, with a readout margin. \emph{Why:} the magnetization that the readout requires would otherwise shift all the branch inputs. \emph{Cost:} $NR$ linear conditions, an entropy $o(N^2)$; without a readout margin nothing changes.
\item[C2.] \emph{Zero population mean of the couplings.} \emph{Why:} for $T\ge2$ a common field would send every input close to the uniform state of its label and the count would have no finite threshold (Section~\ref{si:cap_labels}). For $T=1$ it is a restriction, which lowers the count slightly (Section~\ref{si:cap_readout}); we keep it so that all $T$ refer to the same model.
\item[C3.] \emph{Majority readout, synchronous updates, $\sign(0)=+1$, no thresholds.} A learned readout is not considered. The absence of thresholds makes the network with linear branches odd in its input, which is used in Section~\ref{si:cap_delta}.
\item[C4.] \emph{Order of limits.} $N\to\infty$ first, then $R\to\infty$, with $k_0$, $k_{\mathrm{out}}$, $\lambda_x$ and $J_D$ of order one.
\end{enumerate}

\textbf{D. Inputs with class-dependent correlations} (Section~\ref{si:cap_delta}).
\begin{enumerate}
\item[D1.] \emph{Range of the correlations.} Eq.~\ref{si:eq_inputs} gives binary inputs with the correlations of Eq.~\ref{si:eq_inputcorr} for $\delta\le1/\pi$, and all the results are within this range. For $1/\pi<\delta\le1/2$ the correlation matrix is still positive, but we have no construction of such inputs and report no result.
\item[D2.] \emph{Only the pair correlations matter.} The input of a branch is taken Gaussian with the variance of Eq.~\ref{si:eq_branchvar}. \emph{Why:} it is a sum of $K$ bits with weights of order $K^{-1/2}$ and correlations of order $N^{-1/2}$. \emph{Support:} the simulation of one neuron with binary inputs reproduces the predicted label field within two standard errors.
\item[D3.] \emph{The same alignment for all neurons, and equal overlaps on all branches.} \emph{Why:} the neurons are statistically equivalent, and the readout needs the label field with the same sign on all of them. A spread of alignments among the neurons or the branches is not excluded and was not studied.
\item[D4.] \emph{Later states inherit the correlations of the input.} For the drives produced by $\bm s^t$, $t\ge1$, we keep the part of the correlations of $\bm s^t$ that comes from its overlap with the input (Eq.~\ref{si:eq_rt}) and neglect the correlations that the aligned couplings of the other neurons create in the rest of the state. \emph{Why:} the first part is fixed by the overlap $\rho_{0t}$, which the calculation already contains; the second needs the joint statistics of the alignments of different neurons, which the single-neuron description B1 does not provide. \emph{Effect:} it does not touch the first update. For the rectifier it leaves out a further source of class-dependent variance in the later drives; its sign is not established, and we expect it to add to the label field. For linear branches it is irrelevant to the label field, which vanishes by symmetry.
\item[D5.] \emph{No other alignment.} Besides $\Omega$, the synapses could align with the neuron's own row of $M$, or with $M$ as a whole. Both change the drives in opposite ways for the two classes, so they act at second order. We set them to zero and verified at 16 saddle points, for both slopes, that the unaligned solution is stable against each; for the second only an alignment proportional to the overlap of the replicas was tested. For linear branches the saddle point does not move with $\delta$, and the destabilizing term is proportional to $\delta^2$ with a negative coefficient, so the tests hold at every $\delta$. For the rectifier they were made at $\delta=0$ and not repeated at the saddle points with $\Omega>0$.
\item[D6.] \emph{No concentration on a few eigenvectors.} The cost of Eq.~\ref{si:eq_GSOmega} assumes that the synapses of a branch are not concentrated on the extreme eigenvectors of its block of $M$. The condition is satisfied at all the computed points, with the alignment at most 0.7 of the value at which it would fail.
\end{enumerate}

\textbf{E. Numerical accuracy.}
\begin{enumerate}
\item[E1.] Gaussian averages by Gauss--Hermite quadrature (8 and 5 nodes per dimension for $T\le2$); more nodes change the energetic term by less than $10^{-6}$. Stationarity conditions are solved to $10^{-8}$; the IR and annealed thresholds are converged to the digits quoted. The one-step thresholds of the volume are less precise: differences from $\alpha_{\mathrm{IR}}$ of a few $10^{-4}$ in relative value are at the level of their quadrature error.
\item[E2.] The one-step functional over the cells needs a fine grid in the family part of the drives: a uniform grid for $T=1$, and a lattice along the sharp direction for $T=3$ (Section~\ref{si:cap_breaking}). The onsets $\alpha_{\mathrm d}$ are interpolated linearly in the load between computed loads at most 2.5\% of $\alpha_c$ apart. Most of the one-step capacities for $T=3$ (starred in Table~\ref{si:tab_break3}) use an estimate of second order for the overlaps inside a cell, with an error of at most $10^{-4}\,\alpha_c$.
\item[E3.] The points of instability of plain RS at $T=2$ in Table~\ref{si:tab_grid} come from quadratic fits on grids of the type fractions; grids were re-centered until the optimum lay well inside and the fit residual was below 1\%. Those at the parameters of the main text (Table~\ref{si:tab_at}) are computed at the stationary point of plain RS with a readout margin, with $2^{15}$ quasi-random points for the test; $2^{16}$ points with a different scrambling change $\alpha_{\mathrm{AT}}$ by less than 0.05\%.
\item[E4.] For the count at finite exponent (Section~\ref{si:cap_size}), two expressions of the derivative with respect to $Q_0$ differ by $10^{-4}$ to $2\times10^{-3}$ for $T\ge2$, and one line ($T=3$, linear branches, $k_{\mathrm{out}}=0.4$) is computed on the boundary $Q_0=0$. The thin parts of the lines of Fig.~\ref{fig:capacity} of the main text, below the first computed exponent $n=0.2$, are interpolations.
\item[E5.] The local entropy is too high by 0.003, uniformly, because the hard constraints are represented by a narrow Gaussian kernel; differences smaller than about 0.01 between the quantities of Section~\ref{si:cap_le} are not significant.
\end{enumerate}

\textbf{F. Numerical searches} (Sections~\ref{si:cap_gd} and~\ref{si:cap_multi}).
\begin{enumerate}
\item[F1.] \emph{Finite size.} The searches use $N\le800$ and $R=10$, whereas the calculation takes $N\to\infty$ and then $R\to\infty$. The largest loads change by less than 8\% between $N=400$ and 800; the dependence on $R$ was not studied.
\item[F2.] \emph{What the loads mean.} The largest load reached by a search is a property of the algorithm. It is a lower bound on the load at which homogeneous solutions exist at that size, and it does not test $\alpha_c$. For $T=2$ and 3 the searches stay far below the capacities, which remain untested by numerics.
\item[F3.] \emph{Homogeneous solutions.} The count concerns the homogeneous sector, and the searches separate it from the class solutions by the effective rank of the couplings, with a threshold (0.35) that is a convention. Unrestricted searches find class solutions, for $T=3$ also above $\alpha_c$.
\item[F4.] \emph{Cell sizes.} The size of the cell of a gradient solution is measured by sampling a set that contains the cell (the zero population mean is not imposed), at $N=200$ and 400; at $N=400$ the chains have not fully converged (a drift of about 1\% per block).
\end{enumerate}

\section{Variants of the compared learning rules}
\label{si:learning_rules}

Table~\ref{tab:conditions} grades each property separately, by the hardest benchmark on which a variant of the rule that has it matches backpropagation on the same architecture (criterion and marks in the notes under it).
An exact-gradient method counts as backpropagation: backpropagation through time and recurrent backpropagation.
We order benchmarks as MNIST, Fashion-MNIST, CIFAR-10, CIFAR-100, Tiny ImageNet, ImageNet $32\times32$ and ImageNet.
Table~\ref{tab:si_conditions} lists the variants cited in the cells of Table~\ref{tab:conditions}.

Some reported comparisons do not use the same architecture for the rule and for backpropagation.
We count one of them as a match.
The marks of dendritic microcircuits rest on a reference with a similar, not identical, architecture: the microcircuit of $784$-$500$-$500$-$10$ pyramidal neurons reaches 1.96\% test error on MNIST, against 1.53\% for a $784$-$500$-$300$-$10$ network trained by backpropagation, which Sacramento et al.\ cite~\cite{sacramento2018}.
The smaller second hidden layer of the reference, if anything, favors the microcircuit.
The two networks also differ in other ways: logistic output units with targets $0.1$ and $0.8$ against softmax units with a cross-entropy loss and weight decay, and a training protocol for the reference that is not published.
We do not count a comparison between a network that infers by a recurrent relaxation and a feed-forward network, even with the same number of trainable parameters, because the architectures and the computation implemented are different.
This excludes two reported matches.
Holomorphic equilibrium propagation and non-conservative equilibrium propagation each compare their recurrent network with a feed-forward network trained by backpropagation that has the same number of trainable parameters: the first on CIFAR-10, CIFAR-100 and ImageNet $32\times32$~\cite{laborieux2022}, the second on Fashion-MNIST~\cite{scurria2026}.
We also do not count the comparison of recurrent predictive coding with recurrent backpropagation, whose networks are described only as ``similar or equivalent fully connected architectures''~\cite{salvatori2022}.

\begin{table}[h]
\centering
\caption{Variants cited in the cells of Table~\ref{tab:conditions}.}
\label{tab:si_conditions}
\footnotesize
\setlength{\tabcolsep}{4pt}
\begin{tabular}{@{}>{\raggedright\arraybackslash}p{2.5cm}>{\raggedright\arraybackslash}p{2.0cm}>{\raggedright\arraybackslash}p{5.0cm}>{\raggedright\arraybackslash}p{1.8cm}>{\raggedright\arraybackslash}p{2.3cm}>{\raggedright\arraybackslash}p{2.6cm}@{}}
\toprule
Rule & Property & Variant & Matched benchmark & Variant vs.\ reference & Harder benchmarks \\
\midrule
Equilibrium propagation (feed-forward) & No Lyapunov function required & Dyadic equilibrium propagation for non-conservative dynamics, which still uses the transposed Jacobian~\cite{scurria2026}; reference: backpropagation & CIFAR-10 & 90.69 vs 90.66\% accuracy & None reported \\
\addlinespace
Predictive coding (feed-forward) & Fast relaxation; match backpropagation & Predictive coding with negative nudging on a VGG-5 network, with 4 to 8 inference steps (the range searched)~\cite{pinchetti2025}; deeper networks fall behind (ResNet-18: 15.95 vs 58.00\%) & Tiny ImageNet & 46.40 vs 44.90\% top-1 accuracy & None reported \\
\addlinespace
Predictive coding (feed-forward) & No global coordination & Incremental predictive coding: weights updated at every inference step~\cite{salvatori2024,pinchetti2025} & CIFAR-10 & 72.54 vs 69.34\% accuracy (small convolutional network) & CIFAR-100: 56.07 vs 66.28\% (VGG-5) \\
\addlinespace
Least control (feed-forward) & No weight transport & Deep feedback control, with feedback weights learned by a local rule~\cite{meulemans2021} & Fashion-MNIST & 11.17 vs 10.60\% error & None reported \\
\addlinespace
Least control (feed-forward) & No global coordination & Strong deep feedback control: plasticity during the controlled dynamics~\cite{meulemans2022strong} & MNIST & 2.19 vs 1.83\% error & Fashion-MNIST: 12.07 vs 10.60\% error \\
\addlinespace
Equilibrium propagation (recurrent) & Match backpropagation & Equilibrium propagation with symmetric nudging (three steady states) and a softmax readout, on a convolutional network~\cite{laborieux2021}; reference: BPTT on the same network & CIFAR-10 & 11.68 vs 11.12\% error & None reported \\
\addlinespace
Equilibrium propagation (recurrent) & No weight transport & Continual vector-field equilibrium propagation: separate forward and backward weights, with local updates that are not mirrored~\cite{ernoult2020}; the backward weights start as the forward weights with half of their signs flipped at random (an angle of $90^\circ$), so their magnitudes are copied; one hidden layer (with two, 5.05 vs 2.09\% error); reference: BPTT on the same network with tied weights, trained for 30 epochs instead of 100~\cite{ernoult2019} & MNIST & 2.46 vs 2.00\% error & CIFAR-10, plain vector-field updates: 75.47 vs 9.46\% error~\cite{laborieux2021} \\
\addlinespace
Equilibrium propagation (recurrent) & No Lyapunov function required & The same run uses separate forward and backward weights and requires no energy function. & MNIST & 2.46 vs 2.00\% error & CIFAR-10, with Kolen--Pollack updates: 13.15 vs 9.46\% error~\cite{laborieux2021} \\
\addlinespace
Equilibrium propagation (recurrent) & Low precision & Fully binary networks, convolutional~\cite{laydevant2021}; reference: none on the same architecture, but no network trained by backpropagation is below the 0.17\% error of the best single network reported~\cite{byerly2021} & MNIST & 1.14 vs $\geq 0.17$\% error & None reported \\
\bottomrule
\end{tabular}
\end{table}

\end{document}